\documentclass{article} 
\usepackage{iclr2027_conference,times}

\usepackage{amsmath,amsfonts,bm}

\def\eqref#1{equation~\ref{#1}}

\def\1{\bm{1}}

\DeclareMathAlphabet{\mathsfit}{\encodingdefault}{\sfdefault}{m}{sl}
\SetMathAlphabet{\mathsfit}{bold}{\encodingdefault}{\sfdefault}{bx}{n}

\RequirePackage{fix-cm}
\usepackage{amsmath}
\usepackage{amssymb}
\usepackage{mathtools}
\usepackage{amsthm}

\usepackage{algorithm}
\usepackage{algorithmic}
\usepackage{graphicx}
\usepackage{subcaption} 
\usepackage{wrapfig}
\usepackage{booktabs}
\usepackage{array}
\usepackage{multirow}
\usepackage{colortbl}

\usepackage[dvipsnames]{xcolor}
\usepackage{bbding}

\usepackage{enumitem}
\usepackage{scrextend}

\usepackage{microtype}

\usepackage[textsize=tiny]{todonotes}

\usepackage{url}
\usepackage{hyperref}
\usepackage[capitalize,noabbrev]{cleveref}

\title{\raisebox{-0.1\baselineskip}{\includegraphics[height=1.em]{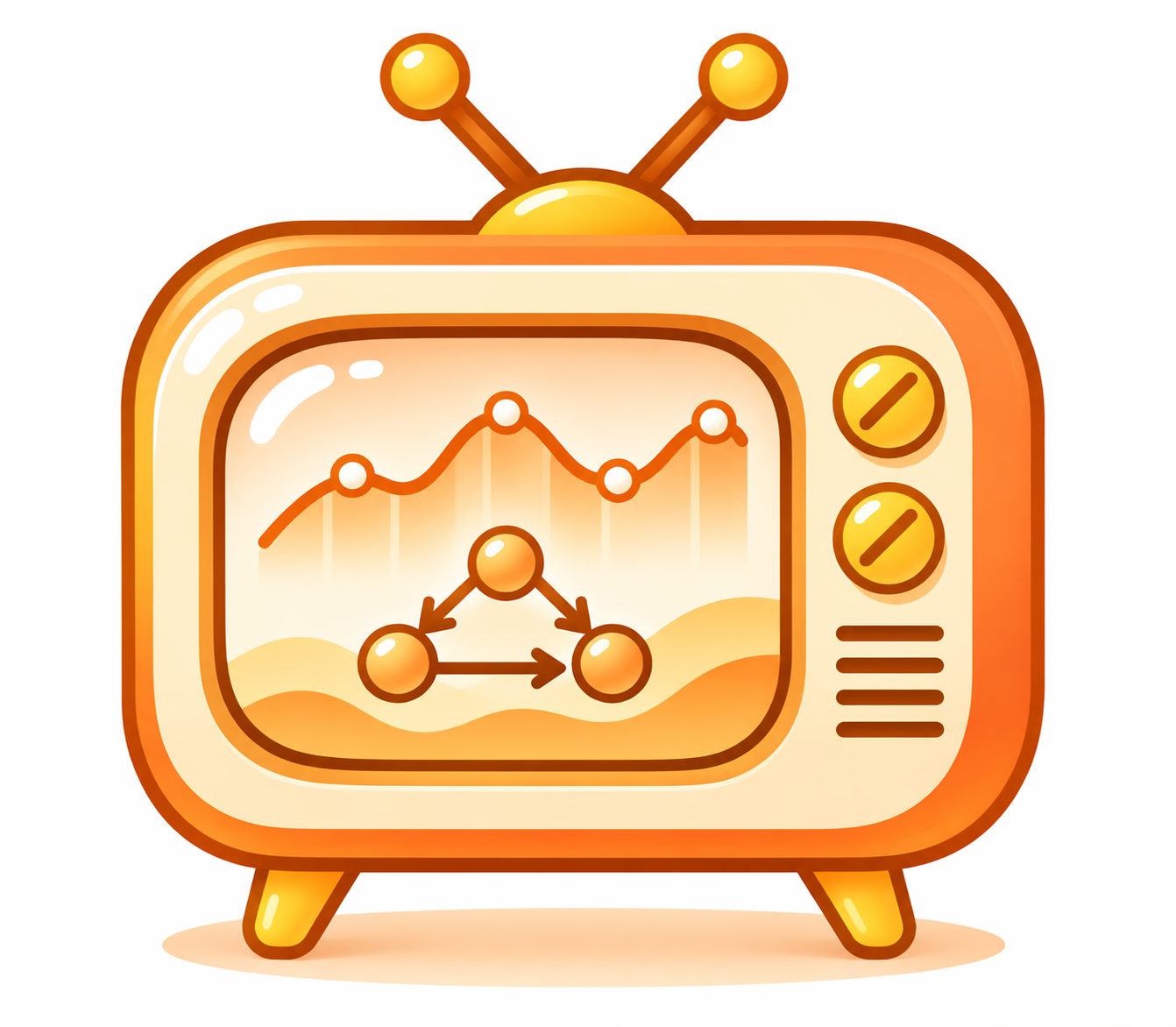}} TVTS: Learning Time-Varying Dynamics and Directed Cross-Variable Dependencies for Multivariate Time Series Forecasting}
 
\author{
Peng He$^{1}$,Yanglei Gan$^{2}$,Yao Liu$^{1}$,Run Lin$^{3}$,Peiyuan Jiang$^{1}$,Qiao Liu$^{1}$\thanks{Corresponding author} \\
$^{1}$University of Electronic Science and Technology of China \\
$^{2}$Southwest University of Nationalities \\
$^{3}$Zhejiang University \\
\texttt{\{hepenglk,darcy\_j\}@std.uestc.edu.cn,yangleigan@swun.edu.cn,}\\
\texttt{runlin@zju.edu.cn,\{liuyao,qliu\}@uestc.edu.cn}
}

\iclrfinalcopy 
\begin{document}

\maketitle

\begin{abstract}
Multivariate Time Series Forecasting (MTSF) requires jointly modeling both temporally heterogeneous patterns and cross-variable dependencies. However, many recent designs rely on time-invariant temporal filters and symmetric similarity for variable interactions, which limits the faithful representation of position-dependent temporal dynamics and directional information propagation. To address these challenges, we propose the \textbf{T}ime-\textbf{V}arying Directed Geometry framework for Multivariate \textbf{T}ime \textbf{S}eries Forecasting (\textbf{TVTS}). For temporal modeling, we introduce a Time-Varying Convolutional Filter that learns distinct spectral responses across relative temporal positions through a structured basis expansion, thereby relaxing the shift-invariance assumption of conventional filters. For cross-variable modeling, we propose Directed Geometric Clustering, which constructs a sparse anisotropic topology to represent non-reciprocal predictive dependencies beyond symmetric similarity. Extensive experiments on diverse and challenging real-world benchmarks demonstrate that TVTS consistently achieves state-of-the-art forecasting performance with high computational efficiency across forecasting horizons. Code is available at \url{https://github.com/AONE-NLP/TVTS-main}.
\end{abstract}

\section{Introduction}

\begin{wrapfigure}[19]{r}{0.48\textwidth}
    \vspace{-3em}
    \centering
    \includegraphics[width=\linewidth]{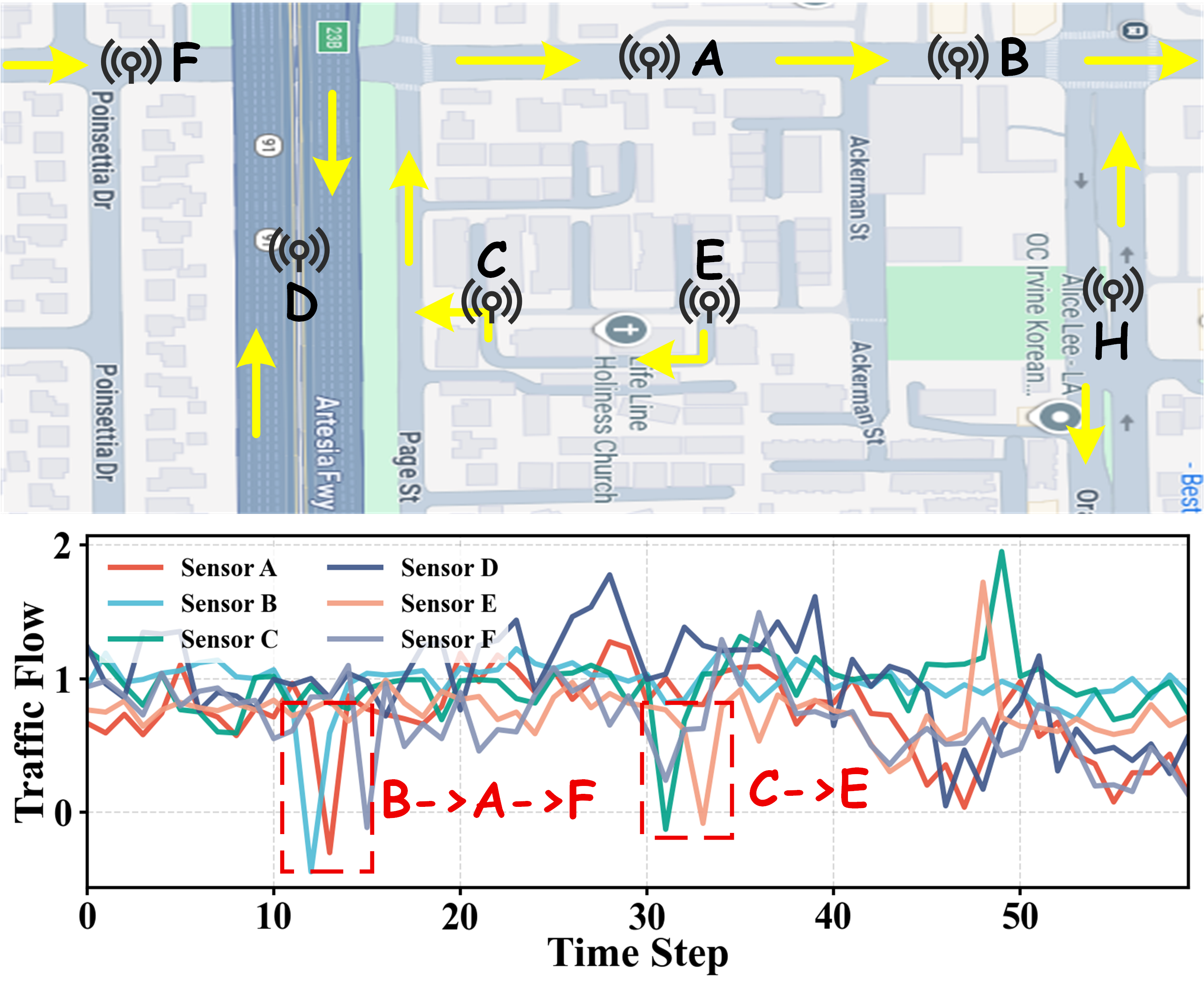}
    \vspace{-2em}
    \caption{
    Example of directional propagation across interconnected traffic sensor networks. The red dashed boxes highlight the propagation paths
    $B \rightarrow A \rightarrow F$ and $C \rightarrow E$,
    demonstrating that dependencies are governed by directed
    connectivity rather than mutual similarity.
    }
    \label{fig:tvts_inter}
\end{wrapfigure}

Multivariate Time Series Forecasting (MTSF) is central to real-world applications such as energy \cite{guo2015ecomark, deb2017review}, traffic \cite{lippi2013short,cirstea2022towards}, finance \cite{cao2003support,sezer2020financial}, and weather \cite{karevan2020transductive}. Given that these systems involve coupled variables evolving over time, accurate forecasting demands models that can capture both intra-series temporal dynamics and inter-series correlations. To capture these patterns, various approaches have been developed, ranging from Convolutional Neural Networks (CNNs) \cite{wu2023timesnet,donghao2024moderntcn} and Recurrent Neural Networks (RNNs) \cite{lai2018modeling} to Graph Neural Networks (GNNs) \cite{cai2024msgnet,huang2023crossgnn} and Multi-layer Perceptron models \cite{zeng2023transformers}. Recently, Transformers have emerged as a prominent choice for MTSF \cite{liu2024itransformer,wang2024card,nie2023a}, owing to their ability to model long-range dependencies within complex temporal data.

Despite their success, self-attention mechanisms face fundamental limitations due to their lack of inductive bias towards sequential structure. While position embeddings provide absolute temporal context, self-attention treats all positions via pairwise correlations without prioritizing local proximity \cite{wang2022antioversmoothing,shin2024attentive,he2026fait}. This global receptive field makes it difficult to capture fine-grained, localized patterns effectively. To compensate, recent models integrate convolutional layers to extract local temporal features \cite{wu2023timesnet,donghao2024moderntcn} or introduce frequency-domain components to emphasize periodic and high-frequency signals \cite{yi2024filternet,piao2024fredformer}. However, these approaches are typically time-invariant, applying a shared filtering response across all temporal positions \cite{liu2025timebridge,qiu2025duet}. When temporal statistics vary across positions, such static designs inadequately capture evolving dynamics.

Beyond temporal locality, modeling the complex interactions among variables (channels) is equally critical \cite{nie2023a,liu2024itransformer}. In multivariate systems, different channels often exhibit heterogeneous temporal evolution \cite{qiu2024tfb}, where the predictive accuracy for a specific channel relies on leveraging information from correlated counterparts \cite{wang2024timexer}. Existing approaches often assume an ``\textit{all-to-all}" structure, which introduces redundancy and noise \cite{zhang2023crossformer,wang2024card}. Alternative methods seek to mitigate this issue by partitioning series into disjoint clusters \cite{liu2024dgcformer}, employing metric-based soft clustering \cite{qiu2025duet,gao2025bidirectional}, or filtering dependencies over learned graphs \cite{zhao2023multiple,hu2025timefilter}.

However, these methods overlook the intrinsic topological constraints of real-world systems \cite{seversky2016time}. As illustrated in Figure \ref{fig:tvts_inter}, physical dependencies are predominantly \textbf{directed} and \textbf{asymmetric} rather than mutual. For instance, consider a traffic congestion event originating at Sensor $B$. This disturbance propagates downstream, affecting Sensor $A$ and subsequently Sensor $F$ with a discernible temporal lag. Crucially, this relationship is non-reciprocal, as a fluctuation at sensor $F$ has no retroactive effect on the upstream traffic at $B$ and $A$. Current approaches typically encode relations as symmetric similarity, which cannot express directional propagation \cite{qiu2025duet,gao2025bidirectional}. Consequently, they often fail to capture the intrinsic geometric structure of multivariate systems, where dependencies are governed by directed connectivity rather than mutual similarity.

To address these limitations, we propose the \textbf{T}ime-\textbf{V}arying Directed Geometry framework for \textbf{T}ime \textbf{S}eries (\textbf{TVTS}). Inspired by graph signal processing, we substitute static convolutional kernels with a \textit{Time-Varying Convolutional Filter (TVCF)} module (Section~\ref{sec_TVCF}). This component learns position-specific spectral responses to model temporal heterogeneity, relaxing the shift-invariance assumption of standard convolution. Furthermore, to decode the non-reciprocal dependencies of multivariate systems, we design a \textit{Directed Geometric Clustering (DGC)} module (Section~\ref{sec:graph_learning}). By leveraging direction-aware metric learning and Top-$k$ sparsification, DGC constructs an anisotropic topology that distinguishes non-reciprocal predictive dependencies from symmetric similarity. Integrating these components, TVTS incorporates \textit{topology-guided fusion} and \textit{frequency-domain residual prediction} mechanisms (Section~\ref{sec_TGF}) to synergize spatio-temporal contexts and iteratively refine forecasting precision. Experiments demonstrate that TVTS achieves state-of-the-art (SOTA) performance across benchmarks in both long- and short-term forecasting. Our contributions are three-fold:

\vspace{-0.8em}
\begin{itemize}[leftmargin=*] 
    \item We propose TVTS, a unified forecasting framework that jointly models position-dependent temporal dynamics and directed cross-variable dependencies, providing a principled solution to the limitations of shift-invariant temporal filtering and reciprocal variable interactions.
    \vspace{-0.3em}
    \item We develop two core components, TVCF and DGC. TVCF learns compact position-specific spectral responses to capture temporal heterogeneity, while DGC constructs a sparse anisotropic topology through source--target decoupling to model non-reciprocal predictive dependencies.
    \vspace{-0.3em}
    \item Comprehensive experiments across diverse real-world datasets demonstrate that TVTS consistently achieves SOTA performance in both long- and short-term forecasting. Extensive ablations, visualizations, and statistical analyses further validate the effectiveness and robustness of TVTS.
\end{itemize}
 
\section{Related Works}

\subsection{Deep Architectures and Filter in MTSF}
Deep learning for MTSF has evolved from complex \textbf{Transformer-based} architectures \cite{zhou2021informer, liu2024itransformer,he2026asynformer,zhang2026emaformer} to efficient \textbf{MLP-based} models \cite{zeng2023transformers,wang2023timemixer,tang2025unlocking}, demonstrating that structurally minimalist linear layers can rival attention mechanisms with superior computational efficiency.

Concurrent with these backbone evolutions, extensive research has focused on explicit feature extraction through specialized filtering mechanisms. This encompasses \textbf{CNNs} \cite{sen2019think, wu2023timesnet,chen2024forecasting} for local feature extraction, \textbf{GNNs} \cite{yu2018spatio,lan2022dstagnn,cai2024msgnet} for modeling inter-variable correlations, and a recent paradigm shift towards \textbf{frequency-domain learning} \cite{yi2023frequency,yi2024filternet,xu2024fits,piao2024fredformer,wang2025fredf,wang2025filterts,Yue25FreEformer,qiu2026bridging} to capture global periodic trends. Despite their diversity, as summarized in the ``Filter Mechanism" column of Table \ref{related}, these methodologies share a critical limitation: they predominantly employ a \textbf{Fixed Filter} mechanism. Whether applying static convolutional kernels or time-invariant frequency transforms, the unified application of identical filters across the entire sequence makes it difficult to capture evolving dynamics or location-specific shifts, thereby limiting adaptability to data characterized by significant local statistical shifts.

\begin{wraptable}[16]{r}{0.498\textwidth}
    \vspace{-1em}
    \centering
    \captionsetup{
        font=small,
        justification=justified,
        singlelinecheck=false,
        skip=3pt
    }
    \caption{
        Qualitative paradigm comparison.
        CI, CD, and CS denote Channel Independence, Channel Dependence,
        and Channel Selectivity, respectively. More
        ``\textcolor{green}{\CheckmarkBold}'' symbols indicate better
        performance or efficiency.
    }
    \label{related}
    \fontsize{5.8pt}{6.1pt}\selectfont
    \renewcommand{\arraystretch}{1}
    \setlength{\tabcolsep}{1.pt}
    \resizebox{\linewidth}{!}{
    \begin{tabular}{@{}c|ccccc@{}}
    \toprule
    Model &
    \begin{tabular}[c]{@{}c@{}}Filter\\Mechanism\end{tabular} &
    \begin{tabular}[c]{@{}c@{}}Channel\\Strategy\end{tabular} &
    \begin{tabular}[c]{@{}c@{}}Directed\\Topology\end{tabular} &
    \begin{tabular}[c]{@{}c@{}}Inference\\Efficiency\end{tabular} &
    \begin{tabular}[c]{@{}c@{}}Predictive\\Performance\end{tabular} \\
    \midrule
    Dlinear \citeyearpar{zeng2023transformers}
    & \textcolor{red}{\XSolidBrush}
    & CI
    & \textcolor{red}{\XSolidBrush}
    & \textcolor{green}{\CheckmarkBold \CheckmarkBold}
    & \textcolor{red}{\XSolidBrush} \\

    PatchTST \citeyearpar{nie2023a}
    & \textcolor{red}{\XSolidBrush}
    & CI
    & \textcolor{red}{\XSolidBrush}
    & \textcolor{red}{\XSolidBrush}
    & \textcolor{red}{\XSolidBrush} \\
    \midrule
    TimesNet \citeyearpar{wu2023timesnet}
    & Fixed
    & CD
    & \textcolor{red}{\XSolidBrush}
    & \textcolor{red}{\XSolidBrush}
    & \textcolor{red}{\XSolidBrush} \\
    CARD \citeyearpar{wang2024card}
    & \textcolor{red}{\XSolidBrush}
    & CD
    & \textcolor{red}{\XSolidBrush}
    & \textcolor{red}{\XSolidBrush}
    & \textcolor{green}{\CheckmarkBold} \\
    MSGNet \citeyearpar{cai2024msgnet}
    & Fixed
    & CD
    & \textcolor{red}{\XSolidBrush}
    & \textcolor{red}{\XSolidBrush}
    & \textcolor{red}{\XSolidBrush} \\
    FilterNet \citeyearpar{yi2024filternet} & Fixed & CD & \textcolor{red}{\XSolidBrush} &  \textcolor{green}{\CheckmarkBold \CheckmarkBold} & \textcolor{red}{\XSolidBrush} \\
    FilterTS \citeyearpar{wang2025filterts}
    & Fixed
    & CD
    & \textcolor{red}{\XSolidBrush}
    & \textcolor{green}{\CheckmarkBold}
    & \textcolor{green}{\CheckmarkBold} \\
    Fredfm. \citeyearpar{piao2024fredformer}
    & Fixed
    & CD
    & \textcolor{red}{\XSolidBrush}
    & \textcolor{red}{\XSolidBrush}
    & \textcolor{green}{\CheckmarkBold \CheckmarkBold} \\
    \midrule
    BIM$^3$ \citeyearpar{gao2025bidirectional}
    & Fixed
    & CS
    & \textcolor{red}{\XSolidBrush}
    & \textcolor{green}{\CheckmarkBold}
    & \textcolor{green}{\CheckmarkBold \CheckmarkBold} \\
    DUET \citeyearpar{qiu2025duet}
    & Fixed
    & CS
    & \textcolor{red}{\XSolidBrush}
    & \textcolor{green}{\CheckmarkBold}
    & \textcolor{green}{\CheckmarkBold \CheckmarkBold} \\
    \midrule
    TVTS (Ours)
    & Time-Varying
    & CS
    & \textcolor{green}{\CheckmarkBold}
    & \textcolor{green}{\CheckmarkBold \CheckmarkBold}
    & \textcolor{green}{\CheckmarkBold \CheckmarkBold} \\
    \bottomrule
    \end{tabular}
    }
\end{wraptable}

\subsection{Cross-Variable Modeling in MTSF}
Effective variable correlation modeling is pivotal for MTSF. Contemporary approaches can be broadly categorized into three paradigms: First, \textbf{Channel Independence (CI)} strategy ensures robustness by modeling variates individually to mitigate spurious correlations \cite{nie2023a, zeng2023transformers,xu2024fits}; however, it inherently overlooks inter-variable dependencies, often yielding suboptimal performance in complex systems \cite{liu2024itransformer}. Conversely, \textbf{Channel Dependence (CD)} approaches capture global interactions via joint embeddings \cite{liu2024itransformer,han2024capacity,wang2024card}. Yet, they face risks of over-smoothing and noise amplification in high-dimensional settings, as they tend to indiscriminately aggregate information from irrelevant or conflicting channels.

To reconcile this trade-off, \textbf{Channel Selectivity (CS)} methods introduce
hybrid mechanisms that preserve individual channel independence while
permitting selective influence from informative peers
\cite{zhao2023multiple,shang2024ada,donghao2024moderntcn,wu2025catch}.
Some approaches construct learned spatial-temporal graphs to adaptively capture and filter
informative inter-channel or patch-level dependencies
\cite{zhao2023multiple,hu2025timefilter,wang2026deep}.
In parallel, recent methods such as DUET \cite{qiu2025duet} and
BIM$^3$ \cite{gao2025bidirectional} employ frequency-domain metric
learning for soft clustering. However, these approaches mainly determine
which relationships should be retained through correlation or similarity,
while overlooking interaction directionality and thus failing to distinguish directional predictive influence from symmetric association.



\section{Preliminary}

\noindent\textbf{Problem Statement.}
Let
$\mathbf{X}=[\mathbf{x}_{1},\ldots,\mathbf{x}_{L}]
\in\mathbb{R}^{N\times L}$
denote a multivariate historical sequence, where
$\mathbf{x}_{t}\in\mathbb{R}^{N}$ contains the observations of
$N$ variables at timestamp $t$, and $L$ is the look-back length.
Given $\mathbf{X}$, multivariate time-series forecasting aims to
predict the subsequent $H$ timestamps,
\mbox{$\mathbf{Y}=[\mathbf{y}_{L+1},\ldots,\mathbf{y}_{L+H}]
\in\mathbb{R}^{N\times H}$}.
We parameterize the forecasting function as
$\mathcal{F}_{\theta}:\mathbb{R}^{N\times L}
\rightarrow\mathbb{R}^{N\times H}$, producing
$\widehat{\mathbf{Y}}=\mathcal{F}_{\theta}(\mathbf{X})$.
Given a training set
$\mathcal{D}=\{(\mathbf{X}^{(i)},\mathbf{Y}^{(i)})\}_{i=1}^{M}$,
the model parameters are optimized by minimizing the forecasting
error across all samples, variables, and prediction steps:
\begin{equation}
\theta^{*}
=
\arg\min_{\theta}
\frac{1}{MNH}
\sum_{i=1}^{M}
\sum_{n=1}^{N}
\sum_{h=1}^{H}
\ell\!\left(
Y_{n,h}^{(i)},
\left[\mathcal{F}_{\theta}
\!\left(\mathbf{X}^{(i)}\right)\right]_{n,h}
\right),
\label{eq:problem_statement}
\end{equation}
where $\ell(\cdot,\cdot)$ denotes the forecasting loss, such as the
Mean Squared Error (MSE).

\noindent \textbf{Graph Signal Processing for Time Series.}\label{GDPTS} 
We formulate multivariate time series via Graph Signal Processing (GSP) by modeling the look-back length $L$ as a signal supported on a Directed Cyclic Graph (DCG). The underlying topology is encoded by a circulant graph shift operator $\mathbf{S} = \mathbf{\Phi} \mathbf{D} \mathbf{\Phi}^{-1}$, where $\mathbf{\Phi} \in \mathbb{C}^{L \times L}$ represents the orthonormal graph Fourier basis and $\mathbf{D} = \text{diag}(\lambda_0, \dots, \lambda_{L-1})$ denotes the spectral eigenvalues. Unlike canonical shift-invariant filters \cite{yi2024filternet}, time-varying filters accommodate non-stationary dynamics by assigning position-specific weights. Leveraging node-variant graph filters \cite{segarra2017optimal,gama2022node}, we allocate unique filter coefficients to individual nodes to model non-stationarity. Formally, we define a filter tap matrix $\mathbf{W} \in \mathbb{R}^{L \times (K+1)}$, where the $k$-th column $\mathbf{w}_k$ governs the $k$-th order shift response. Leveraging a structured Vandermonde matrix $\mathbf{\Lambda} \in \mathbb{C}^{L \times (K+1)}$ (with $\mathbf{\Lambda}_{i,k} = \lambda_i^k$) derived from graph frequencies, the filtering operation admits a computationally efficient spectral representation. The mapping from input $\mathbf{x}$ to output $\mathbf{y}$ is formulated as follows (Please refer to Appendix \ref{proof_TVCF_app} for more details):
\begin{equation}
\label{eq:nvgf}
\begin{aligned}
    \mathbf{y} &= \sum_{k=0}^{K} \text{diag}(\mathbf{w}_k) \mathbf{S}^k \mathbf{x} \iff \mathbf{y} = \left( \mathbf{\Phi} \odot (\mathbf{W} \mathbf{\Lambda}^\top) \right)\tilde{\mathbf{x}},
\end{aligned}
\end{equation}
where $\tilde{\mathbf{x}}=\mathbf{\Phi}^{-1} \mathbf{x}$ denotes the Graph Fourier Transform (GFT) of the input. The term $\mathbf{\Phi}\odot(\mathbf{W}\mathbf{\Lambda}^{\top})$
constitutes a learnable time-varying convolution kernel that assigns distinct spectral responses across temporal positions, effectively capturing localized temporal variations.


\begin{figure*}[t]
  \centering
  \includegraphics[width=0.95\linewidth]{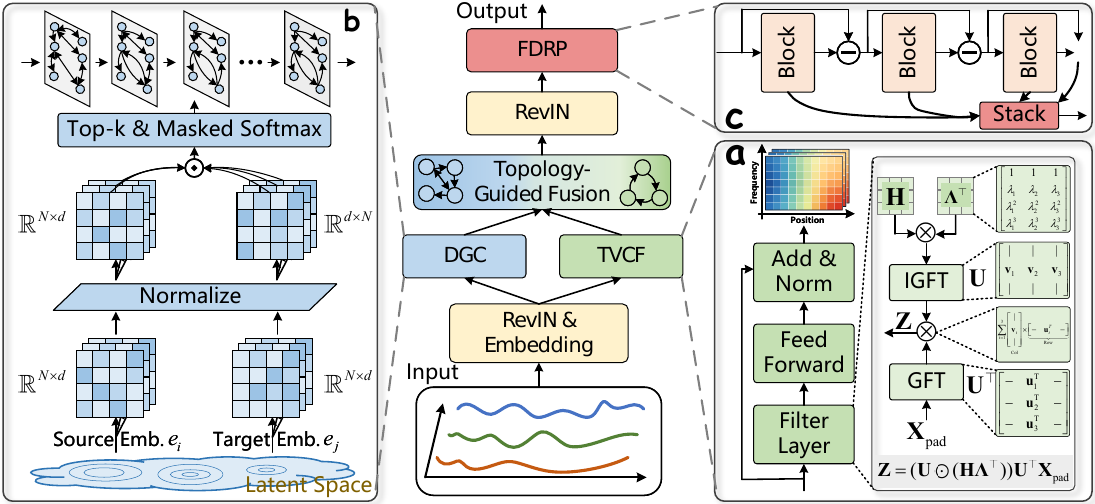}
    \caption{The framework of TVTS consists of three components: \textbf{(a) Time-Varying Convolutional Filter (TVCF)} models temporal evolution on a Directed Cyclic Graph via Graph Fourier Transform (GFT) and position-specific filter taps parameterized by Vandermonde matrix $\mathbf{\Lambda}$ to capture spectral variations; \textbf{(b) Directed Geometric Clustering (DGC)} learns an anisotropic mask from cosine similarity to build a sparse directed topology for directional dependencies; \textbf{(c) Frequency-Domain Residual Prediction (FDRP)} progressively refines forecasts through stacked spectral residual blocks.}
  \label{fig:model}
\end{figure*}


\section{Proposed Method}
\subsection{Series Representation}
Following standard practices to address distribution discrepancies, we first normalize the input using Reversible Instance Normalization (RevIN) \cite{kim2021reversible}, which operates independently on each input variable. To represent the history on a DCG, we append a zero buffer with length $P_{\mathrm{buf}}$:
\begin{equation}
    \mathbf{X}_{\text{pad}} = \text{Concat}(\mathbf{X}, \mathbf{P}) \in \mathbb{R}^{L_{\mathrm{pad}} \times N},
    \qquad \mathbf{P}=\mathbf{0}_{P_{\mathrm{buf}}\times N},
    \qquad L_{\mathrm{pad}}=L+P_{\mathrm{buf}}.
\end{equation}
For shift orders $q=0,\ldots,K$, complete elimination of circular wrap-around at the retained positions requires $P_{\mathrm{buf}}\ge K$. Appendix~\ref{app:dcg_justification} establishes this condition for position-dependent filters. The reported experiments follow the original convention $P_{\mathrm{buf}}=K-1$, which permits a highest-order contribution from the last historical observation to the first retained position without introducing future-target leakage. Accordingly, we do not claim complete elimination of boundary artifacts under this convention; Appendix~\ref{app:padding_boundary} provides the corresponding proof and boundary-case analysis.

\subsection{Time-Varying Convolutional Filtering} \label{sec_TVCF}
Prevailing MTSF models typically employ time-invariant convolutional kernels \cite{wu2023timesnet} or fixed frequency-domain transforms \cite{yi2024filternet}. However, these static designs apply a shared response across temporal positions, limiting their ability to represent position-dependent spectral variations. To overcome this rigidity, we propose the \textbf{Time-Varying Convolutional Filter (TVCF)}, which models temporal heterogeneity by learning position-specific spectral representations.

As illustrated in Figure \ref{fig:model} (a), TVCF performs position-varying spectral filtering on the extended sequence. Inspired by Eq. (\ref{eq:nvgf}), the GFT step and the reconstruction can be formulated as:
\begin{equation}
\label{gft_igft}
\mathbf{Z}
=
\mathcal{T}\!\left(
\left[\mathbf{U}\odot
\left(\mathbf{H}\mathbf{\Lambda}^{\top}\right)\right]
\widetilde{\mathbf{X}}_{\mathrm{pad}}
\right)
=
\mathcal{T}\!\left(
\left[\mathbf{U}\odot
\left(\mathbf{H}\mathbf{\Lambda}^{\top}\right)\right]
\mathbf{U}^{\top}\mathbf{X}_{\mathrm{pad}}
\right)
\in\mathbb{R}^{L\times N},
\end{equation}
where $\mathbf{U}^{\top}$ denotes the GFT basis matrix derived from the
cyclic shift operator, while $\mathbf{U}$ provides the corresponding
reconstruction basis. $\mathbf{\Lambda}$ represents the corresponding eigenvalues, and $\mathbf{H}$ contains
the position-specific filter coefficients. Their product
$\mathbf{H}\mathbf{\Lambda}^{\top}$ therefore
defines the time-varying frequency response. Finally,
$\mathcal{T}(\cdot)$ removes the padding buffer and restores the original
sequence length $L$.

Notably, to model position-dependent filters without introducing an unstructured parameter matrix, we factorize the learnable filter $\mathbf{H}$ through a structured basis expansion:
\begin{equation}
\label{H_C_B}
\overline{\mathbf{B}}_{m,:} = \frac{\mathbf{B}_{m,:}}{\|\mathbf{B}_{m,:}\|_{2} + \varepsilon}, \qquad 
\mathbf{H} = \mathbf{C}\overline{\mathbf{B}} \in \mathbb{C}^{L_{\text{pad}}\times(K+1)},
\end{equation}
where $\mathbf{B}\in\mathbb{C}^{M\times(K+1)}$ denotes the shared complex-valued basis and $\mathbf{C}\in\mathbb{R}^{L_{\mathrm{pad}}\times M}$  contains learnable position-specific coefficients. We normalize each complex basis vector independently as $\overline{\mathbf{B}}_{m,:}=\mathbf{B}_{m,:}/(\|\mathbf{B}_{m,:}\|_{2} + \varepsilon)$, and construct the position-dependent filter matrix as $\mathbf{H}=\mathbf{C}\overline{\mathbf{B}}$. Finally, feed-forward-based refinement further improves the learned temporal representations.

\subsection{Directed Geometric Clustering}
\label{sec:graph_learning}
Many real-world multivariate systems exhibit non-reciprocal predictive dependencies, such that the influence of one variable on another can be asymmetric. However, symmetric similarity-based methods are limited in explicitly representing such anisotropic information flow \cite{qiu2025duet,gao2025bidirectional}. To address this, we propose \textbf{Directed Geometric Clustering (DGC)}, which learns a sparse, asymmetric topology as a predictive inductive bias for modeling directed cross-variable interactions within the topology-guided attention mechanism (as illustrated in Figure~\ref{fig:model} (b)).

Specifically, we quantify the directed dependency between variables by computing an asymmetric adjacency matrix $\mathbf{A} \in \mathbb{R}^{N \times N}$ via a dual-embedding interaction mechanism (more on Appendix \ref{app:dgc_theory}):
\begin{equation}
    \mathbf{A}_{ij} =\tanh\!\left(\alpha\mathbf{E}_s\mathbf{E}_t^{\top}
\right)= \tanh\left(\alpha \cdot \frac{\mathbf{e}_{i,s} (\mathbf{e}_{j,t})^\top}{\|\mathbf{e}_{i,s}\|_2 \|\mathbf{e}_{j,t}\|_2}\right),
\end{equation}
where $\mathbf{e}_{i,s}, \mathbf{e}_{i,t} \in \mathbb{R}^{d}$ represent the source ($\mathbf{E}_s$) and target ($\mathbf{E}_t$) embeddings for variable $i$, respectively, and $\alpha$ is a scaling factor controlling saturation. Notably, this source-target separation breaks the symmetry assumption (i.e., $\mathbf{A}_{ij} \neq \mathbf{A}_{ji}$), enabling the precise modeling of directional flows.

To further eliminate noisy correlations and ensure computational efficiency, we refine $\mathbf{A}$ into a sparse topological mask $\mathbf{M}$ using a hard-thresholding strategy:
\begin{equation}\label{m_learned}
    \mathbf{M}_{ij} = \begin{cases} \mathbf{A}_{ij} & \text{if } \mathbf{A}_{ij} \in \text{Top-}k(\mathbf{A}_{i,:}) \\ 0 & \text{otherwise} \end{cases},
\end{equation}
where $k (k \leq N)$ determines the sparsity budget by retaining only the most significant neighbors. The resulting mask $\mathbf{M}$ is subsequently normalized via Masked $\mathrm{Softmax(\cdot)}$ and injected into the decoder as a structural bias, effectively functioning as a spatial geometric clustering operator.

\subsection{Fusion Attention and Prediction Layer} 
\label{sec_TGF}
To synthesize the dynamic features $\mathbf{Z}$ extracted by TVCF (Section~\ref{sec_TVCF}) and the spatial topology $\mathbf{M}$ derived from DGC (Section~\ref{sec:graph_learning}), we introduce the \textbf{Topology-Guided Fusion (TGF)} attention mechanism (Appendix Figure~\ref{AttENTION_app}). Instead of relying on dense all-to-all attention, TGF utilizes the sparse adjacency matrix $\mathbf{M}$ as a structural prior to regulate cross-variable information flow.

We project the temporal features $\mathbf{Z}$ into a latent representation
$\mathbf{Z}'\in\mathbb{R}^{N\times D}$. The learned topology is then
introduced as an additive structural mask in the attention computation:
\begin{equation}
\label{eq:tgf_attention}
\mathbf{Z}_{\mathrm{TGF}}
=
\operatorname{Att}_{\mathbf{M}}(\mathbf{Q},\mathbf{K},\mathbf{V})
=
\operatorname{Softmax}\!\left(
\frac{(\mathbf{Z}'\mathbf{W}_{Q})
      (\mathbf{Z}'\mathbf{W}_{K})^{\top}}{\sqrt{D}}
+\psi(\mathbf{M})
\right)
(\mathbf{Z}'\mathbf{W}_{V})
\in\mathbb{R}^{N\times D},
\end{equation}
where $\mathbf{W}_{Q},\mathbf{W}_{K},\mathbf{W}_{V}\in
\mathbb{R}^{D\times D}$ are learnable projection matrices, yielding
$\mathbf{Q},\mathbf{K},\mathbf{V}\in\mathbb{R}^{N\times D}$.
The masking function $\psi(\mathbf{M})$ assigns zero to connected pairs
and a large negative value to disconnected pairs, thereby restricting
cross-variable information flow to the learned directed topology.

Following Transformer-style refinement \cite{vaswani2017attention}, the topology-aware representation is processed by a position-wise FFN with residual connection and Layer Normalization (LNorm):
\begin{equation}
\label{TGF_eq}
\hat{\mathbf{Z}}
=
\operatorname{LNorm}\!\left(
\mathbf{Z}' + \operatorname{FFN}(\mathbf{Z}_{\mathrm{TGF}})
\right)
=
\operatorname{LNorm}\!\left(
\mathbf{Z}' +
\operatorname{FFN}\!\left(
\operatorname{Att}_{\mathbf{M}}
(\mathbf{Q},\mathbf{K},\mathbf{V})
\right)
\right)
\in\mathbb{R}^{N\times D},
\end{equation}

\textbf{Frequency-Domain Residual Prediction (FDRP).}
To further refine forecasting precision, we employ $I$ stacked residual blocks in the frequency domain (Appendix Figure~\ref{FDRP_app}). Let $\mathbf{R}^{(0)} = \hat{\mathbf{Z}}$ denote the initial residual derived from the TGF output (Eq. \ref{TGF_eq}). Each block bridges the length mismatch between look-back window $L$ and horizon $H$ using a complex upsampler $\phi$ and spectral modulator $\mathcal{W}$:
\begin{equation}
\label{eq:fdrp}
\tilde{\mathbf{O}}^{(i)}
=
\mathcal{F}^{-1}\!\left[
\phi\!\left(\mathcal{F}(\mathbf{R}^{(i-1)})\right)
\odot
\mathcal{W}\!\left(\mathcal{F}(\mathbf{R}^{(i-1)})\right)
\right],
\end{equation}
where $\mathcal{F}$ and $\mathcal{F}^{-1}$ denote the Fast Fourier Transform (FFT) and its inverse, respectively. The output $\tilde{\mathbf{O}}^{(i)}$ is split into reconstruction $\hat{\mathbf{X}}^{(i)}$ and prediction $\hat{\mathbf{Y}}^{(i)}$ to recursively update the residual and accumulate the final forecast $\hat{\mathbf{Y}}=\sum_{i=1}^{I}\hat{\mathbf{Y}}^{(i)}\in\mathbb{R}^{N\times H}$. Further details are provided in Appendix~\ref{app:fdrp_details}, and the overall pseudocode of TVTS is presented in Algorithm~\ref{alg:tvts_overall}.

\subsection{Learning Objective}
The overall objective function combines basis-diversity regularization and time-frequency loss:
\begin{equation}
\mathcal{L}
=
\mathcal{L}_{\mathrm{pred}}
+
\lambda\mathcal{L}_{\mathrm{ortho}}, \quad \lambda \in [0, 1].
\end{equation}
\noindent\textbf{Basis-Diversity Regularization ($\mathcal{L}_{\mathrm{ortho}}$).}
To encourage diversity in the spectral basis $\mathbf{B}$ (Eq.~\ref{H_C_B}), we penalize pairwise correlations of its real and imaginary components. Components are independently row-normalized: $\tilde{\mathbf{B}}_{p,m,:}=\mathbf{B}_{p,m,:}/\|\mathbf{B}_{p,m,:}\|_2$ for nonzero rows. The regularizer remains:
\begin{equation}
    \mathcal{L}_{\mathrm{ortho}} = \sum_{p \in \{\mathrm{real}, \mathrm{imag}\}} \|\tilde{\mathbf{B}}_{p} \tilde{\mathbf{B}}_{p}^\top - \mathbf{I}_M\|_F^2.
    \label{eq:basis_diversity_regularizer}
\end{equation}
Here, $\mathbf{I}_M$ is the $M\times M$ identity matrix. This regularization encourages basis diversity without imposing an exact orthogonality constraint. When $M>K+1$, the Gram matrix has rank at most $K+1<M$ and cannot equal $\mathbf{I}_M$. For unit-norm rows, each component's penalty is bounded below by $M^2/(K+1)-M>0$. Appendix~\ref{app:basis_diversity} provides the proof and the normalization assumptions.

\noindent\textbf{Time-Frequency Consistency Loss ($\mathcal{L}_{\text{pred}}$).}
To ensure accuracy in both domains, we define
\begin{equation}
    \mathcal{L}_{\text{pred}} = (1 - \beta) \|\mathbf{Y} - \hat{\mathbf{Y}}\|^2 + \beta \|\mathcal{F}(\mathbf{Y}) - \mathcal{F}(\hat{\mathbf{Y}})\|_1, \quad \beta \in [0, 1].
\end{equation}

\section{Experiment}

\subsection{Experimental Setups}
\noindent\textbf{Datasets. }We evaluate TVTS on 17 real-world multivariate time series datasets covering energy, traffic, meteorology, and finance. For standard long-term and short-term forecasting, we use widely adopted benchmarks, including \textbf{ETT (ETTh1/h2/m1/m2)}, \textbf{Weather}, \textbf{Electricity (ECL)}, \textbf{Traffic}, \textbf{Exchange}, and \textbf{PEMS (PEMS03/04/07/08)}. To further assess \textit{DGC} and \textit{TVCF} under higher dimensionality and stronger dynamics, we additionally include five more challenging datasets: \textbf{DowJones}, \textbf{Wiki}, \textbf{METR-LA}, \textbf{COVID-19}, and \textbf{NASDAQ}. Detailed statistics are reported in Appendix \ref{Datasets_app}.

\noindent\textbf{Baselines. } We compare TVTS with representative state-of-the-art (SOTA) methods across four distinct categories:
(i) \textbf{Linear-based models:} GTR \cite{cao2026enhancing}, TimePro \cite{ma2025timepro}, TFPS \cite{sun2025learning}, TimeMixer++ \cite{wang2025timemixer}, TimeMixer \cite{wang2023timemixer}, TimesNet \cite{wu2023timesnet}, DLinear \cite{zeng2023transformers};
(ii) \textbf{Transformer-based models:} DistDF \cite{wang2026distdf}, CARD \cite{wang2024card}, iTransformer \cite{liu2024itransformer}, Leddam \cite{yu2024revitalizing}, PatchTST \cite{nie2023a}, Crossformer \cite{zhang2023crossformer};
(iii) \textbf{Frequency-domain models:} FACT \cite{wang2026fact}, FreDF \cite{wang2025fredf}, FilterTS \cite{wang2025filterts}, FilterNet \cite{yi2024filternet}, FITS \cite{xu2024fits}, Fredformer \cite{piao2024fredformer}, FreTS \cite{yi2023frequency}. (iv) \textbf{Graph-based models:} MSGNet \cite{cai2024msgnet}, CrossGNN \cite{huang2023crossgnn}. 

\noindent\textbf{Evaluation Metrics. } We evaluate forecasting accuracy using five standard metrics: Mean Absolute Error (MAE), Mean Squared Error (MSE), Coefficient of Determination ($R^2$), Pearson Correlation Coefficient ($r$), and Mean Absolute Scaled Error (MASE). More details are reported in Appendix~\ref{Evaluation_app}.

\begin{table}[t]
\centering
\fontsize{5.2pt}{8pt}\selectfont
\renewcommand{\arraystretch}{1.2}
\setlength{\tabcolsep}{0.7pt}
\caption{Aggregated long-term MTSF performance averaged over four horizons $H \in \{96,192,336,720\}$ with a fixed look-back window of $L=96$. \textbf{Bold} and \underline{underlined} values indicate the best and second-best results, respectively. Full results are provided in Table~\ref{over_long_appendix}.}
\begin{tabular}{@{}c|cccccccccccccccccccccccccccc@{}}
\toprule
Model & \multicolumn{2}{c}{\begin{tabular}[c]{@{}c@{}}TVTS\\ (Ours)\end{tabular}} & \multicolumn{2}{c}{\begin{tabular}[c]{@{}c@{}}FACT\\ \citeyearpar{wang2026fact}\end{tabular}} & \multicolumn{2}{c}{\begin{tabular}[c]{@{}c@{}}DistDF\\ \citeyearpar{wang2026distdf}\end{tabular}} & \multicolumn{2}{c}{\begin{tabular}[c]{@{}c@{}}GTR\\ \citeyearpar{cao2026enhancing}\end{tabular}} & \multicolumn{2}{c}{\begin{tabular}[c]{@{}c@{}}TimePro\\ \citeyearpar{ma2025timepro}\end{tabular}} & \multicolumn{2}{c}{\begin{tabular}[c]{@{}c@{}}TFPS\\ \citeyearpar{sun2025learning}\end{tabular}} & \multicolumn{2}{c}{\begin{tabular}[c]{@{}c@{}}FreDF\\ \citeyearpar{wang2025fredf}\end{tabular}} & \multicolumn{2}{c}{\begin{tabular}[c]{@{}c@{}}FilterTS\\ \citeyearpar{wang2025filterts}\end{tabular}} & \multicolumn{2}{c}{\begin{tabular}[c]{@{}c@{}}FilterNet\\ \citeyearpar{yi2024filternet}\end{tabular}} & \multicolumn{2}{c}{\begin{tabular}[c]{@{}c@{}}iTrans.\\ \citeyearpar{liu2024itransformer}\end{tabular}} & \multicolumn{2}{c}{\begin{tabular}[c]{@{}c@{}}MSGNet\\ \citeyearpar{cai2024msgnet}\end{tabular}} & \multicolumn{2}{c}{\begin{tabular}[c]{@{}c@{}}CrossGNN\\ \citeyearpar{huang2023crossgnn}\end{tabular}} & \multicolumn{2}{c}{\begin{tabular}[c]{@{}c@{}}PatchTST\\ \citeyearpar{nie2023a}\end{tabular}} & \multicolumn{2}{c}{\begin{tabular}[c]{@{}c@{}}DLinear\\ \citeyearpar{zeng2023transformers}\end{tabular}} \\
\midrule
Metric & MSE & \multicolumn{1}{c|}{MAE} & MSE & \multicolumn{1}{c|}{MAE} & MSE & \multicolumn{1}{c|}{MAE} & MSE & \multicolumn{1}{c|}{MAE} & MSE & \multicolumn{1}{c|}{MAE} & MSE & \multicolumn{1}{c|}{MAE} & MSE & \multicolumn{1}{c|}{MAE} & MSE & \multicolumn{1}{c|}{MAE} & MSE & \multicolumn{1}{c|}{MAE} & MSE & \multicolumn{1}{c|}{MAE} & MSE & \multicolumn{1}{c|}{MAE} & MSE & \multicolumn{1}{c|}{MAE} & MSE & \multicolumn{1}{c|}{MAE} & MSE & MAE \\
\midrule
ETTm1 & \textbf{0.375} & \multicolumn{1}{c|}{\textbf{0.386}} & 0.385 & \multicolumn{1}{c|}{0.395} & \underline{0.378} & \multicolumn{1}{c|}{\underline{0.394}} & \underline{0.378} & \multicolumn{1}{c|}{\underline{0.394}} & 0.391 & \multicolumn{1}{c|}{0.400} & 0.395 & \multicolumn{1}{c|}{0.406} & 0.392 & \multicolumn{1}{c|}{0.399} & 0.385 & \multicolumn{1}{c|}{0.396} & 0.392 & \multicolumn{1}{c|}{0.401} & 0.407 & \multicolumn{1}{c|}{0.410} & 0.398 & \multicolumn{1}{c|}{0.411} & 0.393 & \multicolumn{1}{c|}{0.404} & 0.387 & \multicolumn{1}{c|}{0.400} & 0.403 & 0.407 \\
ETTm2 & \textbf{0.270} & \multicolumn{1}{c|}{\textbf{0.315}} & 0.281 & \multicolumn{1}{c|}{0.323} & 0.277 & \multicolumn{1}{c|}{0.321} & 0.277 & \multicolumn{1}{c|}{0.321} & 0.281 & \multicolumn{1}{c|}{0.326} & \underline{0.276} & \multicolumn{1}{c|}{0.321} & 0.278 & \multicolumn{1}{c|}{\underline{0.319}} & \underline{0.276} & \multicolumn{1}{c|}{0.321} & 0.285 & \multicolumn{1}{c|}{0.328} & 0.288 & \multicolumn{1}{c|}{0.332} & 0.288 & \multicolumn{1}{c|}{0.330} & 0.282 & \multicolumn{1}{c|}{0.330} & 0.281 & \multicolumn{1}{c|}{0.326} & 0.350 & 0.401 \\
ETTh1 & \textbf{0.428} & \multicolumn{1}{c|}{\textbf{0.426}} & 0.438 & \multicolumn{1}{c|}{0.436} & \underline{0.430} & \multicolumn{1}{c|}{\underline{0.429}} & \underline{0.430} & \multicolumn{1}{c|}{\underline{0.429}} & 0.438 & \multicolumn{1}{c|}{0.438} & 0.448 & \multicolumn{1}{c|}{0.443} & 0.437 & \multicolumn{1}{c|}{0.435} & 0.433 & \multicolumn{1}{c|}{0.430} & 0.441 & \multicolumn{1}{c|}{0.439} & 0.454 & \multicolumn{1}{c|}{0.447} & 0.452 & \multicolumn{1}{c|}{0.452} & 0.437 & \multicolumn{1}{c|}{0.434} & 0.469 & \multicolumn{1}{c|}{0.454} & 0.456 & 0.452 \\
ETTh2 & \textbf{0.363} & \multicolumn{1}{c|}{\textbf{0.390}} & 0.382 & \multicolumn{1}{c|}{0.406} & \underline{0.367} & \multicolumn{1}{c|}{\underline{0.393}} & 0.372 & \multicolumn{1}{c|}{0.400} & 0.377 & \multicolumn{1}{c|}{0.403} & 0.380 & \multicolumn{1}{c|}{0.403} & 0.371 & \multicolumn{1}{c|}{0.396} & 0.372 & \multicolumn{1}{c|}{0.396} & 0.383 & \multicolumn{1}{c|}{0.407} & 0.383 & \multicolumn{1}{c|}{0.407} & 0.396 & \multicolumn{1}{c|}{0.417} & 0.393 & \multicolumn{1}{c|}{0.418} & 0.384 & \multicolumn{1}{c|}{0.405} & 0.559 & 0.515 \\
ECL & \textbf{0.157} & \multicolumn{1}{c|}{\textbf{0.249}} & \underline{0.162} & \multicolumn{1}{c|}{\underline{0.257}} & 0.172 & \multicolumn{1}{c|}{0.267} & 0.166 & \multicolumn{1}{c|}{0.260} & 0.169 & \multicolumn{1}{c|}{0.262} & 0.183 & \multicolumn{1}{c|}{0.280} & 0.170 & \multicolumn{1}{c|}{0.259} & 0.180 & \multicolumn{1}{c|}{0.271} & 0.173 & \multicolumn{1}{c|}{0.268} & 0.178 & \multicolumn{1}{c|}{0.270} & 0.194 & \multicolumn{1}{c|}{0.300} & 0.201 & \multicolumn{1}{c|}{0.300} & 0.208 & \multicolumn{1}{c|}{0.295} & 0.212 & 0.300 \\
Exchange & \textbf{0.334} & \multicolumn{1}{c|}{\textbf{0.390}} & 0.348 & \multicolumn{1}{c|}{0.404} & -- & \multicolumn{1}{c|}{--} & -- & \multicolumn{1}{c|}{--} & 0.352 & \multicolumn{1}{c|}{0.399} & 0.395 & \multicolumn{1}{c|}{0.414} & 0.387 & \multicolumn{1}{c|}{0.421} & 0.352 & \multicolumn{1}{c|}{0.397} & 0.388 & \multicolumn{1}{c|}{0.419} & 0.360 & \multicolumn{1}{c|}{0.403} & 0.399 & \multicolumn{1}{c|}{0.430} & \underline{0.345} & \multicolumn{1}{c|}{\underline{0.395}} & 0.367 & \multicolumn{1}{c|}{0.404} & 0.354 & 0.414 \\
Traffic & 0.428 & \multicolumn{1}{c|}{\textbf{0.277}} & 0.429 & \multicolumn{1}{c|}{\underline{0.278}} & \textbf{0.417} & \multicolumn{1}{c|}{0.279} & 0.470 & \multicolumn{1}{c|}{0.280} & -- & \multicolumn{1}{c|}{--} & -- & \multicolumn{1}{c|}{--} & \underline{0.421} & \multicolumn{1}{c|}{0.279} & 0.471 & \multicolumn{1}{c|}{0.315} & 0.463 & \multicolumn{1}{c|}{0.310} & 0.428 & \multicolumn{1}{c|}{0.282} & 0.641 & \multicolumn{1}{c|}{0.370} & 0.583 & \multicolumn{1}{c|}{0.323} & 0.531 & \multicolumn{1}{c|}{0.343} & 0.625 & 0.383 \\
Weather & \textbf{0.240} & \multicolumn{1}{c|}{\textbf{0.267}} & 0.248 & \multicolumn{1}{c|}{0.275} & 0.248 & \multicolumn{1}{c|}{0.275} & 0.248 & \multicolumn{1}{c|}{0.275} & 0.251 & \multicolumn{1}{c|}{0.276} & \underline{0.241} & \multicolumn{1}{c|}{\underline{0.271}} & 0.254 & \multicolumn{1}{c|}{0.274} & 0.244 & \multicolumn{1}{c|}{0.274} & 0.245 & \multicolumn{1}{c|}{0.272} & 0.258 & \multicolumn{1}{c|}{0.279} & 0.249 & \multicolumn{1}{c|}{0.278} & 0.247 & \multicolumn{1}{c|}{0.289} & 0.259 & \multicolumn{1}{c|}{0.281} & 0.265 & 0.317 \\
\midrule
1$^{st}$ count & \textbf{7} & \multicolumn{1}{c|}{\textbf{8}} & 0 & \multicolumn{1}{c|}{0} & 1 & \multicolumn{1}{c|}{0} & 0 & \multicolumn{1}{c|}{0} & 0 & \multicolumn{1}{c|}{0} & 0 & \multicolumn{1}{c|}{0} & 0 & \multicolumn{1}{c|}{0} & 0 & \multicolumn{1}{c|}{0} & 0 & \multicolumn{1}{c|}{0} & 0 & \multicolumn{1}{c|}{0} & 0 & \multicolumn{1}{c|}{0} & 0 & \multicolumn{1}{c|}{0} & 0 & \multicolumn{1}{c|}{0} & 0 & 0 \\
\bottomrule
\end{tabular}
\label{over_long}
\end{table}

\begin{table*}[h!]
\centering
\fontsize{6.4pt}{8pt} \selectfont 
\renewcommand{\arraystretch}{1.2} 
\setlength{\tabcolsep}{1pt} 
\caption{Short-term forecasting performance evaluation on PEMS datasets. The look-back window is fixed at $L=96$, and metrics are averaged across four prediction horizons $H \in \{12, 24, 48, 96\}$. Other details are consistent with Table \ref{over_long}. See Table \ref{over_short_appendix} for full results.}
\begin{tabular}{@{}c|cc|cc|cc|cc|cc|cc|cc|cc|cc|cc|cc@{}}
\toprule
\multirow{2}{*}{Dataset} & \multicolumn{2}{c}{\begin{tabular}[c]{@{}c@{}}TVTS\\ (Ours)\end{tabular}} & \multicolumn{2}{c}{\begin{tabular}[c]{@{}c@{}}TimeMix.++\\ \citeyearpar{wang2025timemixer}\end{tabular}} & \multicolumn{2}{c}{\begin{tabular}[c]{@{}c@{}}FilterNet\\ \citeyearpar{yi2024filternet}\end{tabular}} & \multicolumn{2}{c}{\begin{tabular}[c]{@{}c@{}}FITS\\ \citeyearpar{xu2024fits}\end{tabular}} & \multicolumn{2}{c}{\begin{tabular}[c]{@{}c@{}}CARD\\ \citeyearpar{wang2024card}\end{tabular}} & \multicolumn{2}{c}{\begin{tabular}[c]{@{}c@{}}Fredfm.\\ \citeyearpar{piao2024fredformer}\end{tabular}} & \multicolumn{2}{c}{\begin{tabular}[c]{@{}c@{}}TimeMix.\\ \citeyearpar{wang2023timemixer}\end{tabular}} & \multicolumn{2}{c}{\begin{tabular}[c]{@{}c@{}}PatchTST\\ \citeyearpar{nie2023a}\end{tabular}} & \multicolumn{2}{c}{\begin{tabular}[c]{@{}c@{}}TimesNet\\ \citeyearpar{wu2023timesnet}\end{tabular}} & \multicolumn{2}{c}{\begin{tabular}[c]{@{}c@{}}Crossfm.\\ \citeyearpar{zhang2023crossformer}\end{tabular}} & \multicolumn{2}{c}{\begin{tabular}[c]{@{}c@{}}Dlinear\\ \citeyearpar{zeng2023transformers}\end{tabular}} \\ \cmidrule(l){2-23} 
 & MSE & MAE & MSE & MAE & MSE & MAE & MSE & MAE & MSE & MAE & MSE & MAE & MSE & MAE & MSE & MAE & MSE & MAE & MSE & MAE & MSE & MAE \\ \midrule
PEMS03 & \textbf{0.120} & \textbf{0.226} & 0.165 & 0.263 & 0.145 & 0.251 & 0.489 & 0.465 & 0.174 & 0.275 & \underline{0.135} & \underline{ 0.243} & 0.167 & 0.267 & 0.180 & 0.291 & 0.147 & 0.248 & 0.169 & 0.282 & 0.278 & 0.375 \\
PEMS04 & \textbf{0.112} & \textbf{0.215} & 0.136 & 0.251 & 0.146 & 0.258 & 0.531 & 0.489 & 0.206 & 0.299 & 0.162 & 0.261 & 0.185 & 0.287 & 0.195 & 0.307 & \underline{ 0.129} & \underline{ 0.241} & 0.209 & 0.314 & 0.295 & 0.388 \\
PEMS07 & \textbf{0.103} & \textbf{0.203} & 0.152 & 0.258 & 0.123 & 0.229 & 0.500 & 0.472 & 0.149 & 0.247 & \underline{ 0.121} & \underline{ 0.222} & 0.181 & 0.271 & 0.211 & 0.303 & 0.124 & 0.225 & 0.235 & 0.315 & 0.329 & 0.396 \\
PEMS08 & \textbf{0.145} & \textbf{0.229} & 0.200 & 0.279 & 0.172 & 0.260 & 0.534 & 0.487 & 0.201 & 0.280 & \underline{ 0.161} & \underline{ 0.250} & 0.226 & 0.299 & 0.280 & 0.321 & 0.193 & 0.271 & 0.268 & 0.307 & 0.379 & 0.416 \\ \bottomrule
\end{tabular}
\label{over_short}
\end{table*}

\subsection{Overall Performance}
\noindent\textbf{Long-term Forecasting.}
Table~\ref{over_long} compares TVTS on eight datasets, with detailed results reported in Table~\ref{over_long_appendix}. TVTS achieves the best performance on \textbf{15 of 16} aggregated metrics, ranking first for both MSE and MAE on seven datasets and obtaining the lowest MAE on Traffic. Its advantages over frequency-domain methods, including TFPS, FreDF, FilterTS, and FilterNet, indicate that TVCF better represents position-dependent spectral variations than static frequency modeling. Meanwhile, the gains over variable-interaction methods such as FACT, iTransformer, MSGNet, and CrossGNN suggest that DGC effectively captures directed cross-variable dependencies. Together, these results demonstrate robust forecasting across heterogeneous temporal patterns and variable interactions.

\noindent\textbf{Short-term Forecasting.} Table \ref{over_short} reports performance on high-dimensional traffic datasets (PEMS). TVTS ranks first on all \textbf{8 metrics} (detailed statistics in Table \ref{over_short_appendix}), demonstrating robust performance under dense sensor settings. Compared with the second-best model (Fredformer), TVTS yields a large gain, with average MSE reductions of 14.9\% on PEMS07. These consistent gains at short horizons suggest that TVTS is effective not only for long-range trend extrapolation, but also for short-term forecasting where performance hinges on capturing rapid local changes.

We further provide comprehensive comparisons on \textbf{additional datasets} (Appendix \ref{app_randg}), \textbf{univariate} forecasting (Appendix \ref{sec:m4_exp_app}), \textbf{LLM-based} comparisons (Appendix \ref{LLM_app_app}), and \textbf{few-shot} evaluations using \textbf{10\%} and \textbf{5\%} training data (Appendix \ref{Few_Shot_app}), further validating the effectiveness of TVTS.

\begin{table}[t]
\centering
\fontsize{6pt}{4pt} \selectfont 
\renewcommand{\arraystretch}{1.6} 
\setlength{\tabcolsep}{2.4pt} 
\caption{Average ablation results with $L = 96$ across the forecast horizons $H \in \{96, 192, 336, 720\}$ on seven datasets. Please refer to Appendix \ref{abla_app} for more detailed experimental results.}
\begin{tabular}{@{}c|cc|cccccc|cccccccc|cccc@{}}
\toprule
Model & \multicolumn{2}{c|}{TVTS} & \multicolumn{2}{c}{w/o FDRP} & \multicolumn{2}{c}{w/o TVCF} & \multicolumn{2}{c|}{w/o DGC} & \multicolumn{2}{c}{Full attention} & \multicolumn{2}{c}{Random-$\mathbf{M}$} & \multicolumn{2}{c}{Based-$\mathbf{H}$} & \multicolumn{2}{c|}{Dual-$\mathbf{A}$} & \multicolumn{2}{c}{w/o $\mathcal{L_F}$} & \multicolumn{2}{c}{w/o $\mathcal{L_O}$} \\ \midrule
Metric & MSE & MAE & MSE & MAE & MSE & MAE & MSE & MAE & MSE & MAE & MSE & MAE & MSE & MAE & MSE & MAE & MSE & MAE & MSE & MAE \\ \midrule
ETTm1 & \textbf{0.375} & \textbf{0.386} & 0.378 & 0.389 & 0.380 & 0.393 & 0.378 & 0.393 & 0.379 & 0.392 & 0.379 & 0.393 & 0.377 & 0.388 & 0.376 & 0.391 & 0.379 & 0.395 & 0.379 & 0.393 \\ \midrule
ETTm2 & \textbf{0.270} & \textbf{0.315} & 0.272 & 0.317 & 0.276 & 0.319 & 0.274 & 0.319 & 0.273 & 0.317 & 0.272 & 0.316 & 0.272 & 0.316 & 0.270 & 0.316 & 0.276 & 0.320 & 0.273 & 0.316 \\ \midrule
ETTh1 & \textbf{0.428} & \textbf{0.426} & 0.436 & 0.431 & 0.441 & 0.435 & 0.439 & 0.432 & 0.440 & 0.433 & 0.461 & 0.442 & 0.433 & 0.427 & 0.429 & 0.427 & 0.445 & 0.436 & 0.442 & 0.434 \\ \midrule
ETTh2 & \textbf{0.363} & \textbf{0.390} & 0.367 & 0.392 & 0.371 & 0.396 & 0.373 & 0.398 & 0.367 & 0.395 & 0.377 & 0.401 & 0.366 & 0.392 & 0.366 & 0.391 & 0.376 & 0.401 & 0.375 & 0.400 \\ \midrule
ECL & \textbf{0.157} & \textbf{0.249} & 0.160 & 0.254 & 0.172 & 0.263 & 0.184 & 0.269 & 0.175 & 0.263 & 0.178 & 0.269 & 0.161 & 0.254 & 0.162 & 0.253 & 0.169 & 0.262 & 0.162 & 0.253 \\ \midrule
Exchange & \textbf{0.334} & \textbf{0.390} & 0.349 & 0.401 & 0.364 & 0.408 & 0.359 & 0.403 & 0.357 & 0.404 & 0.363 & 0.407 & 0.352 & 0.401 & 0.355 & 0.399 & 0.357 & 0.405 & 0.347 & 0.393 \\ \midrule
Weather & \textbf{0.240} & \textbf{0.267} & 0.244 & 0.269 & 0.248 & 0.274 & 0.246 & 0.270 & 0.249 & 0.272 & 0.247 & 0.273 & 0.244 & 0.270 & 0.241 & 0.269 & 0.248 & 0.274 & 0.246 & 0.270 \\ \bottomrule
\end{tabular}
\label{over_abla}
\end{table}

\subsection{Ablation Studies}
\label{abla_main}

We evaluate nine variants to isolate each component of TVTS:
(i) \textbf{w/o DGC/TVCF/FDRP} removes the corresponding module;
(ii) \textbf{Full Attention} replaces topology-guided attention with dense
all-to-all attention;
(iii) \textbf{Random-$\mathbf{M}$} replaces the learned topology with a
random matrix;
(iv) \textbf{Based-$\mathbf{H}$} replaces the time-varying filter with a static filter;
(v) \textbf{Dual-$\mathbf{A}$} replaces the directed topology with its
bidirectional counterpart; and
(vi) \textbf{w/o $\mathcal{L}_{F}$/$\mathcal{L}_{O}$} removes the frequency loss or regularization loss.

\noindent\textbf{\textit{Temporal Modeling.}}
As shown in Table~\ref{over_abla}, removing TVCF (w/o TVCF) consistently increases
forecasting errors, particularly on ETTh1 and Exchange. Replacing its
time-varying filter with Based-$\mathbf{H}$ also degrades
performance, confirming that the gains arise from position-varying responses rather than spectral filtering alone. The consistent decline without FDRP (w/o FDRP) further demonstrates the benefit of iterative frequency-domain residual
refinement for improving forecast accuracy.

\noindent\textbf{\textit{Directed Topology.}}
Removing DGC (w/o DGC) causes substantial degradation, including a $17.2\%$ MSE
increase on ECL. Full Attention and Random-$\mathbf{M}$ perform worse than
TVTS, showing that dense or unstructured interactions introduce irrelevant
cross-variable information. Moreover, Dual-$\mathbf{A}$ remains
inferior to the directed formulation, especially on ECL and Exchange,
validating the importance of modeling asymmetric dependencies rather than
merely preserving graph connectivity.

\noindent\textbf{\textit{Auxiliary Objectives.}}
Removing either $\mathcal{L_F}$ or $\mathcal{L_O}$ consistently reduces
accuracy, supporting their roles in maintaining time-frequency consistency
and spectral basis diversity.


\subsection{Visualization Analysis}

\noindent\textbf{Time-Varying Spectral Analysis.}

\begin{wrapfigure}[10]{r}{0.5\textwidth}
    \vspace{-3.7em}
    \centering
    \begin{subfigure}[t]{0.485\linewidth}
        \centering
        \includegraphics[width=\linewidth]
        {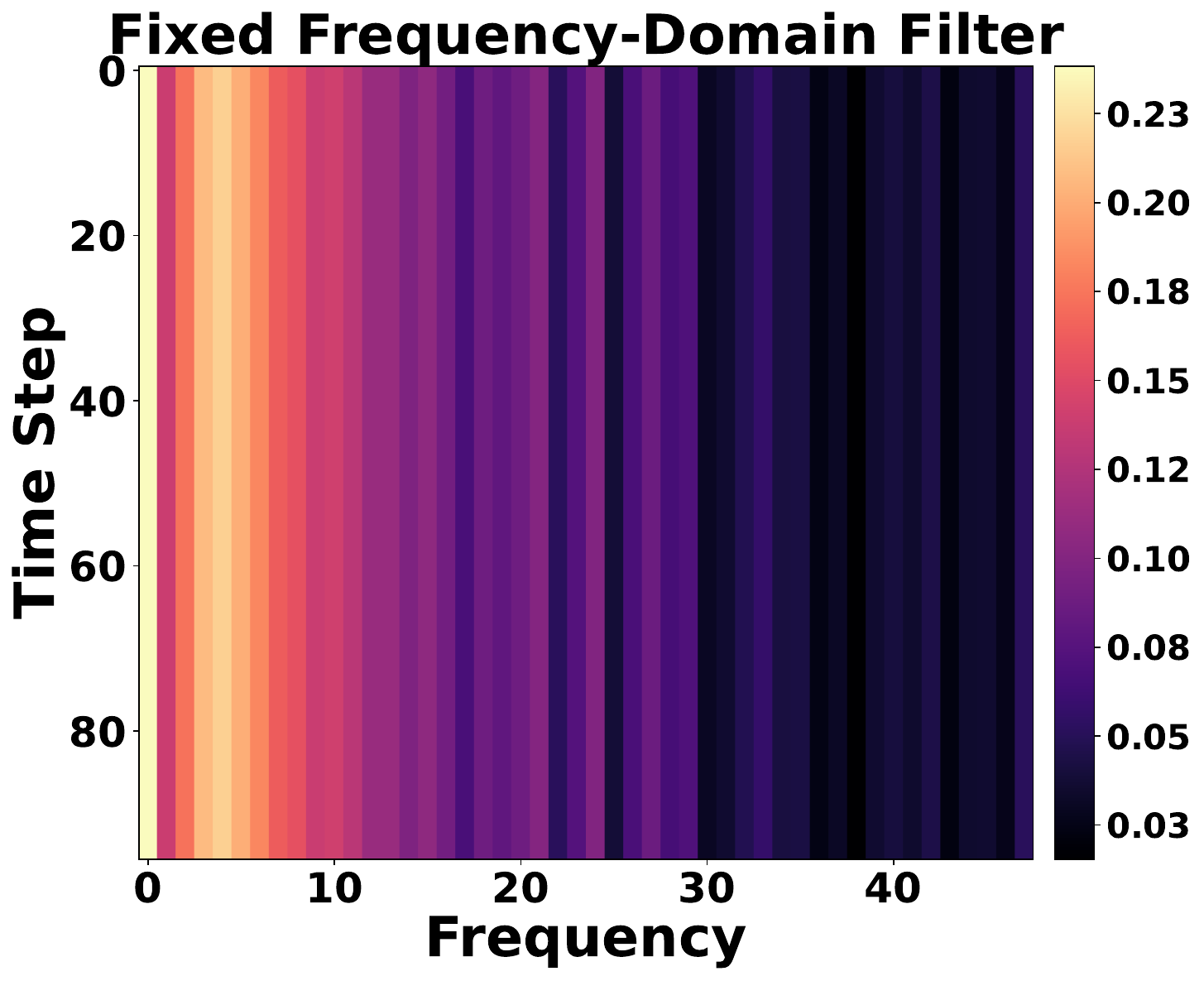}
        \caption{Fixed Filter}
        \label{fig:weather_fixed_filter}
    \end{subfigure}
    \hfill
    \begin{subfigure}[t]{0.485\linewidth}
        \centering
        \includegraphics[width=\linewidth]
        {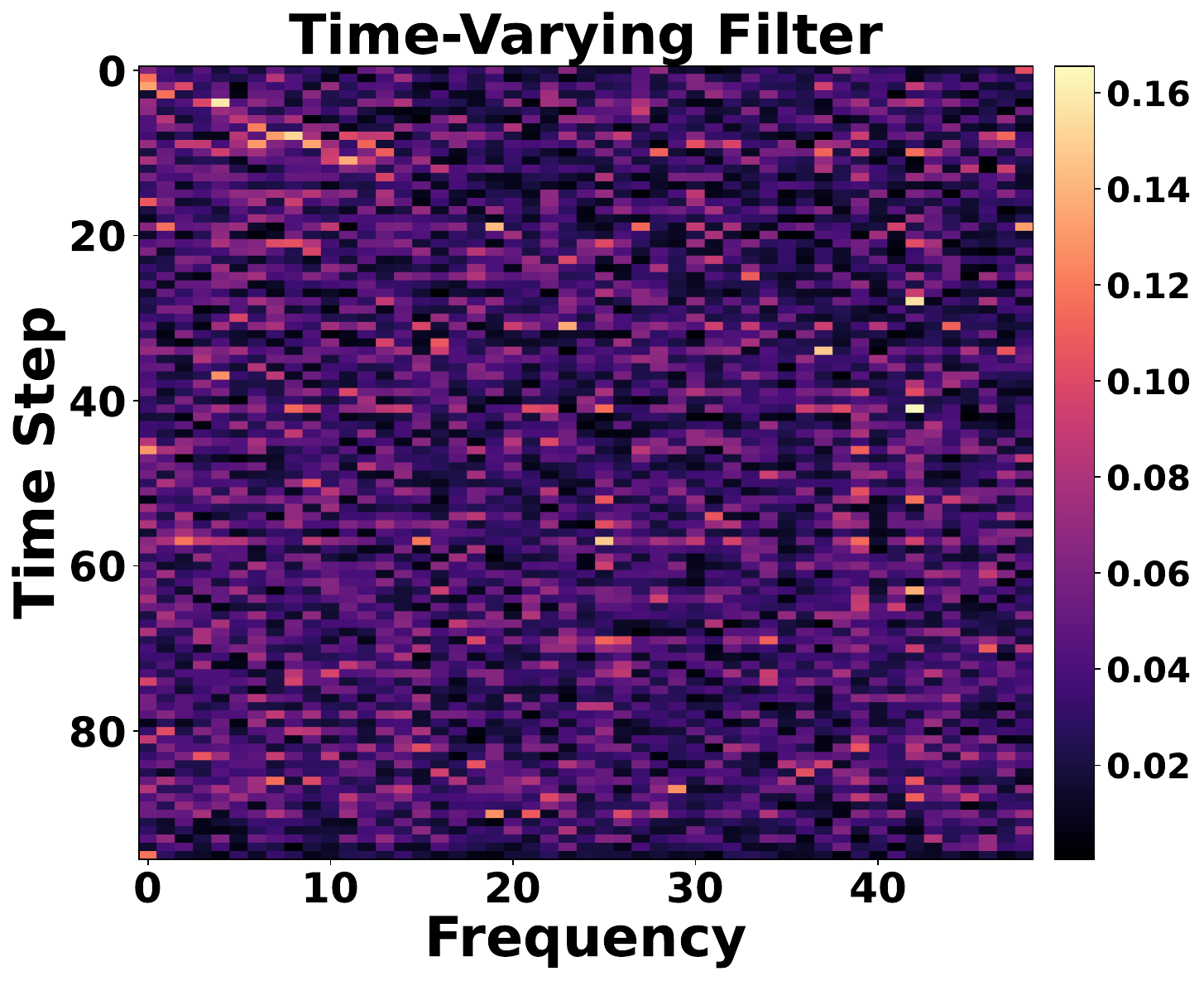}
        \caption{TV Filter}
        \label{fig:weather_tv_filter}
    \end{subfigure}
    \vspace{-0.5em}
    \caption{
        Learned graph spectral filters on the Weather dataset.
        The horizontal and vertical axes denote spectral bands and
        time steps, respectively. Additional results are provided in
        Appendix~\ref{Filter_app}.
    }
    \label{Visu_filter}
\end{wrapfigure}

Figure~\ref{Visu_filter} compares the \textbf{Fixed} \cite{yi2024filternet} and \textbf{Time-Varying (TV)} filters learned on Weather. The fixed filter in Figure~\ref{Visu_filter} (a) exhibits nearly uniform vertical patterns across timestamps, reflecting a time-invariant spectral response. In contrast, the TV filter in Figure~\ref{Visu_filter} (b) shows clear position-dependent variations, with its spectral emphasis continuously evolving over time. This comparison provides intuitive evidence that TVCF models position-dependent spectral variations beyond static spectral filtering.

\begin{wrapfigure}[15]{r}{0.5\textwidth}
    \vspace{0.1em}
    \centering
    \includegraphics[width=\linewidth]
    {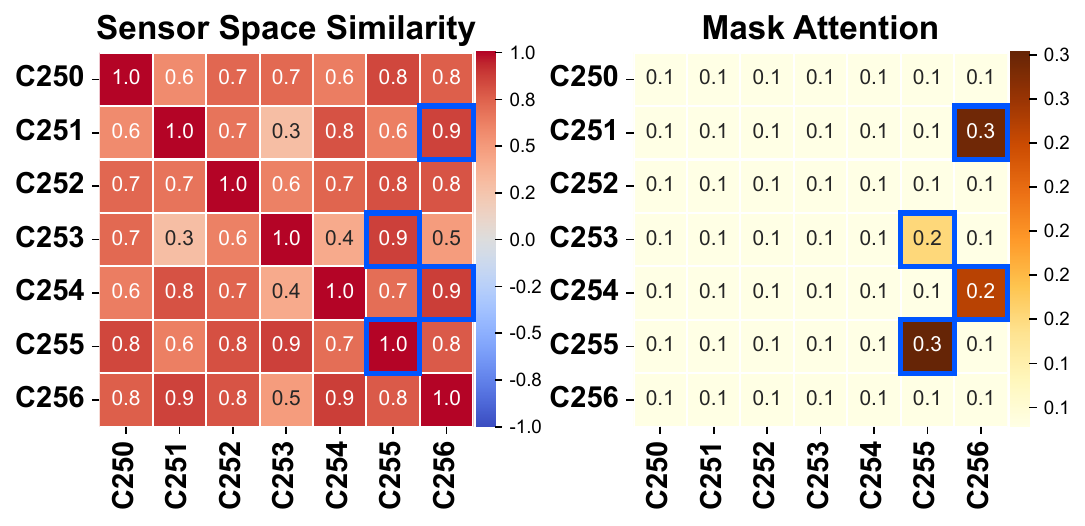}
    \vspace{-1.3em}
    \caption{
        Topological visualization of learned dependencies on PEMS07.
        The left panel shows static sensor-space similarity, while
        the right panel presents the learned Geometric
        Mask $\mathbf{M}$. Additional results are provided in
        Appendix~\ref{clustering_app}.
    }
    \label{channel_show_attentioon}
\end{wrapfigure}

\noindent\textbf{Cross-Variable Dependencies.}\label{sec_channel_show_attention}
Figure~\ref{channel_show_attentioon} contrasts the static cosine similarity in sensor space with the learned DGC mask attention. The similarity matrices (left) are dense and strictly symmetric, which makes dependencies appear mutual (e.g., DUET and BIM$^3$). In contrast, the DGC mask (right) is sparse and clearly asymmetric, indicating that the model does not simply mirror undirected similarity but instead learns an anisotropic dependency structure. For example, sensors C251 and C256 exhibit high symmetric similarity (0.9) in the sensor space, yet DGC assigns a much stronger weight from C251 to C256 (0.3) than in the reverse direction (0.1). This discrepancy suggests that DGC can disentangle non-reciprocal interactions and translate static correlation patterns into directed dependencies that are more suitable for modeling asymmetric cross-sensor influence in real-world systems.

\begin{wrapfigure}[18]{r}{0.5\textwidth}
    \vspace{-1.4em}
    \centering
    \begin{subfigure}[t]{0.485\linewidth}
        \centering
        \includegraphics[width=\linewidth]
        {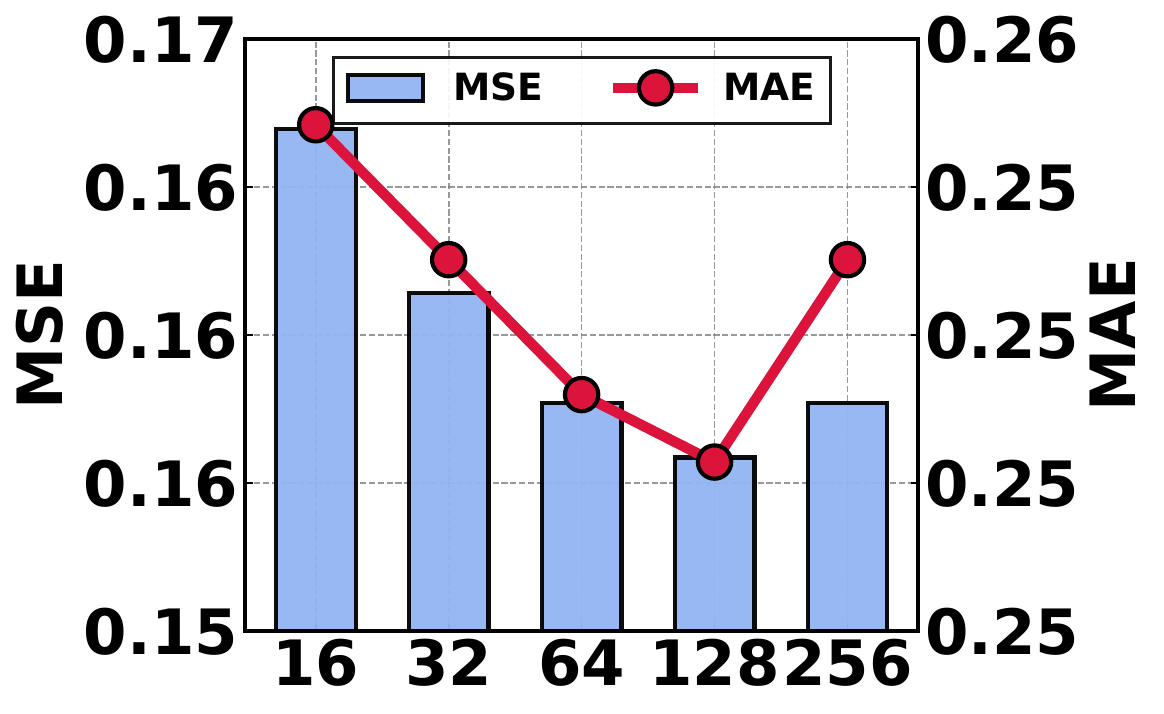}
        \caption{$M$ on ECL}
        \label{fig:m_ecl}
    \end{subfigure}
    \hfill
    \begin{subfigure}[t]{0.485\linewidth}
        \centering
        \includegraphics[width=\linewidth]
        {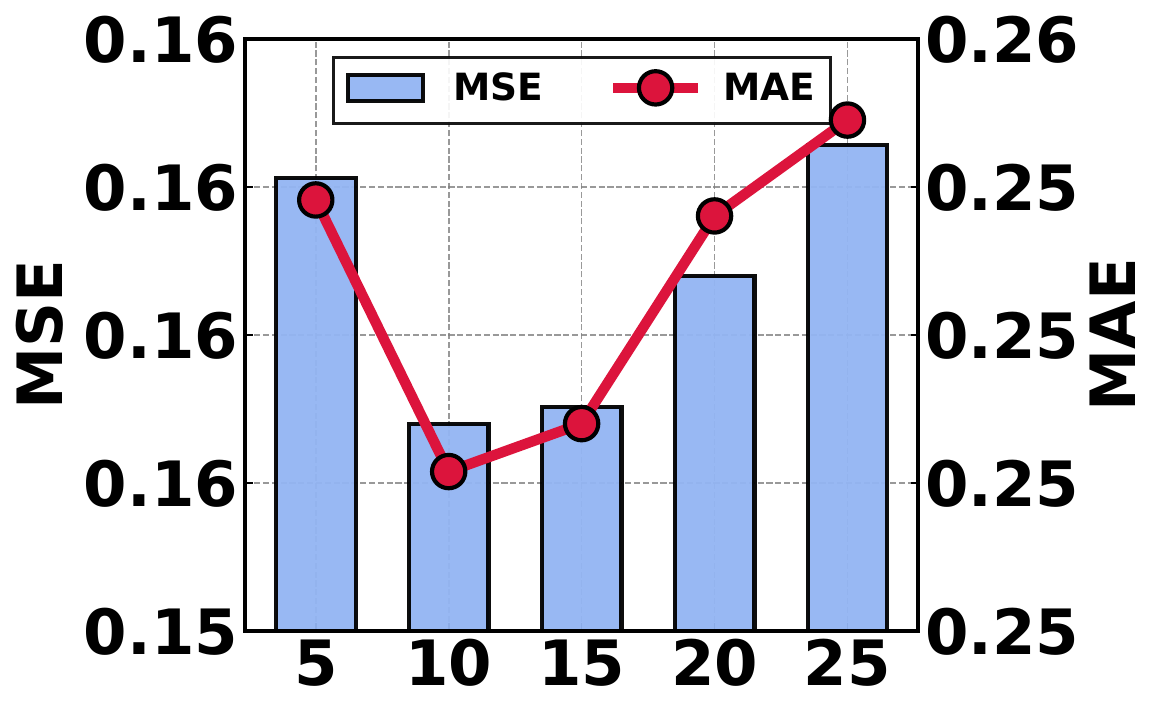}
        \caption{Top-$k$ on ECL}
        \label{fig:k_ecl}
    \end{subfigure}
    
    \begin{subfigure}[t]{0.485\linewidth}
        \centering
        \includegraphics[width=\linewidth]
        {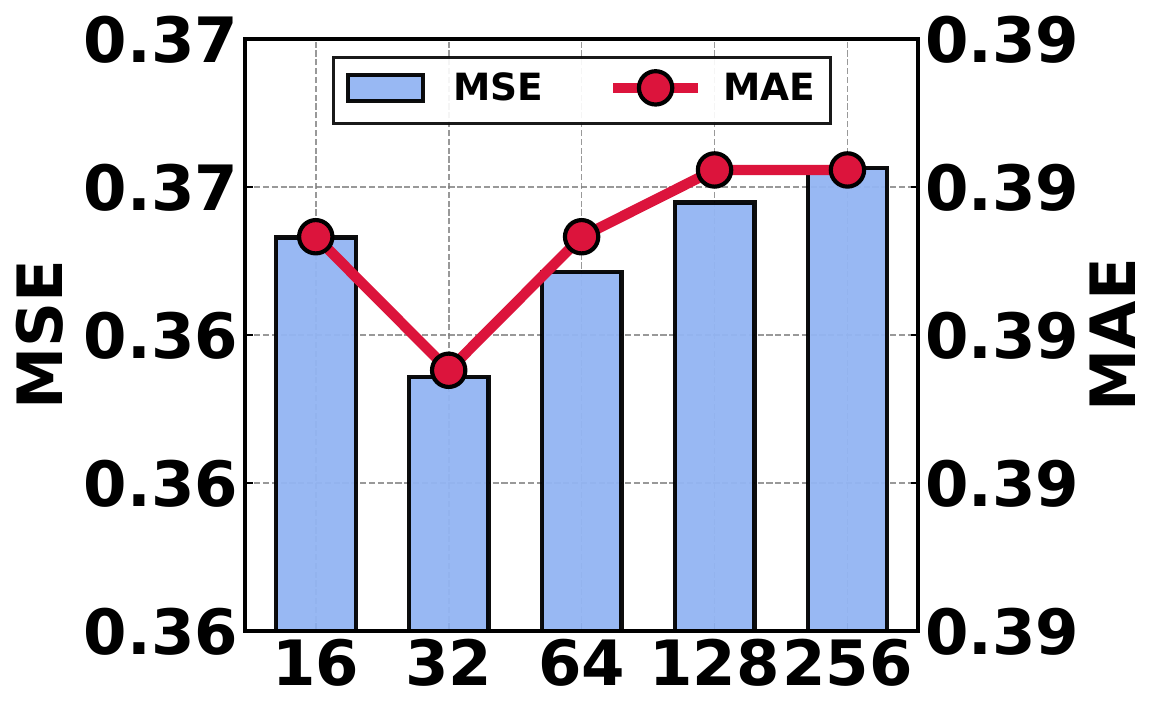}
        \caption{$M$ on ETTh2}
        \label{fig:m_etth2}
    \end{subfigure}
    \hfill
    \begin{subfigure}[t]{0.485\linewidth}
        \centering
        \includegraphics[width=\linewidth]
        {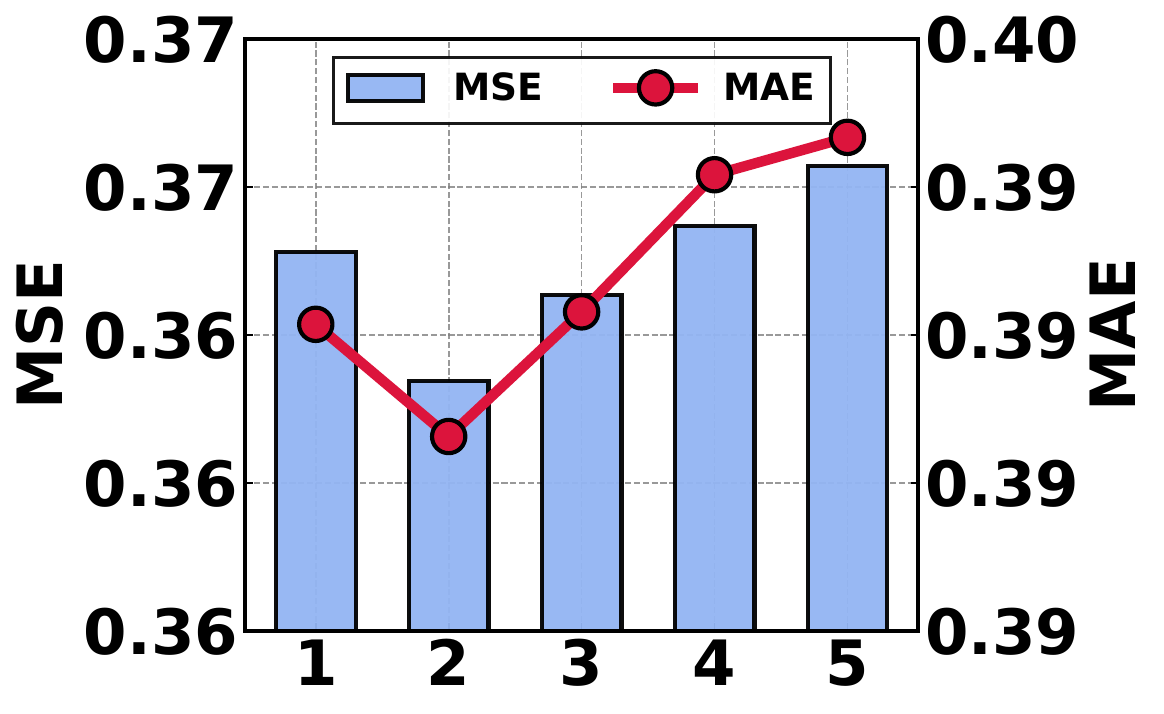}
        \caption{Top-$k$ on ETTh2}
        \label{fig:k_etth2}
    \end{subfigure}
    \vspace{-0.7em}
    \caption{
        Sensitivity analysis of basis size $\mathbf{M}$ and sparsity
        Top-$k$. Results are averaged over
        $H\in\{96,192,336,720\}$ with look-back length $L=96$.
        Additional results are provided in Appendix~\ref{sensi_app}.
    }
    \label{Vis_par}
\end{wrapfigure}

\noindent\textbf{Parameter Sensitivity.} 
\label{sec:sensitivity}
Figure \ref{Vis_par} analyzes the sensitivity to spectral basis $M$ and sparsity $k$.
\vspace{-1.em}
\begin{itemize}[leftmargin=*,noitemsep]
    \item \textbf{Impact of Spectral Basis Size $M$.} Performance follows a convex trajectory (Figure~\ref{Vis_par} (a, c)). Increasing $M$ enhances resolution to more effectively capture evolving temporal patterns, yet excessive values (e.g., $M>128$) introduce spectral noise. This confirms that a balanced basis count is critical for modeling temporal variations without overfitting.
    \item \textbf{Impact of Sparsity Top-$k$ Neighbors.} Optimal $k$ correlates positively with dimensionality (Figure \ref{Vis_par} (b, d)). While high-dimensional data (ECL) requires broader receptive fields ($k=10$), low-dimensional ones (ETTh2) favor strict sparsity ($k=2$). This validates that DGC effectively prunes the redundancy of symmetric ``all-to-all'' assumptions, constructing a precise anisotropic topology tailored to the dataset's intrinsic structural complexity.
\end{itemize}

\begin{figure}[t]
    \centering
    \includegraphics[width=\linewidth]{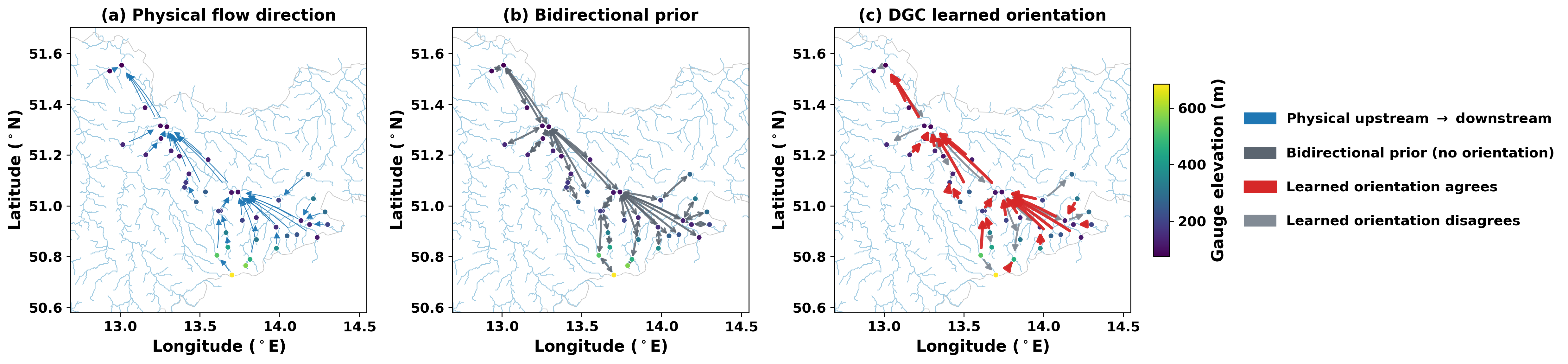}
    \vspace{-0.5em}
    \caption{Alignment of DGC-learned relations with physical flow directions in the Elbe flood (42 gauges, 42 reference edges). \textcolor{red}{Red} arrows indicate agreement; \textcolor{gray}{gray} arrows indicate disagreement.}
    \label{real-rivers}
\end{figure}

\subsection{Learning Directional Dependencies in Real-World Systems}
\label{sec:river_direction}

\noindent\textbf{Experimental Setup.}
To evaluate whether DGC captures meaningful directional dependencies in real-world systems, we conduct experiments on the CausalRivers benchmark~\cite{stein2025causalrivers}, which provides river discharge measurements and physically grounded flow directions. We consider the Elbe flood event, comprising 42 gauges and 42 reference edges. The data are chronologically split into training, validation, and test sets (70\%/20\%/10\%), with $L=96$ and $H=24$. TVTS is trained solely with forecasting supervision, without access to the physical reference graph. For each reference edge $u\rightarrow v$, the learned orientation is considered correct when $W_{vu}>W_{uv}$, where $W_{ij}$ represents the learned relation weight from variable $j$ to variable $i$.

\noindent\textbf{Results and Analysis.}
As illustrated in Figure~\ref{real-rivers}, DGC correctly identifies 26 of 42 reference directions (61.9\%). Despite receiving no explicit directional supervision, DGC learns asymmetric relational weights that partially align with the physical flow directions. This suggests that DGC can capture directional predictive dependencies rather than merely symmetric correlations, thereby facilitating the modeling of cross-variable interactions. Additional validation on the Oder watershed, using hourly discharge measurements from another river system, is provided in Appendix~\ref{app:river_direction}.

\begin{wrapfigure}[13]{r}{0.5\textwidth}
    \vspace{-2.2em}
    \centering
    \includegraphics[width=\linewidth]
    {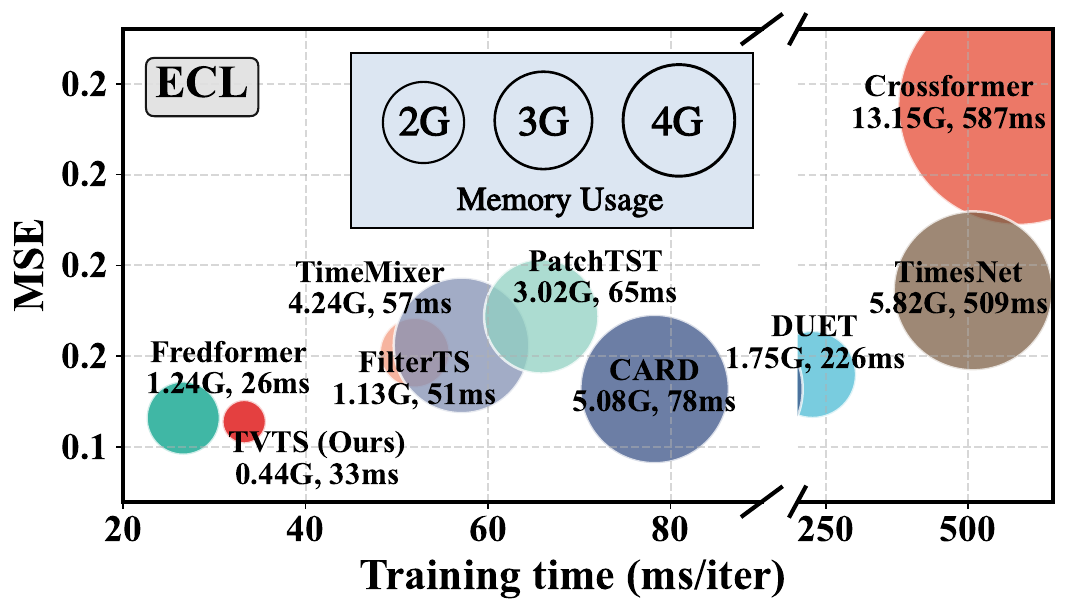}
    \vspace{-2em}
    \caption{
        Model efficiency comparison on ECL dataset. The horizontal axis
        is training time, while bubble size represents
        training GPU memory.
    }
    \label{complexity}
\end{wrapfigure}

\subsection{Complexity and Efficiency Analysis}
Figure \ref{complexity} benchmarks computational viability. Attributable to its streamlined spectral architecture, TVTS demonstrates an optimal memory profile (\textbf{0.44G}) and rapid convergence (\textbf{33ms/iter}). It significantly outperforms computationally intensive Transformers (e.g., Crossformer) while matching the efficiency of lightweight linear baselines (e.g., FilterTS). Crucially, this efficiency does not compromise fidelity as TVTS simultaneously attains the lowest MSE, validating that our framework strikes a superior balance between computational cost and predictive performance for resource-constrained scenarios. Detailed complexity analysis and metrics are provided in Appendix \ref{comp_Complexity_app} and Table \ref{Efficiency_app}.


\section{Limitation}
TVTS introduces moderate training overhead due to repeated spectral transformations and position-specific filter generation, although its inference efficiency remains high, as shown in Table~\ref{Efficiency_app}. Moreover, TVCF generates filters based on temporal positions rather than individual sequence content, which may limit its adaptability to highly irregular instance-specific dynamics. Finally, the asymmetric topology learned by DGC provides a useful approximation of directional dependencies, while a rigorous causal interpretation may require additional assumptions and interventional validation.

\section{Conclusion}
In this work, we proposed TVTS to address the challenges of evolving dynamics and directed dependencies in multivariate time series forecasting. Unlike existing methods relying on static filters and symmetric attention, TVTS integrates a Time-Varying Convolutional Filter to capture heterogeneous temporal patterns and a Directed Geometric Clustering module to model anisotropic variable interactions via sparse topology learning. Complementing these core designs, the framework further incorporates topology-guided fusion and frequency-domain residual prediction to rigorously harmonize spatial-temporal representations and iterative forecasting. Comprehensive experiments confirm that TVTS significantly outperforms SOTA baselines across various benchmarks. By effectively unifying time-varying filtering with directed geometric modeling, our approach offers a precise and efficient paradigm for capturing the intrinsic structure of complex multivariate systems. 

\section*{Acknowledgements}
This work was supported by the National Natural Science Foundation of China (U22B2061), the National Key RD Program of China (2022YFB4300603), and the Natural Science Foundation of Sichuan, China (2026NSFSC0429).

\bibliography{iclr2027_conference}

@inproceedings{kim2021reversible,
  title={Reversible instance normalization for accurate time-series forecasting against distribution shift},
  author={Kim, Taesung and Kim, Jinhee and Tae, Yunwon and Park, Cheonbok and Choi, Jang-Ho and Choo, Jaegul},
  booktitle={International conference on learning representations},
  year={2021}
}

@article{wang2024timexer,
  title={Timexer: Empowering transformers for time series forecasting with exogenous variables},
  author={Wang, Yuxuan and Wu, Haixu and Dong, Jiaxiang and Qin, Guo and Zhang, Haoran and Liu, Yong and Qiu, Yunzhong and Wang, Jianmin and Long, Mingsheng},
  journal={Advances in Neural Information Processing Systems},
  volume={37},
  pages={469--498},
  year={2024}
}

@article{yi2024filternet,
  title={Filternet: Harnessing frequency filters for time series forecasting},
  author={Yi, Kun and Fei, Jingru and Zhang, Qi and He, Hui and Hao, Shufeng and Lian, Defu and Fan, Wei},
  journal={Advances in Neural Information Processing Systems},
  volume={37},
  pages={55115--55140},
  year={2024}
}

@article{yi2023frequency,
  title={Frequency-domain MLPs are more effective learners in time series forecasting},
  author={Yi, Kun and Zhang, Qi and Fan, Wei and Wang, Shoujin and Wang, Pengyang and He, Hui and An, Ning and Lian, Defu and Cao, Longbing and Niu, Zhendong},
  journal={Advances in Neural Information Processing Systems},
  volume={36},
  pages={76656--76679},
  year={2023}
}

@inproceedings{zeng2023transformers,
  title={Are transformers effective for time series forecasting?},
  author={Zeng, Ailing and Chen, Muxi and Zhang, Lei and Xu, Qiang},
  booktitle={Proceedings of the AAAI conference on artificial intelligence},
  volume={37},
  number={9},
  pages={11121--11128},
  year={2023}
}

@inproceedings{
nie2023a,
title={A Time Series is Worth 64 Words:  Long-term Forecasting with Transformers},
author={Yuqi Nie and Nam H Nguyen and Phanwadee Sinthong and Jayant Kalagnanam},
booktitle={The Eleventh International Conference on Learning Representations },
year={2023},
}

@article{wu2021autoformer,
  title={Autoformer: Decomposition transformers with auto-correlation for long-term series forecasting},
  author={Wu, Haixu and Xu, Jiehui and Wang, Jianmin and Long, Mingsheng},
  journal={Advances in neural information processing systems},
  volume={34},
  pages={22419--22430},
  year={2021}
}

@inproceedings{zhang2023crossformer,
  title={Crossformer: Transformer utilizing cross-dimension dependency for multivariate time series forecasting},
  author={Zhang, Yunhao and Yan, Junchi},
  booktitle={The eleventh international conference on learning representations},
  year={2023}
}

@inproceedings{zhou2022fedformer,
  title={Fedformer: Frequency enhanced decomposed transformer for long-term series forecasting},
  author={Zhou, Tian and Ma, Ziqing and Wen, Qingsong and Wang, Xue and Sun, Liang and Jin, Rong},
  booktitle={International conference on machine learning},
  pages={27268--27286},
  year={2022},
  organization={PMLR}
}

@inproceedings{wu2023timesnet,
  title={TimesNet: Temporal 2D-Variation Modeling for General Time Series Analysis},
  author={Haixu Wu and Tengge Hu and Yong Liu and Hang Zhou and Jianmin Wang and Mingsheng Long},
  booktitle={International Conference on Learning Representations},
  year={2023},
}

@article{liu2025timebridge,
      title={TimeBridge: Non-Stationarity Matters for Long-term Time Series Forecasting}, 
      author={Liu, Peiyuan and Wu, Beiliang and Hu, Yifan and Li, Naiqi and Dai, Tao and Bao, Jigang and Xia, Shu-Tao},
      journal={International Conference on Machine Learning},
      year={2025},
}

@article{sezer2020financial,
  title={Financial time series forecasting with deep learning: A systematic literature review: 2005--2019},
  author={Sezer, Omer Berat and Gudelek, Mehmet Ugur and Ozbayoglu, Ahmet Murat},
  journal={Applied soft computing},
  volume={90},
  pages={106181},
  year={2020},
  publisher={Elsevier}
}

@article{cao2003support,
  title={Support vector machine with adaptive parameters in financial time series forecasting},
  author={Cao, Li-Juan and Tay, Francis Eng Hock},
  journal={IEEE Transactions on neural networks},
  volume={14},
  number={6},
  pages={1506--1518},
  year={2003},
  publisher={IEEE}
}

@article{lippi2013short,
  title={Short-term traffic flow forecasting: An experimental comparison of time-series analysis and supervised learning},
  author={Lippi, Marco and Bertini, Matteo and Frasconi, Paolo},
  journal={IEEE Transactions on Intelligent Transportation Systems},
  volume={14},
  number={2},
  pages={871--882},
  year={2013},
  publisher={IEEE}
}

@inproceedings{cirstea2022towards,
  title={Towards spatio-temporal aware traffic time series forecasting},
  author={Cirstea, Razvan-Gabriel and Yang, Bin and Guo, Chenjuan and Kieu, Tung and Pan, Shirui},
  booktitle={2022 IEEE 38th International Conference on Data Engineering (ICDE)},
  pages={2900--2913},
  year={2022},
  organization={IEEE}
}

@article{karevan2020transductive,
  title={Transductive LSTM for time-series prediction: An application to weather forecasting},
  author={Karevan, Zahra and Suykens, Johan AK},
  journal={Neural Networks},
  volume={125},
  pages={1--9},
  year={2020},
  publisher={Elsevier}
}

@article{deb2017review,
  title={A review on time series forecasting techniques for building energy consumption},
  author={Deb, Chirag and Zhang, Fan and Yang, Junjing and Lee, Siew Eang and Shah, Kwok Wei},
  journal={Renewable and Sustainable Energy Reviews},
  volume={74},
  pages={902--924},
  year={2017},
  publisher={Elsevier}
}

@inproceedings{yu2024revitalizing,
  title={Revitalizing Multivariate Time Series Forecasting: Learnable Decomposition with Inter-Series Dependencies and Intra-Series Variations Modeling},
  author={Yu, Guoqi and Zou, Jing and Hu, Xiaowei and Aviles-Rivero, Angelica I and Qin, Jing and Wang, Shujun},
  booktitle={International Conference on Machine Learning},
  pages={57818--57841},
  year={2024},
  organization={PMLR}
}

@inproceedings{cai2024msgnet,
  title={Msgnet: Learning multi-scale inter-series correlations for multivariate time series forecasting},
  author={Cai, Wanlin and Liang, Yuxuan and Liu, Xianggen and Feng, Jianshuai and Wu, Yuankai},
  booktitle={Proceedings of the AAAI conference on artificial intelligence},
  volume={38},
  number={10},
  pages={11141--11149},
  year={2024}
}

@inproceedings{liu2024itransformer,
title={iTransformer: Inverted Transformers Are Effective for Time Series Forecasting},
author={Yong Liu and Tengge Hu and Haoran Zhang and Haixu Wu and Shiyu Wang and Lintao Ma and Mingsheng Long},
booktitle={The Twelfth International Conference on Learning Representations},
year={2024},
}

@article{liu2022scinet,
  title={Scinet: Time series modeling and forecasting with sample convolution and interaction},
  author={Liu, Minhao and Zeng, Ailing and Chen, Muxi and Xu, Zhijian and Lai, Qiuxia and Ma, Lingna and Xu, Qiang},
  journal={Advances in Neural Information Processing Systems},
  volume={35},
  pages={5816--5828},
  year={2022}
}

@inproceedings{zhou2021informer,
  title={Informer: Beyond efficient transformer for long sequence time-series forecasting},
  author={Zhou, Haoyi and Zhang, Shanghang and Peng, Jieqi and Zhang, Shuai and Li, Jianxin and Xiong, Hui and Zhang, Wancai},
  booktitle={Proceedings of the AAAI conference on artificial intelligence},
  volume={35},
  number={12},
  pages={11106--11115},
  year={2021}
}

@inproceedings{Kitaev2020Reformer,
title={Reformer: The Efficient Transformer},
author={Nikita Kitaev and Lukasz Kaiser and Anselm Levskaya},
booktitle={International Conference on Learning Representations},
year={2020},
}

@inproceedings{vaswani2017attention,
  title={Attention is all you need},
  author={Vaswani, Ashish and Shazeer, Noam and Parmar, Niki and Uszkoreit, Jakob and Jones, Llion and Gomez, Aidan N and Kaiser, {\L}ukasz and Polosukhin, Illia},
  booktitle={Proceedings of the 31st International Conference on Neural Information Processing Systems},
  pages={6000--6010},
  year={2017}
}

@inproceedings{lai2018modeling,
  title={Modeling long-and short-term temporal patterns with deep neural networks},
  author={Lai, Guokun and Chang, Wei-Cheng and Yang, Yiming and Liu, Hanxiao},
  booktitle={The 41st international ACM SIGIR conference on research \& development in information retrieval},
  pages={95--104},
  year={2018}
}

@inproceedings{
wang2025fredf,
title={Fre{DF}: Learning to Forecast in the Frequency Domain},
author={Hao Wang and Lichen Pan and Yuan Shen and Zhichao Chen and Degui Yang and Yifei Yang and Sen Zhang and Xinggao Liu and Haoxuan Li and Dacheng Tao},
booktitle={The Thirteenth International Conference on Learning Representations},
year={2025},
}

@inproceedings{piao2024fredformer,
  title={Fredformer: Frequency debiased transformer for time series forecasting},
  author={Piao, Xihao and Chen, Zheng and Murayama, Taichi and Matsubara, Yasuko and Sakurai, Yasushi},
  booktitle={Proceedings of the 30th ACM SIGKDD conference on knowledge discovery and data mining},
  pages={2400--2410},
  year={2024}
}

@inproceedings{shin2024attentive,
  title={An attentive inductive bias for sequential recommendation beyond the self-attention},
  author={Shin, Yehjin and Choi, Jeongwhan and Wi, Hyowon and Park, Noseong},
  booktitle={Proceedings of the AAAI conference on artificial intelligence},
  volume={38},
  number={8},
  pages={8984--8992},
  year={2024}
}

@inproceedings{wang2023timemixer,
  title={TimeMixer: Decomposable Multiscale Mixing for Time Series Forecasting},
  author={Wang, Shiyu and Wu, Haixu and Shi, Xiaoming and Hu, Tengge and Luo, Huakun and Ma, Lintao and Zhang, James Y and ZHOU, JUN},
  booktitle={International Conference on Learning Representations (ICLR)},
  year={2024}
}

@inproceedings{
wang2024card,
title={{CARD}: Channel Aligned Robust Blend Transformer for Time Series Forecasting},
author={Xue Wang and Tian Zhou and Qingsong Wen and Jinyang Gao and Bolin Ding and Rong Jin},
booktitle={The Twelfth International Conference on Learning Representations},
year={2024},
}

@inproceedings{wang2025filterts,
  title={Filterts: Comprehensive frequency filtering for multivariate time series forecasting},
  author={Wang, Yulong and Liu, Yushuo and Duan, Xiaoyi and Wang, Kai},
  booktitle={Proceedings of the AAAI Conference on Artificial Intelligence},
  volume={39},
  number={20},
  pages={21375--21383},
  year={2025}
}

@inproceedings{
xu2024fits,
title={{FITS}: Modeling Time Series with \$10k\$ Parameters},
author={Zhijian Xu and Ailing Zeng and Qiang Xu},
booktitle={The Twelfth International Conference on Learning Representations},
year={2024},
}

@inproceedings{
wang2025timemixer,
title={TimeMixer++: A General Time Series Pattern Machine for Universal Predictive Analysis},
author={Shiyu Wang and Jiawei LI and Xiaoming Shi and Zhou Ye and Baichuan Mo and Wenze Lin and Ju Shengtong and Zhixuan Chu and Ming Jin},
booktitle={The Thirteenth International Conference on Learning Representations},
year={2025},
}

@inproceedings{Yue25FreEformer,
author = {Yue, Wenzhen and Liu, Yong and Ying, Xianghua and Xing, Bowei and Guo, Ruohao and Shi, Ji},
title = {FreEformer: frequency enhanced transformer for multivariate time series forecasting},
year = {2025},
isbn = {978-1-956792-06-5},
doi = {10.24963/ijcai.2025/401},
booktitle = {Proceedings of the Thirty-Fourth International Joint Conference on Artificial Intelligence},
articleno = {401},
numpages = {9},
location = {Montreal, Canada},
series = {IJCAI '25}
}

@inproceedings{liu2025timecma,
  title={Timecma: Towards llm-empowered multivariate time series forecasting via cross-modality alignment},
  author={Liu, Chenxi and Xu, Qianxiong and Miao, Hao and Yang, Sun and Zhang, Lingzheng and Long, Cheng and Li, Ziyue and Zhao, Rui},
  booktitle={Proceedings of the AAAI Conference on Artificial Intelligence},
  volume={39},
  number={18},
  pages={18780--18788},
  year={2025}
}

@inproceedings{jin2023time,
  title={{Time-LLM}: Time series forecasting by reprogramming large language models},
  author={Jin, Ming and Wang, Shiyu and Ma, Lintao and Chu, Zhixuan and Zhang, James Y and Shi, Xiaoming and Chen, Pin-Yu and Liang, Yuxuan and Li, Yuan-Fang and Pan, Shirui and Wen, Qingsong},
  booktitle={International Conference on Learning Representations (ICLR)},
  year={2024}
}

@inproceedings{liu2024unitime,
  title={Unitime: A language-empowered unified model for cross-domain time series forecasting},
  author={Liu, Xu and Hu, Junfeng and Li, Yuan and Diao, Shizhe and Liang, Yuxuan and Hooi, Bryan and Zimmermann, Roger},
  booktitle={Proceedings of the ACM Web Conference 2024},
  pages={4095--4106},
  year={2024}
}

@article{zhou2023one,
  title={One fits all: Power general time series analysis by pretrained lm},
  author={Zhou, Tian and Niu, Peisong and Sun, Liang and Jin, Rong and others},
  journal={Advances in neural information processing systems},
  volume={36},
  pages={43322--43355},
  year={2023}
}

@article{chang2025llm4ts,
  title={Llm4ts: Aligning pre-trained llms as data-efficient time-series forecasters},
  author={Chang, Ching and Wang, Wei-Yao and Peng, Wen-Chih and Chen, Tien-Fu},
  journal={ACM Transactions on Intelligent Systems and Technology},
  volume={16},
  number={3},
  pages={1--20},
  year={2025},
  publisher={ACM New York, NY}
}

@inproceedings{
cao2024tempo,
title={{TEMPO}: Prompt-based Generative Pre-trained Transformer for Time Series Forecasting},
author={Defu Cao and Furong Jia and Sercan O Arik and Tomas Pfister and Yixiang Zheng and Wen Ye and Yan Liu},
booktitle={The Twelfth International Conference on Learning Representations},
year={2024},
}

@inproceedings{
yue2025olinear,
title={{OL}inear: A Linear Model for Time Series Forecasting in Orthogonally Transformed Domain},
author={Wenzhen Yue and Yong Liu and Hao Wang and Haoxuan Li and Xianghua Ying and Ruohao Guo and Bowei Xing and Ji Shi},
booktitle={The Thirty-ninth Annual Conference on Neural Information Processing Systems},
year={2025},
}

@inproceedings{qiu2025duet,
  title={Duet: Dual clustering enhanced multivariate time series forecasting},
  author={Qiu, Xiangfei and Wu, Xingjian and Lin, Yan and Guo, Chenjuan and Hu, Jilin and Yang, Bin},
  booktitle={Proceedings of the 31st ACM SIGKDD Conference on Knowledge Discovery and Data Mining V. 1},
  pages={1185--1196},
  year={2025}
}

@inproceedings{gao2025bidirectional,
  title={Bidirectional Temporal-Aware Modeling with Multi-Scale Mixture-of-Experts for Multivariate Time Series Forecasting},
  author={Gao, Yifan and Zhao, Boming and Peng, Haocheng and Bao, Hujun and Zhao, Jiashu and Cui, Zhaopeng},
  booktitle={Proceedings of the 34th ACM International Conference on Information and Knowledge Management},
  pages={696--706},
  year={2025}
}

@article{huang2023crossgnn,
  title={Crossgnn: Confronting noisy multivariate time series via cross interaction refinement},
  author={Huang, Qihe and Shen, Lei and Zhang, Ruixin and Ding, Shouhong and Wang, Binwu and Zhou, Zhengyang and Wang, Yang},
  journal={Advances in Neural Information Processing Systems},
  volume={36},
  pages={46885--46902},
  year={2023}
}

@inproceedings{chen2022tamp,
  title={TAMP-S2GCNets: coupling time-aware multipersistence knowledge representation with spatio-supra graph convolutional networks for time-series forecasting},
  author={Chen, Yuzhou and Segovia-Dominguez, Ignacio and Coskunuzer, Baris and Gel, Yulia},
  booktitle={International conference on learning representations},
  year={2022}
}

@inproceedings{tang2025unlocking,
  title={Unlocking the Power of Patch: Patch-Based MLP for Long-Term Time Series Forecasting},
  author={Tang, Peiwang and Zhang, Weitai},
  booktitle={Proceedings of the AAAI Conference on Artificial Intelligence},
  volume={39},
  number={12},
  pages={12640--12648},
  year={2025}
}

@article{sen2019think,
  title={Think globally, act locally: A deep neural network approach to high-dimensional time series forecasting},
  author={Sen, Rajat and Yu, Hsiang-Fu and Dhillon, Inderjit S},
  journal={Advances in neural information processing systems},
  volume={32},
  year={2019}
}

@article{chen2024forecasting,
  title={Forecasting tourism demand with search engine data: A hybrid CNN-BiLSTM model based on Boruta feature selection},
  author={Chen, Ji and Ying, Zhihao and Zhang, Chonghui and Balezentis, Tomas},
  journal={Information Processing \& Management},
  volume={61},
  number={3},
  pages={103699},
  year={2024},
  publisher={Elsevier}
}

@inproceedings{yu2018spatio,
  title={Spatio-Temporal Graph Convolutional Networks: A Deep Learning Framework for Traffic Forecasting},
  author={Yu, Bing and Yin, Haoteng and Zhu, Zhanxing},
  booktitle={Proceedings of the Twenty-Seventh International Joint Conference on Artificial Intelligence},
  pages={3634--3640},
  year={2018},
  organization={International Joint Conferences on Artificial Intelligence Organization}
}

@inproceedings{lan2022dstagnn,
  title={Dstagnn: Dynamic spatial-temporal aware graph neural network for traffic flow forecasting},
  author={Lan, Shiyong and Ma, Yitong and Huang, Weikang and Wang, Wenwu and Yang, Hongyu and Li, Pyang},
  booktitle={International conference on machine learning},
  pages={11906--11917},
  year={2022},
  organization={PMLR}
}

@article{guo2015ecomark,
  title={Ecomark 2.0: empowering eco-routing with vehicular environmental models and actual vehicle fuel consumption data},
  author={Guo, Chenjuan and Yang, Bin and Andersen, Ove and Jensen, Christian S and Torp, Kristian},
  journal={GeoInformatica},
  volume={19},
  number={3},
  pages={567--599},
  year={2015},
  publisher={Springer}
}

@article{qiu2024tfb,
  title={TFB: Towards Comprehensive and Fair Benchmarking of Time Series Forecasting Methods},
  author={Qiu, Xiangfei and Hu, Jilin and Zhou, Lekui and Wu, Xingjian and Du, Junyang and Zhang, Buang and Guo, Chenjuan and Zhou, Aoying and Jensen, Christian S and Sheng, Zhenli and others},
  journal={Proceedings of the VLDB Endowment},
  volume={17},
  number={9},
  pages={2363--2377},
  year={2024},
  publisher={VLDB Endowment}
}

@inproceedings{
Oreshkin2020N-BEATS:,
title={N-BEATS: Neural basis expansion analysis for interpretable time series forecasting},
author={Boris N. Oreshkin and Dmitri Carpov and Nicolas Chapados and Yoshua Bengio},
booktitle={International Conference on Learning Representations},
year={2020},
}

@inproceedings{challu2023nhits,
  title={Nhits: Neural hierarchical interpolation for time series forecasting},
  author={Challu, Cristian and Olivares, Kin G and Oreshkin, Boris N and Ramirez, Federico Garza and Canseco, Max Mergenthaler and Dubrawski, Artur},
  booktitle={Proceedings of the AAAI conference on artificial intelligence},
  volume={37},
  number={6},
  pages={6989--6997},
  year={2023}
}

@article{liu2023koopa,
  title={Koopa: Learning non-stationary time series dynamics with koopman predictors},
  author={Liu, Yong and Li, Chenyu and Wang, Jianmin and Long, Mingsheng},
  journal={Advances in neural information processing systems},
  volume={36},
  pages={12271--12290},
  year={2023}
}

@inproceedings{gama2022node,
  title={Node-variant graph filters in graph neural networks},
  author={Gama, Fernando and Anderson, Brendon G and Sojoudi, Somayeh},
  booktitle={2022 IEEE Data Science and Learning Workshop (DSLW)},
  pages={1--6},
  year={2022},
  organization={IEEE}
}

@article{isufi2024graph,
  title={Graph filters for signal processing and machine learning on graphs},
  author={Isufi, Elvin and Gama, Fernando and Shuman, David I and Segarra, Santiago},
  journal={IEEE Transactions on Signal Processing},
  volume={72},
  pages={4745--4781},
  year={2024},
  publisher={IEEE}
}

@inproceedings{
shin2025tvrec,
title={{TV}-Rec: Time-Variant Convolutional Filter for Sequential Recommendation},
author={Yehjin Shin and Jeongwhan Choi and Seojin Kim and Noseong Park},
booktitle={The Thirty-ninth Annual Conference on Neural Information Processing Systems},
year={2025},
}

@article{segarra2017optimal,
  title={Optimal graph-filter design and applications to distributed linear network operators},
  author={Segarra, Santiago and Marques, Antonio G and Ribeiro, Alejandro},
  journal={IEEE Transactions on Signal Processing},
  volume={65},
  number={15},
  pages={4117--4131},
  year={2017},
  publisher={IEEE}
}

@article{stankovic2025fourier,
  title={Fourier analysis of signals on directed acyclic graphs (dag) using graph zero-padding},
  author={Stankovi{\'c}, Ljubi{\v{s}}a and Dakovi{\'c}, Milo{\v{s}} and Bardi, Ali Bagheri and Brajovi{\'c}, Milo{\v{s}} and Stankovi{\'c}, Isidora},
  journal={Digital Signal Processing},
  volume={159},
  pages={104995},
  year={2025},
  publisher={Elsevier}
}

@inproceedings{jin2024time,
  title={Time-LLM: Time Series Forecasting by Reprogramming Large Language Models},
  author={Jin, Ming and Wang, Shiyu and Ma, Lintao and Chu, Zhixuan and Zhang, James and Shi, Xiaoming and Chen, Pin-Yu and Liang, Yuxuan and Li, Yuan-fang and Pan, Shirui and others},
  booktitle={International Conference on Learning Representations},
  year={2024}
}

@article{Zhang2022LessIM,
  title={Less Is More: Fast Multivariate Time Series Forecasting with Light Sampling-oriented MLP Structures},
  author={T. Zhang and Yizhuo Zhang and Wei Cao and J. Bian and Xiaohan Yi and Shun Zheng and Jian Li},
  journal={ArXiv},
  year={2022},
  volume={abs/2207.01186},
}

@misc{
woo2023etsformer,
title={{ETS}former: Exponential Smoothing Transformers for Time-series Forecasting},
author={Gerald Woo and Chenghao Liu and Doyen Sahoo and Akshat Kumar and Steven Hoi},
year={2023},
}

@article{liu2022non,
  title={Non-stationary transformers: Exploring the stationarity in time series forecasting},
  author={Liu, Yong and Wu, Haixu and Wang, Jianmin and Long, Mingsheng},
  journal={Advances in neural information processing systems},
  volume={35},
  pages={9881--9893},
  year={2022}
}

@article{han2024capacity,
  title={The capacity and robustness trade-off: Revisiting the channel independent strategy for multivariate time series forecasting},
  author={Han, Lu and Ye, Han-Jia and Zhan, De-Chuan},
  journal={IEEE Transactions on Knowledge and Data Engineering},
  volume={36},
  number={11},
  pages={7129--7142},
  year={2024},
  publisher={IEEE}
}

@article{liu2024dgcformer,
  title={Dgcformer: Deep graph clustering transformer for multivariate time series forecasting},
  author={Liu, Qinshuo and Fang, Yanwen and Jiang, Pengtao and Li, Guodong},
  journal={arXiv preprint arXiv:2405.08440},
  year={2024}
}

@article{zhao2023multiple,
  title={Multiple time series forecasting with dynamic graph modeling},
  author={Zhao, Kai and Guo, Chenjuan and Cheng, Yunyao and Han, Peng and Zhang, Miao and Yang, Bin},
  journal={Proceedings of the VLDB Endowment},
  volume={17},
  number={4},
  pages={753--765},
  year={2023},
  publisher={VLDB Endowment}
}

@article{shang2024ada,
  title={Ada-MSHyper: adaptive multi-scale hypergraph transformer for time series forecasting},
  author={Shang, Zongjiang and Chen, Ling and Wu, Binqing and Cui, Dongliang},
  journal={Advances in Neural Information Processing Systems},
  volume={37},
  pages={33310--33337},
  year={2024}
}

@inproceedings{
donghao2024moderntcn,
title={Modern{TCN}: A Modern Pure Convolution Structure for General Time Series Analysis},
author={Luo, Donghao and Wang, Xue},
booktitle={The Twelfth International Conference on Learning Representations},
year={2024},
}

@inproceedings{
wang2022antioversmoothing,
title={Anti-Oversmoothing in Deep Vision Transformers via the Fourier Domain Analysis: From Theory to Practice},
author={Peihao Wang and Wenqing Zheng and Tianlong Chen and Zhangyang Wang},
booktitle={International Conference on Learning Representations},
year={2022},
}

@inproceedings{seversky2016time,
  title={On time-series topological data analysis: New data and opportunities},
  author={Seversky, Lee M and Davis, Shelby and Berger, Matthew},
  booktitle={Proceedings of the IEEE conference on computer vision and pattern recognition workshops},
  pages={59--67},
  year={2016}
}

@inproceedings{hu2025timefilter,
  title={TimeFilter: Patch-Specific Spatial-Temporal Graph Filtration for Time Series Forecasting},
  author={Hu, Yifan and Zhang, Guibin and Liu, Peiyuan and Lan, Disen and Li, Naiqi and Cheng, Dawei and Dai, Tao and Xia, Shu-Tao and Pan, Shirui},
  booktitle={International Conference on Machine Learning},
  pages={24893--24911},
  year={2025},
  organization={PMLR}
}

@inproceedings{
qiu2026bridging,
title={Bridging Time and Frequency: A Joint Modeling Framework for Irregular Multivariate Time Series Forecasting},
author={Xiangfei Qiu and Kangjia Yan and Xvyuan Liu and Xingjian Wu and Jilin Hu},
booktitle={Forty-third International Conference on Machine Learning},
year={2026},
}

@article{wang2026deep,
  title={Deep time series models: A comprehensive survey and benchmark},
  author={Wang, Yuxuan and Wu, Haixu and Dong, Jiaxiang and Liu, Yong and Wang, Chen and Long, Mingsheng and Wang, Jianmin},
  journal={IEEE Transactions on Pattern Analysis and Machine Intelligence},
  year={2026},
  publisher={IEEE}
}

@inproceedings{zhang2026emaformer,
  title={EMAformer: enhancing transformer through embedding armor for time series forecasting},
  author={Zhang, Zhiwei and Du, Xinyi and Guo, Xuanchi and Wang, Weihao and Han, Wenjuan},
  booktitle={Proceedings of the AAAI Conference on Artificial Intelligence},
  volume={40},
  number={34},
  pages={28636--28644},
  year={2026}
}

@inproceedings{wang2026distdf,
  title={Distdf: Time-series forecasting needs joint-distribution wasserstein alignment},
  author={Wang, Hao and Pan, Licheng and Lu, Yuan and Chu, Zhixuan and Li, Xiaoxi and He, Shuting and Chan, Zi and Wen, Qingsong and Li, Haoxuan and Lin, Zhouchen},
  booktitle={International Conference on Learning Representations},
  volume={2026},
  pages={131512--131535},
  year={2026}
}

@inproceedings{
cao2026enhancing,
title={Enhancing Multivariate Time Series Forecasting with Global Temporal Retrieval},
author={Fanpu Cao and Lu Dai and Jindong Han and Hui Xiong},
booktitle={The Fourteenth International Conference on Learning Representations},
year={2026},
}

@inproceedings{
ma2025timepro,
title={TimePro: Efficient Multivariate Long-term Time Series Forecasting with Variable- and Time-Aware Hyper-state},
author={Xiaowen Ma and Zhen-Liang Ni and Shuai Xiao and Xinghao Chen},
booktitle={Forty-second International Conference on Machine Learning},
year={2025},
}

@inproceedings{
sun2025learning,
title={Learning Pattern-Specific Experts for Time Series Forecasting Under Patch-level Distribution Shift},
author={Yanru Sun and Zongxia Xie and Emadeldeen Eldele and Dongyue Chen and Qinghua Hu and Min Wu},
booktitle={The Thirty-ninth Annual Conference on Neural Information Processing Systems},
year={2025},
}

@inproceedings{
wang2026fact,
title={{FACT}: Fine-grained Across-variable Convolution for Multivariate Time Series Forecasting},
author={Huiqiang Wang and Jieming Shi and Li Qing},
booktitle={The Fourteenth International Conference on Learning Representations},
year={2026},
}

@inproceedings{he2026fait,
  title={FAiT: Frequency-Aware Inverted Transformer for Multivariate Time Series Forecasting},
  author={He, Peng and Liu, Yao and Gan, Yanglei and Lin, Run and Cai, Yuxiang and Liu, Qiao},
  booktitle={Proceedings of the 32nd ACM SIGKDD Conference on Knowledge Discovery and Data Mining V. 2},
  pages={1614--1625},
  year={2026}
}

@article{welch1947generalization,
  title={The generalization of ‘STUDENT'S’problem when several different population varlances are involved},
  author={Welch, Bernard L},
  journal={Biometrika},
  volume={34},
  number={1-2},
  pages={28--35},
  year={1947},
  publisher={Oxford University Press}
}

@article{granger1969investigating,
  title={Investigating causal relations by econometric models and cross-spectral methods},
  author={Granger, Clive WJ},
  journal={Econometrica: journal of the Econometric Society},
  pages={424--438},
  year={1969},
  publisher={JSTOR}
}

@inproceedings{wu2025catch,
  title={Catch: Channel-aware multivariate time series anomaly detection via frequency patching},
  author={Wu, Xingjian and Qiu, Xiangfei and Li, Zhengyu and Wang, Yihang and Hu, Jilin and Guo, Chenjuan and Xiong, Hui and Yang, Bin},
  booktitle={International conference on learning representations},
  volume={2025},
  pages={17017--17045},
  year={2025}
}

@article{he2026asynformer,
  title={AsynFormer: Transformer capturing asynchronous cross-variate dependencies for efficient multivariate time series forecasting},
  author={He, Peng and Gan, Yanglei and Liu, Yuxiang and Lin, Run and Zhou, Guanyu and Xie, Jun and Liu, Yao and Liu, Qiao},
  journal={Knowledge-Based Systems},
  pages={115557},
  year={2026},
  publisher={Elsevier}
}

@inproceedings{stein2025causalrivers,
  title={CausalRivers-Scaling up benchmarking of causal discovery for real-world time-series},
  author={Stein, Gideon and Shadaydeh, Maha and Blunk, Jan and Penzel, Niklas and Denzler, Joachim},
  booktitle={International Conference on Learning Representations},
  volume={2025},
  pages={64516--64531},
  year={2025}
}
\bibliographystyle{iclr2027_conference}

\newpage
\appendix
\onecolumn

\section{Proof of Spectral Representation for Time-Varying Convolutional Filters}
\label{proof_TVCF_app}
In this section, we provide a detailed proof of the Spectral Representation for Time-Varying Convolutional Filters (TVCF), corresponding to Eq. \ref{eq:nvgf} of the main text. Our derivation references \cite{gama2022node,isufi2024graph}.

\textbf{Theorem 1.} \textit{Given a graph shift operator $\mathbf{S} \in \mathbb{R}^{L \times L}$ with eigendecomposition $\mathbf{S} = \mathbf{\Phi} \mathbf{D} \mathbf{\Phi}^{-1}$, a Time-Varying Convolutional filter defined by the filter tap matrix $\mathbf{W} \in \mathbb{R}^{L \times (K+1)}$ operates on an input signal $\mathbf{x}$ as:}
\begin{equation}
    \mathbf{y} = \sum_{k=0}^{K} \text{diag}(\mathbf{w}_k) \mathbf{S}^k \mathbf{x}.
\end{equation}
\textit{This operation is mathematically equivalent to the spectral formulation:}
\begin{equation}
    \mathbf{y} = \left( \mathbf{\Phi} \odot (\mathbf{W} \mathbf{\Lambda}^\top) \right) \tilde{\mathbf{x}},
\end{equation}
\textit{where $\odot$ denotes the Hadamard product, $\tilde{\mathbf{x}} = \mathbf{\Phi}^{-1}\mathbf{x}$ is the spectral input, and $\mathbf{\Lambda} \in \mathbb{C}^{L \times (K+1)}$ is a Vandermonde matrix with entries $\mathbf{\Lambda}_{j,k} = \lambda_j^k$ (where $\lambda_j$ is the $j$-th eigenvalue in $\mathbf{D}$).}

\textbf{Proof.}
We begin by expanding the definition of the output signal $\mathbf{y}$ in the vertex domain. By substituting the spectral decomposition $\mathbf{S}^k = \mathbf{\Phi} \mathbf{D}^k \mathbf{\Phi}^{-1}$ into the filter definition, we obtain:
\begin{equation}
    \mathbf{y} = \sum_{k=0}^{K} \text{diag}(\mathbf{w}_k) \mathbf{\Phi} \mathbf{D}^k \underbrace{\mathbf{\Phi}^{-1} \mathbf{x}}_{\tilde{\mathbf{x}}} = \sum_{k=0}^{K} \text{diag}(\mathbf{w}_k) \mathbf{\Phi} \mathbf{D}^k \tilde{\mathbf{x}}.
\end{equation}
Since matrix operations involving diagonal matrices and Hadamard products are best analyzed element-wise, we proceed by examining the $t$-th entry of the output vector $\mathbf{y}$, denoted as $y_t$. Let $\phi_{t,j}$ represent the element of the basis matrix $\mathbf{\Phi}$ at row $t$ and column $j$. The term $\mathbf{D}^k \tilde{\mathbf{x}}$ scales the $j$-th frequency component $\tilde{x}_j$ by the eigenvalue power $\lambda_j^k$. Thus, the matrix-vector multiplication for the $t$-th element can be written as:
\begin{equation}
    \label{eq:element_step1}
    y_t = \sum_{k=0}^{K} w_{t,k} \left( \sum_{j=0}^{L-1} \phi_{t,j} \lambda_j^k \tilde{x}_j \right),
\end{equation}
where $w_{t,k}$ corresponds to the filter weight at time step $t$ for the $k$-th shift order (i.e., the entry $\mathbf{W}_{t,k}$).

Assuming finite dimensions, we interchange the order of summation in Eq. (\ref{eq:element_step1}) to group terms related to the frequency index $j$:
\begin{equation}
    y_t = \sum_{j=0}^{L-1} \phi_{t,j} \tilde{x}_j \left( \sum_{k=0}^{K} w_{t,k} \lambda_j^k \right).
\end{equation}
We now focus on the inner summation term $\sum_{k=0}^{K} w_{t,k} \lambda_j^k$. Recall the definition of the Vandermonde matrix $\mathbf{\Lambda}$, where $\mathbf{\Lambda}_{j,k} = \lambda_j^k$. The summation can be interpreted as the dot product between the $t$-th row of the filter matrix $\mathbf{W}$ and the $j$-th column of the transposed Vandermonde matrix $\mathbf{\Lambda}^\top$:
\begin{equation}
    \sum_{k=0}^{K} \mathbf{W}_{t,k} (\mathbf{\Lambda}^\top)_{k,j} = (\mathbf{W} \mathbf{\Lambda}^\top)_{t,j}.
\end{equation}
Substituting this result back into the expression for $y_t$, we have:
\begin{equation}
    y_t = \sum_{j=0}^{L-1} \underbrace{\phi_{t,j}}_{\mathbf{\Phi}_{t,j}} \underbrace{(\mathbf{W} \mathbf{\Lambda}^\top)_{t,j}}_{\text{Modulation}} \tilde{x}_j.
\end{equation}
The term $\phi_{t,j} (\mathbf{W} \mathbf{\Lambda}^\top)_{t,j}$ is precisely the definition of the element at $(t, j)$ of the Hadamard product $\mathbf{\Phi} \odot (\mathbf{W} \mathbf{\Lambda}^\top)$. Let $\mathbf{H}_{TV} = \mathbf{\Phi} \odot (\mathbf{W} \mathbf{\Lambda}^\top)$ be the Time-Varying spectral kernel. The equation for $y_t$ simplifies to:
\begin{equation}
    y_t = \sum_{j=0}^{L-1} (\mathbf{H}_{TV})_{t,j} \tilde{x}_j.
\end{equation}
In matrix notation, this summation corresponds to the matrix-vector product:
\begin{equation}
    \mathbf{y} = \mathbf{H}_{TV} \tilde{\mathbf{x}} = \left( \mathbf{\Phi} \odot (\mathbf{W} \mathbf{\Lambda}^\top) \right) \tilde{\mathbf{x}}.
\end{equation}
This completes the proof, demonstrating the equivalence between the vertex-domain Time-Varying recursion and the proposed spectral formulation. \hfill $\square$

\paragraph{Expressive Generalization over Static Filtering.}
Beyond the spectral equivalence above, we further characterize the expressive relation between TVCF and conventional shift-invariant filtering.

\textbf{Proposition 1 (TVCF Generalizes Static (Fixed) Filtering).} \textit{Let $\mathbf{S}$ be the directed cyclic shift operator. Define the static and time-varying filter families as:}
\begin{equation}
\mathcal{F}_{\mathrm{static}}
=
\left\{
\sum_{k=0}^{K} h_k\mathbf{S}^k
\right\},
\qquad
\mathcal{F}_{\mathrm{TVCF}}
=
\left\{
\sum_{k=0}^{K}
\operatorname{diag}(\mathbf{w}_k)\mathbf{S}^k
\right\}.
\end{equation}
\textit{Then
$\mathcal{F}_{\mathrm{static}}\subsetneq\mathcal{F}_{\mathrm{TVCF}}$.}

\textbf{Proof.}
For any static filter, setting
$\mathbf{w}_k=h_k\mathbf{1}$ yields
$\operatorname{diag}(\mathbf{w}_k)=h_k\mathbf{I}$, recovering
$\sum_{k=0}^{K}h_k\mathbf{S}^k$. Hence,
$\mathcal{F}_{\mathrm{static}}\subseteq\mathcal{F}_{\mathrm{TVCF}}$.
To establish strict inclusion, consider a nonconstant $\mathbf{w}_0$ and
$\mathbf{w}_k=\mathbf{0}$ for $k>0$. The resulting operator
$\operatorname{diag}(\mathbf{w}_0)$ generally does not commute with
$\mathbf{S}$, whereas every static polynomial filter does. Therefore, it cannot
be represented by any static shift-invariant filter.
\hfill $\square$

This establishes that TVCF enlarges the filtering function class by relaxing
temporal shift invariance while retaining conventional static filtering as a
special case.

\subsection{Basis Diversity in the Overcomplete Regime}
\label{app:basis_diversity}
The regularizer in Eq.~\ref{eq:basis_diversity_regularizer} encourages diversity among learned basis vectors; it does not impose exact orthogonality. Let $d=K+1$ and let $\mathbf{U}\in\mathbb{R}^{M\times d}$ denote one separately row-normalized component of $\mathbf{B}$, either real or imaginary. When its rows are nonzero before normalization, $\|\mathbf{u}_m\|_2=1$. The Gram matrix $\mathbf{G}=\mathbf{U}\mathbf{U}^\top$ satisfies:
\begin{equation}
\operatorname{rank}(\mathbf{G})\le d,
\qquad
\operatorname{tr}(\mathbf{G})=M.
\end{equation}
For $M>d$, the rank constraint alone rules out $\mathbf{G}=\mathbf{I}_M$.

\noindent\textbf{Positive lower bound.}
Let $\mu_1,\ldots,\mu_r$ be the nonzero eigenvalues of $\mathbf{G}$, where $r\le d$. Since $\mathbf{G}$ is positive semidefinite, Cauchy--Schwarz gives:
\begin{equation}
\operatorname{tr}(\mathbf{G}^2)
=\sum_{a=1}^{r}\mu_a^2
\ge\frac{(\sum_{a=1}^{r}\mu_a)^2}{r}
\ge\frac{M^2}{d}.
\end{equation}
Consequently,
\begin{equation}
\label{eq:overcomplete_basis_bound}
\|\mathbf{U}\mathbf{U}^\top-\mathbf{I}_M\|_F^2
=\sum_{m\ne n}(\mathbf{u}_m^\top\mathbf{u}_n)^2
=\operatorname{tr}(\mathbf{G}^2)-M
\ge\frac{M^2}{K+1}-M>0
\quad (M>K+1).
\end{equation}
The bound applies to each component separately; if both components have unit-norm rows, their summed penalty is at least $2[M^2/(K+1)-M]$. We do not claim that training attains this bound.

\noindent\textbf{Normalization and interpretation.}
The proof concerns the separately normalized real and imaginary components used in the regularizer, not the complex-row normalization $\overline{\mathbf{B}}$ used to construct $\mathbf{H}$ in Eq.~\ref{H_C_B}. The unit-row bound assumes exact normalization of nonzero rows. Numerical safeguards for very small or zero rows can relax this assumption, but not the rank obstruction: for any such $M\times d$ matrix with $M>d$, $\|\mathbf{U}\mathbf{U}^\top-\mathbf{I}_M\|_F^2\ge M-d$. Thus, the regularizer promotes reduced pairwise correlation rather than guaranteeing an orthogonal basis. Table~\ref{over_abla} supports its empirical utility (ECL MSE: 0.157 with the regularizer versus 0.162 without it), not the attainability of exact orthogonality. The objective, hyperparameters, and reported results are unchanged.

\section{Spectral Foundation of the Directed Cyclic Graph}
\label{app:dcg_justification}
This section explains DCG spectral diagonalizability and sufficient zero-padding for suppressing circular boundary artifacts in position-dependent temporal filtering. Spectral diagonalizability holds for the cyclic shift operator; artifact suppression requires a buffer of at least $K$ zeros for shift orders $0,\ldots,K$. We distinguish this condition from the $K-1$ buffer used in the reported experiments.

\textbf{1. Spectral Diagonalizability.}
Standard time series modeling often assumes a line graph structure. However, the adjacency matrix of a line graph is not diagonalizable by a unified, computationally efficient basis. In contrast, consider a DGC $\mathcal{G}_{cyc}$ with $L_{pad}$ nodes. Its graph shift operator (adjacency matrix), denoted as $\mathbf{S}_{cyc} \in \{0,1\}^{L_{pad} \times L_{pad}}$, is a circulant matrix:
\begin{equation}
    \mathbf{S}_{cyc} = \begin{bmatrix}
    0 & 0 & \dots & 0 & 1 \\
    1 & 0 & \dots & 0 & 0 \\
    \vdots & \ddots & \ddots & \vdots & \vdots \\
    0 & 0 & \dots & 1 & 0
    \end{bmatrix}.
\end{equation}
A fundamental property of circulant matrices is that they are diagonalized by the Discrete Fourier Transform (DFT) matrix $\mathbf{U}$. Specifically, $\mathbf{S}_{cyc} = \mathbf{U} \mathbf{\Lambda} \mathbf{U}^H$, where $\mathbf{U}_{k,n} = \frac{1}{\sqrt{L_{pad}}} e^{-j \frac{2\pi k n}{L_{pad}}}$.
This property is pivotal for our TVCF (Eq. \ref{gft_igft}), as it allows the graph convolution to be performed via element-wise multiplication in the frequency domain with complexity $\mathcal{O}(L_{pad} \log L_{pad})$, avoiding the prohibitive $\mathcal{O}(L_{pad}^3)$ cost of general graph eigendecomposition.

\textbf{2. Sufficient Padding for Position-Dependent Filtering.}
The cyclic shift wraps the last entry into the first. To eliminate wrapped contributions at the retained positions, a zero buffer must cover the maximum shift order, following the padded-graph construction in \citet{shin2025tvrec,stankovic2025fourier}. Let $P_{\mathrm{buf}}\ge K$ and $T=L+P_{\mathrm{buf}}$, and construct:
\begin{equation}
    \mathbf{x}_{\mathrm{pad}}=[x_1,\ldots,x_L,\underbrace{0,\ldots,0}_{P_{\mathrm{buf}}\text{ zeros}}]^\top\in\mathbb{R}^{T}.
\end{equation}
For $1\le t\le L$ and $0\le q\le K$, if $t>q$, the shifted entry is $x_{t-q}$. If $t\le q$, the wrapped index is $T+t-q$. Since $T+t-q\ge L+P_{\mathrm{buf}}+1-K\ge L+1$ and $T+t-q\le T$, it lies entirely in the zero buffer. Hence,
\begin{equation}
\label{eq:padded_shift_support}
    (\mathbf{S}_{\mathrm{cyc}}^q\mathbf{x}_{\mathrm{pad}})_t
    =\begin{cases}
    x_{t-q}, & t>q,\\
    0, & t\le q,
    \end{cases}
    \qquad 1\le t\le L,\quad 0\le q\le K.
\end{equation}
Position-dependent coefficients do not change this support: multiplication by $\operatorname{diag}(\mathbf{w}_q)$ scales each shifted entry but cannot introduce a new source index. Therefore, the full time-varying filter satisfies:
\begin{equation}
\label{eq:padded_time_varying_filter}
\left[\sum_{q=0}^{K}\operatorname{diag}(\mathbf{w}_q)\mathbf{S}_{\mathrm{cyc}}^q\mathbf{x}_{\mathrm{pad}}\right]_t
=\sum_{q=0}^{\min(K,t-1)}w_{t,q}x_{t-q},
\qquad 1\le t\le L.
\end{equation}
Retaining the first $L$ positions gives a linear, position-dependent filter with zero boundary conditions and no wrap-around when $P_{\mathrm{buf}}\ge K$. This applies independently to every variable. It establishes the filter's temporal support. Identifying causal cross-variable relations lies outside its scope.

\subsection{Boundary Case Under the Reported Padding Convention}
\label{app:padding_boundary}
The reported implementation instead uses $P_{\mathrm{buf}}=K-1$ with shifts through order $K$. For $T=L+K-1$, the highest-order shift at the first retained position is:
\begin{equation}
\label{eq:padding_boundary_counterexample}
(\mathbf{S}_{\mathrm{cyc}}^K\mathbf{x}_{\mathrm{pad}})_1
=x_{\mathrm{pad},\,T+1-K}
=x_L.
\end{equation}
Thus, the first filtered output can contain $w_{1,K}x_L$, which need not vanish. For this convention, all other retained-position shifts have the zero-boundary support above, but this highest-order term does not. Cropping the final padding positions cannot remove a contribution already present at the first position. This counterexample shows that $K-1$ zeros do not guarantee complete artifact elimination for arbitrary coefficients; a buffer of at least $K$ zeros is necessary for that uniform guarantee.

The residual term concerns interactions within the observed history, not leakage from future prediction targets. We withdraw the unconditional claim of complete artifact elimination under $K-1$ padding. The revised sufficient condition is $P_{\mathrm{buf}}\ge K$, while all reported forecasting and efficiency measurements retain their original boundary convention. The performance and computational impact of changing the buffer length have not been re-evaluated; no revised numerical results are claimed.

\begin{figure*}[t]
    \centering
    \subfloat[Topology-Guided Fusion Module]{
        \includegraphics[scale=0.75]{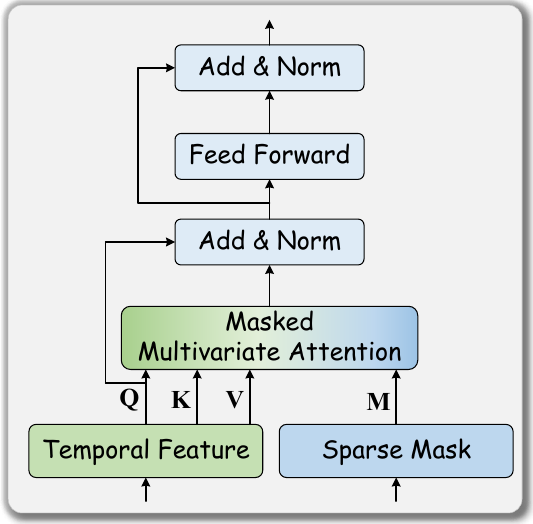}
        \label{AttENTION_app}
    }%
    \hspace{1em}
    \subfloat[Frequency Domain Residual Prediction]{
        \includegraphics[scale=0.75]{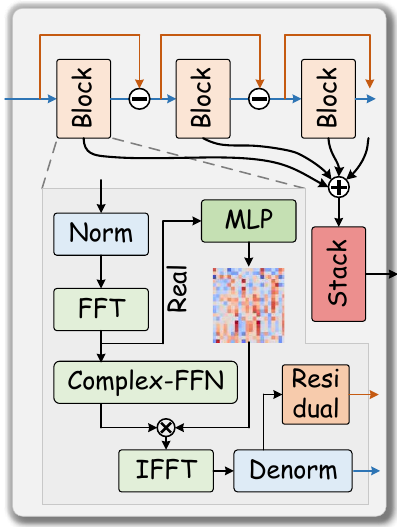}
        \label{FDRP_app}
    }%
    \centering
    \caption{\textbf{Detailed architectural schematics.} (a) The Topology-Guided Fusion Module aggregates spatial features using the learned anisotropic mask. (b) The Frequency Domain Residual Prediction (FDRP) Module employs a spectral decomposition strategy to refine forecasting accuracy.}
    \label{Visu_block_app}
\end{figure*}

\section{Theoretical Analysis of Directed Geometric Clustering}
\label{app:dgc_theory}

We further characterize the expressive capacity of Directed Geometric Clustering (DGC) relative to conventional symmetric similarity learning. The key distinction arises from the decoupled source and target embeddings, which remove the reciprocity constraint imposed by symmetric similarity.

\textbf{Proposition 2 (DGC Generalizes Symmetric Similarity).} \textit{
Let $\mathbf{E}_s,\mathbf{E}_t\in\mathbb{R}^{N\times d}$ denote the
row-normalized source and target embeddings, and define the DGC affinity as:}
\begin{equation}
\mathbf{A}
=
\tanh\!\left(
\alpha\mathbf{E}_s\mathbf{E}_t^{\top}
\right).
\end{equation}
\textit{Conventional symmetric cosine similarity is a strict special case of the DGC affinity family.}

\textbf{Proof.}
When $\mathbf{E}_s=\mathbf{E}_t=\mathbf{E}$, the pre-activation matrix becomes $\mathbf{E}\mathbf{E}^{\top}$, which is symmetric. Since $\tanh(\cdot)$ is applied element-wise, the resulting affinity matrix remains symmetric. Thus, conventional symmetric similarity is contained in the DGC affinity family.

Conversely, decoupled source and target embeddings generally satisfy:
\[
\mathbf{E}_s\mathbf{E}_t^{\top}
\neq
\mathbf{E}_t\mathbf{E}_s^{\top},
\]
allowing $A_{ij}\neq A_{ji}$. Such asymmetric affinities cannot be represented by a symmetric Gram-based similarity matrix, establishing strict inclusion.
\hfill $\square$

Therefore, DGC strictly extends symmetric similarity by relaxing the reciprocity constraint while retaining symmetric interactions as a special case. This provides the representational capacity required to model non-reciprocal predictive dependencies.

\section{Overall Forward Procedure of TVTS}
\label{sec:tvts_algorithm}

To complement the mathematical formulations in Sections~\ref{sec_TVCF}--\ref{sec_TGF}, we summarize the overall forward procedure of TVTS in Algorithm~\ref{alg:tvts_overall}. The algorithm consists of four stages. First, the \emph{TVCF} extracts dynamic temporal representations by performing position-specific spectral filtering on a padded directed cyclic graph. Second, \emph{DGC} learns an asymmetric and sparse topology that captures non-reciprocal inter-variable dependencies. Third, the \emph{TGF} injects the learned topology into attention to selectively aggregate cross-variable information. Finally, \emph{FDRP} iteratively refines the forecast by decomposing the prediction into reconstruction and future residual components in the frequency.

Algorithm~\ref{alg:tvts_overall} records the original $K-1$ padding convention used for the reported results. A wrap-around-free version must instead set $P_{\mathrm{buf}}\ge K$, $L_{\mathrm{pad}}=L+P_{\mathrm{buf}}$, and $\mathbf{P}=\mathbf{0}_{P_{\mathrm{buf}}\times N}$, with the GFT and position-specific coefficient matrices sized accordingly. Appendix~\ref{app:padding_boundary} explains the remaining boundary term under the original convention. The buffer change is outside the reported evaluation.

\begin{algorithm}[t]
\caption{Overall Forward Procedure of TVTS}
\label{alg:tvts_overall}
\begin{algorithmic}[1]
    \setlength{\itemsep}{0pt}
    \setlength{\parsep}{0pt}
    \setlength{\parskip}{0pt}
    \STATE \textbf{Input:} Historical sequence
    $\mathbf{X}\in\mathbb{R}^{L\times N}$,
    number of TVCF layers $N_{\mathrm{T}}$,
    filter order $K$, basis size $M$,
    neighbor budget $k$, scaling factor $\alpha$,
    and number of FDRP blocks $I$.
    \STATE \textbf{Parameters:}
    spectral bases $\{\mathbf{B}^{(\ell)}\}_{\ell=1}^{N_{\mathrm{T}}}$,
    position-specific coefficients
    $\{\mathbf{C}^{(\ell)}\}_{\ell=1}^{N_{\mathrm{T}}}$,
    source/target embeddings
    $\mathbf{E}_{1},\mathbf{E}_{2}\in\mathbb{R}^{N\times d}$,
    projection matrices
    $\mathbf{W}_{Q},\mathbf{W}_{K},\mathbf{W}_{V}$, spectral modulator $\mathcal{W}$.
    \STATE \textbf{Output:} Forecast
    $\hat{\mathbf{Y}}\in\mathbb{R}^{H\times N}$.
    \STATE $L_{\mathrm{pad}}=L+K-1$, \quad
    $\mathbf{P}=\mathbf{0}_{(K-1)\times N}$
    \hfill $\triangleright$ Reported experimental convention.
    \STATE $\mathbf{S}_{\mathrm{cyc}}
    =\mathrm{DirectedCyclicShift}(L_{\mathrm{pad}})$
    \hfill $\triangleright$ Construct the directed cyclic graph.
    \STATE $(\mathbf{U},\{\lambda_r\}_{r=1}^{L_{\mathrm{pad}}})
    =\mathrm{Eigendecompose}(\mathbf{S}_{\mathrm{cyc}})$
    \hfill $\triangleright$ Obtain the GFT basis.
    \STATE $\boldsymbol{\Lambda}_{r,q}=\lambda_r^{q}$,
    \quad $q=0,\ldots,K$
    \hfill $\triangleright$ Construct the Vandermonde matrix.
    \STATE \textbf{Time-Varying Convolutional Filtering (TVCF) (Section \ref{sec_TVCF}):}
    \FOR{$\ell=1$ to $N_{\mathrm{T}}$}
        \STATE $\mathbf{X}_{\mathrm{pad}}^{(\ell)}
        =\mathrm{Concat}(\mathbf{X}^{(\ell-1)},\mathbf{P})$
        \hfill $\triangleright$ Extend the sequence.
        \STATE $\widetilde{\mathbf{X}}_{\mathrm{pad}}^{(\ell)}
        =\mathbf{U}^{\top}\mathbf{X}_{\mathrm{pad}}^{(\ell)}$
        \hfill $\triangleright$ Transform into the graph spectral domain.
        \STATE $\overline{\mathbf{B}}_{m,:}^{(\ell)}
        =
        \dfrac{\mathbf{B}_{m,:}^{(\ell)}}
        {\|\mathbf{B}_{m,:}^{(\ell)}\|_{2}+\varepsilon}$,
        \quad $m=1,\ldots,M$
        \hfill $\triangleright$ Normalize spectral bases.
        \STATE $\mathbf{F}^{(\ell)}
        =\mathbf{U}\odot
        \left([\mathbf{C}^{(\ell)}\overline{\mathbf{B}}^{(\ell)}]\boldsymbol{\Lambda}^{\top}\right)$
        \hfill $\triangleright$ Form the time-varying spectral kernel.
        \STATE $\mathbf{Z}_{\mathrm{pad}}^{(\ell)}
        =
        \operatorname{Re}\!\left(
        \mathbf{F}^{(\ell)}
        \widetilde{\mathbf{X}}_{\mathrm{pad}}^{(\ell)}
        \right)$
        \hfill $\triangleright$ Reconstruct filtered temporal features.
        \STATE $\mathbf{Z}^{(\ell)}
        =\mathcal{T}_{L}
        \left(\mathbf{Z}_{\mathrm{pad}}^{(\ell)}\right)$
        \hfill $\triangleright$ Remove the padding buffer.
        \STATE $\mathbf{X}^{(\ell)}
        =
        \mathrm{LayerNorm}\!\left(
        \mathbf{X}^{(\ell-1)}
        +
        \mathrm{Dropout}\!\left(
        \mathrm{ReLU}(\mathbf{Z}^{(\ell)})
        \right)\right)$
        \hfill $\triangleright$ Residual temporal refinement.
    \ENDFOR
    \STATE $\mathbf{Z}=\mathbf{X}^{(N_{\mathrm{T}})}$
    \STATE \textbf{Directed Geometric Clustering (DGC) (Section \ref{sec:graph_learning}):}
    \STATE $\overline{\mathbf{E}}_{1}
    =\mathrm{RowNormalize}(\mathbf{E}_{1})$, \quad
    $\overline{\mathbf{E}}_{2}
    =\mathrm{RowNormalize}(\mathbf{E}_{2})$
    \hfill $\triangleright$ Source and target embeddings.
    \STATE $\mathbf{A}
    =
    \tanh\!\left(
    \alpha\,
    \overline{\mathbf{E}}_{1}
    \overline{\mathbf{E}}_{2}^{\top}
    \right)$
    \hfill $\triangleright$ Compute asymmetric affinities.
    \FOR{$i=1$ to $N$}
        \STATE $\mathcal{I}_{i}
        =\mathrm{Top}$-K$(\mathbf{A}_{i,:},k)$
        \hfill $\triangleright$ Select outgoing neighbors.
        \STATE
        $\widetilde{\mathbf{A}}_{ij}
        =
        \begin{cases}
        \mathbf{A}_{ij}, & j\in\mathcal{I}_{i},\\
        0, & j\notin\mathcal{I}_{i},
        \end{cases}$
        \hfill $\triangleright$ Enforce directed sparsity.
        \STATE $\mathbf{M}_{i,:}
        =\mathrm{Softmax}(\widetilde{\mathbf{A}}_{i,:})$
        \hfill $\triangleright$ Normalize retained dependencies.
    \ENDFOR
    \STATE \textbf{Topology-Guided Fusion (TGF) (Section \ref{sec_TGF}):}
    \STATE $\mathbf{Z}'=\mathrm{Linear}(\mathbf{Z}^{\top})$
    \hfill $\triangleright$ Project temporal features into variable tokens.
    \STATE $\mathbf{Q}=\mathbf{Z}'\mathbf{W}_{Q},\quad
    \mathbf{K}=\mathbf{Z}'\mathbf{W}_{K},\quad
    \mathbf{V}=\mathbf{Z}'\mathbf{W}_{V}$
    \hfill $\triangleright$ Construct queries, keys, and values.
    \STATE $\mathbf{Z}_{\mathrm{TGF}}
    =
    \mathrm{Softmax}\!\left(
    \dfrac{\mathbf{Q}\mathbf{K}^{\top}}{\sqrt{D}}
    +\psi(\mathbf{M})
    \right)\mathbf{V}$
    \hfill $\triangleright$ Inject topology as structural bias.
    \STATE $\hat{\mathbf{Z}}
    =
    \mathrm{LayerNorm}\!\left(
    \mathbf{Z}'
    +
    \mathrm{FFN}(\mathbf{Z}_{\mathrm{TGF}})
    \right)$
    \hfill $\triangleright$ Refine the topology-aware representation.
    \STATE \textbf{Frequency-Domain Residual Prediction (FDRP) (Section \ref{sec_TGF}):}
    \STATE $\mathbf{R}^{(0)}=\hat{\mathbf{Z}}, \quad
    \hat{\mathbf{Y}}=\mathbf{0}$
    \hfill $\triangleright$ Initialize residual and forecast.
    \FOR{$i=1$ to $I$}
        \STATE $\tilde{\mathbf{O}}^{(i)}
        =
        \mathcal{F}^{-1}\!\left(
        \phi\!\left(\mathcal{F}(\mathbf{R}^{(i-1)})\right)
        \odot
        \mathcal{W}\!\left(\mathcal{F}(\mathbf{R}^{(i-1)})\right)
        \right)$
        \hfill $\triangleright$ Residual forecasting.
        \STATE $[\hat{\mathbf{X}}^{(i)},\hat{\mathbf{Y}}^{(i)}]
        =
        \mathrm{Split}(\tilde{\mathbf{O}}^{(i)})$
        \hfill $\triangleright$ Separate reconstruction and prediction.
        \STATE $\mathbf{R}^{(i)}
        =
        \mathbf{R}^{(i-1)}-\hat{\mathbf{X}}^{(i)}$
        \hfill $\triangleright$ Update the residual.
        \STATE $\hat{\mathbf{Y}}
        =
        \hat{\mathbf{Y}}+\hat{\mathbf{Y}}^{(i)}$
        \hfill $\triangleright$ Accumulate the forecast.
    \ENDFOR
    \RETURN $\hat{\mathbf{Y}}$
\end{algorithmic}
\end{algorithm}

\section{Additional Architectural Details}
\label{Additional_arch_app}

In this section, we provide detailed schematics and functional descriptions of two critical auxiliary components within the TVTS framework, as illustrated in Figure \ref{Visu_block_app}.

\paragraph{Topology-Guided Fusion Module.}
Figure \ref{Visu_block_app} (a) elucidates the internal mechanism of the topology-guided fusion module. This component incorporates a masked multi-head attention mechanism \cite{qiu2025duet}, serving as a vital bridge between the learned temporal dynamics (Section \ref{sec_TVCF}) and spatial structure (Section \ref{sec:graph_learning}). By leveraging the sparse mask attention matrix $\mathbf{M}$ generated by the DGC module (Eq. \ref{m_learned}), the fusion layer performs selective feature aggregation. It dynamically weights contributions from neighboring nodes based on the learned directional correlations, effectively enhancing the representation of relevant spatial dependencies while suppressing noise from irrelevant sensors. This ensures that the subsequent filtering process operates on spatially contextualized signals.


\paragraph{Frequency Domain Residual Prediction (FDRP) Implementation Details.}
\label{app:fdrp_details}

As summarized in the main text, the FDRP module employs a stack of $I$ blocks to iteratively refine forecasts by capturing global temporal dependencies in the spectral domain. Detailed in Figure \ref{FDRP_app}, the workflow of the $i$-th block consists of three mathematically distinct phases:

\noindent\textbf{1. Normalization and Spectral Transformation.} 
To mitigate distribution shifts and stabilize spectral learning, we first apply Instance Normalization to the input residual $\mathbf{R}^{(i-1)} \in \mathbb{R}^{N \times L}$. The time-domain signal is then transformed into the frequency domain using the FFT:
\begin{equation}
    \bar{\mathbf{R}} = \frac{\mathbf{R}^{(i-1)} - \mu}{\sqrt{\sigma^2 + \epsilon}}, \quad \mathbf{S}_{in} = \text{FFT}(\bar{\mathbf{R}}) \in \mathbb{C}^{N \times F_{in}},
\end{equation}
where $\mu, \sigma \in \mathbb{R}^{N \times 1}$ represent the instance-wise mean and standard deviation, respectively. Since the input is real-valued, we only retain the positive frequency components ($F_{in} = \lfloor L/2 \rfloor + 1$).

\noindent\textbf{2. Complex Upsampling and Dynamic Modulation.}
We address the dimension gap between the look-back window $L$ and the prediction horizon $H$ via a complex-valued network operating.

\textbf{Complex Upsampler $\phi(\cdot)$:} We design a complex-valued MLP to map the spectrum from $F_{in}$ to $F_{out} = \lfloor (L+H)/2 \rfloor + 1$. The network comprises two complex linear layers interspersed with ComplexReLU activation and ComplexDropout:
\begin{equation}
    \mathbf{S}_{up} = \phi(\mathbf{S}_{in}) = \mathbf{W}_{c2}\left(\text{CDropout}(\text{CReLU}(\mathbf{W}_{c1}\mathbf{S}_{in}))\right) \in \mathbb{C}^{N \times F_{out}},
\end{equation}
where $\mathbf{W}_{c1}, \mathbf{W}_{c2}$ are learnable complex weights. The \textit{ComplexReLU} (CReLU) is defined as:
\begin{equation}
    \text{CReLU}(z) = \text{ReLU}(\text{Real}(z)) + j \cdot \text{ReLU}(\text{Imag}(z)).
\end{equation}

\textbf{Spectral Modulator $\mathbf{W}_{mask}(\cdot)$:} To generate a content-aware frequency mask, a real-valued MLP $\mathcal{K}$ processes the magnitude of the input spectrum:
\begin{equation}
    \mathbf{W}_{mask} = \text{Sigmoid}\left(\mathcal{K}(|\mathbf{S}_{in}|)\right) \in \mathbb{R}^{N \times F_{out}},
    \quad \tilde{\mathbf{S}} = \mathbf{S}_{up} \odot \mathbf{W}_{mask}.
\end{equation}
Note that the output of $\mathcal{K}$ is projected to dimension $F_{out}$ to match the upsampled spectrum.

\noindent\textbf{3. Reconstruction and Recursive Update.}
The refined spectrum $\tilde{\mathbf{S}}$ is converted back to the time domain via IFFT. To compensate for energy dispersion caused by extending the sequence length in the frequency domain (implicit zero-padding), we introduce a scaling factor $\alpha = (L+H)/L$. The signal is reconstructed and denormalized as:
\begin{equation}
    \tilde{\mathbf{O}}^{(i)} = \left( \text{IFFT}(\tilde{\mathbf{S}}) \cdot \alpha \right) \cdot \sqrt{\sigma^2 + \epsilon} + \mu.
\end{equation}
Finally, $\tilde{\mathbf{O}}^{(i)} \in \mathbb{R}^{N \times (L+H)}$ is sliced into reconstruction $\hat{\mathbf{X}}^{(i)}$ (first $L$ steps) and prediction $\hat{\mathbf{Y}}^{(i)}$ (last $H$ steps). As described in the main text, $\hat{\mathbf{X}}^{(i)}$ updates the residual for the next block, while $\hat{\mathbf{Y}}^{(i)}$ is accumulated into the final forecast.

\section{Computational Complexity Analysis} \label{comp_Complexity_app}

\begin{table*}[t]
\centering
\fontsize{9pt}{9pt} \selectfont 
\renewcommand{\arraystretch}{1.4} 
\setlength{\tabcolsep}{1.5pt} 
\caption{Theoretical complexity breakdown per layer for Transformer backbones. In this context, the look-back window size is symbolized by $L$. The term $N$ corresponds to the quantity of variables, and $P$ indicates the patch length for patch-wise models.}
\begin{tabular}{@{}c|c|c|c|c|c|c|c|c@{}}
\toprule
Models & \begin{tabular}[c]{@{}c@{}}PatchTST\\ \citeyearpar{nie2023a}\end{tabular} & \begin{tabular}[c]{@{}c@{}}Crossformer\\ \citeyearpar{zhang2023crossformer}\end{tabular} & \begin{tabular}[c]{@{}c@{}}iTransformer\\ \citeyearpar{liu2024itransformer}\end{tabular} & \begin{tabular}[c]{@{}c@{}}CARD\\ \citeyearpar{wang2024card}\end{tabular} & \begin{tabular}[c]{@{}c@{}}Fredformer\\ \citeyearpar{piao2024fredformer}\end{tabular} & \begin{tabular}[c]{@{}c@{}}Leddam\\ \citeyearpar{yu2024revitalizing}\end{tabular} & \begin{tabular}[c]{@{}c@{}}DUET\\ \citeyearpar{qiu2025duet}\end{tabular} & \begin{tabular}[c]{@{}c@{}}TVTS\\ (Ours)\end{tabular} \\ \midrule
Complexity & $\mathcal{O}((\frac{L}{P})^2)$ & $\mathcal{O}(N^2+(\frac{L}{P})^2)$ & $\mathcal{O}(N^2)$ & $\mathcal{O}((\frac{L}{P})^2N)$ & $\mathcal{O}(\frac{L}{P}N^2)$ & $\mathcal{O}(N^2)$ & $\mathcal{O}(N^2)$ & $\mathcal{O}(N^2)$ \\ \bottomrule
\end{tabular}
\label{Complexity_app}
\end{table*}

Table \ref{Complexity_app} summarizes the theoretical computational complexity per layer. Channel-independent methods, such as PatchTST \cite{nie2023a}, achieve high efficiency by processing variables in isolation, typically $\mathcal{O}((\frac{L}{P})^2)$; however, this approach inherently neglects critical inter-variable correlations. In contrast, multivariate models like iTransformer \cite{liu2024itransformer} and DUET \cite{qiu2025duet} incur a complexity of $\mathcal{O}(N^2)$ (where $N$ is the number of variables), allowing them to explicitly capture spatial dependencies and better model complex system dynamics.

Our proposed TVTS aligns with the multivariate category with a complexity of $\mathcal{O}(N^2)$, which is primarily driven by the spatial attention mechanism required for modeling variable interactions. This design choice is computationally feasible because our spectral-based TVCF scales linearly or log-linearly with the sequence length $L$, ensuring a low temporal computational cost. Consequently, TVTS maintains an efficiency tier comparable to state-of-the-art models like DUET, successfully striking a balance between robust time series modeling and computational feasibility.

\section{Experimental Setups.}
\label{exp_app}
\subsection{Datasets} 
\label{Datasets_app}
We elaborate on the datasets employed in TVTS with the following details:

\begin{itemize}[leftmargin=*] 
    \item \textbf{ETT} (Electricity Transformer Temperature) \cite{zhou2021informer}: This dataset captures critical power system metrics, specifically recording the oil temperature and six distinct power load features from two electricity transformers (Unit 1 and Unit 2). The data spans a two-year period from July 2016 to July 2018. Following standard protocols, we utilize four subsets based on sampling granularity: \textbf{ETTh1}, \textbf{ETTh2}, \textbf{ETTm1} and \textbf{ETTm2}.

    \item \textbf{Electricity} (ECL) \cite{liu2024itransformer}: This dataset monitors the hourly electricity consumption patterns of 321 distinct clients. The sequence covers a temporal range from 2012 to 2014, serving as a representative benchmark for MTSF.

    \item \textbf{Weather} \cite{wu2021autoformer}: Sourced from the Max Planck Institute for Biogeochemistry, this dataset comprises climatological data recorded throughout 2020. It contains 21 meteorological indicators (e.g.,  humidity, pressure) collected at 10-minute intervals, offering a comprehensive view of regional atmospheric dynamics.

    \item \textbf{Traffic} \cite{wu2021autoformer}: This dataset consists of hourly road occupancy rates captured by 862 sensors deployed across the San Francisco Bay Area freeway system. The data, collected between 2015 and 2016, effectively reflects complex spatial-temporal traffic patterns.

    \item \textbf{Exchange} \cite{lai2018modeling}: Focusing on financial stability, this dataset tracks the daily exchange rates of eight major national currencies against the U.S. dollar. The data spans a long historical period from 1990 to 2016.

    \item \textbf{PEMS} (Caltrans Performance Measurement System) \cite{liu2022scinet}: This large-scale traffic dataset aggregates flow data sampled every 5 minutes from distinct districts in California. We utilize four specific subsets: \textbf{PEMS03}, \textbf{PEMS04}, \textbf{PEMS07}, \textbf{PEMS08}, each representing a different topological structure of the sensor network.
    
    \item \textbf{DowJones} \cite{yue2025olinear}: This financial dataset tracks the daily stock prices of 27 component companies of the Dow Jones Industrial Average (DJIA). The collection period extends from January 1999 to March 2025, providing a volatile environment for testing long-range dependency modeling.

    \item \textbf{NASDAQ} \footnote{https://www.kaggle.com/datasets/sai14karthik/nasdq-dataset}: Similar to DowJones but broader in scope, this dataset includes the daily NASDAQ index alongside key macroeconomic indicators. Spanning from 2010 to 2024, it serves as a testbed for multivariate financial forecasting.

    \item \textbf{Wiki} \footnote{https://www.kaggle.com/datasets/sandeshbhat/wikipedia-web-traffic-201819}: This dataset logs the daily web traffic volume for Wikipedia articles over a two-year duration (2018–2019). We utilize the top 99 prominent channels to evaluate the model's ability to handle erratic user behavior patterns.

    \item \textbf{METR-LA} \footnote{https://github.com/liyaguang/DCRNN}: A benchmark for spatial-temporal modeling, this dataset records traffic speed statistics from 207 sensors in the Los Angeles highway network.

    \item \textbf{COVID-19} \cite{chen2022tamp}: Provided by Johns Hopkins University, this epidemiological dataset contains daily hospitalization records related to the COVID-19 pandemic in California during 2020.
    
\end{itemize}

\begin{table*}[t]
\centering
\fontsize{9pt}{9pt} \selectfont 
\renewcommand{\arraystretch}{1.3} 
\setlength{\tabcolsep}{7pt} 
\caption{Dataset specifications. ``Prediction Length" indicates the future time steps to be predicted. ``Split" indicates the (Train, Validation, Test) ratio. ``Frequency" specifies the sampling interval of timestamps.}
\begin{tabular}{@{}c|c|c|c|c|c|c@{}}
\toprule
Dataset & Dim & Prediction Length & Total length & Split & Frequency & Information \\ \midrule
ETTm1 & 7 & {[}96, 192, 336, 720{]} & 69680 & 6:2:2 & 15 mins & Electricity \\ \midrule
ETTm2 & 7 & {[}96, 192, 336, 720{]} & 69680 & 6:2:2 & 15 mins & Electricity \\ \midrule
ETTh1 & 7 & {[}96, 192, 336, 720{]} & 17420 & 7:1:2 & Hourly & Electricity \\ \midrule
ETTh2 & 7 & {[}96, 192, 336, 720{]} & 17420 & 7:1:2 & Hourly & Electricity \\ \midrule
Electricity (ECL) & 321 & {[}96, 192, 336, 720{]} & 26304 & 7:1:2 & Hourly & Electricity \\ \midrule
Traffic & 862 & {[}96, 192, 336, 720{]} & 17544 & 7:1:2 & Hourly & Transportation \\ \midrule
Weather & 21 & {[}96, 192, 336, 720{]} & 52696 & 7:1:2 & 10 mins & Weather \\ \midrule
Exchange & 8 & {[}96, 192, 336, 720{]} & 7588 & 7:1:2 & Daily & Economy \\ \midrule
PEMS03 & 358 & {[}12, 24, 48, 96{]} & 26209 & 6:2:2 & 5 mins & Transportation \\ \midrule
PEMS04 & 307 & {[}12, 24, 48, 96{]} & 16992 & 6:2:2 & 5 mins & Transportation \\ \midrule
PEMS07 & 883 & {[}12, 24, 48, 96{]} & 28224 & 6:2:2 & 5 mins & Transportation \\ \midrule
PEMS08 & 170 & {[}12, 24, 48, 96{]} & 17856 & 6:2:2 & 5 mins & Transportation \\ \midrule
DowJones & 27 & \begin{tabular}[c]{@{}c@{}}{[}3, 6, 9, 12{]}\\ {[}24, 36, 48, 60{]}\end{tabular} & 6577 & 7:1:2 & Daily & Finance \\ \midrule
Wiki & 99 & \begin{tabular}[c]{@{}c@{}}{[}3, 6, 9, 12{]}\\ {[}24, 36, 48, 60{]}\end{tabular} & 730 & 7:1:2 & Daily & Web \\ \midrule
METR-LA & 207 & \begin{tabular}[c]{@{}c@{}}{[}3, 6, 9, 12{]}\\ {[}24, 36, 48, 60{]}\end{tabular} & 34272 & 7:1:2 & 5 mins & Transportation \\ \midrule
COVID-19 & 55 & \begin{tabular}[c]{@{}c@{}}{[}3, 6, 9, 12{]}\\ {[}24, 36, 48, 60{]}\end{tabular} & 335 & \begin{tabular}[c]{@{}c@{}}7:1:2\\ 6:2:2\end{tabular} & Daily & Health \\ \midrule
NASDAQ & 12 & \begin{tabular}[c]{@{}c@{}}{[}3, 6, 9, 12{]}\\ {[}24, 36, 48, 60{]}\end{tabular} & 3914 & 7:1:2 & Daily & Finance \\ \bottomrule
\end{tabular}
\label{dataset_app_data}
\end{table*}


\subsection{Detailed Evaluation Metrics}
\label{Evaluation_app}
To provide a comprehensive assessment of prediction performance, we utilize five distinct metrics: Mean Squared Error (MSE), Mean Absolute Error (MAE), Coefficient of Determination ($R^2$), Mean Absolute Scaled Error (MASE), and Pearson Correlation Coefficient ($r$). Let $H$ denote the prediction horizon. Given the ground-truth $\mathbf{Y}=\{\mathbf{y}_1, \dots, \mathbf{y}_H\}$ and the predicted $\hat{\mathbf{Y}}=\{\hat{\mathbf{y}}_{1},\dots,\hat{\mathbf{y}}_{H}\}$, where $\mathbf{y}_t, \hat{\mathbf{y}}_t \in \mathbb{R}^{N}$ represent true and predicted vectors at step $t$, the formulas are as follows:
\begin{itemize}[leftmargin=*] 
    \item \textbf{Mean Squared Error (MSE):}
    MSE measures the average squared difference between the estimated values and the actual value. It is sensitive to outliers and penalizes larger errors more heavily.
    \begin{equation}
        \mathrm{MSE} = \frac{1}{H}\sum_{t=1}^H \|\mathbf{y}_t - \hat{\mathbf{y}}_t\|_2^2
    \end{equation}
    \item \textbf{Mean Absolute Error (MAE):}
    MAE calculates the average magnitude of errors in a set of predictions, without considering their direction. It provides a robust measure of accuracy that is less sensitive to outliers compared to MSE.
    \begin{equation}
        \mathrm{MAE} = \frac{1}{H}\sum_{t=1}^H \|\mathbf{y}_t - \hat{\mathbf{y}}_t\|_1
    \end{equation}
    \item \textbf{Coefficient of Determination ($R^2$):}
    $R^2$ indicates the proportion of the variance in the dependent variable that is predictable from the independent variables. A value closer to 1 implies a better fit.
    \begin{equation}
        R^2 = 1 - \frac{\sum_{t=1}^H \|\mathbf{y}_t - \hat{\mathbf{y}}_t\|_2^2}{\sum_{t=1}^H \|\mathbf{y}_t - \bar{\mathbf{y}}\|_2^2}
    \end{equation}

    \item \textbf{Mean Absolute Scaled Error (MASE):}
    MASE is a scale-independent metric that compares the model's forecast error against the mean absolute error of a naive one-step random walk method.
    \begin{equation}
        \mathrm{MASE} = \frac{\frac{1}{H}\sum_{t=1}^H \|\mathbf{y}_t - \hat{\mathbf{y}}_t\|_1}{\frac{1}{H-1}\sum_{t=2}^H \|\mathbf{y}_t - \mathbf{y}_{t-1}\|_1}
    \end{equation}

    \item \textbf{Pearson Correlation Coefficient ($r$):}
    The Pearson correlation coefficient measures the linear correlation between the predicted and observed series, reflecting the model's ability to capture temporal trends regardless of scale.
    \begin{equation}
        r = \frac{\sum_{t=1}^{H}(\mathbf{y}_{t}-\bar{\mathbf{y}})^{T}(\hat{\mathbf{y}}_{t}-\bar{\hat{\mathbf{y}}})}{\sqrt{\sum_{t=1}^{H}\|\mathbf{y}_{t}-\bar{\mathbf{y}}\|_2^{2}}\sqrt{\sum_{t=1}^{H}\|\hat{\mathbf{y}}_{t}-\bar{\hat{\mathbf{y}}}\|_2^{2}}}
    \end{equation}
\end{itemize}

\noindent In the above equations, $\|\cdot\|_2^{2}$ and $\|\cdot\|_1$ denote the $L_2$ and $L_1$ norms, respectively. $\bar{\mathbf{y}}=\frac{1}{H}\sum_{t=1}^H\mathbf{y}_t$ and $\bar{\hat{\mathbf{y}}}=\frac{1}{H}\sum_{t=1}^{H}\hat{\mathbf{y}}_{t}$ represent the temporal averages of the ground truth and predicted sequences.

\subsection{Implementation Details}\label{Implementation_app}
\noindent\textbf{Regularization and Boundary Convention.}
All reported TVTS experiments retain the original basis-correlation penalty and $P_{\mathrm{buf}}=K-1$ padding with shift orders $0,\ldots,K$. The regularizer encourages basis diversity, including when $M>K+1$; it does not enforce exact orthogonality (Appendix~\ref{app:basis_diversity}). Complete wrap-around suppression requires $P_{\mathrm{buf}}\ge K$ (Appendix~\ref{app:dcg_justification}). The revised text clarifies this sufficient condition and the original convention's residual boundary term; it does not replace reported accuracy or efficiency values with results from corrected-padding runs.

\noindent\textbf{Computational Protocol.} All experiments are implemented in PyTorch and conducted on a single NVIDIA A100 GPU (80GB). Consistent with standard evaluation protocols, we integrate TVTS into the widely adopted \textit{Time-Series-Library} benchmark repository \footnote{\url{https://github.com/thuml/Time-Series-Library}}. Optimization is performed using the Adam optimizer with an early stopping mechanism to mitigate overfitting. For comparative fairness, baseline results are either reproduced using their official open-source implementations under identical settings or cited directly from the original literature.

\noindent\textbf{Hyperparameter Configuration.} To ensure optimal performance, hyperparameters are selected via a rigorous grid search. The general search space includes learning rates (lr) in $\{\text{1e-4}, \text{5e-4}, \text{1e-3}\}$ and batch sizes (bs) in $\{4, 8, 16, 32\}$. Structurally, we tune the hidden dimension $D \in \{128, 256, 512\}$ and the layer depths for TVCF ($N_{l1}$), DGC ($N_{l2}$), and FDRP ($I$) modules within $\{1, 2, 3, 4\}$. Key model-specific parameters are configured as follows: the spectral basis size $M$ is searched from $\{16, 32, 64, 128, 256\}$, the filter order is fixed at $K=L/2$, and the loss balancing coefficient is tuned within $\beta \in [0.1 \sim 0.9]$. We set the regularization weight $\lambda=1\times 10^{-4}$ and saturation factor $\alpha=3$ by default. Notably, the sparsity threshold Top-$k$ is adapted to dataset dimensionality: we search Top-$k \in [1 \sim 10]$ for lower-dimensional datasets (e.g., ETTm1/m2/h1/h2, Exchange) and Top-$k \in [5 \sim 30]$ for high-dimensional ones (e.g., ECL, Traffic, Weather, PEMS03/04/07/08). Specific optimal configurations for each dataset are detailed in Table \ref{hyper_app}.

\begin{table*}[t]
\centering
\fontsize{8.pt}{8.pt} \selectfont 
\renewcommand{\arraystretch}{1.2} 
\setlength{\tabcolsep}{2pt} 
\caption{Hyperparameter settings for different datasets. See the Appendix \ref{Implementation_app} section for detailed information on the parameters.}
\begin{tabular}{@{}c|cccccccccccc@{}}
\toprule
Parameter & ETTm1 & ETTm2 & ETTh1 & ETTh2 & ECL & Traffic & Weather & Exchange & PEMS03 & PEMS04 & PEMS07 & PEMS08 \\ \midrule
lr & 0.001 & 0.001 & 0.001 & 0.001 & 0.001 & 0.001 & 0.001 & 0.001 & 0.0005 & 0.0005 & 0.0005 & 0.001 \\ \midrule
bs & 16 & 16 & 16 & 16 & 16 & 16 & 32 & 16 & 16 & 16 & 16 & 16 \\ \midrule
$D$ & 512 & 512 & 512 & 512 & 512 & 512 & 512 & 512 & 512 & 512 & 512 & 512 \\ \midrule
$N_{l1}$ & 3 & 4 & 4 & 2 & 4 & 3 & 4 & 2 & 3 & 3 & 3 & 3 \\ \midrule
$N_{l2}$ & 1 & 1 & 2 & 1 & 3 & 3 & 3 & 2 & 2 & 2 & 2 & 2 \\ \midrule
$I$ & 3 & 2 & 2 & 2 & 2 & 3 & 3 & 2 & 2 & 3 & 4 & 2 \\ \midrule
$M$ & 64 & 64 & 64 & 32 & 128 & 128 & 128 & 64 & 64 & 64 & 128 & 64 \\ \midrule
$\beta$ & 0.1 & 0.1 & 0.3 & 0.3 & 0.7 & 0.7 & 0.7 & 0.1 & 0.7 & 0.7 & 0.3 & 0.3 \\ \midrule
Top-$k$ & 2 & 2 & 2 & 2 & 10 & 25 & 2 & 2 & 15 & 10 & 10 & 15 \\ \bottomrule
\end{tabular}
\label{hyper_app}
\end{table*}

\section{Detailed Results and Other Comparative Analysis}

\subsection{Main Experiments.}
\label{Main_app}
\subsubsection{Long-term Forecasting Experiments}\label{long_for_app}
Table \ref{over_long_appendix} comprehensively enumerates the detailed performance metrics for long-term forecasting tasks. These experiments were conducted with a fixed look-back window of $L=96$, extending across four distinct prediction horizons $H \in \{96, 192, 336, 720\}$. As evidenced by the results, TVTS consistently achieves superior performance across the vast majority of evaluated scenarios. Specifically, out of the 40 total experimental settings, our framework secures the SOTA position in \textbf{33} for MSE and \textbf{38} for MAE. This dominance validates the holistic efficacy of TVTS as proposed in our introduction: effective forecasting requires addressing both temporal non-stationarity and spatial anisotropy. By combining TVCF to represent position-dependent temporal patterns with DGC to capture directional cross-variable dependencies, TVTS mitigates the error accumulation typically seen in baselines. This dual capability ensures high-fidelity predictions, even as the forecasting horizon expands.

\begin{table*}[t]
\centering
\fontsize{5pt}{5.6pt}\selectfont
\renewcommand{\arraystretch}{1.3}
\setlength{\tabcolsep}{0.9pt}
\caption{Comparison of long-term MTSF performance. The look-back length $L$ is 96, and prediction horizons $H \in \{96,192,336,720\}$. The best and second-best results are highlighted in \textbf{bold} and \underline{underlined}, respectively.}
\begin{tabular}{@{}cc|cccccccccccccccccccccccccccc@{}}
\toprule
\multicolumn{1}{c|}{\multirow{2}{*}{\rotatebox{90}{Datasets}}} & Model & \multicolumn{2}{c}{\begin{tabular}[c]{@{}c@{}}TVTS\\ (Ours)\end{tabular}} & \multicolumn{2}{c}{\begin{tabular}[c]{@{}c@{}}FACT\\ \citeyearpar{wang2026fact}\end{tabular}} & \multicolumn{2}{c}{\begin{tabular}[c]{@{}c@{}}DistDF\\ \citeyearpar{wang2026distdf}\end{tabular}} & \multicolumn{2}{c}{\begin{tabular}[c]{@{}c@{}}GTR\\ \citeyearpar{cao2026enhancing}\end{tabular}} & \multicolumn{2}{c}{\begin{tabular}[c]{@{}c@{}}TimePro\\ \citeyearpar{ma2025timepro}\end{tabular}} & \multicolumn{2}{c}{\begin{tabular}[c]{@{}c@{}}TFPS\\ \citeyearpar{sun2025learning}\end{tabular}} & \multicolumn{2}{c}{\begin{tabular}[c]{@{}c@{}}FreDF\\ \citeyearpar{wang2025fredf}\end{tabular}} & \multicolumn{2}{c}{\begin{tabular}[c]{@{}c@{}}FilterTS\\ \citeyearpar{wang2025filterts}\end{tabular}} & \multicolumn{2}{c}{\begin{tabular}[c]{@{}c@{}}FilterNet\\ \citeyearpar{yi2024filternet}\end{tabular}} & \multicolumn{2}{c}{\begin{tabular}[c]{@{}c@{}}iTrans.\\ \citeyearpar{liu2024itransformer}\end{tabular}} & \multicolumn{2}{c}{\begin{tabular}[c]{@{}c@{}}MSGNet\\ \citeyearpar{cai2024msgnet}\end{tabular}} & \multicolumn{2}{c}{\begin{tabular}[c]{@{}c@{}}CrossGNN\\ \citeyearpar{huang2023crossgnn}\end{tabular}} & \multicolumn{2}{c}{\begin{tabular}[c]{@{}c@{}}PatchTST\\ \citeyearpar{nie2023a}\end{tabular}} & \multicolumn{2}{c}{\begin{tabular}[c]{@{}c@{}}DLinear\\ \citeyearpar{zeng2023transformers}\end{tabular}} \\
\cmidrule(l){2-30}
\multicolumn{1}{c|}{} & Metric & MSE & \multicolumn{1}{c|}{MAE} & MSE & \multicolumn{1}{c|}{MAE} & MSE & \multicolumn{1}{c|}{MAE} & MSE & \multicolumn{1}{c|}{MAE} & MSE & \multicolumn{1}{c|}{MAE} & MSE & \multicolumn{1}{c|}{MAE} & MSE & \multicolumn{1}{c|}{MAE} & MSE & \multicolumn{1}{c|}{MAE} & MSE & \multicolumn{1}{c|}{MAE} & MSE & \multicolumn{1}{c|}{MAE} & MSE & \multicolumn{1}{c|}{MAE} & MSE & \multicolumn{1}{c|}{MAE} & MSE & \multicolumn{1}{c|}{MAE} & MSE & MAE \\
\midrule
\multicolumn{1}{c|}{\multirow{5}{*}{\rotatebox{90}{ETTm1}}} & 96 & \textbf{0.313} & \multicolumn{1}{c|}{\textbf{0.350}} & 0.327 & \multicolumn{1}{c|}{0.367} & \underline{0.316} & \multicolumn{1}{c|}{\underline{0.357}} & \underline{0.316} & \multicolumn{1}{c|}{\underline{0.357}} & 0.326 & \multicolumn{1}{c|}{0.364} & 0.327 & \multicolumn{1}{c|}{0.367} & 0.324 & \multicolumn{1}{c|}{0.362} & 0.321 & \multicolumn{1}{c|}{0.360} & 0.321 & \multicolumn{1}{c|}{0.361} & 0.334 & \multicolumn{1}{c|}{0.368} & 0.319 & \multicolumn{1}{c|}{0.366} & 0.335 & \multicolumn{1}{c|}{0.373} & 0.329 & \multicolumn{1}{c|}{0.367} & 0.345 & 0.372 \\
\multicolumn{1}{c|}{} & 192 & \textbf{0.356} & \multicolumn{1}{c|}{\textbf{0.369}} & 0.365 & \multicolumn{1}{c|}{\underline{0.372}} & \underline{0.358} & \multicolumn{1}{c|}{0.380} & \underline{0.358} & \multicolumn{1}{c|}{0.380} & 0.367 & \multicolumn{1}{c|}{0.383} & 0.374 & \multicolumn{1}{c|}{0.395} & 0.373 & \multicolumn{1}{c|}{0.385} & 0.363 & \multicolumn{1}{c|}{0.382} & 0.367 & \multicolumn{1}{c|}{0.387} & 0.377 & \multicolumn{1}{c|}{0.391} & 0.376 & \multicolumn{1}{c|}{0.397} & 0.372 & \multicolumn{1}{c|}{0.390} & 0.367 & \multicolumn{1}{c|}{0.385} & 0.380 & 0.389 \\
\multicolumn{1}{c|}{} & 336 & \textbf{0.384} & \multicolumn{1}{c|}{\textbf{0.397}} & 0.397 & \multicolumn{1}{c|}{0.409} & \underline{0.392} & \multicolumn{1}{c|}{0.404} & \underline{0.392} & \multicolumn{1}{c|}{0.404} & 0.402 & \multicolumn{1}{c|}{0.409} & 0.401 & \multicolumn{1}{c|}{0.408} & 0.402 & \multicolumn{1}{c|}{0.404} & 0.395 & \multicolumn{1}{c|}{\underline{0.403}} & 0.401 & \multicolumn{1}{c|}{0.409} & 0.426 & \multicolumn{1}{c|}{0.420} & 0.417 & \multicolumn{1}{c|}{0.422} & 0.403 & \multicolumn{1}{c|}{0.411} & 0.399 & \multicolumn{1}{c|}{0.410} & 0.413 & 0.413 \\
\multicolumn{1}{c|}{} & 720 & \textbf{0.445} & \multicolumn{1}{c|}{\textbf{0.429}} & 0.451 & \multicolumn{1}{c|}{\underline{0.433}} & \underline{0.448} & \multicolumn{1}{c|}{0.437} & \underline{0.448} & \multicolumn{1}{c|}{0.437} & 0.469 & \multicolumn{1}{c|}{0.446} & 0.479 & \multicolumn{1}{c|}{0.456} & 0.469 & \multicolumn{1}{c|}{0.444} & 0.462 & \multicolumn{1}{c|}{0.438} & 0.477 & \multicolumn{1}{c|}{0.448} & 0.491 & \multicolumn{1}{c|}{0.459} & 0.481 & \multicolumn{1}{c|}{0.458} & 0.461 & \multicolumn{1}{c|}{0.442} & 0.454 & \multicolumn{1}{c|}{0.439} & 0.474 & 0.453 \\
\cmidrule(l){2-30}
\multicolumn{1}{c|}{} & Avg & \textbf{0.375} & \multicolumn{1}{c|}{\textbf{0.386}} & 0.385 & \multicolumn{1}{c|}{0.395} & \underline{0.378} & \multicolumn{1}{c|}{\underline{0.394}} & \underline{0.378} & \multicolumn{1}{c|}{\underline{0.394}} & 0.391 & \multicolumn{1}{c|}{0.400} & 0.395 & \multicolumn{1}{c|}{0.406} & 0.392 & \multicolumn{1}{c|}{0.399} & 0.385 & \multicolumn{1}{c|}{0.396} & 0.392 & \multicolumn{1}{c|}{0.401} & 0.407 & \multicolumn{1}{c|}{0.410} & 0.398 & \multicolumn{1}{c|}{0.411} & 0.393 & \multicolumn{1}{c|}{0.404} & 0.387 & \multicolumn{1}{c|}{0.400} & 0.403 & 0.407 \\
\midrule
\multicolumn{1}{c|}{\multirow{5}{*}{\rotatebox{90}{ETTm2}}} & 96 & \textbf{0.170} & \multicolumn{1}{c|}{\textbf{0.250}} & 0.175 & \multicolumn{1}{c|}{0.255} & 0.174 & \multicolumn{1}{c|}{0.256} & 0.174 & \multicolumn{1}{c|}{0.256} & 0.178 & \multicolumn{1}{c|}{0.260} & \textbf{0.170} & \multicolumn{1}{c|}{0.255} & 0.173 & \multicolumn{1}{c|}{\underline{0.252}} & \underline{0.172} & \multicolumn{1}{c|}{0.255} & 0.175 & \multicolumn{1}{c|}{0.258} & 0.180 & \multicolumn{1}{c|}{0.264} & 0.177 & \multicolumn{1}{c|}{0.262} & 0.176 & \multicolumn{1}{c|}{0.266} & 0.175 & \multicolumn{1}{c|}{0.259} & 0.193 & 0.292 \\
\multicolumn{1}{c|}{} & 192 & \textbf{0.233} & \multicolumn{1}{c|}{\textbf{0.291}} & 0.239 & \multicolumn{1}{c|}{0.299} & 0.239 & \multicolumn{1}{c|}{0.298} & 0.239 & \multicolumn{1}{c|}{0.298} & 0.242 & \multicolumn{1}{c|}{0.303} & \underline{0.235} & \multicolumn{1}{c|}{\underline{0.296}} & 0.241 & \multicolumn{1}{c|}{0.298} & 0.237 & \multicolumn{1}{c|}{0.299} & 0.240 & \multicolumn{1}{c|}{0.301} & 0.250 & \multicolumn{1}{c|}{0.309} & 0.247 & \multicolumn{1}{c|}{0.307} & 0.240 & \multicolumn{1}{c|}{0.307} & 0.241 & \multicolumn{1}{c|}{0.302} & 0.284 & 0.362 \\
\multicolumn{1}{c|}{} & 336 & \textbf{0.289} & \multicolumn{1}{c|}{\textbf{0.330}} & 0.311 & \multicolumn{1}{c|}{0.344} & 0.300 & \multicolumn{1}{c|}{0.338} & 0.300 & \multicolumn{1}{c|}{0.338} & 0.303 & \multicolumn{1}{c|}{0.342} & \underline{0.297} & \multicolumn{1}{c|}{0.335} & 0.298 & \multicolumn{1}{c|}{\underline{0.334}} & 0.299 & \multicolumn{1}{c|}{0.398} & 0.311 & \multicolumn{1}{c|}{0.347} & 0.311 & \multicolumn{1}{c|}{0.348} & 0.312 & \multicolumn{1}{c|}{0.346} & 0.304 & \multicolumn{1}{c|}{0.345} & 0.305 & \multicolumn{1}{c|}{0.343} & 0.369 & 0.427 \\
\multicolumn{1}{c|}{} & 720 & \textbf{0.387} & \multicolumn{1}{c|}{\textbf{0.387}} & 0.398 & \multicolumn{1}{c|}{0.395} & \underline{0.397} & \multicolumn{1}{c|}{0.394} & \underline{0.397} & \multicolumn{1}{c|}{0.394} & 0.400 & \multicolumn{1}{c|}{0.399} & 0.401 & \multicolumn{1}{c|}{0.397} & 0.398 & \multicolumn{1}{c|}{\underline{0.393}} & \underline{0.397} & \multicolumn{1}{c|}{0.394} & 0.414 & \multicolumn{1}{c|}{0.405} & 0.412 & \multicolumn{1}{c|}{0.407} & 0.414 & \multicolumn{1}{c|}{0.403} & 0.406 & \multicolumn{1}{c|}{0.400} & 0.402 & \multicolumn{1}{c|}{0.400} & 0.554 & 0.522 \\
\cmidrule(l){2-30}
\multicolumn{1}{c|}{} & Avg & \textbf{0.270} & \multicolumn{1}{c|}{\textbf{0.315}} & 0.281 & \multicolumn{1}{c|}{0.323} & 0.277 & \multicolumn{1}{c|}{0.321} & 0.277 & \multicolumn{1}{c|}{0.321} & 0.281 & \multicolumn{1}{c|}{0.326} & \underline{0.276} & \multicolumn{1}{c|}{0.321} & 0.278 & \multicolumn{1}{c|}{\underline{0.319}} & \underline{0.276} & \multicolumn{1}{c|}{0.321} & 0.285 & \multicolumn{1}{c|}{0.328} & 0.288 & \multicolumn{1}{c|}{0.332} & 0.288 & \multicolumn{1}{c|}{0.330} & 0.282 & \multicolumn{1}{c|}{0.330} & 0.281 & \multicolumn{1}{c|}{0.326} & 0.350 & 0.401 \\
\midrule
\multicolumn{1}{c|}{\multirow{5}{*}{\rotatebox{90}{ETTh1}}} & 96 & \textbf{0.367} & \multicolumn{1}{c|}{\textbf{0.389}} & \underline{0.370} & \multicolumn{1}{c|}{0.392} & 0.373 & \multicolumn{1}{c|}{0.393} & 0.373 & \multicolumn{1}{c|}{0.393} & 0.375 & \multicolumn{1}{c|}{0.398} & 0.398 & \multicolumn{1}{c|}{0.413} & 0.382 & \multicolumn{1}{c|}{0.400} & 0.374 & \multicolumn{1}{c|}{\underline{0.391}} & 0.382 & \multicolumn{1}{c|}{0.402} & 0.386 & \multicolumn{1}{c|}{0.405} & 0.390 & \multicolumn{1}{c|}{0.411} & 0.382 & \multicolumn{1}{c|}{0.398} & 0.414 & \multicolumn{1}{c|}{0.419} & 0.386 & 0.400 \\
\multicolumn{1}{c|}{} & 192 & \textbf{0.421} & \multicolumn{1}{c|}{\textbf{0.419}} & 0.428 & \multicolumn{1}{c|}{0.430} & 0.428 & \multicolumn{1}{c|}{0.425} & 0.428 & \multicolumn{1}{c|}{0.425} & 0.427 & \multicolumn{1}{c|}{0.429} & \underline{0.423} & \multicolumn{1}{c|}{0.423} & 0.430 & \multicolumn{1}{c|}{0.427} & 0.424 & \multicolumn{1}{c|}{\underline{0.421}} & 0.430 & \multicolumn{1}{c|}{0.429} & 0.441 & \multicolumn{1}{c|}{0.436} & 0.442 & \multicolumn{1}{c|}{0.442} & 0.427 & \multicolumn{1}{c|}{0.425} & 0.460 & \multicolumn{1}{c|}{0.445} & 0.437 & 0.432 \\
\multicolumn{1}{c|}{} & 336 & \textbf{0.463} & \multicolumn{1}{c|}{\textbf{0.438}} & 0.476 & \multicolumn{1}{c|}{0.449} & 0.466 & \multicolumn{1}{c|}{0.445} & 0.466 & \multicolumn{1}{c|}{0.445} & 0.472 & \multicolumn{1}{c|}{0.450} & 0.484 & \multicolumn{1}{c|}{0.461} & 0.474 & \multicolumn{1}{c|}{0.451} & \underline{0.464} & \multicolumn{1}{c|}{\underline{0.441}} & 0.472 & \multicolumn{1}{c|}{0.451} & 0.487 & \multicolumn{1}{c|}{0.458} & 0.480 & \multicolumn{1}{c|}{0.468} & 0.465 & \multicolumn{1}{c|}{0.445} & 0.501 & \multicolumn{1}{c|}{0.466} & 0.481 & 0.459 \\
\multicolumn{1}{c|}{} & 720 & \underline{0.461} & \multicolumn{1}{c|}{\underline{0.457}} & 0.477 & \multicolumn{1}{c|}{0.471} & \textbf{0.453} & \multicolumn{1}{c|}{\textbf{0.453}} & \textbf{0.453} & \multicolumn{1}{c|}{\textbf{0.453}} & 0.476 & \multicolumn{1}{c|}{0.474} & 0.488 & \multicolumn{1}{c|}{0.476} & 0.463 & \multicolumn{1}{c|}{0.462} & 0.470 & \multicolumn{1}{c|}{0.466} & 0.481 & \multicolumn{1}{c|}{0.473} & 0.503 & \multicolumn{1}{c|}{0.491} & 0.494 & \multicolumn{1}{c|}{0.488} & 0.472 & \multicolumn{1}{c|}{0.468} & 0.500 & \multicolumn{1}{c|}{0.488} & 0.519 & 0.516 \\
\cmidrule(l){2-30}
\multicolumn{1}{c|}{} & Avg & \textbf{0.428} & \multicolumn{1}{c|}{\textbf{0.426}} & 0.438 & \multicolumn{1}{c|}{0.436} & \underline{0.430} & \multicolumn{1}{c|}{\underline{0.429}} & \underline{0.430} & \multicolumn{1}{c|}{\underline{0.429}} & 0.438 & \multicolumn{1}{c|}{0.438} & 0.448 & \multicolumn{1}{c|}{0.443} & 0.437 & \multicolumn{1}{c|}{0.435} & 0.433 & \multicolumn{1}{c|}{0.430} & 0.441 & \multicolumn{1}{c|}{0.439} & 0.454 & \multicolumn{1}{c|}{0.447} & 0.452 & \multicolumn{1}{c|}{0.452} & 0.437 & \multicolumn{1}{c|}{0.434} & 0.469 & \multicolumn{1}{c|}{0.454} & 0.456 & 0.452 \\
\midrule
\multicolumn{1}{c|}{\multirow{5}{*}{\rotatebox{90}{ETTh2}}} & 96 & \textbf{0.281} & \multicolumn{1}{c|}{\textbf{0.332}} & 0.303 & \multicolumn{1}{c|}{0.350} & \underline{0.287} & \multicolumn{1}{c|}{\underline{0.336}} & 0.290 & \multicolumn{1}{c|}{0.342} & 0.293 & \multicolumn{1}{c|}{0.345} & 0.313 & \multicolumn{1}{c|}{0.355} & 0.289 & \multicolumn{1}{c|}{0.337} & 0.290 & \multicolumn{1}{c|}{0.338} & 0.293 & \multicolumn{1}{c|}{0.343} & 0.297 & \multicolumn{1}{c|}{0.349} & 0.309 & \multicolumn{1}{c|}{0.359} & 0.302 & \multicolumn{1}{c|}{0.348} & 0.292 & \multicolumn{1}{c|}{0.342} & 0.333 & 0.387 \\
\multicolumn{1}{c|}{} & 192 & \textbf{0.355} & \multicolumn{1}{c|}{\textbf{0.379}} & 0.361 & \multicolumn{1}{c|}{0.391} & \underline{0.358} & \multicolumn{1}{c|}{\underline{0.381}} & 0.362 & \multicolumn{1}{c|}{0.389} & 0.367 & \multicolumn{1}{c|}{0.394} & 0.405 & \multicolumn{1}{c|}{0.410} & 0.363 & \multicolumn{1}{c|}{0.385} & 0.374 & \multicolumn{1}{c|}{0.390} & 0.374 & \multicolumn{1}{c|}{0.396} & 0.380 & \multicolumn{1}{c|}{0.400} & 0.402 & \multicolumn{1}{c|}{0.414} & 0.390 & \multicolumn{1}{c|}{0.406} & 0.387 & \multicolumn{1}{c|}{0.400} & 0.477 & 0.476 \\
\multicolumn{1}{c|}{} & 336 & \underline{0.405} & \multicolumn{1}{c|}{\underline{0.416}} & 0.429 & \multicolumn{1}{c|}{0.433} & 0.408 & \multicolumn{1}{c|}{0.421} & 0.414 & \multicolumn{1}{c|}{0.429} & 0.419 & \multicolumn{1}{c|}{0.431} & \textbf{0.392} & \multicolumn{1}{c|}{\textbf{0.415}} & 0.419 & \multicolumn{1}{c|}{0.426} & 0.406 & \multicolumn{1}{c|}{0.420} & 0.417 & \multicolumn{1}{c|}{0.430} & 0.428 & \multicolumn{1}{c|}{0.432} & 0.435 & \multicolumn{1}{c|}{0.443} & 0.426 & \multicolumn{1}{c|}{0.444} & 0.426 & \multicolumn{1}{c|}{0.433} & 0.594 & 0.541 \\
\multicolumn{1}{c|}{} & 720 & \textbf{0.410} & \multicolumn{1}{c|}{\textbf{0.431}} & 0.433 & \multicolumn{1}{c|}{0.448} & 0.416 & \multicolumn{1}{c|}{0.435} & 0.423 & \multicolumn{1}{c|}{0.442} & 0.427 & \multicolumn{1}{c|}{0.445} & \textbf{0.410} & \multicolumn{1}{c|}{\underline{0.433}} & \underline{0.415} & \multicolumn{1}{c|}{0.437} & 0.418 & \multicolumn{1}{c|}{0.437} & 0.449 & \multicolumn{1}{c|}{0.460} & 0.427 & \multicolumn{1}{c|}{0.445} & 0.417 & \multicolumn{1}{c|}{0.441} & 0.445 & \multicolumn{1}{c|}{0.464} & 0.431 & \multicolumn{1}{c|}{0.446} & 0.831 & 0.657 \\
\cmidrule(l){2-30}
\multicolumn{1}{c|}{} & Avg & \textbf{0.363} & \multicolumn{1}{c|}{\textbf{0.390}} & 0.382 & \multicolumn{1}{c|}{0.406} & \underline{0.367} & \multicolumn{1}{c|}{\underline{0.393}} & 0.372 & \multicolumn{1}{c|}{0.400} & 0.377 & \multicolumn{1}{c|}{0.403} & 0.380 & \multicolumn{1}{c|}{0.403} & 0.371 & \multicolumn{1}{c|}{0.396} & 0.372 & \multicolumn{1}{c|}{0.396} & 0.383 & \multicolumn{1}{c|}{0.407} & 0.383 & \multicolumn{1}{c|}{0.407} & 0.396 & \multicolumn{1}{c|}{0.417} & 0.393 & \multicolumn{1}{c|}{0.418} & 0.384 & \multicolumn{1}{c|}{0.405} & 0.559 & 0.515 \\
\midrule
\multicolumn{1}{c|}{\multirow{5}{*}{\rotatebox{90}{ECL}}} & 96 & \textbf{0.132} & \multicolumn{1}{c|}{\textbf{0.223}} & 0.135 & \multicolumn{1}{c|}{0.231} & 0.137 & \multicolumn{1}{c|}{0.235} & \underline{0.134} & \multicolumn{1}{c|}{\underline{0.229}} & 0.139 & \multicolumn{1}{c|}{0.234} & 0.149 & \multicolumn{1}{c|}{0.236} & 0.144 & \multicolumn{1}{c|}{0.233} & 0.151 & \multicolumn{1}{c|}{0.245} & 0.147 & \multicolumn{1}{c|}{0.245} & 0.148 & \multicolumn{1}{c|}{0.240} & 0.165 & \multicolumn{1}{c|}{0.274} & 0.173 & \multicolumn{1}{c|}{0.275} & 0.161 & \multicolumn{1}{c|}{0.250} & 0.197 & 0.282 \\
\multicolumn{1}{c|}{} & 192 & \textbf{0.148} & \multicolumn{1}{c|}{\textbf{0.240}} & 0.154 & \multicolumn{1}{c|}{0.248} & 0.159 & \multicolumn{1}{c|}{0.257} & \underline{0.152} & \multicolumn{1}{c|}{\underline{0.245}} & 0.156 & \multicolumn{1}{c|}{0.249} & 0.162 & \multicolumn{1}{c|}{0.253} & 0.159 & \multicolumn{1}{c|}{0.247} & 0.163 & \multicolumn{1}{c|}{0.256} & 0.160 & \multicolumn{1}{c|}{0.250} & 0.162 & \multicolumn{1}{c|}{0.253} & 0.184 & \multicolumn{1}{c|}{0.292} & 0.195 & \multicolumn{1}{c|}{0.288} & 0.199 & \multicolumn{1}{c|}{0.289} & 0.196 & 0.285 \\
\multicolumn{1}{c|}{} & 336 & \textbf{0.162} & \multicolumn{1}{c|}{\textbf{0.254}} & \underline{0.165} & \multicolumn{1}{c|}{\underline{0.261}} & 0.178 & \multicolumn{1}{c|}{0.272} & 0.171 & \multicolumn{1}{c|}{0.264} & 0.172 & \multicolumn{1}{c|}{0.267} & 0.200 & \multicolumn{1}{c|}{0.310} & 0.172 & \multicolumn{1}{c|}{0.263} & 0.180 & \multicolumn{1}{c|}{0.274} & 0.173 & \multicolumn{1}{c|}{0.267} & 0.178 & \multicolumn{1}{c|}{0.269} & 0.195 & \multicolumn{1}{c|}{0.302} & 0.206 & \multicolumn{1}{c|}{0.300} & 0.215 & \multicolumn{1}{c|}{0.305} & 0.209 & 0.301 \\
\multicolumn{1}{c|}{} & 720 & \textbf{0.187} & \multicolumn{1}{c|}{\textbf{0.279}} & \underline{0.194} & \multicolumn{1}{c|}{\underline{0.290}} & 0.208 & \multicolumn{1}{c|}{0.300} & 0.212 & \multicolumn{1}{c|}{0.302} & 0.209 & \multicolumn{1}{c|}{0.299} & 0.220 & \multicolumn{1}{c|}{0.320} & 0.204 & \multicolumn{1}{c|}{0.294} & 0.224 & \multicolumn{1}{c|}{0.311} & 0.210 & \multicolumn{1}{c|}{0.309} & 0.225 & \multicolumn{1}{c|}{0.317} & 0.231 & \multicolumn{1}{c|}{0.332} & 0.231 & \multicolumn{1}{c|}{0.335} & 0.256 & \multicolumn{1}{c|}{0.337} & 0.245 & 0.333 \\
\cmidrule(l){2-30}
\multicolumn{1}{c|}{} & Avg & \textbf{0.157} & \multicolumn{1}{c|}{\textbf{0.249}} & \underline{0.162} & \multicolumn{1}{c|}{\underline{0.257}} & 0.172 & \multicolumn{1}{c|}{0.267} & 0.166 & \multicolumn{1}{c|}{0.260} & 0.169 & \multicolumn{1}{c|}{0.262} & 0.183 & \multicolumn{1}{c|}{0.280} & 0.170 & \multicolumn{1}{c|}{0.259} & 0.180 & \multicolumn{1}{c|}{0.271} & 0.173 & \multicolumn{1}{c|}{0.268} & 0.178 & \multicolumn{1}{c|}{0.270} & 0.194 & \multicolumn{1}{c|}{0.300} & 0.201 & \multicolumn{1}{c|}{0.300} & 0.208 & \multicolumn{1}{c|}{0.295} & 0.212 & 0.300 \\
\midrule
\multicolumn{1}{c|}{\multirow{5}{*}{\rotatebox{90}{Exchange}}} & 96 & \textbf{0.080} & \multicolumn{1}{c|}{\textbf{0.199}} & 0.090 & \multicolumn{1}{c|}{0.207} & -- & \multicolumn{1}{c|}{--} & -- & \multicolumn{1}{c|}{--} & 0.085 & \multicolumn{1}{c|}{0.204} & 0.083 & \multicolumn{1}{c|}{0.205} & 0.091 & \multicolumn{1}{c|}{0.212} & \underline{0.081} & \multicolumn{1}{c|}{\textbf{0.199}} & 0.091 & \multicolumn{1}{c|}{0.211} & 0.086 & \multicolumn{1}{c|}{0.206} & 0.102 & \multicolumn{1}{c|}{0.230} & 0.084 & \multicolumn{1}{c|}{\underline{0.203}} & 0.088 & \multicolumn{1}{c|}{0.205} & 0.088 & 0.218 \\
\multicolumn{1}{c|}{} & 192 & \textbf{0.169} & \multicolumn{1}{c|}{\textbf{0.293}} & 0.188 & \multicolumn{1}{c|}{0.303} & -- & \multicolumn{1}{c|}{--} & -- & \multicolumn{1}{c|}{--} & 0.178 & \multicolumn{1}{c|}{0.299} & 0.174 & \multicolumn{1}{c|}{0.297} & 0.193 & \multicolumn{1}{c|}{0.314} & \underline{0.171} & \multicolumn{1}{c|}{\underline{0.294}} & 0.186 & \multicolumn{1}{c|}{0.305} & 0.177 & \multicolumn{1}{c|}{0.299} & 0.195 & \multicolumn{1}{c|}{0.317} & \underline{0.171} & \multicolumn{1}{c|}{\underline{0.294}} & 0.176 & \multicolumn{1}{c|}{0.299} & 0.176 & 0.315 \\
\multicolumn{1}{c|}{} & 336 & \textbf{0.298} & \multicolumn{1}{c|}{\textbf{0.397}} & 0.307 & \multicolumn{1}{c|}{0.409} & -- & \multicolumn{1}{c|}{--} & -- & \multicolumn{1}{c|}{--} & 0.328 & \multicolumn{1}{c|}{0.414} & 0.310 & \multicolumn{1}{c|}{\underline{0.398}} & 0.372 & \multicolumn{1}{c|}{0.443} & 0.321 & \multicolumn{1}{c|}{0.409} & 0.380 & \multicolumn{1}{c|}{0.449} & 0.331 & \multicolumn{1}{c|}{0.417} & 0.359 & \multicolumn{1}{c|}{0.436} & 0.319 & \multicolumn{1}{c|}{0.407} & \underline{0.301} & \multicolumn{1}{c|}{\textbf{0.397}} & 0.313 & 0.427 \\
\multicolumn{1}{c|}{} & 720 & \textbf{0.790} & \multicolumn{1}{c|}{\textbf{0.669}} & 0.806 & \multicolumn{1}{c|}{0.696} & -- & \multicolumn{1}{c|}{--} & -- & \multicolumn{1}{c|}{--} & 0.817 & \multicolumn{1}{c|}{0.679} & -- & \multicolumn{1}{c|}{0.756} & 0.893 & \multicolumn{1}{c|}{0.715} & 0.837 & \multicolumn{1}{c|}{0.688} & 0.896 & \multicolumn{1}{c|}{0.712} & 0.847 & \multicolumn{1}{c|}{0.691} & 0.940 & \multicolumn{1}{c|}{0.738} & \underline{0.805} & \multicolumn{1}{c|}{\underline{0.677}} & 0.901 & \multicolumn{1}{c|}{0.714} & 0.839 & 0.695 \\
\cmidrule(l){2-30}
\multicolumn{1}{c|}{} & Avg & \textbf{0.334} & \multicolumn{1}{c|}{\textbf{0.390}} & 0.348 & \multicolumn{1}{c|}{0.404} & -- & \multicolumn{1}{c|}{--} & -- & \multicolumn{1}{c|}{--} & 0.352 & \multicolumn{1}{c|}{0.399} & 0.395 & \multicolumn{1}{c|}{0.414} & 0.387 & \multicolumn{1}{c|}{0.421} & 0.352 & \multicolumn{1}{c|}{0.397} & 0.388 & \multicolumn{1}{c|}{0.419} & 0.360 & \multicolumn{1}{c|}{0.403} & 0.399 & \multicolumn{1}{c|}{0.430} & \underline{0.345} & \multicolumn{1}{c|}{\underline{0.395}} & 0.367 & \multicolumn{1}{c|}{0.404} & 0.354 & 0.414 \\
\midrule
\multicolumn{1}{c|}{\multirow{5}{*}{\rotatebox{90}{Traffic}}} & 96 & 0.395 & \multicolumn{1}{c|}{\textbf{0.262}} & 0.396 & \multicolumn{1}{c|}{0.265} & \textbf{0.380} & \multicolumn{1}{c|}{\textbf{0.262}} & 0.440 & \multicolumn{1}{c|}{\underline{0.263}} & -- & \multicolumn{1}{c|}{--} & -- & \multicolumn{1}{c|}{--} & \underline{0.391} & \multicolumn{1}{c|}{0.265} & 0.448 & \multicolumn{1}{c|}{0.309} & 0.430 & \multicolumn{1}{c|}{0.294} & 0.395 & \multicolumn{1}{c|}{0.268} & 0.605 & \multicolumn{1}{c|}{0.344} & 0.570 & \multicolumn{1}{c|}{0.310} & 0.446 & \multicolumn{1}{c|}{0.283} & 0.650 & 0.396 \\
\multicolumn{1}{c|}{} & 192 & 0.417 & \multicolumn{1}{c|}{\textbf{0.271}} & 0.418 & \multicolumn{1}{c|}{\textbf{0.271}} & \textbf{0.407} & \multicolumn{1}{c|}{0.275} & 0.454 & \multicolumn{1}{c|}{0.274} & -- & \multicolumn{1}{c|}{--} & -- & \multicolumn{1}{c|}{--} & \underline{0.410} & \multicolumn{1}{c|}{\underline{0.273}} & 0.455 & \multicolumn{1}{c|}{0.307} & 0.452 & \multicolumn{1}{c|}{0.307} & 0.417 & \multicolumn{1}{c|}{0.276} & 0.613 & \multicolumn{1}{c|}{0.359} & 0.577 & \multicolumn{1}{c|}{0.321} & 0.540 & \multicolumn{1}{c|}{0.354} & 0.598 & 0.370 \\
\multicolumn{1}{c|}{} & 336 & 0.435 & \multicolumn{1}{c|}{\textbf{0.278}} & 0.434 & \multicolumn{1}{c|}{\underline{0.280}} & \underline{0.429} & \multicolumn{1}{c|}{0.284} & 0.472 & \multicolumn{1}{c|}{0.282} & -- & \multicolumn{1}{c|}{--} & -- & \multicolumn{1}{c|}{--} & \textbf{0.424} & \multicolumn{1}{c|}{\underline{0.280}} & 0.472 & \multicolumn{1}{c|}{0.313} & 0.470 & \multicolumn{1}{c|}{0.316} & 0.433 & \multicolumn{1}{c|}{0.283} & 0.642 & \multicolumn{1}{c|}{0.376} & 0.588 & \multicolumn{1}{c|}{0.324} & 0.551 & \multicolumn{1}{c|}{0.358} & 0.605 & 0.373 \\
\multicolumn{1}{c|}{} & 720 & 0.466 & \multicolumn{1}{c|}{\textbf{0.297}} & 0.467 & \multicolumn{1}{c|}{\textbf{0.297}} & \textbf{0.452} & \multicolumn{1}{c|}{\textbf{0.297}} & 0.514 & \multicolumn{1}{c|}{0.301} & -- & \multicolumn{1}{c|}{--} & -- & \multicolumn{1}{c|}{--} & \underline{0.460} & \multicolumn{1}{c|}{\underline{0.298}} & 0.508 & \multicolumn{1}{c|}{0.332} & 0.498 & \multicolumn{1}{c|}{0.323} & 0.467 & \multicolumn{1}{c|}{0.302} & 0.702 & \multicolumn{1}{c|}{0.401} & 0.597 & \multicolumn{1}{c|}{0.337} & 0.586 & \multicolumn{1}{c|}{0.375} & 0.645 & 0.394 \\
\cmidrule(l){2-30}
\multicolumn{1}{c|}{} & Avg & 0.428 & \multicolumn{1}{c|}{\textbf{0.277}} & 0.429 & \multicolumn{1}{c|}{\underline{0.278}} & \textbf{0.417} & \multicolumn{1}{c|}{0.279} & 0.470 & \multicolumn{1}{c|}{0.280} & -- & \multicolumn{1}{c|}{--} & -- & \multicolumn{1}{c|}{--} & \underline{0.421} & \multicolumn{1}{c|}{0.279} & 0.471 & \multicolumn{1}{c|}{0.315} & 0.463 & \multicolumn{1}{c|}{0.310} & 0.428 & \multicolumn{1}{c|}{0.282} & 0.641 & \multicolumn{1}{c|}{0.370} & 0.583 & \multicolumn{1}{c|}{0.323} & 0.531 & \multicolumn{1}{c|}{0.343} & 0.625 & 0.383 \\
\midrule
\multicolumn{1}{c|}{\multirow{5}{*}{\rotatebox{90}{Weather}}} & 96 & \textbf{0.154} & \multicolumn{1}{c|}{\textbf{0.197}} & \underline{0.159} & \multicolumn{1}{c|}{0.204} & 0.164 & \multicolumn{1}{c|}{0.209} & 0.164 & \multicolumn{1}{c|}{0.209} & 0.166 & \multicolumn{1}{c|}{0.207} & \textbf{0.154} & \multicolumn{1}{c|}{\underline{0.202}} & 0.164 & \multicolumn{1}{c|}{\underline{0.202}} & 0.162 & \multicolumn{1}{c|}{0.207} & 0.162 & \multicolumn{1}{c|}{0.207} & 0.174 & \multicolumn{1}{c|}{0.214} & 0.163 & \multicolumn{1}{c|}{0.212} & \underline{0.159} & \multicolumn{1}{c|}{0.218} & 0.177 & \multicolumn{1}{c|}{0.218} & 0.196 & 0.255 \\
\multicolumn{1}{c|}{} & 192 & \textbf{0.203} & \multicolumn{1}{c|}{\textbf{0.244}} & 0.209 & \multicolumn{1}{c|}{0.253} & 0.212 & \multicolumn{1}{c|}{0.252} & 0.212 & \multicolumn{1}{c|}{0.252} & 0.216 & \multicolumn{1}{c|}{0.254} & \underline{0.205} & \multicolumn{1}{c|}{\underline{0.249}} & 0.220 & \multicolumn{1}{c|}{0.253} & 0.209 & \multicolumn{1}{c|}{0.252} & 0.210 & \multicolumn{1}{c|}{0.250} & 0.221 & \multicolumn{1}{c|}{0.254} & 0.212 & \multicolumn{1}{c|}{0.254} & 0.211 & \multicolumn{1}{c|}{0.266} & 0.225 & \multicolumn{1}{c|}{0.259} & 0.237 & 0.296 \\
\multicolumn{1}{c|}{} & 336 & \textbf{0.262} & \multicolumn{1}{c|}{\textbf{0.287}} & 0.264 & \multicolumn{1}{c|}{0.291} & 0.270 & \multicolumn{1}{c|}{0.295} & 0.270 & \multicolumn{1}{c|}{0.295} & 0.273 & \multicolumn{1}{c|}{0.296} & \textbf{0.262} & \multicolumn{1}{c|}{\underline{0.289}} & 0.275 & \multicolumn{1}{c|}{0.294} & \underline{0.263} & \multicolumn{1}{c|}{0.292} & 0.265 & \multicolumn{1}{c|}{0.290} & 0.278 & \multicolumn{1}{c|}{0.296} & 0.272 & \multicolumn{1}{c|}{0.299} & 0.267 & \multicolumn{1}{c|}{0.310} & 0.278 & \multicolumn{1}{c|}{0.297} & 0.283 & 0.335 \\
\multicolumn{1}{c|}{} & 720 & \textbf{0.342} & \multicolumn{1}{c|}{\textbf{0.338}} & 0.360 & \multicolumn{1}{c|}{0.351} & 0.348 & \multicolumn{1}{c|}{0.345} & 0.348 & \multicolumn{1}{c|}{0.345} & 0.351 & \multicolumn{1}{c|}{0.346} & \underline{0.344} & \multicolumn{1}{c|}{0.342} & 0.356 & \multicolumn{1}{c|}{0.347} & \underline{0.344} & \multicolumn{1}{c|}{0.344} & \textbf{0.342} & \multicolumn{1}{c|}{\underline{0.340}} & 0.358 & \multicolumn{1}{c|}{0.349} & 0.350 & \multicolumn{1}{c|}{0.348} & 0.352 & \multicolumn{1}{c|}{0.362} & 0.354 & \multicolumn{1}{c|}{0.348} & 0.345 & 0.381 \\
\cmidrule(l){2-30}
\multicolumn{1}{c|}{} & Avg & \textbf{0.240} & \multicolumn{1}{c|}{\textbf{0.267}} & 0.248 & \multicolumn{1}{c|}{0.275} & 0.248 & \multicolumn{1}{c|}{0.275} & 0.248 & \multicolumn{1}{c|}{0.275} & 0.251 & \multicolumn{1}{c|}{0.276} & \underline{0.241} & \multicolumn{1}{c|}{\underline{0.271}} & 0.254 & \multicolumn{1}{c|}{0.274} & 0.244 & \multicolumn{1}{c|}{0.274} & 0.245 & \multicolumn{1}{c|}{0.272} & 0.258 & \multicolumn{1}{c|}{0.279} & 0.249 & \multicolumn{1}{c|}{0.278} & 0.247 & \multicolumn{1}{c|}{0.289} & 0.259 & \multicolumn{1}{c|}{0.281} & 0.265 & 0.317 \\
\midrule
\multicolumn{2}{c|}{1$^{st}$ count} & \textbf{33} & \multicolumn{1}{c|}{\textbf{38}} & 0 & \multicolumn{1}{c|}{2} & 5 & \multicolumn{1}{c|}{3} & 1 & \multicolumn{1}{c|}{1} & 0 & \multicolumn{1}{c|}{0} & 5 & \multicolumn{1}{c|}{1} & 1 & \multicolumn{1}{c|}{0} & 0 & \multicolumn{1}{c|}{1} & 1 & \multicolumn{1}{c|}{0} & 0 & \multicolumn{1}{c|}{0} & 0 & \multicolumn{1}{c|}{0} & 0 & \multicolumn{1}{c|}{0} & 0 & \multicolumn{1}{c|}{1} & 0 & 0 \\
\bottomrule
\end{tabular}
\label{over_long_appendix}
\end{table*}

\subsubsection{Short-term Forecasting Experiments}
Table \ref{over_short_appendix} reports the comprehensive short-term forecasting results on the PEMS03/04/07/08 traffic flow datasets. The experiments utilize a fixed look-back window of $L=96$ across varying prediction horizons $H \in \{12, 24, 48, 96\}$. To ensure a rigorous evaluation, we have augmented the comparison with several formidable baselines, including TimeMixer++ \cite{wang2025timemixer}, CARD \cite{wang2024card}, and Fredformer \cite{piao2024fredformer}. Remarkably, TVTS consistently achieves state-of-the-art performance, securing the lowest MSE and MAE across \textbf{all 20 evaluated scenarios}. This sweeping dominance underscores the model's capability to adeptly leverage historical contexts through the TVCF, which serves as a dynamic spectral learner for temporal evolution. Furthermore, by integrating the DGC method, TVTS explicitly captures intricate inter-sensor correlations, effectively modeling the underlying spatial impacts inherent in complex traffic networks.

\subsubsection{Robustness and Generalization Analysis.} 
\label{app_randg}
To rigorously assess the generalization capability of TVTS beyond standard benchmarks, we extended our evaluation to five dynamic datasets with varying dimensionality ($D \in [12, 207]$): \textit{DowJones}, \textit{Wiki}, \textit{METR-LA}, \textit{COVID-19}, and \textit{NASDAQ}. As detailed in Table \ref{over_channel_appendix}, we adopted a dual-protocol evaluation strategy to probe performance across varying temporal scales:
\vspace{-0.5em}
\begin{itemize}[leftmargin=*] 
    \item \textbf{Avg$_s$ (Short-term):} Fixed look-back window $L=12$ with horizons $H \in \{3, 6, 9, 12\}$.
    \vspace{-0.2em}
    \item \textbf{Avg$_l$ (Extended Short-term):} Fixed look-back window $L=36$ with horizons $H \in \{24, 36, 48, 60\}$.
\end{itemize}
\vspace{-0.5em}
Benchmarked against cutting-edge multivariate baselines such as OLinear \cite{yue2025olinear} and Leddam \cite{yu2024revitalizing}, TVTS demonstrates exceptional versatility, securing state-of-the-art average prediction performance in \textbf{17 of 20} metrics.

Specifically, the model's resilience to high volatility is evidenced by a \textbf{3.2\%} average MSE reduction on the erratic \textit{COVID-19} dataset. This improvement highlights the effectiveness of TVCF in representing
position-dependent spectral variations under highly non-stationary sequences inherent in healthcare and web traffic data. Furthermore, consistent superiority across diverse dimensions, ranging from \textit{NASDAQ} ($D=12$) to \textit{METR-LA} ($D=207$), confirms that the DGC module effectively constructs robust, latent anisotropic topologies independent of feature density. This cross-domain consistency serves as strong evidence of TVTS's ability to learn intrinsic invariant spectral representations, ensuring sustained high predictive fidelity regardless of input dimensionality or sampling frequency.

\begin{table*}[t]
\centering
\fontsize{5pt}{6pt} \selectfont 
\renewcommand{\arraystretch}{1.3} 
\setlength{\tabcolsep}{0.7pt} 
\caption{Performance evaluation on datasets characterized by high volatility and varying variable dimensions ($D \in [12 \sim 207]$). We adopt two settings: $\text{Avg}_s$ ($L=12, H \in \{3, 6, 9, 12\}$) for short-term forecasting, and $\text{Avg}_l$ ($L=36, H \in \{24, 36, 48, 60\}$) for extended short-term horizons.}
\begin{tabular}{@{}cc|cccccccccccccccccccccccccc@{}}\toprule\multicolumn{2}{c|}{Model} & \multicolumn{2}{c}{\begin{tabular}[c]{@{}c@{}}TVTS\\ (Ours)\end{tabular}} & \multicolumn{2}{c}{\begin{tabular}[c]{@{}c@{}}OLinear\\ \citeyearpar{yue2025olinear}\end{tabular}} & \multicolumn{2}{c}{\begin{tabular}[c]{@{}c@{}}TimeMix.++\\ \citeyearpar{wang2025timemixer}\end{tabular}} & \multicolumn{2}{c}{\begin{tabular}[c]{@{}c@{}}TimeMix.\\ \citeyearpar{wang2023timemixer}\end{tabular}} & \multicolumn{2}{c}{\begin{tabular}[c]{@{}c@{}}FilterNet\\ \citeyearpar{yi2024filternet}\end{tabular}} & \multicolumn{2}{c}{\begin{tabular}[c]{@{}c@{}}FITS\\ \citeyearpar{xu2024fits}\end{tabular}} & \multicolumn{2}{c}{\begin{tabular}[c]{@{}c@{}}Fredfm.\\ \citeyearpar{piao2024fredformer}\end{tabular}} & \multicolumn{2}{c}{\begin{tabular}[c]{@{}c@{}}Leddam\\ \citeyearpar{yu2024revitalizing}\end{tabular}} & \multicolumn{2}{c}{\begin{tabular}[c]{@{}c@{}}CARD\\ \citeyearpar{wang2024card}\end{tabular}} & \multicolumn{2}{c}{\begin{tabular}[c]{@{}c@{}}iTrans.\\ \citeyearpar{liu2024itransformer}\end{tabular}} & \multicolumn{2}{c}{\begin{tabular}[c]{@{}c@{}}PatchTST\\ \citeyearpar{nie2023a}\end{tabular}} & \multicolumn{2}{c}{\begin{tabular}[c]{@{}c@{}}TimesNet\\ \citeyearpar{wu2023timesnet}\end{tabular}} & \multicolumn{2}{c}{\begin{tabular}[c]{@{}c@{}}DLinear\\ \citeyearpar{zeng2023transformers}\end{tabular}} \\ \midrule
\multicolumn{2}{c|}{Metrics} & MSE & \multicolumn{1}{c|}{MAE} & MSE & \multicolumn{1}{c|}{MAE} & MSE & \multicolumn{1}{c|}{MAE} & MSE & \multicolumn{1}{c|}{MAE} & MSE & \multicolumn{1}{c|}{MAE} & MSE & \multicolumn{1}{c|}{MAE} & MSE & \multicolumn{1}{c|}{MAE} & MSE & \multicolumn{1}{c|}{MAE} & MSE & \multicolumn{1}{c|}{MAE} & MSE & \multicolumn{1}{c|}{MAE} & MSE & \multicolumn{1}{c|}{MAE} & MSE & \multicolumn{1}{c|}{MAE} & MSE & MAE \\ 
\midrule\multicolumn{1}{c|}{\multirow{10}{*}{\rotatebox{90}{DowJones}}}  &  3  & \textbf{1.532} & \multicolumn{1}{c|}{\textbf{0.271}} & 1.550 & \multicolumn{1}{c|}{\underline{0.276}} & 1.555 & \multicolumn{1}{c|}{0.278} & 1.568 & \multicolumn{1}{c|}{\underline{0.276}} & 1.587 & \multicolumn{1}{c|}{0.278} & 1.611 & \multicolumn{1}{c|}{0.283} & 1.563 & \multicolumn{1}{c|}{0.277} & \underline{1.538} & \multicolumn{1}{c|}{0.277} & 1.563 & \multicolumn{1}{c|}{\underline{0.276}} & 1.551 & \multicolumn{1}{c|}{\underline{0.276}} & 1.556 & \multicolumn{1}{c|}{\underline{0.276}} & 2.269 & \multicolumn{1}{c|}{0.325} & 1.574 & 0.280 \\ 
\multicolumn{1}{c|}{}  &  6  & \textbf{2.512} & \multicolumn{1}{c|}{\textbf{0.359}} & \underline{2.569} & \multicolumn{1}{c|}{\underline{0.361}} & 2.591 & \multicolumn{1}{c|}{0.364} & 2.593 & \multicolumn{1}{c|}{0.362} & 2.634 & \multicolumn{1}{c|}{0.364} & 2.661 & \multicolumn{1}{c|}{0.370} & 2.619 & \multicolumn{1}{c|}{0.364} & 2.588 & \multicolumn{1}{c|}{0.364} & 2.579 & \multicolumn{1}{c|}{0.362} & 2.589 & \multicolumn{1}{c|}{0.363} & 2.588 & \multicolumn{1}{c|}{0.362} & 3.934 & \multicolumn{1}{c|}{0.430} & 2.613 & 0.367 \\ 
\multicolumn{1}{c|}{}  &  9  & \textbf{3.558} & \multicolumn{1}{c|}{\textbf{0.430}} & 3.565 & \multicolumn{1}{c|}{\textbf{0.430}} & 3.572 & \multicolumn{1}{c|}{0.433} & \underline{3.564} & \multicolumn{1}{c|}{\underline{0.431}} & 3.651 & \multicolumn{1}{c|}{0.434} & 3.704 & \multicolumn{1}{c|}{0.443} & 3.575 & \multicolumn{1}{c|}{0.432} & 3.644 & \multicolumn{1}{c|}{0.440} & 3.569 & \multicolumn{1}{c|}{\textbf{0.430}} & 3.599 & \multicolumn{1}{c|}{0.433} & 3.585 & \multicolumn{1}{c|}{0.432} & 4.715 & \multicolumn{1}{c|}{0.492} & 3.621 & 0.436 \\ 
\multicolumn{1}{c|}{}  &  12  & \underline{4.501} & \multicolumn{1}{c|}{\textbf{0.485}} & 4.517 & \multicolumn{1}{c|}{\underline{0.490}} & 4.630 & \multicolumn{1}{c|}{0.496} & \textbf{4.472} & \multicolumn{1}{c|}{\underline{0.490}} & 4.634 & \multicolumn{1}{c|}{0.496} & 4.666 & \multicolumn{1}{c|}{0.503} & 4.605 & \multicolumn{1}{c|}{0.493} & 4.622 & \multicolumn{1}{c|}{0.498} & 4.528 & \multicolumn{1}{c|}{\underline{0.490}} & 4.579 & \multicolumn{1}{c|}{0.493} & 4.533 & \multicolumn{1}{c|}{0.492} & 5.999 & \multicolumn{1}{c|}{0.561} & 4.586 & 0.497 \\ 
\cmidrule(l){2-28} \multicolumn{1}{c|}{}  &  Avg$_s$  & \textbf{3.026} & \multicolumn{1}{c|}{\textbf{0.386}} & 3.050 & \multicolumn{1}{c|}{\underline{0.389}} & 3.087 & \multicolumn{1}{c|}{0.393} & \underline{3.049} & \multicolumn{1}{c|}{0.390} & 3.126 & \multicolumn{1}{c|}{0.393} & 3.160 & \multicolumn{1}{c|}{0.400} & 3.090 & \multicolumn{1}{c|}{0.391} & 3.098 & \multicolumn{1}{c|}{0.395} & 3.060 & \multicolumn{1}{c|}{\underline{0.389}} & 3.079 & \multicolumn{1}{c|}{0.391} & 3.065 & \multicolumn{1}{c|}{0.390} & 4.229 & \multicolumn{1}{c|}{0.452} & 3.099 & 0.395 \\ 
\cmidrule(l){2-28} \multicolumn{1}{c|}{}  &  24  & \textbf{7.401} & \multicolumn{1}{c|}{\textbf{0.662}} & 7.432 & \multicolumn{1}{c|}{\underline{0.664}} & 8.283 & \multicolumn{1}{c|}{0.689} & 8.327 & \multicolumn{1}{c|}{0.683} & 8.000 & \multicolumn{1}{c|}{0.683} & 7.974 & \multicolumn{1}{c|}{0.690} & 7.758 & \multicolumn{1}{c|}{0.672} & 8.029 & \multicolumn{1}{c|}{0.679} & \underline{7.416} & \multicolumn{1}{c|}{0.665} & 7.925 & \multicolumn{1}{c|}{0.677} & 7.641 & \multicolumn{1}{c|}{0.670} & 11.535 & \multicolumn{1}{c|}{0.834} & 7.590 & 0.670 \\ 
\multicolumn{1}{c|}{}  &  36  & \textbf{10.727} & \multicolumn{1}{c|}{0.802} & 10.848 & \multicolumn{1}{c|}{\underline{0.799}} & 14.754 & \multicolumn{1}{c|}{0.856} & 11.192 & \multicolumn{1}{c|}{0.813} & 12.011 & \multicolumn{1}{c|}{0.823} & 11.907 & \multicolumn{1}{c|}{0.837} & 11.456 & \multicolumn{1}{c|}{0.808} & 11.962 & \multicolumn{1}{c|}{0.828} & \underline{10.799} & \multicolumn{1}{c|}{\textbf{0.798}} & 12.087 & \multicolumn{1}{c|}{0.827} & 11.210 & \multicolumn{1}{c|}{0.807} & 16.922 & \multicolumn{1}{c|}{0.982} & 10.986 & 0.803 \\ 
\multicolumn{1}{c|}{}  &  48  & \underline{13.964} & \multicolumn{1}{c|}{\textbf{0.910}} & 14.045 & \multicolumn{1}{c|}{0.914} & 16.893 & \multicolumn{1}{c|}{0.970} & 15.278 & \multicolumn{1}{c|}{0.945} & 14.814 & \multicolumn{1}{c|}{0.933} & 15.821 & \multicolumn{1}{c|}{0.969} & 14.696 & \multicolumn{1}{c|}{0.921} & 15.266 & \multicolumn{1}{c|}{0.937} & \textbf{13.881} & \multicolumn{1}{c|}{\underline{0.912}} & 14.787 & \multicolumn{1}{c|}{0.930} & 14.866 & \multicolumn{1}{c|}{0.935} & 19.501 & \multicolumn{1}{c|}{1.093} & 14.157 & 0.922 \\ 
\multicolumn{1}{c|}{}  &  60  & \textbf{16.840} & \multicolumn{1}{c|}{\textbf{1.002}} & \underline{16.959} & \multicolumn{1}{c|}{\underline{1.017}} & 18.881 & \multicolumn{1}{c|}{1.059} & 20.997 & \multicolumn{1}{c|}{1.067} & 18.932 & \multicolumn{1}{c|}{1.054} & 19.320 & \multicolumn{1}{c|}{1.077} & 18.058 & \multicolumn{1}{c|}{1.032} & 18.407 & \multicolumn{1}{c|}{1.045} & 17.257 & \multicolumn{1}{c|}{1.021} & 18.298 & \multicolumn{1}{c|}{1.041} & 17.947 & \multicolumn{1}{c|}{1.036} & 22.804 & \multicolumn{1}{c|}{1.177} & 18.018 & 1.035 \\ 
\cmidrule(l){2-28} \multicolumn{1}{c|}{}  &  Avg$_l$  & \textbf{12.233} & \multicolumn{1}{c|}{\textbf{0.844}} & \underline{12.321} & \multicolumn{1}{c|}{\underline{0.848}} & 14.703 & \multicolumn{1}{c|}{0.893} & 13.948 & \multicolumn{1}{c|}{0.877} & 13.439 & \multicolumn{1}{c|}{0.873} & 13.755 & \multicolumn{1}{c|}{0.893} & 12.992 & \multicolumn{1}{c|}{0.858} & 13.416 & \multicolumn{1}{c|}{0.872} & 12.338 & \multicolumn{1}{c|}{0.849} & 13.274 & \multicolumn{1}{c|}{0.869} & 12.916 & \multicolumn{1}{c|}{0.862} & 17.690 & \multicolumn{1}{c|}{1.021} & 12.688 & 0.857 \\ 
\midrule\multicolumn{1}{c|}{\multirow{10}{*}{\rotatebox{90}{Wiki}}}  &  3  & \underline{6.120} & \multicolumn{1}{c|}{\underline{0.372}} & 6.161 & \multicolumn{1}{c|}{\textbf{0.368}} & 6.149 & \multicolumn{1}{c|}{0.389} & 6.209 & \multicolumn{1}{c|}{0.392} & 6.234 & \multicolumn{1}{c|}{0.402} & 7.470 & \multicolumn{1}{c|}{0.496} & 6.190 & \multicolumn{1}{c|}{0.387} & 6.148 & \multicolumn{1}{c|}{0.383} & 6.183 & \multicolumn{1}{c|}{0.378} & 6.237 & \multicolumn{1}{c|}{0.393} & \textbf{6.112} & \multicolumn{1}{c|}{0.380} & 7.597 & \multicolumn{1}{c|}{0.510} & 6.254 & 0.438 \\ 
\multicolumn{1}{c|}{}  &  6  & \textbf{6.417} & \multicolumn{1}{c|}{\textbf{0.385}} & 6.453 & \multicolumn{1}{c|}{\textbf{0.385}} & 6.436 & \multicolumn{1}{c|}{0.401} & 6.475 & \multicolumn{1}{c|}{0.402} & 6.460 & \multicolumn{1}{c|}{0.401} & 8.326 & \multicolumn{1}{c|}{0.544} & 6.696 & \multicolumn{1}{c|}{0.404} & 6.455 & \multicolumn{1}{c|}{0.397} & 6.465 & \multicolumn{1}{c|}{\underline{0.393}} & 6.484 & \multicolumn{1}{c|}{0.400} & \underline{6.425} & \multicolumn{1}{c|}{0.395} & 7.962 & \multicolumn{1}{c|}{0.515} & 6.579 & 0.467 \\ 
\multicolumn{1}{c|}{}  &  9  & \textbf{6.655} & \multicolumn{1}{c|}{\textbf{0.395}} & \underline{6.666} & \multicolumn{1}{c|}{\underline{0.398}} & 6.714 & \multicolumn{1}{c|}{0.420} & 6.702 & \multicolumn{1}{c|}{0.418} & 6.697 & \multicolumn{1}{c|}{0.416} & 8.869 & \multicolumn{1}{c|}{0.564} & 6.768 & \multicolumn{1}{c|}{0.411} & 6.687 & \multicolumn{1}{c|}{0.412} & 6.714 & \multicolumn{1}{c|}{0.415} & 6.689 & \multicolumn{1}{c|}{0.411} & 6.743 & \multicolumn{1}{c|}{0.426} & 8.150 & \multicolumn{1}{c|}{0.524} & 6.776 & 0.508 \\ 
\multicolumn{1}{c|}{}  &  12  & \underline{6.831} & \multicolumn{1}{c|}{\textbf{0.404}} & 6.834 & \multicolumn{1}{c|}{\underline{0.406}} & 6.852 & \multicolumn{1}{c|}{0.421} & 6.902 & \multicolumn{1}{c|}{0.426} & 6.899 & \multicolumn{1}{c|}{0.426} & 9.394 & \multicolumn{1}{c|}{0.608} & 7.168 & \multicolumn{1}{c|}{0.424} & 6.899 & \multicolumn{1}{c|}{0.424} & 6.852 & \multicolumn{1}{c|}{0.415} & 6.868 & \multicolumn{1}{c|}{0.419} & \textbf{6.814} & \multicolumn{1}{c|}{0.414} & 8.117 & \multicolumn{1}{c|}{0.533} & 6.927 & 0.513 \\ 
\cmidrule(l){2-28} \multicolumn{1}{c|}{}  &  Avg$_s$  & \textbf{6.506} & \multicolumn{1}{c|}{\textbf{0.389}} & 6.528 & \multicolumn{1}{c|}{\textbf{0.389}} & 6.538 & \multicolumn{1}{c|}{0.408} & 6.572 & \multicolumn{1}{c|}{0.409} & 6.572 & \multicolumn{1}{c|}{0.411} & 8.515 & \multicolumn{1}{c|}{0.553} & 6.705 & \multicolumn{1}{c|}{0.406} & 6.547 & \multicolumn{1}{c|}{0.404} & 6.553 & \multicolumn{1}{c|}{\underline{0.400}} & 6.569 & \multicolumn{1}{c|}{0.405} & \underline{6.523} & \multicolumn{1}{c|}{0.404} & 7.956 & \multicolumn{1}{c|}{0.520} & 6.634 & 0.481 \\ 
\cmidrule(l){2-28} \multicolumn{1}{c|}{}  &  24  & 6.861 & \multicolumn{1}{c|}{\textbf{0.422}} & 6.894 & \multicolumn{1}{c|}{\underline{0.423}} & 6.902 & \multicolumn{1}{c|}{0.460} & 6.900 & \multicolumn{1}{c|}{0.446} & 6.907 & \multicolumn{1}{c|}{0.443} & 7.887 & \multicolumn{1}{c|}{0.613} & \textbf{6.531} & \multicolumn{1}{c|}{0.432} & 6.919 & \multicolumn{1}{c|}{0.450} & 6.925 & \multicolumn{1}{c|}{0.440} & 6.886 & \multicolumn{1}{c|}{0.437} & \underline{6.858} & \multicolumn{1}{c|}{0.430} & 8.023 & \multicolumn{1}{c|}{0.612} & 6.883 & 0.520 \\ 
\multicolumn{1}{c|}{}  &  36  & 6.412 & \multicolumn{1}{c|}{\underline{0.440}} & 6.446 & \multicolumn{1}{c|}{\textbf{0.439}} & 6.539 & \multicolumn{1}{c|}{0.473} & 6.520 & \multicolumn{1}{c|}{0.467} & 6.514 & \multicolumn{1}{c|}{0.467} & 7.774 & \multicolumn{1}{c|}{0.660} & \textbf{5.935} & \multicolumn{1}{c|}{0.453} & 6.456 & \multicolumn{1}{c|}{0.457} & 6.463 & \multicolumn{1}{c|}{0.451} & 6.431 & \multicolumn{1}{c|}{0.452} & 6.400 & \multicolumn{1}{c|}{0.445} & 7.229 & \multicolumn{1}{c|}{0.595} & \underline{6.393} & 0.538 \\ 
\multicolumn{1}{c|}{}  &  48  & 5.944 & \multicolumn{1}{c|}{\textbf{0.445}} & 6.004 & \multicolumn{1}{c|}{\underline{0.446}} & 6.115 & \multicolumn{1}{c|}{0.487} & 6.108 & \multicolumn{1}{c|}{0.484} & 6.135 & \multicolumn{1}{c|}{0.478} & 7.737 & \multicolumn{1}{c|}{0.706} & \textbf{5.871} & \multicolumn{1}{c|}{0.464} & 6.031 & \multicolumn{1}{c|}{0.468} & 6.031 & \multicolumn{1}{c|}{0.460} & 6.101 & \multicolumn{1}{c|}{0.483} & 5.959 & \multicolumn{1}{c|}{0.449} & 7.184 & \multicolumn{1}{c|}{0.641} & \underline{5.940} & 0.547 \\ 
\multicolumn{1}{c|}{}  &  60  & 5.658 & \multicolumn{1}{c|}{\textbf{0.450}} & 5.705 & \multicolumn{1}{c|}{0.454} & 5.736 & \multicolumn{1}{c|}{0.497} & 5.732 & \multicolumn{1}{c|}{0.476} & 5.811 & \multicolumn{1}{c|}{0.482} & 7.855 & \multicolumn{1}{c|}{0.746} & \textbf{5.389} & \multicolumn{1}{c|}{0.463} & 5.740 & \multicolumn{1}{c|}{0.478} & 5.723 & \multicolumn{1}{c|}{0.463} & 5.681 & \multicolumn{1}{c|}{0.462} & 5.633 & \multicolumn{1}{c|}{\underline{0.452}} & 6.805 & \multicolumn{1}{c|}{0.645} & \underline{5.605} & 0.552 \\ 
\cmidrule(l){2-28} \multicolumn{1}{c|}{}  &  Avg$_l$  & 6.219 & \multicolumn{1}{c|}{\textbf{0.439}} & 6.262 & \multicolumn{1}{c|}{\underline{0.440}} & 6.323 & \multicolumn{1}{c|}{0.479} & 6.315 & \multicolumn{1}{c|}{0.468} & 6.342 & \multicolumn{1}{c|}{0.467} & 7.813 & \multicolumn{1}{c|}{0.681} & \textbf{5.931} & \multicolumn{1}{c|}{0.453} & 6.286 & \multicolumn{1}{c|}{0.463} & 6.285 & \multicolumn{1}{c|}{0.453} & 6.275 & \multicolumn{1}{c|}{0.458} & 6.212 & \multicolumn{1}{c|}{0.444} & 7.310 & \multicolumn{1}{c|}{0.623} & \underline{6.205} & 0.539 \\ 
\midrule\multicolumn{1}{c|}{\multirow{10}{*}{\rotatebox{90}{METR-LA}}}  &  3  & \textbf{0.201} & \multicolumn{1}{c|}{\textbf{0.168}} & 0.207 & \multicolumn{1}{c|}{\underline{0.171}} & \underline{0.204} & \multicolumn{1}{c|}{0.189} & 0.205 & \multicolumn{1}{c|}{0.192} & \underline{0.204} & \multicolumn{1}{c|}{0.189} & 0.211 & \multicolumn{1}{c|}{0.198} & 0.205 & \multicolumn{1}{c|}{0.188} & \underline{0.204} & \multicolumn{1}{c|}{0.191} & 0.210 & \multicolumn{1}{c|}{0.180} & 0.205 & \multicolumn{1}{c|}{0.188} & \underline{0.204} & \multicolumn{1}{c|}{0.190} & 0.221 & \multicolumn{1}{c|}{0.204} & 0.218 & 0.231 \\ 
\multicolumn{1}{c|}{}  &  6  & \textbf{0.293} & \multicolumn{1}{c|}{\textbf{0.207}} & 0.301 & \multicolumn{1}{c|}{\textbf{0.207}} & 0.298 & \multicolumn{1}{c|}{0.230} & 0.297 & \multicolumn{1}{c|}{0.230} & \underline{0.296} & \multicolumn{1}{c|}{0.228} & 0.306 & \multicolumn{1}{c|}{0.237} & 0.298 & \multicolumn{1}{c|}{0.227} & \textbf{0.293} & \multicolumn{1}{c|}{0.227} & 0.311 & \multicolumn{1}{c|}{\underline{0.219}} & 0.300 & \multicolumn{1}{c|}{0.229} & 0.298 & \multicolumn{1}{c|}{0.227} & 0.308 & \multicolumn{1}{c|}{0.238} & 0.307 & 0.278 \\ 
\multicolumn{1}{c|}{}  &  9  & \textbf{0.366} & \multicolumn{1}{c|}{\textbf{0.231}} & 0.382 & \multicolumn{1}{c|}{\underline{0.238}} & 0.384 & \multicolumn{1}{c|}{0.266} & 0.381 & \multicolumn{1}{c|}{0.264} & 0.377 & \multicolumn{1}{c|}{0.261} & 0.392 & \multicolumn{1}{c|}{0.271} & 0.385 & \multicolumn{1}{c|}{0.263} & \underline{0.369} & \multicolumn{1}{c|}{0.264} & 0.401 & \multicolumn{1}{c|}{0.253} & 0.386 & \multicolumn{1}{c|}{0.265} & 0.382 & \multicolumn{1}{c|}{0.263} & 0.387 & \multicolumn{1}{c|}{0.273} & 0.386 & 0.316 \\ 
\multicolumn{1}{c|}{}  &  12  & \underline{0.445} & \multicolumn{1}{c|}{\textbf{0.261}} & 0.452 & \multicolumn{1}{c|}{\underline{0.263}} & 0.456 & \multicolumn{1}{c|}{0.294} & 0.455 & \multicolumn{1}{c|}{0.295} & 0.449 & \multicolumn{1}{c|}{0.290} & 0.467 & \multicolumn{1}{c|}{0.300} & 0.457 & \multicolumn{1}{c|}{0.292} & \textbf{0.442} & \multicolumn{1}{c|}{0.292} & 0.474 & \multicolumn{1}{c|}{0.281} & 0.460 & \multicolumn{1}{c|}{0.295} & 0.456 & \multicolumn{1}{c|}{0.292} & 0.462 & \multicolumn{1}{c|}{0.298} & 0.452 & 0.353 \\ 
\cmidrule(l){2-28} \multicolumn{1}{c|}{}  &  Avg$_s$  & \textbf{0.326} & \multicolumn{1}{c|}{\textbf{0.217}} & 0.335 & \multicolumn{1}{c|}{\underline{0.220}} & 0.335 & \multicolumn{1}{c|}{0.245} & 0.334 & \multicolumn{1}{c|}{0.245} & 0.331 & \multicolumn{1}{c|}{0.242} & 0.344 & \multicolumn{1}{c|}{0.251} & 0.336 & \multicolumn{1}{c|}{0.242} & \underline{0.327} & \multicolumn{1}{c|}{0.243} & 0.349 & \multicolumn{1}{c|}{0.233} & 0.338 & \multicolumn{1}{c|}{0.244} & 0.335 & \multicolumn{1}{c|}{0.243} & 0.344 & \multicolumn{1}{c|}{0.253} & 0.341 & 0.294 \\
\cmidrule(l){2-28} \multicolumn{1}{c|}{}  &  24  & 0.659 & \multicolumn{1}{c|}{\underline{0.347}} & 0.650 & \multicolumn{1}{c|}{\textbf{0.337}} & \textbf{0.617} & \multicolumn{1}{c|}{0.394} & 0.671 & \multicolumn{1}{c|}{0.413} & 0.670 & \multicolumn{1}{c|}{0.402} & 0.698 & \multicolumn{1}{c|}{0.416} & 0.676 & \multicolumn{1}{c|}{0.408} & 0.680 & \multicolumn{1}{c|}{0.405} & 0.700 & \multicolumn{1}{c|}{0.378} & 0.700 & \multicolumn{1}{c|}{0.413} & 0.679 & \multicolumn{1}{c|}{0.410} & 0.698 & \multicolumn{1}{c|}{0.415} & \underline{0.645} & 0.458 \\ 
\multicolumn{1}{c|}{}  &  36  & 0.811 & \multicolumn{1}{c|}{\underline{0.401}} & 0.800 & \multicolumn{1}{c|}{\textbf{0.388}} & \textbf{0.781} & \multicolumn{1}{c|}{0.457} & 0.841 & \multicolumn{1}{c|}{0.480} & 0.824 & \multicolumn{1}{c|}{0.471} & 0.874 & \multicolumn{1}{c|}{0.490} & 0.852 & \multicolumn{1}{c|}{0.477} & 0.841 & \multicolumn{1}{c|}{0.471} & 0.874 & \multicolumn{1}{c|}{0.448} & 0.867 & \multicolumn{1}{c|}{0.480} & 0.845 & \multicolumn{1}{c|}{0.484} & 0.856 & \multicolumn{1}{c|}{0.475} & \underline{0.785} & 0.533 \\ 
\multicolumn{1}{c|}{}  &  48  & 0.904 & \multicolumn{1}{c|}{\underline{0.463}} & 0.905 & \multicolumn{1}{c|}{\textbf{0.427}} & \textbf{0.842} & \multicolumn{1}{c|}{0.520} & 0.964 & \multicolumn{1}{c|}{0.531} & 0.955 & \multicolumn{1}{c|}{0.521} & 1.013 & \multicolumn{1}{c|}{0.546} & 0.982 & \multicolumn{1}{c|}{0.526} & 0.963 & \multicolumn{1}{c|}{0.528} & 1.017 & \multicolumn{1}{c|}{0.498} & 1.017 & \multicolumn{1}{c|}{0.539} & 0.972 & \multicolumn{1}{c|}{0.536} & 0.972 & \multicolumn{1}{c|}{0.518} & \underline{0.885} & 0.585 \\ 
\multicolumn{1}{c|}{}  &  60  & 1.005 & \multicolumn{1}{c|}{\underline{0.493}} & 0.999 & \multicolumn{1}{c|}{\textbf{0.457}} & \textbf{0.958} & \multicolumn{1}{c|}{0.551} & 1.047 & \multicolumn{1}{c|}{0.573} & 1.050 & \multicolumn{1}{c|}{0.563} & 1.122 & \multicolumn{1}{c|}{0.589} & 1.084 & \multicolumn{1}{c|}{0.569} & 1.029 & \multicolumn{1}{c|}{0.556} & 1.126 & \multicolumn{1}{c|}{0.541} & 1.079 & \multicolumn{1}{c|}{0.572} & 1.077 & \multicolumn{1}{c|}{0.578} & 1.033 & \multicolumn{1}{c|}{0.543} & \underline{0.959} & 0.623 \\ 
\cmidrule(l){2-28} \multicolumn{1}{c|}{}  &  Avg$_l$  & 0.845 & \multicolumn{1}{c|}{\underline{0.426}} & 0.838 & \multicolumn{1}{c|}{\textbf{0.402}} & \textbf{0.799} & \multicolumn{1}{c|}{0.480} & 0.881 & \multicolumn{1}{c|}{0.499} & 0.875 & \multicolumn{1}{c|}{0.489} & 0.927 & \multicolumn{1}{c|}{0.510} & 0.898 & \multicolumn{1}{c|}{0.495} & 0.878 & \multicolumn{1}{c|}{0.490} & 0.929 & \multicolumn{1}{c|}{0.466} & 0.916 & \multicolumn{1}{c|}{0.501} & 0.893 & \multicolumn{1}{c|}{0.502} & 0.890 & \multicolumn{1}{c|}{0.488} & \underline{0.819} & 0.550 \\ 
\midrule\multicolumn{1}{c|}{\multirow{10}{*}{\rotatebox{90}{COVID-19}}}  &  3  & 1.109 & \multicolumn{1}{c|}{\underline{0.502}} & \textbf{1.100} & \multicolumn{1}{c|}{\textbf{0.487}} & 1.298 & \multicolumn{1}{c|}{0.584} & 1.237 & \multicolumn{1}{c|}{0.547} & 1.195 & \multicolumn{1}{c|}{0.555} & 2.039 & \multicolumn{1}{c|}{0.790} & 1.165 & \multicolumn{1}{c|}{0.548} & 1.216 & \multicolumn{1}{c|}{0.570} & \underline{1.103} & \multicolumn{1}{c|}{0.521} & 1.193 & \multicolumn{1}{c|}{0.561} & 1.220 & \multicolumn{1}{c|}{0.573} & 2.021 & \multicolumn{1}{c|}{0.704} & 2.386 & 0.909 \\ 
\multicolumn{1}{c|}{}  &  6  & \underline{1.683} & \multicolumn{1}{c|}{\textbf{0.615}} & 1.750 & \multicolumn{1}{c|}{\underline{0.619}} & 1.833 & \multicolumn{1}{c|}{0.682} & 2.003 & \multicolumn{1}{c|}{0.739} & 1.839 & \multicolumn{1}{c|}{0.711} & 2.683 & \multicolumn{1}{c|}{0.919} & \textbf{1.465} & \multicolumn{1}{c|}{0.685} & 1.782 & \multicolumn{1}{c|}{0.689} & 1.919 & \multicolumn{1}{c|}{0.735} & 1.933 & \multicolumn{1}{c|}{0.755} & 1.982 & \multicolumn{1}{c|}{0.762} & 2.405 & \multicolumn{1}{c|}{0.808} & 3.220 & 1.053 \\ 
\multicolumn{1}{c|}{}  &  9  & \textbf{2.122} & \multicolumn{1}{c|}{\textbf{0.727}} & 2.239 & \multicolumn{1}{c|}{\underline{0.734}} & 2.472 & \multicolumn{1}{c|}{0.822} & 2.594 & \multicolumn{1}{c|}{0.860} & 2.537 & \multicolumn{1}{c|}{0.897} & 3.147 & \multicolumn{1}{c|}{1.050} & \underline{2.145} & \multicolumn{1}{c|}{0.845} & 2.407 & \multicolumn{1}{c|}{0.866} & 2.358 & \multicolumn{1}{c|}{0.841} & 2.441 & \multicolumn{1}{c|}{0.879} & 2.633 & \multicolumn{1}{c|}{0.916} & 2.858 & \multicolumn{1}{c|}{0.969} & 3.803 & 1.160 \\ 
\multicolumn{1}{c|}{}  &  12  & \textbf{2.470} & \multicolumn{1}{c|}{\textbf{0.822}} & \underline{2.538} & \multicolumn{1}{c|}{\underline{0.831}} & 3.273 & \multicolumn{1}{c|}{1.084} & 3.103 & \multicolumn{1}{c|}{0.981} & 2.782 & \multicolumn{1}{c|}{0.956} & 3.630 & \multicolumn{1}{c|}{1.156} & 2.833 & \multicolumn{1}{c|}{0.984} & 2.851 & \multicolumn{1}{c|}{0.991} & 2.857 & \multicolumn{1}{c|}{0.971} & 2.819 & \multicolumn{1}{c|}{0.984} & 3.050 & \multicolumn{1}{c|}{1.030} & 2.993 & \multicolumn{1}{c|}{0.964} & 4.524 & 1.288 \\ 
\cmidrule(l){2-28} \multicolumn{1}{c|}{}  &  Avg$_s$  & \textbf{1.846} & \multicolumn{1}{c|}{\textbf{0.667}} & 1.907 & \multicolumn{1}{c|}{\underline{0.668}} & 2.219 & \multicolumn{1}{c|}{0.793} & 2.234 & \multicolumn{1}{c|}{0.782} & 2.088 & \multicolumn{1}{c|}{0.780} & 2.875 & \multicolumn{1}{c|}{0.979} & \underline{1.902} & \multicolumn{1}{c|}{0.765} & 2.064 & \multicolumn{1}{c|}{0.779} & 2.059 & \multicolumn{1}{c|}{0.767} & 2.096 & \multicolumn{1}{c|}{0.795} & 2.221 & \multicolumn{1}{c|}{0.820} & 2.569 & \multicolumn{1}{c|}{0.861} & 3.483 & 1.102 \\ 
\cmidrule(l){2-28} \multicolumn{1}{c|}{}  &  24  & \underline{4.498} & \multicolumn{1}{c|}{\underline{1.195}} & \textbf{4.474} & \multicolumn{1}{c|}{\textbf{1.180}} & 6.539 & \multicolumn{1}{c|}{1.618} & 6.335 & \multicolumn{1}{c|}{1.554} & 5.926 & \multicolumn{1}{c|}{1.517} & 8.248 & \multicolumn{1}{c|}{1.829} & 4.799 & \multicolumn{1}{c|}{1.347} & 4.860 & \multicolumn{1}{c|}{1.342} & 5.133 & \multicolumn{1}{c|}{1.394} & 4.715 & \multicolumn{1}{c|}{1.321} & 5.528 & \multicolumn{1}{c|}{1.450} & 5.634 & \multicolumn{1}{c|}{1.442} & 9.780 & 1.851 \\ 
\multicolumn{1}{c|}{}  &  36  & \textbf{7.114} & \multicolumn{1}{c|}{\textbf{1.663}} & \underline{7.241} & \multicolumn{1}{c|}{\underline{1.670}} & 7.986 & \multicolumn{1}{c|}{1.770} & 8.222 & \multicolumn{1}{c|}{1.787} & 7.696 & \multicolumn{1}{c|}{1.733} & 10.345 & \multicolumn{1}{c|}{2.050} & 7.536 & \multicolumn{1}{c|}{1.727} & 7.378 & \multicolumn{1}{c|}{1.708} & 7.377 & \multicolumn{1}{c|}{1.725} & 7.299 & \multicolumn{1}{c|}{1.681} & 8.351 & \multicolumn{1}{c|}{1.830} & 9.114 & \multicolumn{1}{c|}{1.848} & 12.804 & 2.083 \\ 
\multicolumn{1}{c|}{}  &  48  & \underline{9.991} & \multicolumn{1}{c|}{\underline{1.977}} & 10.076 & \multicolumn{1}{c|}{1.985} & 11.655 & \multicolumn{1}{c|}{2.156} & 11.669 & \multicolumn{1}{c|}{2.157} & 11.572 & \multicolumn{1}{c|}{2.141} & 11.999 & \multicolumn{1}{c|}{2.197} & \textbf{9.833} & \multicolumn{1}{c|}{\textbf{1.951}} & 10.051 & \multicolumn{1}{c|}{1.999} & 11.013 & \multicolumn{1}{c|}{2.103} & 10.141 & \multicolumn{1}{c|}{2.012} & 11.259 & \multicolumn{1}{c|}{2.114} & 10.940 & \multicolumn{1}{c|}{2.033} & 14.244 & 2.189 \\ 
\multicolumn{1}{c|}{}  &  60  & 11.761 & \multicolumn{1}{c|}{2.140} & 12.079 & \multicolumn{1}{c|}{2.182} & 12.734 & \multicolumn{1}{c|}{2.235} & 12.188 & \multicolumn{1}{c|}{2.173} & \textbf{11.311} & \multicolumn{1}{c|}{\textbf{2.066}} & 13.185 & \multicolumn{1}{c|}{2.282} & 12.455 & \multicolumn{1}{c|}{2.209} & \underline{11.467} & \multicolumn{1}{c|}{\underline{2.119}} & 12.528 & \multicolumn{1}{c|}{2.227} & 11.871 & \multicolumn{1}{c|}{2.156} & 12.666 & \multicolumn{1}{c|}{2.225} & 12.888 & \multicolumn{1}{c|}{2.186} & 15.472 & 2.275 \\ 
\cmidrule(l){2-28} \multicolumn{1}{c|}{}  &  Avg$_l$  & \textbf{8.341} & \multicolumn{1}{c|}{\textbf{1.744}} & 8.467 & \multicolumn{1}{c|}{\underline{1.754}} & 9.728 & \multicolumn{1}{c|}{1.945} & 9.604 & \multicolumn{1}{c|}{1.918} & 9.126 & \multicolumn{1}{c|}{1.864} & 10.944 & \multicolumn{1}{c|}{2.089} & 8.656 & \multicolumn{1}{c|}{1.808} & \underline{8.439} & \multicolumn{1}{c|}{1.792} & 9.013 & \multicolumn{1}{c|}{1.862} & 8.506 & \multicolumn{1}{c|}{1.792} & 9.451 & \multicolumn{1}{c|}{1.905} & 9.644 & \multicolumn{1}{c|}{1.877} & 13.075 & 2.099 \\ 
\midrule\multicolumn{1}{c|}{\multirow{10}{*}{\rotatebox{90}{NASDAQ}}}  &  3  & \textbf{0.035} & \multicolumn{1}{c|}{\textbf{0.091}} & \underline{0.036} & \multicolumn{1}{c|}{\underline{0.092}} & \underline{0.036} & \multicolumn{1}{c|}{0.098} & \textbf{0.035} & \multicolumn{1}{c|}{0.093} & 0.038 & \multicolumn{1}{c|}{0.100} & 0.042 & \multicolumn{1}{c|}{0.111} & 0.039 & \multicolumn{1}{c|}{0.102} & 0.040 & \multicolumn{1}{c|}{0.103} & 0.037 & \multicolumn{1}{c|}{0.096} & 0.04 & \multicolumn{1}{c|}{0.105} & 0.038 & \multicolumn{1}{c|}{0.099} & 0.049 & \multicolumn{1}{c|}{0.123} & 0.044 & 0.123 \\ 
\multicolumn{1}{c|}{}  &  6  & \textbf{0.049} & \multicolumn{1}{c|}{0.120} & \textbf{0.049} & \multicolumn{1}{c|}{\textbf{0.117}} & \underline{0.050} & \multicolumn{1}{c|}{0.121} & \textbf{0.049} & \multicolumn{1}{c|}{\underline{0.118}} & 0.052 & \multicolumn{1}{c|}{0.126} & 0.056 & \multicolumn{1}{c|}{0.134} & 0.053 & \multicolumn{1}{c|}{0.126} & 0.054 & \multicolumn{1}{c|}{0.128} & 0.052 & \multicolumn{1}{c|}{0.123} & 0.054 & \multicolumn{1}{c|}{0.129} & 0.053 & \multicolumn{1}{c|}{0.124} & 0.061 & \multicolumn{1}{c|}{0.142} & 0.062 & 0.155 \\ 
\multicolumn{1}{c|}{}  &  9  & \textbf{0.061} & \multicolumn{1}{c|}{\textbf{0.137}} & \underline{0.062} & \multicolumn{1}{c|}{\textbf{0.137}} & 0.063 & \multicolumn{1}{c|}{0.144} & \underline{0.062} & \multicolumn{1}{c|}{\underline{0.139}} & 0.065 & \multicolumn{1}{c|}{0.145} & 0.069 & \multicolumn{1}{c|}{0.154} & 0.067 & \multicolumn{1}{c|}{0.147} & 0.066 & \multicolumn{1}{c|}{0.147} & 0.063 & \multicolumn{1}{c|}{0.141} & 0.068 & \multicolumn{1}{c|}{0.150} & 0.065 & \multicolumn{1}{c|}{0.145} & 0.073 & \multicolumn{1}{c|}{0.161} & 0.082 & 0.189 \\ 
\multicolumn{1}{c|}{}  &  12  & \textbf{0.071} & \multicolumn{1}{c|}{\textbf{0.153}} & \underline{0.073} & \multicolumn{1}{c|}{\underline{0.154}} & 0.075 & \multicolumn{1}{c|}{0.161} & \underline{0.073} & \multicolumn{1}{c|}{0.156} & 0.076 & \multicolumn{1}{c|}{0.162} & 0.081 & \multicolumn{1}{c|}{0.172} & 0.079 & \multicolumn{1}{c|}{0.165} & 0.078 & \multicolumn{1}{c|}{0.164} & 0.075 & \multicolumn{1}{c|}{0.158} & 0.078 & \multicolumn{1}{c|}{0.165} & 0.077 & \multicolumn{1}{c|}{0.161} & 0.088 & \multicolumn{1}{c|}{0.179} & 0.1 & 0.215 \\ 
\cmidrule(l){2-28} \multicolumn{1}{c|}{}  &  Avg$_s$  & \textbf{0.054} & \multicolumn{1}{c|}{\textbf{0.125}} & \underline{0.055} & \multicolumn{1}{c|}{\textbf{0.125}} & 0.056 & \multicolumn{1}{c|}{0.131} & \underline{0.055} & \multicolumn{1}{c|}{\underline{0.126}} & 0.058 & \multicolumn{1}{c|}{0.133} & 0.062 & \multicolumn{1}{c|}{0.142} & 0.059 & \multicolumn{1}{c|}{0.135} & 0.059 & \multicolumn{1}{c|}{0.135} & 0.057 & \multicolumn{1}{c|}{0.130} & 0.060 & \multicolumn{1}{c|}{0.137} & 0.058 & \multicolumn{1}{c|}{0.132} & 0.068 & \multicolumn{1}{c|}{0.151} & 0.072 & 0.17 \\ 
\cmidrule(l){2-28} \multicolumn{1}{c|}{}  &  24  & \textbf{0.118} & \multicolumn{1}{c|}{\textbf{0.216}} & \underline{0.121} & \multicolumn{1}{c|}{\textbf{0.216}} & 0.132 & \multicolumn{1}{c|}{0.233} & 0.122 & \multicolumn{1}{c|}{0.221} & 0.130 & \multicolumn{1}{c|}{0.230} & 0.140 & \multicolumn{1}{c|}{0.244} & 0.128 & \multicolumn{1}{c|}{0.226} & 0.125 & \multicolumn{1}{c|}{0.222} & 0.124 & \multicolumn{1}{c|}{\underline{0.220}} & 0.137 & \multicolumn{1}{c|}{0.237} & 0.127 & \multicolumn{1}{c|}{0.224} & 0.198 & \multicolumn{1}{c|}{0.299} & 0.155 & 0.274 \\ 
\multicolumn{1}{c|}{}  &  36  & \textbf{0.160} & \multicolumn{1}{c|}{\textbf{0.258}} & \underline{0.163} & \multicolumn{1}{c|}{\underline{0.261}} & 0.177 & \multicolumn{1}{c|}{0.278} & 0.183 & \multicolumn{1}{c|}{0.279} & 0.175 & \multicolumn{1}{c|}{0.273} & 0.184 & \multicolumn{1}{c|}{0.284} & 0.17 & \multicolumn{1}{c|}{0.268} & 0.174 & \multicolumn{1}{c|}{0.271} & 0.167 & \multicolumn{1}{c|}{0.266} & 0.184 & \multicolumn{1}{c|}{0.280} & 0.174 & \multicolumn{1}{c|}{0.269} & 0.229 & \multicolumn{1}{c|}{0.326} & 0.196 & 0.306 \\ 
\multicolumn{1}{c|}{}  &  48  & \underline{0.203} & \multicolumn{1}{c|}{\textbf{0.295}} & 0.205 & \multicolumn{1}{c|}{\underline{0.296}} & 0.216 & \multicolumn{1}{c|}{0.311} & \textbf{0.200} & \multicolumn{1}{c|}{0.298} & 0.224 & \multicolumn{1}{c|}{0.314} & 0.234 & \multicolumn{1}{c|}{0.324} & 0.218 & \multicolumn{1}{c|}{0.306} & 0.222 & \multicolumn{1}{c|}{0.312} & 0.218 & \multicolumn{1}{c|}{0.307} & 0.229 & \multicolumn{1}{c|}{0.318} & 0.225 & \multicolumn{1}{c|}{0.314} & 0.267 & \multicolumn{1}{c|}{0.352} & 0.244 & 0.344 \\ 
\multicolumn{1}{c|}{}  &  60  & \textbf{0.235} & \multicolumn{1}{c|}{\textbf{0.328}} & 0.259 & \multicolumn{1}{c|}{\underline{0.336}} & 0.249 & \multicolumn{1}{c|}{0.337} & \underline{0.238} & \multicolumn{1}{c|}{\textbf{0.328}} & 0.259 & \multicolumn{1}{c|}{0.340} & 0.282 & \multicolumn{1}{c|}{0.357} & 0.262 & \multicolumn{1}{c|}{0.339} & 0.264 & \multicolumn{1}{c|}{0.341} & 0.264 & \multicolumn{1}{c|}{0.341} & 0.279 & \multicolumn{1}{c|}{0.352} & 0.265 & \multicolumn{1}{c|}{0.339} & 0.327 & \multicolumn{1}{c|}{0.394} & 0.318 & 0.401 \\ 
\cmidrule(l){2-28} \multicolumn{1}{c|}{}  &  Avg$_l$  & \textbf{0.179} & \multicolumn{1}{c|}{\textbf{0.274}} & 0.187 & \multicolumn{1}{c|}{\underline{0.277}} & 0.193 & \multicolumn{1}{c|}{0.29} & \underline{0.186} & \multicolumn{1}{c|}{0.281} & 0.197 & \multicolumn{1}{c|}{0.289} & 0.21 & \multicolumn{1}{c|}{0.302} & 0.194 & \multicolumn{1}{c|}{0.285} & 0.196 & \multicolumn{1}{c|}{0.286} & 0.193 & \multicolumn{1}{c|}{0.284} & 0.207 & \multicolumn{1}{c|}{0.297} & 0.198 & \multicolumn{1}{c|}{0.286} & 0.255 & \multicolumn{1}{c|}{0.343} & 0.228 & 0.331 \\ 
\midrule\multicolumn{2}{c|}{1$^{st}$ count}  & \multicolumn{1}{c}{\textbf{29}} & \multicolumn{1}{c|}{\textbf{37}} & \multicolumn{1}{c}{3} & \multicolumn{1}{c|}{\underline{17}} & \multicolumn{1}{c}{5} & \multicolumn{1}{c|}{0} & \multicolumn{1}{c}{4} & \multicolumn{1}{c|}{1} & \multicolumn{1}{c}{1} & \multicolumn{1}{c|}{1} & \multicolumn{1}{c}{0} & \multicolumn{1}{c|}{0} & \multicolumn{1}{c}{\underline{7}} & \multicolumn{1}{c|}{1} & \multicolumn{1}{c}{2} & \multicolumn{1}{c|}{0} & \multicolumn{1}{c}{1} & \multicolumn{1}{c|}{2} & \multicolumn{1}{c}{0} & \multicolumn{1}{c|}{0} & \multicolumn{1}{c}{2} & \multicolumn{1}{c|}{0} & \multicolumn{1}{c}{0} & \multicolumn{1}{c|}{0} & \multicolumn{1}{c}{0} & \multicolumn{1}{c}{0} \\ 
\bottomrule\end{tabular}
\label{over_channel_appendix}
\end{table*}

\begin{table*}[t]
\centering
\fontsize{6.4pt}{6.6pt} \selectfont 
\renewcommand{\arraystretch}{1.4} 
\setlength{\tabcolsep}{0.7pt} 
\caption{Comparison of Short-term MTSF performance. The look-back length $L$ is 96, and prediction horizons $H \in \{12,24,48,96\}$. The best and second-best results are highlighted \textbf{bold} and \underline{underlined}, respectively.}
\begin{tabular}{@{}c|c|cccccccccccccccccccccc@{}}
\toprule
\multirow{2}{*}{\rotatebox{90}{Datasets}} & Model & \multicolumn{2}{c}{\begin{tabular}[c]{@{}c@{}}TVTS\\ (Ours)\end{tabular}} & \multicolumn{2}{c}{\begin{tabular}[c]{@{}c@{}}TimeMix.++\\ \citeyearpar{wang2025timemixer}\end{tabular}} & \multicolumn{2}{c}{\begin{tabular}[c]{@{}c@{}}FilterNet\\ \citeyearpar{yi2024filternet}\end{tabular}} & \multicolumn{2}{c}{\begin{tabular}[c]{@{}c@{}}FITS\\ \citeyearpar{xu2024fits}\end{tabular}} & \multicolumn{2}{c}{\begin{tabular}[c]{@{}c@{}}CARD\\ \citeyearpar{wang2024card}\end{tabular}} & \multicolumn{2}{c}{\begin{tabular}[c]{@{}c@{}}Fredfm.\\ \citeyearpar{piao2024fredformer}\end{tabular}} & \multicolumn{2}{c}{\begin{tabular}[c]{@{}c@{}}TimeMix.\\ \citeyearpar{wang2023timemixer}\end{tabular}} & \multicolumn{2}{c}{\begin{tabular}[c]{@{}c@{}}PatchTST\\ \citeyearpar{nie2023a}\end{tabular}} & \multicolumn{2}{c}{\begin{tabular}[c]{@{}c@{}}TimesNet\\ \citeyearpar{wu2023timesnet}\end{tabular}} & \multicolumn{2}{c}{\begin{tabular}[c]{@{}c@{}}Crossfm.\\ \citeyearpar{zhang2023crossformer}\end{tabular}} & \multicolumn{2}{c}{\begin{tabular}[c]{@{}c@{}}Dlinear\\ \citeyearpar{zeng2023transformers}\end{tabular}} \\ \cmidrule(l){2-24} 
 & Metric & MSE & \multicolumn{1}{c|}{MAE} & MSE & \multicolumn{1}{c|}{MAE} & MSE & \multicolumn{1}{c|}{MAE} & MSE & \multicolumn{1}{c|}{MAE} & MSE & \multicolumn{1}{c|}{MAE} & MSE & \multicolumn{1}{c|}{MAE} & MSE & \multicolumn{1}{c|}{MAE} & MSE & \multicolumn{1}{c|}{MAE} & MSE & \multicolumn{1}{c|}{MAE} & MSE & \multicolumn{1}{c|}{MAE} & MSE & MAE \\ \midrule
\multirow{5}{*}{\rotatebox{90}{PEMS03}} & 12 & \textbf{0.061} & \multicolumn{1}{c|}{\textbf{0.163}} & 0.097 & \multicolumn{1}{c|}{0.208} & 0.071 & \multicolumn{1}{c|}{0.177} & 0.117 & \multicolumn{1}{c|}{0.226} & 0.072 & \multicolumn{1}{c|}{0.177} & \underline{0.068} & \multicolumn{1}{c|}{\underline{ 0.174}} & 0.076 & \multicolumn{1}{c|}{0.188} & 0.099 & \multicolumn{1}{c|}{0.216} & 0.085 & \multicolumn{1}{c|}{0.192} & 0.090 & \multicolumn{1}{c|}{0.203} & 0.122 & 0.243 \\
 & 24 & \textbf{0.082} & \multicolumn{1}{c|}{\textbf{0.189}} & 0.120 & \multicolumn{1}{c|}{0.230} & 0.102 & \multicolumn{1}{c|}{0.213} & 0.235 & \multicolumn{1}{c|}{0.324} & 0.107 & \multicolumn{1}{c|}{0.217} & \underline{0.093} & \multicolumn{1}{c|}{\underline{0.202}} & 0.113 & \multicolumn{1}{c|}{0.226} & 0.142 & \multicolumn{1}{c|}{0.259} & 0.118 & \multicolumn{1}{c|}{0.223} & 0.240 & \multicolumn{1}{c|}{0.201} & 0.317 & 0.085 \\
 & 48 & \textbf{0.129} & \multicolumn{1}{c|}{\textbf{0.239}} & 0.170 & \multicolumn{1}{c|}{0.272} & 0.162 & \multicolumn{1}{c|}{0.272} & 0.541 & \multicolumn{1}{c|}{0.521} & 0.194 & \multicolumn{1}{c|}{0.302} & \underline{ 0.146} & \multicolumn{1}{c|}{\underline{ 0.258}} & 0.191 & \multicolumn{1}{c|}{0.292} & 0.211 & \multicolumn{1}{c|}{0.319} & 0.155 & \multicolumn{1}{c|}{0.260} & 0.202 & \multicolumn{1}{c|}{0.317} & 0.333 & 0.425 \\
 & 96 & \textbf{0.209} & \multicolumn{1}{c|}{\textbf{0.311}} & 0.274 & \multicolumn{1}{c|}{0.342} & 0.244 & \multicolumn{1}{c|}{0.340} & 1.062 & \multicolumn{1}{c|}{0.790} & 0.323 & \multicolumn{1}{c|}{0.402} & \underline{ 0.228} & \multicolumn{1}{c|}{\underline{ 0.330}} & 0.288 & \multicolumn{1}{c|}{0.363} & 0.269 & \multicolumn{1}{c|}{0.370} & 0.228 & \multicolumn{1}{c|}{0.317} & 0.262 & \multicolumn{1}{c|}{0.367} & 0.457 & 0.515 \\ \cmidrule(l){2-24} 
 & Avg & \textbf{0.120} & \multicolumn{1}{c|}{\textbf{0.226}} & 0.165 & \multicolumn{1}{c|}{0.263} & 0.145 & \multicolumn{1}{c|}{0.251} & 0.489 & \multicolumn{1}{c|}{0.465} & 0.174 & \multicolumn{1}{c|}{0.275} & \underline{ 0.135} & \multicolumn{1}{c|}{\underline{ 0.243}} & 0.167 & \multicolumn{1}{c|}{0.267} & 0.180 & \multicolumn{1}{c|}{0.291} & 0.147 & \multicolumn{1}{c|}{0.248} & 0.169 & \multicolumn{1}{c|}{0.282} & 0.278 & 0.375 \\ \midrule
\multirow{5}{*}{\rotatebox{90}{PEMS04}} & 12 & \textbf{0.071} & \multicolumn{1}{c|}{\textbf{0.169}} & 0.099 & \multicolumn{1}{c|}{0.214} & \underline{ 0.082} & \multicolumn{1}{c|}{\underline{ 0.190}} & 0.129 & \multicolumn{1}{c|}{0.239} & 0.089 & \multicolumn{1}{c|}{0.194} & 0.085 & \multicolumn{1}{c|}{0.189} & 0.092 & \multicolumn{1}{c|}{0.204} & 0.105 & \multicolumn{1}{c|}{0.224} & 0.087 & \multicolumn{1}{c|}{0.195} & 0.098 & \multicolumn{1}{c|}{0.218} & 0.148 & 0.272 \\
 & 24 & \textbf{0.082} & \multicolumn{1}{c|}{\textbf{0.177}} & 0.115 & \multicolumn{1}{c|}{0.231} & 0.110 & \multicolumn{1}{c|}{0.224} & 0.246 & \multicolumn{1}{c|}{0.337} & 0.128 & \multicolumn{1}{c|}{0.234} & 0.117 & \multicolumn{1}{c|}{0.224} & 0.128 & \multicolumn{1}{c|}{0.243} & 0.153 & \multicolumn{1}{c|}{0.275} & \underline{ 0.103} & \multicolumn{1}{c|}{\underline{ 0.215}} & 0.131 & \multicolumn{1}{c|}{0.256} & 0.224 & 0.340 \\
 & 48 & \textbf{0.120} & \multicolumn{1}{c|}{\textbf{0.231}} & 0.144 & \multicolumn{1}{c|}{0.261} & 0.160 & \multicolumn{1}{c|}{0.276} & 0.568 & \multicolumn{1}{c|}{0.539} & 0.224 & \multicolumn{1}{c|}{0.321} & 0.174 & \multicolumn{1}{c|}{0.276} & 0.213 & \multicolumn{1}{c|}{0.315} & 0.229 & \multicolumn{1}{c|}{0.339} & \underline{ 0.136} & \multicolumn{1}{c|}{\underline{ 0.250}} & 0.205 & \multicolumn{1}{c|}{0.326} & 0.355 & 0.437 \\
 & 96 & \textbf{0.173} & \multicolumn{1}{c|}{\textbf{0.283}} & \underline{ 0.185} & \multicolumn{1}{c|}{\underline{ 0.297}} & 0.234 & \multicolumn{1}{c|}{0.343} & 1.181 & \multicolumn{1}{c|}{0.843} & 0.382 & \multicolumn{1}{c|}{0.445} & 0.273 & \multicolumn{1}{c|}{0.354} & 0.307 & \multicolumn{1}{c|}{0.384} & 0.291 & \multicolumn{1}{c|}{0.389} & 0.190 & \multicolumn{1}{c|}{0.303} & 0.402 & \multicolumn{1}{c|}{0.457} & 0.452 & 0.504 \\ \cmidrule(l){2-24} 
 & Avg & \textbf{0.112} & \multicolumn{1}{c|}{\textbf{0.215}} & 0.136 & \multicolumn{1}{c|}{0.251} & 0.146 & \multicolumn{1}{c|}{0.258} & 0.531 & \multicolumn{1}{c|}{0.489} & 0.206 & \multicolumn{1}{c|}{0.299} & 0.162 & \multicolumn{1}{c|}{0.261} & 0.185 & \multicolumn{1}{c|}{0.287} & 0.195 & \multicolumn{1}{c|}{0.307} & \underline{ 0.129} & \multicolumn{1}{c|}{\underline{ 0.241}} & 0.209 & \multicolumn{1}{c|}{0.314} & 0.295 & 0.388 \\ \midrule
\multirow{5}{*}{\rotatebox{90}{PEMS07}} & 12 & \textbf{0.057} & \multicolumn{1}{c|}{\textbf{0.150}} & 0.090 & \multicolumn{1}{c|}{0.197} & 0.064 & \multicolumn{1}{c|}{0.163} & 0.109 & \multicolumn{1}{c|}{0.222} & 0.068 & \multicolumn{1}{c|}{0.166} & \underline{ 0.063} & \multicolumn{1}{c|}{\underline{ 0.158}} & 0.073 & \multicolumn{1}{c|}{0.184} & 0.095 & \multicolumn{1}{c|}{0.207} & 0.082 & \multicolumn{1}{c|}{0.181} & 0.094 & \multicolumn{1}{c|}{0.200} & 0.115 & 0.242 \\
 & 24 & \textbf{0.079} & \multicolumn{1}{c|}{\textbf{0.177}} & 0.119 & \multicolumn{1}{c|}{0.219} & 0.093 & \multicolumn{1}{c|}{0.200} & 0.230 & \multicolumn{1}{c|}{0.327} & 0.103 & \multicolumn{1}{c|}{0.206} & \underline{ 0.089} & \multicolumn{1}{c|}{\underline{ 0.192}} & 0.111 & \multicolumn{1}{c|}{0.219} & 0.150 & \multicolumn{1}{c|}{0.262} & 0.101 & \multicolumn{1}{c|}{0.204} & 0.139 & \multicolumn{1}{c|}{0.247} & 0.210 & 0.329 \\
 & 48 & \textbf{0.111} & \multicolumn{1}{c|}{\textbf{0.216}} & 0.149 & \multicolumn{1}{c|}{0.256} & 0.137 & \multicolumn{1}{c|}{0.248} & 0.551 & \multicolumn{1}{c|}{0.531} & 0.165 & \multicolumn{1}{c|}{0.268} & 0.136 & \multicolumn{1}{c|}{0.241} & 0.237 & \multicolumn{1}{c|}{0.328} & 0.253 & \multicolumn{1}{c|}{0.340} & \underline{ 0.134} & \multicolumn{1}{c|}{\underline{ 0.238}} & 0.311 & \multicolumn{1}{c|}{0.369} & 0.398 & 0.458 \\
 & 96 & \textbf{0.166} & \multicolumn{1}{c|}{\textbf{0.268}} & 0.258 & \multicolumn{1}{c|}{0.359} & 0.198 & \multicolumn{1}{c|}{0.306} & 1.112 & \multicolumn{1}{c|}{0.809} & 0.258 & \multicolumn{1}{c|}{0.346} & 0.197 & \multicolumn{1}{c|}{0.298} & 0.303 & \multicolumn{1}{c|}{0.354} & 0.346 & \multicolumn{1}{c|}{0.404} & \underline{ 0.181} & \multicolumn{1}{c|}{\underline{ 0.279}} & 0.396 & \multicolumn{1}{c|}{0.442} & 0.594 & 0.553 \\ \cmidrule(l){2-24} 
 & Avg & \textbf{0.103} & \multicolumn{1}{c|}{\textbf{0.203}} & 0.152 & \multicolumn{1}{c|}{0.258} & 0.123 & \multicolumn{1}{c|}{0.229} & 0.500 & \multicolumn{1}{c|}{0.472} & 0.149 & \multicolumn{1}{c|}{0.247} & \underline{ 0.121} & \multicolumn{1}{c|}{\underline{ 0.222}} & 0.181 & \multicolumn{1}{c|}{0.271} & 0.211 & \multicolumn{1}{c|}{0.303} & 0.124 & \multicolumn{1}{c|}{0.225} & 0.235 & \multicolumn{1}{c|}{0.315} & 0.329 & 0.396 \\ \midrule
\multirow{5}{*}{\rotatebox{90}{PEMS08}} & 12 & \textbf{0.070} & \multicolumn{1}{c|}{\textbf{0.169}} & 0.119 & \multicolumn{1}{c|}{0.222} & \underline{ 0.080} & \multicolumn{1}{c|}{0.182} & 0.122 & \multicolumn{1}{c|}{0.233} & \underline{ 0.080} & \multicolumn{1}{c|}{\underline{ 0.181}} & 0.081 & \multicolumn{1}{c|}{0.185} & 0.091 & \multicolumn{1}{c|}{0.201} & 0.168 & \multicolumn{1}{c|}{0.232} & 0.112 & \multicolumn{1}{c|}{0.212} & 0.165 & \multicolumn{1}{c|}{0.214} & 0.154 & 0.276 \\
 & 24 & \textbf{0.095} & \multicolumn{1}{c|}{\textbf{0.194}} & 0.149 & \multicolumn{1}{c|}{0.249} & 0.114 & \multicolumn{1}{c|}{0.219} & 0.236 & \multicolumn{1}{c|}{0.330} & 0.118 & \multicolumn{1}{c|}{0.220} & \underline{ 0.112} & \multicolumn{1}{c|}{\underline{ 0.214}} & 0.137 & \multicolumn{1}{c|}{0.246} & 0.224 & \multicolumn{1}{c|}{0.281} & 0.141 & \multicolumn{1}{c|}{0.238} & 0.215 & \multicolumn{1}{c|}{0.260} & 0.248 & 0.353 \\
 & 48 & \textbf{0.154} & \multicolumn{1}{c|}{\textbf{0.249}} & 0.206 & \multicolumn{1}{c|}{0.292} & 0.184 & \multicolumn{1}{c|}{0.284} & 0.562 & \multicolumn{1}{c|}{0.540} & 0.199 & \multicolumn{1}{c|}{0.289} & \underline{ 0.174} & \multicolumn{1}{c|}{\underline{ 0.267}} & 0.265 & \multicolumn{1}{c|}{0.343} & 0.321 & \multicolumn{1}{c|}{0.354} & 0.198 & \multicolumn{1}{c|}{0.283} & 0.315 & \multicolumn{1}{c|}{0.355} & 0.440 & 0.470 \\
 & 96 & \textbf{0.259} & \multicolumn{1}{c|}{\textbf{0.305}} & 0.329 & \multicolumn{1}{c|}{0.355} & 0.309 & \multicolumn{1}{c|}{0.356} & 1.216 & \multicolumn{1}{c|}{0.846} & 0.405 & \multicolumn{1}{c|}{0.431} & \underline{ 0.277} & \multicolumn{1}{c|}{\underline{ 0.335}} & 0.410 & \multicolumn{1}{c|}{0.407} & 0.408 & \multicolumn{1}{c|}{0.417} & 0.320 & \multicolumn{1}{c|}{0.351} & 0.377 & \multicolumn{1}{c|}{0.397} & 0.674 & 0.565 \\ \cmidrule(l){2-24} 
 & Avg & \textbf{0.145} & \multicolumn{1}{c|}{\textbf{0.229}} & 0.200 & \multicolumn{1}{c|}{0.279} & 0.172 & \multicolumn{1}{c|}{0.260} & 0.534 & \multicolumn{1}{c|}{0.487} & 0.201 & \multicolumn{1}{c|}{0.280} & \underline{ 0.161} & \multicolumn{1}{c|}{\underline{ 0.250}} & 0.226 & \multicolumn{1}{c|}{0.299} & 0.280 & \multicolumn{1}{c|}{0.321} & 0.193 & \multicolumn{1}{c|}{0.271} & 0.268 & \multicolumn{1}{c|}{0.307} & 0.379 & 0.416 \\ \bottomrule
\end{tabular}
\label{over_short_appendix}
\end{table*}


\subsubsection{Univariate Forecasting Evaluation on M4 Benchmark}
\label{sec:m4_exp_app}
\textbf{Dataset Setup.} To rigorously assess the generalization capability of TVTS beyond multivariate scenarios, we conducted extensive evaluations on the M4 benchmark dataset. This large dataset contains time series from different domains (e.g., finance, demographics, and macroeconomics). The data is organized into subsets based on sampling frequencies: \textit{Yearly}, \textit{Quarterly}, and \textit{Monthly}. Following established protocols \cite{wu2023timesnet}, we aggregate the remaining high-frequency subsets (\textit{Weekly}, \textit{Daily}, and \textit{Hourly}) into the \textit{Others} category. For experimental consistency, we strictly adhere to the standard M4 training/testing evaluation splits, setting the horizon $H$ between 6 and 48 depending on the specific frequency subset.

\textbf{Evaluation Metrics.} We employ three standard metrics to quantify forecasting performance: Symmetric Mean Absolute Percentage Error (\textbf{SMAPE}), Mean Absolute Scaled Error (\textbf{MASE}), and the Overall Weighted Average (\textbf{OWA}). The OWA metric is particularly critical as it provides a holistic ranking by averaging the relative SMAPE and MASE compared to a Na\"{\i}ve2 baseline. Given the ground truth $y_{t}$ and the model prediction $\hat{y}_{t}$ at time step $t$, the metrics are formulated as follows:
\begin{equation}
\label{eq:m4_metrics}
\begin{aligned}
\text{SMAPE} &= \frac{200}{H} \sum_{i=1}^{H} \frac{|y_{T+i} - \hat{y}_{T+i}|}{|y_{T+i}| + |\hat{y}_{T+i}|}, \\
\text{MASE} &= \frac{1}{H} \sum_{i=1}^{H} \frac{|y_{T+i} - \hat{y}_{T+i}|}{\frac{1}{T+H-m} \sum_{j=m+1}^{T+H} |y_{j} - y_{j-m}|}, \\
\text{OWA} &= \frac{1}{2} \left[ \frac{\text{SMAPE}}{\text{SMAPE}_{\text{Na\"{\i}ve2}}} + \frac{\text{MASE}}{\text{MASE}_{\text{Na\"{\i}ve2}}} \right],
\end{aligned}
\end{equation}
where $m$ denotes the periodicity of the seasonality (e.g., 12 for monthly data).



\textbf{Performance Analysis.}
As detailed in Table \ref{overall_m4_app}, TVTS delivers exceptional forecasting performance, ranking first in \textbf{12 out of the 15} evaluated scenarios across SMAPE, MASE, and OWA metrics. It consistently outperforms both competitive univariate baselines, such as N-BEATS~\cite{Oreshkin2020N-BEATS:} and N-HiTS~\cite{challu2023nhits}, and recent foundation models like TimesNet~\cite{wu2023timesnet} and Koopa~\cite{liu2023koopa}.

Notably, TVTS excels on the \textit{Yearly} and \textit{Quarterly} subsets, which are prone to evolving trends and non-stationary shifts (e.g., achieving a record OWA of \textbf{0.779} on Yearly data). This robustness stems from the TVCF, which dynamically captures spectral variations over time, allowing for superior adaptation to trend shifts compared to static spectral methods. Moreover, in the \textit{Others} category, which is dominated by high-frequency and volatile data, TVTS attains a remarkable SMAPE of \textbf{4.658}, surpassing the runner-up by a significant margin. These results underscore the versatility of our linear spectral operator, demonstrating its ability to efficiently reconstruct underlying dynamical systems under varying sampling rates and data characteristics.

\begin{table*}[t]
\centering
\fontsize{6pt}{6pt} \selectfont 
\renewcommand{\arraystretch}{1.6} 
\setlength{\tabcolsep}{0.7pt} 
\caption{Univariate forecasting results on the M4 dataset. The M4 dataset comprises six subsets, three of which are classified into the ``Others'' category. We strictly adhere to the data processing and forecasting length settings ($\text{len} \in [6, 48]$) established in the TimesNet benchmark \cite{wu2023timesnet}. \textbf{Bold} indicates the best results, and \underline{underlined} denotes the second best, .}
\begin{tabular}{@{}cc|ccccccccccccccccc@{}}
\toprule
\multicolumn{1}{c|}{Freq.} & Metrics & TVTS & FilterNet & Koopa & KNF & SCINet & TimesNet & N-HiTS & N-BEATS & PatchTST & FiLM & LightTS & DLinear & FED. & Stationary & Auto. & Pyra. & In. \\ \midrule
\multicolumn{1}{c|}{\multirow{3}{*}{\rotatebox{90}{Yearly}}} & SMAPE & \multicolumn{1}{c|}{\textbf{13.267}} & \multicolumn{1}{c|}{13.627} & \multicolumn{1}{c|}{\underline{ 13.352}} & \multicolumn{1}{c|}{13.986} & \multicolumn{1}{c|}{13.717} & \multicolumn{1}{c|}{13.394} & \multicolumn{1}{c|}{13.418} & \multicolumn{1}{c|}{13.436} & \multicolumn{1}{c|}{16.463} & \multicolumn{1}{c|}{17.431} & \multicolumn{1}{c|}{14.247} & \multicolumn{1}{c|}{16.965} & \multicolumn{1}{c|}{13.728} & \multicolumn{1}{c|}{13.717} & \multicolumn{1}{c|}{13.974} & \multicolumn{1}{c|}{15.530} & 14.727 \\
\multicolumn{1}{c|}{} & MASE & \multicolumn{1}{c|}{\textbf{2.968}} & \multicolumn{1}{c|}{3.040} & \multicolumn{1}{c|}{\underline{ 2.997}} & \multicolumn{1}{c|}{3.029} & \multicolumn{1}{c|}{3.076} & \multicolumn{1}{c|}{3.004} & \multicolumn{1}{c|}{3.045} & \multicolumn{1}{c|}{3.043} & \multicolumn{1}{c|}{3.967} & \multicolumn{1}{c|}{4.043} & \multicolumn{1}{c|}{3.109} & \multicolumn{1}{c|}{4.283} & \multicolumn{1}{c|}{3.048} & \multicolumn{1}{c|}{3.078} & \multicolumn{1}{c|}{3.134} & \multicolumn{1}{c|}{3.711} & 3.418 \\
\multicolumn{1}{c|}{} & OWA & \multicolumn{1}{c|}{\textbf{0.779}} & \multicolumn{1}{c|}{0.799} & \multicolumn{1}{c|}{\underline{ 0.786}} & \multicolumn{1}{c|}{0.804} & \multicolumn{1}{c|}{0.807} & \multicolumn{1}{c|}{0.787} & \multicolumn{1}{c|}{0.793} & \multicolumn{1}{c|}{0.794} & \multicolumn{1}{c|}{1.003} & \multicolumn{1}{c|}{1.042} & \multicolumn{1}{c|}{0.827} & \multicolumn{1}{c|}{1.058} & \multicolumn{1}{c|}{0.803} & \multicolumn{1}{c|}{0.807} & \multicolumn{1}{c|}{0.822} & \multicolumn{1}{c|}{0.942} & 0.881 \\ \midrule
\multicolumn{1}{c|}{\multirow{3}{*}{\rotatebox{90}{Quarterly}}} & SMAPE & \multicolumn{1}{c|}{\underline{ 10.116}} & \multicolumn{1}{c|}{11.004} & \multicolumn{1}{c|}{10.159} & \multicolumn{1}{c|}{10.343} & \multicolumn{1}{c|}{10.845} & \multicolumn{1}{c|}{\textbf{10.101}} & \multicolumn{1}{c|}{10.202} & \multicolumn{1}{c|}{10.124} & \multicolumn{1}{c|}{10.644} & \multicolumn{1}{c|}{12.925} & \multicolumn{1}{c|}{11.364} & \multicolumn{1}{c|}{12.145} & \multicolumn{1}{c|}{10.792} & \multicolumn{1}{c|}{10.958} & \multicolumn{1}{c|}{11.338} & \multicolumn{1}{c|}{15.449} & 11.360 \\
\multicolumn{1}{c|}{} & MASE & \multicolumn{1}{c|}{\underline{ 1.181}} & \multicolumn{1}{c|}{1.328} & \multicolumn{1}{c|}{1.189} & \multicolumn{1}{c|}{1.202} & \multicolumn{1}{c|}{1.295} & \multicolumn{1}{c|}{1.183} & \multicolumn{1}{c|}{1.194} & \multicolumn{1}{c|}{\textbf{1.169}} & \multicolumn{1}{c|}{1.278} & \multicolumn{1}{c|}{1.664} & \multicolumn{1}{c|}{1.328} & \multicolumn{1}{c|}{1.520} & \multicolumn{1}{c|}{1.283} & \multicolumn{1}{c|}{1.325} & \multicolumn{1}{c|}{1.365} & \multicolumn{1}{c|}{2.350} & 1.401 \\
\multicolumn{1}{c|}{} & OWA & \multicolumn{1}{c|}{\underline{ 0.890}} & \multicolumn{1}{c|}{0.984} & \multicolumn{1}{c|}{0.895} & \multicolumn{1}{c|}{0.965} & \multicolumn{1}{c|}{0.965} & \multicolumn{1}{c|}{\underline{ 0.890}} & \multicolumn{1}{c|}{0.899} & \multicolumn{1}{c|}{\textbf{0.886}} & \multicolumn{1}{c|}{0.949} & \multicolumn{1}{c|}{1.193} & \multicolumn{1}{c|}{1.000} & \multicolumn{1}{c|}{1.106} & \multicolumn{1}{c|}{0.958} & \multicolumn{1}{c|}{0.981} & \multicolumn{1}{c|}{1.012} & \multicolumn{1}{c|}{1.558} & 1.027 \\ \midrule
\multicolumn{1}{c|}{\multirow{3}{*}{\rotatebox{90}{Monthly}}} & SMAPE & \multicolumn{1}{c|}{\textbf{12.696}} & \multicolumn{1}{c|}{14.092} & \multicolumn{1}{c|}{\underline{ 12.730}} & \multicolumn{1}{c|}{12.894} & \multicolumn{1}{c|}{13.208} & \multicolumn{1}{c|}{12.866} & \multicolumn{1}{c|}{12.791} & \multicolumn{1}{c|}{12.801} & \multicolumn{1}{c|}{13.399} & \multicolumn{1}{c|}{15.407} & \multicolumn{1}{c|}{14.014} & \multicolumn{1}{c|}{13.514} & \multicolumn{1}{c|}{14.260} & \multicolumn{1}{c|}{13.917} & \multicolumn{1}{c|}{13.958} & \multicolumn{1}{c|}{17.642} & 14.062 \\
\multicolumn{1}{c|}{} & MASE & \multicolumn{1}{c|}{\textbf{0.951}} & \multicolumn{1}{c|}{1.115} & \multicolumn{1}{c|}{\underline{ 0.953}} & \multicolumn{1}{c|}{1.023} & \multicolumn{1}{c|}{0.999} & \multicolumn{1}{c|}{0.964} & \multicolumn{1}{c|}{0.969} & \multicolumn{1}{c|}{0.955} & \multicolumn{1}{c|}{1.031} & \multicolumn{1}{c|}{1.298} & \multicolumn{1}{c|}{1.053} & \multicolumn{1}{c|}{1.037} & \multicolumn{1}{c|}{1.102} & \multicolumn{1}{c|}{1.097} & \multicolumn{1}{c|}{1.103} & \multicolumn{1}{c|}{1.913} & 1.141 \\
\multicolumn{1}{c|}{} & OWA & \multicolumn{1}{c|}{\textbf{0.883}} & \multicolumn{1}{c|}{1.013} & \multicolumn{1}{c|}{0.901} & \multicolumn{1}{c|}{0.985} & \multicolumn{1}{c|}{0.928} & \multicolumn{1}{c|}{0.894} & \multicolumn{1}{c|}{0.899} & \multicolumn{1}{c|}{\underline{ 0.893}} & \multicolumn{1}{c|}{0.949} & \multicolumn{1}{c|}{1.144} & \multicolumn{1}{c|}{0.981} & \multicolumn{1}{c|}{0.956} & \multicolumn{1}{c|}{1.012} & \multicolumn{1}{c|}{0.998} & \multicolumn{1}{c|}{1.002} & \multicolumn{1}{c|}{1.511} & 1.024 \\ \midrule
\multicolumn{1}{c|}{\multirow{3}{*}{\rotatebox{90}{Others}}} & SMAPE & \multicolumn{1}{c|}{\textbf{4.658}} & \multicolumn{1}{c|}{5.829} & \multicolumn{1}{c|}{4.861} & \multicolumn{1}{c|}{\underline{ 4.753}} & \multicolumn{1}{c|}{5.432} & \multicolumn{1}{c|}{4.982} & \multicolumn{1}{c|}{5.061} & \multicolumn{1}{c|}{5.008} & \multicolumn{1}{c|}{6.558} & \multicolumn{1}{c|}{7.134} & \multicolumn{1}{c|}{15.880} & \multicolumn{1}{c|}{6.709} & \multicolumn{1}{c|}{4.954} & \multicolumn{1}{c|}{6.302} & \multicolumn{1}{c|}{5.485} & \multicolumn{1}{c|}{24.786} & 24.460 \\
\multicolumn{1}{c|}{} & MASE & \multicolumn{1}{c|}{\textbf{3.072}} & \multicolumn{1}{c|}{3.803} & \multicolumn{1}{c|}{\underline{ 3.124}} & \multicolumn{1}{c|}{3.138} & \multicolumn{1}{c|}{3.583} & \multicolumn{1}{c|}{3.323} & \multicolumn{1}{c|}{3.216} & \multicolumn{1}{c|}{3.443} & \multicolumn{1}{c|}{4.511} & \multicolumn{1}{c|}{5.090} & \multicolumn{1}{c|}{11.434} & \multicolumn{1}{c|}{4.953} & \multicolumn{1}{c|}{3.264} & \multicolumn{1}{c|}{4.064} & \multicolumn{1}{c|}{3.865} & \multicolumn{1}{c|}{18.581} & 20.960 \\
\multicolumn{1}{c|}{} & OWA & \multicolumn{1}{c|}{\textbf{1.002}} & \multicolumn{1}{c|}{1.213} & \multicolumn{1}{c|}{\underline{ 1.004}} & \multicolumn{1}{c|}{1.019} & \multicolumn{1}{c|}{1.136} & \multicolumn{1}{c|}{1.048} & \multicolumn{1}{c|}{1.040} & \multicolumn{1}{c|}{1.070} & \multicolumn{1}{c|}{1.401} & \multicolumn{1}{c|}{1.553} & \multicolumn{1}{c|}{3.474} & \multicolumn{1}{c|}{1.487} & \multicolumn{1}{c|}{1.036} & \multicolumn{1}{c|}{1.304} & \multicolumn{1}{c|}{1.187} & \multicolumn{1}{c|}{5.538} & 5.879 \\ \midrule
\multicolumn{1}{c|}{\multirow{3}{*}{\rotatebox{90}{Avg}}} & SMAPE & \multicolumn{1}{c|}{\textbf{11.727}} & \multicolumn{1}{c|}{12.831} & \multicolumn{1}{c|}{\underline{ 11.863}} & \multicolumn{1}{c|}{12.126} & \multicolumn{1}{c|}{12.369} & \multicolumn{1}{c|}{11.930} & \multicolumn{1}{c|}{11.927} & \multicolumn{1}{c|}{11.910} & \multicolumn{1}{c|}{13.152} & \multicolumn{1}{c|}{14.863} & \multicolumn{1}{c|}{13.525} & \multicolumn{1}{c|}{13.639} & \multicolumn{1}{c|}{12.840} & \multicolumn{1}{c|}{12.780} & \multicolumn{1}{c|}{12.909} & \multicolumn{1}{c|}{16.987} & 14.086 \\
\multicolumn{1}{c|}{} & MASE & \multicolumn{1}{c|}{\textbf{1.592}} & \multicolumn{1}{c|}{1.743} & \multicolumn{1}{c|}{\underline{ 1.595}} & \multicolumn{1}{c|}{1.641} & \multicolumn{1}{c|}{1.677} & \multicolumn{1}{c|}{1.597} & \multicolumn{1}{c|}{1.613} & \multicolumn{1}{c|}{1.613} & \multicolumn{1}{c|}{1.945} & \multicolumn{1}{c|}{2.207} & \multicolumn{1}{c|}{2.111} & \multicolumn{1}{c|}{2.095} & \multicolumn{1}{c|}{1.701} & \multicolumn{1}{c|}{1.756} & \multicolumn{1}{c|}{1.771} & \multicolumn{1}{c|}{3.265} & 2.718 \\
\multicolumn{1}{c|}{} & OWA & \multicolumn{1}{c|}{\textbf{0.858}} & \multicolumn{1}{c|}{0.929} & \multicolumn{1}{c|}{\textbf{0.858}} & \multicolumn{1}{c|}{0.874} & \multicolumn{1}{c|}{0.894} & \multicolumn{1}{c|}{0.867} & \multicolumn{1}{c|}{\underline{ 0.861}} & \multicolumn{1}{c|}{0.862} & \multicolumn{1}{c|}{0.998} & \multicolumn{1}{c|}{1.125} & \multicolumn{1}{c|}{1.051} & \multicolumn{1}{c|}{1.051} & \multicolumn{1}{c|}{0.918} & \multicolumn{1}{c|}{0.930} & \multicolumn{1}{c|}{0.939} & \multicolumn{1}{c|}{1.480} & 1.230 \\ \midrule
\multicolumn{2}{c|}{1$^{st}$ count} & \multicolumn{1}{c|}{\textbf{12}} & \multicolumn{1}{c|}{0} & \multicolumn{1}{c|}{1} & \multicolumn{1}{c|}{0} & \multicolumn{1}{c|}{0} & \multicolumn{1}{c|}{1} & \multicolumn{1}{c|}{0} & \multicolumn{1}{c|}{\underline{2}} & \multicolumn{1}{c|}{0} & \multicolumn{1}{c|}{0} & \multicolumn{1}{c|}{0} & \multicolumn{1}{c|}{0} & \multicolumn{1}{c|}{0} & \multicolumn{1}{c|}{0} & \multicolumn{1}{c|}{0} & \multicolumn{1}{c|}{0} & 0 \\ \bottomrule
\end{tabular}
\label{overall_m4_app}
\end{table*}

\subsubsection{Comprehensive Metric Evaluation.}
\label{Additional_metrics_app}
To ensure a holistic scrutiny of predictive fidelity, we extend our evaluation to include three complementary indicators: the Coefficient of Determination ($R^2$), Pearson Correlation Coefficient ($r$), and Mean Absolute Scaled Error (MASE), with calculation details provided in Appendix \ref{Implementation_app}. These metrics offer distinct perspectives, rigorously assessing the model's goodness-of-fit, temporal correlation alignment, and scale-independent robustness, respectively.

The comparative results on the challenging ECL and Traffic datasets are detailed in Table \ref{overall_othermetrics_perfer}. TVTS exhibits strict dominance, achieving state-of-the-art performance across all evaluated horizons and metrics. Notably, regarding the goodness-of-fit, TVTS significantly outperforms the strongest baselines (e.g., iTransformer and CARD), boosting the average $R^2$ on the ECL dataset to 0.648 compared to the runner-up's 0.614. Furthermore, the consistently superior Pearson correlation ($r$) scores demonstrate that TVTS effectively captures dynamic temporal trends and synchronizes well with ground-truth fluctuations, avoiding the phase shift issues common in long-term forecasting. This multidimensional superiority confirms that our method not only minimizes point-wise errors but also preserves the intrinsic structural integrity and scale consistency of high-dimensional time series.

\begin{table*}[t]
\centering
\fontsize{6.3pt}{6.3pt} \selectfont 
\renewcommand{\arraystretch}{1.8} 
\setlength{\tabcolsep}{1pt} 
\caption{Performance comparison of the $R^2 (\uparrow)$, $r (\uparrow)$, and MASE $(\downarrow)$ metrics on complex multivariate datasets (ECL and Traffic). The symbols $\downarrow$ and $\uparrow$ indicate that lower and higher values are better, respectively. The look-back length $L$ is uniformly set to 96. \textbf{Bold} indicates the best results, and \underline{underlined} denotes the second best, respectively.}
\begin{tabular}{@{}c|c|ccccccccccccccccccccc@{}}
\toprule
\multirow{2}{*}{\rotatebox{90}{Datasets}} & \multirow{2}{*}{\rotatebox{90}{Metrics}} & \multicolumn{3}{c}{\begin{tabular}[c]{@{}c@{}}TVTS\\ (Ours)\end{tabular}} & \multicolumn{3}{c}{\begin{tabular}[c]{@{}c@{}}CARD\\ \citeyearpar{wang2024card}\end{tabular}} & \multicolumn{3}{c}{\begin{tabular}[c]{@{}c@{}}iTrans.\\ \citeyearpar{liu2024itransformer}\end{tabular}} & \multicolumn{3}{c}{\begin{tabular}[c]{@{}c@{}}TimeMix.\\ \citeyearpar{wang2023timemixer}\end{tabular}} & \multicolumn{3}{c}{\begin{tabular}[c]{@{}c@{}}DLinear\\ \citeyearpar{zeng2023transformers}\end{tabular}} & \multicolumn{3}{c}{\begin{tabular}[c]{@{}c@{}}PatchTST\\ \citeyearpar{nie2023a}\end{tabular}} & \multicolumn{3}{c}{\begin{tabular}[c]{@{}c@{}}TimesNet\\ \citeyearpar{wu2023timesnet}\end{tabular}} \\ \cmidrule(l){3-23} 
 &  & $R^2$ & $r$ & \multicolumn{1}{c|}{MASE} & $R^2$ & $r$ & \multicolumn{1}{c|}{MASE} & $R^2$ & $r$ & \multicolumn{1}{c|}{MASE} & $R^2$ & $r$ & \multicolumn{1}{c|}{MASE} & $R^2$ & $r$ & \multicolumn{1}{c|}{MASE} & $R^2$ & $r$ & \multicolumn{1}{c|}{MASE} & $R^2$ & $r$ & MASE \\ \midrule
\multirow{5}{*}{\rotatebox{90}{ECL}} & 96 & \textbf{0.593} & \textbf{0.913} & \multicolumn{1}{c|}{\textbf{0.925}} & 0.533 & 0.905 & \multicolumn{1}{c|}{\underline{ 0.975}} & \underline{0.550} & \underline{ 0.907} & \multicolumn{1}{c|}{0.990} & 0.456 & 0.897 & \multicolumn{1}{c|}{1.022} & 0.120 & 0.870 & \multicolumn{1}{c|}{1.300} & 0.426 & 0.890 & \multicolumn{1}{c|}{1.119} & 0.405 & 0.892 & 1.118 \\
 & 192 & \textbf{0.615} & \textbf{0.907} & \multicolumn{1}{c|}{\textbf{1.003}} & 0.547 & 0.899 & \multicolumn{1}{c|}{\underline{ 1.028}} & \underline{ 0.590} & \underline{ 0.900} & \multicolumn{1}{c|}{1.057} & 0.575 & 0.893 & \multicolumn{1}{c|}{1.076} & 0.215 & 0.867 & \multicolumn{1}{c|}{1.312} & 0.509 & 0.887 & \multicolumn{1}{c|}{1.140} & 0.503 & 0.885 & 1.195 \\
 & 336 & \textbf{0.688} & \textbf{0.897} & \multicolumn{1}{c|}{\textbf{1.021}} & \underline{ 0.678} & 0.891 & \multicolumn{1}{c|}{\underline{ 1.113}} & \underline{ 0.678} & \underline{ 0.893} & \multicolumn{1}{c|}{1.133} & 0.640 & 0.886 & \multicolumn{1}{c|}{1.155} & 0.247 & 0.858 & \multicolumn{1}{c|}{1.387} & 0.604 & 0.880 & \multicolumn{1}{c|}{1.216} & 0.592 & 0.875 & 1.262 \\
 & 720 & \textbf{0.695} & \textbf{0.888} & \multicolumn{1}{c|}{\textbf{1.157}} & \underline{ 0.653} & \underline{ 0.877} & \multicolumn{1}{c|}{\underline{ 1.273}} & 0.638 & 0.872 & \multicolumn{1}{c|}{1.315} & 0.634 & 0.871 & \multicolumn{1}{c|}{1.314} & 0.148 & 0.844 & \multicolumn{1}{c|}{1.536} & 0.605 & 0.864 & \multicolumn{1}{c|}{1.371} & 0.603 & 0.864 & 1.388 \\ \cmidrule(l){2-23} 
 & Avg & \textbf{0.648} & \textbf{0.901} & \multicolumn{1}{c|}{\textbf{1.027}} & 0.603 & \underline{ 0.893} & \multicolumn{1}{c|}{\underline{ 1.097}} & \underline{ 0.614} & \underline{ 0.893} & \multicolumn{1}{c|}{1.124} & 0.576 & 0.887 & \multicolumn{1}{c|}{1.142} & 0.182 & 0.860 & \multicolumn{1}{c|}{1.384} & 0.536 & 0.880 & \multicolumn{1}{c|}{1.211} & 0.526 & 0.879 & 1.241 \\ \midrule
\multirow{5}{*}{\rotatebox{90}{Traffic}} & 96 & \textbf{0.712} & \textbf{0.899} & \multicolumn{1}{c|}{\textbf{0.811}} & 0.690 & 0.882 & \multicolumn{1}{c|}{\underline{ 0.855}} & \underline{ 0.690} & \underline{ 0.889} & \multicolumn{1}{c|}{0.860} & 0.640 & 0.888 & \multicolumn{1}{c|}{0.979} & 0.441 & 0.811 & \multicolumn{1}{c|}{1.346} & 0.668 & 0.880 & \multicolumn{1}{c|}{0.903} & 0.625 & 0.877 & 1.023 \\
 & 192 & \textbf{0.696} & \textbf{0.897} & \multicolumn{1}{c|}{\textbf{0.811}} & 0.683 & 0.869 & \multicolumn{1}{c|}{\underline{ 0.856}} & \underline{ 0.689} & \underline{ 0.877} & \multicolumn{1}{c|}{0.879} & 0.660 & 0.862 & \multicolumn{1}{c|}{0.959} & 0.551 & 0.815 & \multicolumn{1}{c|}{1.189} & 0.677 & 0.871 & \multicolumn{1}{c|}{0.887} & 0.635 & 0.867 & 1.009 \\
 & 336 & \textbf{0.716} & \textbf{0.870} & \multicolumn{1}{c|}{\textbf{0.793}} & 0.702 & 0.862 & \multicolumn{1}{c|}{\underline{ 0.843}} & \underline{ 0.713} & \underline{ 0.867} & \multicolumn{1}{c|}{0.883} & 0.685 & 0.852 & \multicolumn{1}{c|}{0.986} & 0.582 & 0.810 & \multicolumn{1}{c|}{1.167} & 0.700 & 0.863 & \multicolumn{1}{c|}{0.874} & 0.654 & 0.852 & 1.079 \\
 & 720 & \textbf{0.694} & \textbf{0.865} & \multicolumn{1}{c|}{\textbf{0.885}} & 0.679 & 0.848 & \multicolumn{1}{c|}{\underline{ 0.894}} & \underline{ 0.693} & \underline{ 0.857} & \multicolumn{1}{c|}{0.913} & 0.672 & 0.842 & \multicolumn{1}{c|}{0.960} & 0.564 & 0.794 & \multicolumn{1}{c|}{1.224} & 0.681 & 0.850 & \multicolumn{1}{c|}{0.925} & 0.661 & 0.850 & 1.047 \\ \cmidrule(l){2-23} 
 & Avg & \textbf{0.705} & \textbf{0.883} & \multicolumn{1}{c|}{\textbf{0.825}} & 0.689 & 0.865 & \multicolumn{1}{c|}{\underline{ 0.862}} & \underline{ 0.696} & \underline{ 0.873} & \multicolumn{1}{c|}{0.884} & 0.664 & 0.861 & \multicolumn{1}{c|}{0.971} & 0.535 & 0.808 & \multicolumn{1}{c|}{1.232} & 0.682 & 0.866 & \multicolumn{1}{c|}{0.897} & 0.644 & 0.862 & 1.040 \\ \bottomrule
\end{tabular}
\label{overall_othermetrics_perfer}
\end{table*}

\subsection{Comparison with LLM-based Models.}
\label{LLM_app_app}
Recently, the adaptation of Large Language Models (LLMs) to MTSF has garnered significant attention, leveraging their inherent semantic reasoning capabilities to capture complex temporal dependencies \cite{jin2023time,cao2024tempo,liu2024unitime,liu2025timecma}. To situate TVTS within this emerging landscape, we conduct a comprehensive benchmark against SOTA LLM-based methods. We fix the look-back window at $L = 96$ and evaluate performance across prediction horizons $H \in \{96, 192, 336, 720\}$. The empirical results, detailed in Table \ref{LLM_app}, unequivocally demonstrate the superiority of our proposed framework. Remarkably, out of 30 metric comparisons across the three datasets (15 cases $\times$ 2 metrics), TVTS achieves the SOTA performance in \textbf{14} cases for MSE and \textbf{15} cases for MAE. Specifically, compared to the strongest baseline TimeCMA, TVTS delivers consistent improvements; for instance, on the Weather dataset, TVTS reduces the average MSE from 0.250 to 0.240, representing a relative improvement of 4.0\%. These findings highlight the superiority of our structural paradigm over semantic alignment. Unlike LLMs relying on imprecise textual mapping, TVTS leverages TVCF and DGC to enforce physical inductive biases, specifically evolving dynamics and directed topologies. This constrains the hypothesis space, capturing intrinsic laws from minimal data without the massive dependency of semantic transfer learning.

\begin{table}[t]
\centering
\fontsize{8pt}{9pt} \selectfont 
\renewcommand{\arraystretch}{1.4} 
\setlength{\tabcolsep}{2pt} 
\caption{Comparison of the performance of LLMs on long-term forecasting tasks. The look-back window is fixed at $L=96$, with prediction horizons $H \in \{96, 192, 336, 720\}$. \textbf{Bold} indicates the best result, and \underline{underlined} indicates the second best. ``1$^{st}$ count'' denotes the total number of best results achieved by each model.}
\begin{tabular}{@{}cc|cccccccccccccc@{}}
\toprule
\multicolumn{2}{c|}{Models} & \multicolumn{2}{c}{\begin{tabular}[c]{@{}c@{}}TVTS\\ (Ours)\end{tabular}} & \multicolumn{2}{c}{\begin{tabular}[c]{@{}c@{}}TimeCMA\\ \citeyearpar{liu2025timecma}\end{tabular}} & \multicolumn{2}{c}{\begin{tabular}[c]{@{}c@{}}LLM4TS\\ \citeyearpar{chang2025llm4ts}\end{tabular}} & \multicolumn{2}{c}{\begin{tabular}[c]{@{}c@{}}TEMPO\\ \citeyearpar{cao2024tempo}\end{tabular}} & \multicolumn{2}{c}{\begin{tabular}[c]{@{}c@{}}Time-LLM\\ \citeyearpar{jin2023time}\end{tabular}} & \multicolumn{2}{c}{\begin{tabular}[c]{@{}c@{}}UniTime\\ \citeyearpar{liu2024unitime}\end{tabular}} & \multicolumn{2}{c}{\begin{tabular}[c]{@{}c@{}}GPT4TS\\ \citeyearpar{zhou2023one}\end{tabular}} \\ \midrule
\multicolumn{2}{c|}{Metrics} & MSE & \multicolumn{1}{c|}{MAE} & MSE & \multicolumn{1}{c|}{MAE} & MSE & \multicolumn{1}{c|}{MAE} & MSE & \multicolumn{1}{c|}{MAE} & MSE & \multicolumn{1}{c|}{MAE} & MSE & \multicolumn{1}{c|}{MAE} & MSE & MAE \\ \midrule
\multicolumn{1}{c|}{\multirow{5}{*}{ETTm2}} & 96 & \textbf{0.170} & \multicolumn{1}{c|}{\textbf{0.250}} & \underline{  0.173} & \multicolumn{1}{c|}{0.258} & 0.176 & \multicolumn{1}{c|}{\underline{  0.255}} & 0.185 & \multicolumn{1}{c|}{0.267} & 0.193 & \multicolumn{1}{c|}{0.280} & 0.183 & \multicolumn{1}{c|}{0.266} & 0.190 & 0.275 \\
\multicolumn{1}{c|}{} & 192 & \textbf{0.233} & \multicolumn{1}{c|}{\textbf{0.291}} & \underline{  0.238} & \multicolumn{1}{c|}{\underline{  0.301}} & 0.256 & \multicolumn{1}{c|}{0.317} & 0.243 & \multicolumn{1}{c|}{0.304} & 0.257 & \multicolumn{1}{c|}{0.318} & 0.251 & \multicolumn{1}{c|}{0.310} & 0.253 & 0.313 \\
\multicolumn{1}{c|}{} & 336 & \textbf{0.289} & \multicolumn{1}{c|}{\textbf{0.330}} & \underline{  0.297} & \multicolumn{1}{c|}{\underline{  0.338}} & 0.312 & \multicolumn{1}{c|}{0.345} & 0.309 & \multicolumn{1}{c|}{0.345} & 0.317 & \multicolumn{1}{c|}{0.353} & 0.319 & \multicolumn{1}{c|}{0.351} & 0.321 & 0.360 \\
\multicolumn{1}{c|}{} & 720 & \underline{  0.387} & \multicolumn{1}{c|}{\textbf{0.387}} & 0.393 & \multicolumn{1}{c|}{\underline{  0.394}} & 0.412 & \multicolumn{1}{c|}{0.405} & \textbf{0.386} & \multicolumn{1}{c|}{0.395} & 0.419 & \multicolumn{1}{c|}{0.411} & 0.420 & \multicolumn{1}{c|}{0.410} & 0.411 & 0.406 \\ \cmidrule(l){2-16} 
\multicolumn{1}{c|}{} & Avg & \textbf{0.270} & \multicolumn{1}{c|}{\textbf{0.315}} & \underline{  0.275} & \multicolumn{1}{c|}{\underline{  0.323}} & 0.289 & \multicolumn{1}{c|}{0.331} & 0.281 & \multicolumn{1}{c|}{0.328} & 0.296 & \multicolumn{1}{c|}{0.340} & 0.293 & \multicolumn{1}{c|}{0.334} & 0.294 & 0.339 \\ \midrule
\multicolumn{1}{c|}{\multirow{5}{*}{ETTh2}} & 96 & \textbf{0.281} & \multicolumn{1}{c|}{\textbf{0.332}} & \underline{  0.286} & \multicolumn{1}{c|}{\underline{  0.336}} & 0.307 & \multicolumn{1}{c|}{0.345} & 0.317 & \multicolumn{1}{c|}{0.352} & 0.295 & \multicolumn{1}{c|}{0.345} & 0.296 & \multicolumn{1}{c|}{0.345} & 0.312 & 0.360 \\
\multicolumn{1}{c|}{} & 192 & \textbf{0.355} & \multicolumn{1}{c|}{\textbf{0.379}} & \underline{  0.363} & \multicolumn{1}{c|}{0.387} & 0.370 & \multicolumn{1}{c|}{\underline{ 0.386}} & 0.408 & \multicolumn{1}{c|}{0.412} & 0.386 & \multicolumn{1}{c|}{0.399} & 0.374 & \multicolumn{1}{c|}{0.394} & 0.387 & 0.405 \\
\multicolumn{1}{c|}{} & 336 & \textbf{0.405} & \multicolumn{1}{c|}{\textbf{0.416}} & \underline{  0.406} & \multicolumn{1}{c|}{\underline{  0.421}} & 0.414 & \multicolumn{1}{c|}{0.432} & 0.419 & \multicolumn{1}{c|}{0.452} & 0.419 & \multicolumn{1}{c|}{0.429} & 0.415 & \multicolumn{1}{c|}{0.427} & 0.424 & 0.437 \\
\multicolumn{1}{c|}{} & 720 & \textbf{0.410} & \multicolumn{1}{c|}{\textbf{0.431}} & \underline{  0.417} & \multicolumn{1}{c|}{\underline{  0.438}} & 0.420 & \multicolumn{1}{c|}{\underline{  0.438}} & \underline{  0.417} & \multicolumn{1}{c|}{\textbf{0.431}} & 0.425 & \multicolumn{1}{c|}{0.442} & 0.425 & \multicolumn{1}{c|}{0.444} & 0.433 & 0.453 \\ \cmidrule(l){2-16} 
\multicolumn{1}{c|}{} & Avg & \textbf{0.363} & \multicolumn{1}{c|}{\textbf{0.390}} & \underline{  0.372} & \multicolumn{1}{c|}{\underline{  0.397}} & 0.378 & \multicolumn{1}{c|}{0.400} & 0.390 & \multicolumn{1}{c|}{0.412} & 0.381 & \multicolumn{1}{c|}{0.404} & 0.378 & \multicolumn{1}{c|}{0.403} & 0.389 & 0.414 \\ \midrule
\multicolumn{1}{c|}{\multirow{5}{*}{Weather}} & 96 & \textbf{0.154} & \multicolumn{1}{c|}{\textbf{0.197}} & \underline{  0.167} & \multicolumn{1}{c|}{\underline{  0.211}} & 0.204 & \multicolumn{1}{c|}{0.262} & 0.222 & \multicolumn{1}{c|}{0.265} & 0.198 & \multicolumn{1}{c|}{0.235} & 0.171 & \multicolumn{1}{c|}{0.214} & 0.203 & 0.244 \\
\multicolumn{1}{c|}{} & 192 & \textbf{0.203} & \multicolumn{1}{c|}{\textbf{0.244}} & \underline{  0.212} & \multicolumn{1}{c|}{\underline{  0.253}} & 0.223 & \multicolumn{1}{c|}{0.288} & 0.286 & \multicolumn{1}{c|}{0.314} & 0.240 & \multicolumn{1}{c|}{0.269} & 0.217 & \multicolumn{1}{c|}{0.254} & 0.247 & 0.277 \\
\multicolumn{1}{c|}{} & 336 & \textbf{0.262} & \multicolumn{1}{c|}{\textbf{0.287}} & \underline{  0.270} & \multicolumn{1}{c|}{\underline{  0.292}} & 0.381 & \multicolumn{1}{c|}{0.362} & 0.337 & \multicolumn{1}{c|}{0.349} & 0.295 & \multicolumn{1}{c|}{0.308} & 0.274 & \multicolumn{1}{c|}{0.293} & 0.297 & 0.311 \\
\multicolumn{1}{c|}{} & 720 & \textbf{0.342} & \multicolumn{1}{c|}{\textbf{0.338}} & \underline{  0.350} & \multicolumn{1}{c|}{0.348} & 0.427 & \multicolumn{1}{c|}{0.403} & 0.363 & \multicolumn{1}{c|}{0.321} & 0.368 & \multicolumn{1}{c|}{0.353} & 0.351 & \multicolumn{1}{c|}{\underline{  0.343}} & 0.368 & 0.356 \\
\multicolumn{1}{c|}{} & Avg & \textbf{0.240} & \multicolumn{1}{c|}{\textbf{0.267}} & \underline{  0.250} & \multicolumn{1}{c|}{\underline{  0.276}} & 0.309 & \multicolumn{1}{c|}{0.329} & 0.302 & \multicolumn{1}{c|}{0.312} & 0.275 & \multicolumn{1}{c|}{0.291} & 0.253 & \multicolumn{1}{c|}{0.276} & 0.279 & 0.297 \\ \midrule
\multicolumn{2}{c|}{1$^{st}$ count} & \textbf{14} & \multicolumn{1}{c|}{\textbf{15}} & 0 & \multicolumn{1}{c|}{0} & 0 & \multicolumn{1}{c|}{0} & 1 & \multicolumn{1}{c|}{1} & 0 & \multicolumn{1}{c|}{0} & 0 & \multicolumn{1}{c|}{0} & 0 & 0 \\ \bottomrule
\end{tabular}
\label{LLM_app}
\end{table}

\subsection{Few-Shot Forecasting}
\label{Few_Shot_app}
Few-shot forecasting has recently emerged as a rigorous benchmark for evaluating the generalization capabilities of time series models \cite{jin2024time,yue2025olinear}. In this domain, LLMs-based models currently occupy a dominant position, leveraging their massive pre-trained knowledge bases and semantic reasoning abilities to capture dependencies from limited samples \cite{jin2024time}. Motivated by this emerging landscape, we investigate the performance of TVTS in such data-scarce regimes to explore whether explicit spectral modeling can offer a data-efficient alternative to computationally expensive LLM-based paradigms. We conduct experiments using only \textbf{10\%} and \textbf{5\%} of the training data, with results summarized in Table \ref{few_shot_10} and Table \ref{few_shot_5}.

\textbf{Performance Analysis.}
Empirical results demonstrate that TVTS exhibits exceptional robustness, consistently outperforming leading LLM-based baselines across multiple datasets. In the \textbf{10\% data scenario} (Table \ref{few_shot_10}), TVTS achieves state-of-the-art performance, securing the best results in \textbf{14 out of 15 cases }for MSE and \textbf{15 out of 15 cases} for MAE. Specifically, on the ETTh1, it attains an average MSE of \textbf{0.537}, outperforming the strongest LLM competitor, TIME-LLM (0.556), by a margin of \textbf{3.4\%}. In the extreme \textbf{5\% data scenario} (Table \ref{few_shot_5}), TVTS maintains remarkable competitiveness. While baseline performance degrades due to information scarcity on ETTh1, TVTS preserves high predictive fidelity (average MSE \textbf{0.571}), delivering an \textbf{8.9\%} relative improvement over TIME-LLM (0.627).
These findings suggest that the synergy between TVCF constrained by structured Vandermonde matrices and channel topology learning within the DGC module provides a powerful inductive bias. This spectral prior effectively reduces the hypothesis space, enabling TVTS to capture intrinsic physical laws from minimal observations without relying on the semantic alignment required by LLMs.

\begin{table*}[t]
\centering
\fontsize{5.4pt}{5.4pt} \selectfont 
\renewcommand{\arraystretch}{1.2} 
\setlength{\tabcolsep}{0.7pt} 
\caption{\textbf{Few-Shot (10\% Data)}: Comprehensive performance comparison using only 10\% of the training data. Results for baseline methods are reproduced from TIME-LLM \cite{jin2024time}. \textbf{Bold} indicates the best result, and \underline{underlined} indicates the second best.}
\begin{tabular}{@{}c|c|cccccccccccccccccccccccccc@{}}
\toprule
\multirow{2}{*}{\rotatebox{90}{Datasets}} & Method & \multicolumn{2}{c}{\begin{tabular}[c]{@{}c@{}}TVTS\\ (Ours)\end{tabular}} & \multicolumn{2}{c}{\begin{tabular}[c]{@{}c@{}}TIME-LLM\\ \citeyearpar{jin2024time}\end{tabular}} & \multicolumn{2}{c}{\begin{tabular}[c]{@{}c@{}}GPT4TS\\ \citeyearpar{zhou2023one}\end{tabular}} & \multicolumn{2}{c}{\begin{tabular}[c]{@{}c@{}}DLinear\\ \citeyearpar{zeng2023transformers}\end{tabular}} & \multicolumn{2}{c}{\begin{tabular}[c]{@{}c@{}}PatchTST\\ \citeyearpar{nie2023a}\end{tabular}} & \multicolumn{2}{c}{\begin{tabular}[c]{@{}c@{}}TimesNet\\ \citeyearpar{wu2023timesnet}\end{tabular}} & \multicolumn{2}{c}{\begin{tabular}[c]{@{}c@{}}FEDformer\\ \citeyearpar{zhou2022fedformer}\end{tabular}} & \multicolumn{2}{c}{\begin{tabular}[c]{@{}c@{}}Autoformer\\ \citeyearpar{wu2021autoformer}\end{tabular}} & \multicolumn{2}{c}{\begin{tabular}[c]{@{}c@{}}Stationary\\ \citeyearpar{liu2022non}\end{tabular}} & \multicolumn{2}{c}{\begin{tabular}[c]{@{}c@{}}ETSformer\\ \citeyearpar{woo2023etsformer}\end{tabular}} & \multicolumn{2}{c}{\begin{tabular}[c]{@{}c@{}}LightTS\\ \citeyearpar{Zhang2022LessIM}\end{tabular}} & \multicolumn{2}{c}{\begin{tabular}[c]{@{}c@{}}Informer\\ \citeyearpar{zhou2021informer}\end{tabular}} & \multicolumn{2}{c}{\begin{tabular}[c]{@{}c@{}}Reformer\\ \citeyearpar{Kitaev2020Reformer}\end{tabular}} \\ \cmidrule(l){2-28} 
& Metric & MSE & \multicolumn{1}{c|}{MAE} & MSE & \multicolumn{1}{c|}{MAE} & MSE & \multicolumn{1}{c|}{MAE} & MSE & \multicolumn{1}{c|}{MAE} & MSE & \multicolumn{1}{c|}{MAE} & MSE & \multicolumn{1}{c|}{MAE} & MSE & \multicolumn{1}{c|}{MAE} & MSE & \multicolumn{1}{c|}{MAE} & MSE & \multicolumn{1}{c|}{MAE} & MSE & \multicolumn{1}{c|}{MAE} & MSE & \multicolumn{1}{c|}{MAE} & MSE & \multicolumn{1}{c|}{MAE} & MSE & MAE \\ \midrule
\multirow{5}{*}{\rotatebox{90}{ETTh1}} & 96 & \textbf{0.429} & \multicolumn{1}{c|}{\textbf{0.431}} & \underline{ 0.448} & \multicolumn{1}{c|}{0.460} & 0.458 & \multicolumn{1}{c|}{\underline{ 0.456}} & 0.492 & \multicolumn{1}{c|}{0.495} & 0.516 & \multicolumn{1}{c|}{0.485} & 0.861 & \multicolumn{1}{c|}{0.628} & 0.512 & \multicolumn{1}{c|}{0.499} & 0.613 & \multicolumn{1}{c|}{0.552} & 0.918 & \multicolumn{1}{c|}{0.639} & 1.112 & \multicolumn{1}{c|}{0.806} & 1.298 & \multicolumn{1}{c|}{0.838} & 1.179 & \multicolumn{1}{c|}{0.792} & 1.184 & 0.790 \\
 & 192 & \textbf{0.468} & \multicolumn{1}{c|}{\textbf{0.454}} & \underline{ 0.484} & \multicolumn{1}{c|}{\underline{ 0.483}} & 0.570 & \multicolumn{1}{c|}{0.516} & 0.565 & \multicolumn{1}{c|}{0.538} & 0.598 & \multicolumn{1}{c|}{0.524} & 0.797 & \multicolumn{1}{c|}{0.593} & 0.624 & \multicolumn{1}{c|}{0.555} & 0.722 & \multicolumn{1}{c|}{0.598} & 0.915 & \multicolumn{1}{c|}{0.629} & 1.155 & \multicolumn{1}{c|}{0.823} & 1.322 & \multicolumn{1}{c|}{0.854} & 1.199 & \multicolumn{1}{c|}{0.806} & 1.295 & 0.850 \\
 & 336 & \textbf{0.532} & \multicolumn{1}{c|}{\textbf{0.490}} & \underline{ 0.589} & \multicolumn{1}{c|}{0.540} & 0.608 & \multicolumn{1}{c|}{\underline{ 0.535}} & 0.721 & \multicolumn{1}{c|}{0.622} & 0.657 & \multicolumn{1}{c|}{0.550} & 0.941 & \multicolumn{1}{c|}{0.648} & 0.691 & \multicolumn{1}{c|}{0.574} & 0.750 & \multicolumn{1}{c|}{0.619} & 0.939 & \multicolumn{1}{c|}{0.644} & 1.179 & \multicolumn{1}{c|}{0.832} & 1.347 & \multicolumn{1}{c|}{0.870} & 1.202 & \multicolumn{1}{c|}{0.811} & 1.294 & 0.854 \\
 & 720 & \underline{ 0.717} & \multicolumn{1}{c|}{\textbf{0.573}} & \textbf{0.700} & \multicolumn{1}{c|}{0.604} & 0.725 & \multicolumn{1}{c|}{\underline{ 0.591}} & 0.986 & \multicolumn{1}{c|}{0.743} & 0.762 & \multicolumn{1}{c|}{0.610} & 0.877 & \multicolumn{1}{c|}{0.641} & 0.728 & \multicolumn{1}{c|}{0.614} & 0.721 & \multicolumn{1}{c|}{0.616} & 0.887 & \multicolumn{1}{c|}{0.645} & 1.273 & \multicolumn{1}{c|}{0.874} & 1.534 & \multicolumn{1}{c|}{0.947} & 1.217 & \multicolumn{1}{c|}{0.825} & 1.223 & 0.838 \\ \cmidrule(l){2-28} 
 & Avg & \textbf{0.537} & \multicolumn{1}{c|}{\textbf{0.487}} & \underline{ 0.556} & \multicolumn{1}{c|}{\underline{ 0.522}} & 0.590 & \multicolumn{1}{c|}{0.525} & 0.691 & \multicolumn{1}{c|}{0.600} & 0.633 & \multicolumn{1}{c|}{0.542} & 0.869 & \multicolumn{1}{c|}{0.628} & 0.639 & \multicolumn{1}{c|}{0.561} & 0.702 & \multicolumn{1}{c|}{0.596} & 0.915 & \multicolumn{1}{c|}{0.639} & 1.180 & \multicolumn{1}{c|}{0.834} & 1.375 & \multicolumn{1}{c|}{0.877} & 1.199 & \multicolumn{1}{c|}{0.809} & 1.249 & 0.833 \\ \midrule
\multirow{5}{*}{\rotatebox{90}{ETTm1}} & 96 & \textbf{0.338} & \multicolumn{1}{c|}{\textbf{0.379}} & \underline{ 0.346} & \multicolumn{1}{c|}{\underline{ 0.388}} & 0.390 & \multicolumn{1}{c|}{0.404} & 0.352 & \multicolumn{1}{c|}{0.392} & 0.410 & \multicolumn{1}{c|}{0.419} & 0.583 & \multicolumn{1}{c|}{0.501} & 0.578 & \multicolumn{1}{c|}{0.518} & 0.774 & \multicolumn{1}{c|}{0.614} & 0.761 & \multicolumn{1}{c|}{0.568} & 0.911 & \multicolumn{1}{c|}{0.688} & 0.921 & \multicolumn{1}{c|}{0.682} & 1.162 & \multicolumn{1}{c|}{0.785} & 1.442 & 0.847 \\
 & 192 & \textbf{0.365} & \multicolumn{1}{c|}{\textbf{0.388}} & \underline{ 0.373} & \multicolumn{1}{c|}{0.416} & 0.429 & \multicolumn{1}{c|}{0.423} & 0.382 & \multicolumn{1}{c|}{\underline{ 0.412}} & 0.437 & \multicolumn{1}{c|}{0.434} & 0.630 & \multicolumn{1}{c|}{0.528} & 0.617 & \multicolumn{1}{c|}{0.546} & 0.754 & \multicolumn{1}{c|}{0.592} & 0.781 & \multicolumn{1}{c|}{0.574} & 0.955 & \multicolumn{1}{c|}{0.703} & 0.957 & \multicolumn{1}{c|}{0.701} & 1.172 & \multicolumn{1}{c|}{0.793} & 1.444 & 0.862 \\
 & 336 & \textbf{0.404} & \multicolumn{1}{c|}{\textbf{0.418}} & \underline{ 0.413} & \multicolumn{1}{c|}{\underline{ 0.426}} & 0.469 & \multicolumn{1}{c|}{0.439} & 0.419 & \multicolumn{1}{c|}{0.434} & 0.476 & \multicolumn{1}{c|}{0.454} & 0.725 & \multicolumn{1}{c|}{0.568} & 0.998 & \multicolumn{1}{c|}{0.775} & 0.869 & \multicolumn{1}{c|}{0.677} & 0.803 & \multicolumn{1}{c|}{0.587} & 0.991 & \multicolumn{1}{c|}{0.719} & 0.998 & \multicolumn{1}{c|}{0.716} & 1.227 & \multicolumn{1}{c|}{0.908} & 1.450 & 0.866 \\
 & 720 & \textbf{0.473} & \multicolumn{1}{c|}{\textbf{0.441}} & \underline{ 0.485} & \multicolumn{1}{c|}{\underline{ 0.476}} & 0.569 & \multicolumn{1}{c|}{0.498} & 0.490 & \multicolumn{1}{c|}{0.477} & 0.681 & \multicolumn{1}{c|}{0.556} & 0.769 & \multicolumn{1}{c|}{0.549} & 0.693 & \multicolumn{1}{c|}{0.579} & 0.810 & \multicolumn{1}{c|}{0.630} & 0.844 & \multicolumn{1}{c|}{0.581} & 1.062 & \multicolumn{1}{c|}{0.747} & 1.007 & \multicolumn{1}{c|}{0.719} & 1.207 & \multicolumn{1}{c|}{0.797} & 1.366 & 0.850 \\ \cmidrule(l){2-28} 
 & Avg & \textbf{0.395} & \multicolumn{1}{c|}{\textbf{0.407}} & \underline{ 0.404} & \multicolumn{1}{c|}{0.427} & 0.464 & \multicolumn{1}{c|}{0.441} & 0.411 & \multicolumn{1}{c|}{0.429} & 0.501 & \multicolumn{1}{c|}{0.466} & 0.677 & \multicolumn{1}{c|}{0.537} & 0.722 & \multicolumn{1}{c|}{0.605} & 0.802 & \multicolumn{1}{c|}{0.628} & 0.797 & \multicolumn{1}{c|}{0.578} & 0.980 & \multicolumn{1}{c|}{0.714} & 0.971 & \multicolumn{1}{c|}{0.705} & 1.192 & \multicolumn{1}{c|}{0.821} & 1.426 & 0.856 \\ \midrule
\multirow{5}{*}{\rotatebox{90}{ETTm2}} & 96 & \textbf{0.175} & \multicolumn{1}{c|}{\textbf{0.261}} & \underline{ 0.177} & \multicolumn{1}{c|}{\textbf{0.261}} & 0.188 & \multicolumn{1}{c|}{\underline{ 0.269}} & 0.213 & \multicolumn{1}{c|}{0.303} & 0.191 & \multicolumn{1}{c|}{0.274} & 0.212 & \multicolumn{1}{c|}{0.285} & 0.291 & \multicolumn{1}{c|}{0.399} & 0.352 & \multicolumn{1}{c|}{0.454} & 0.229 & \multicolumn{1}{c|}{0.308} & 0.331 & \multicolumn{1}{c|}{0.430} & 0.813 & \multicolumn{1}{c|}{0.688} & 3.203 & \multicolumn{1}{c|}{1.407} & 4.195 & 1.628 \\
 & 192 & \textbf{0.224} & \multicolumn{1}{c|}{\textbf{0.305}} & \underline{ 0.241} & \multicolumn{1}{c|}{\underline{ 0.314}} & 0.251 & \multicolumn{1}{c|}{0.309} & 0.278 & \multicolumn{1}{c|}{0.345} & 0.252 & \multicolumn{1}{c|}{0.317} & 0.270 & \multicolumn{1}{c|}{0.323} & 0.307 & \multicolumn{1}{c|}{0.379} & 0.694 & \multicolumn{1}{c|}{0.691} & 0.291 & \multicolumn{1}{c|}{0.343} & 0.400 & \multicolumn{1}{c|}{0.464} & 1.008 & \multicolumn{1}{c|}{0.768} & 3.112 & \multicolumn{1}{c|}{1.387} & 4.042 & 1.601 \\
 & 336 & \textbf{0.265} & \multicolumn{1}{c|}{\textbf{0.323}} & \underline{ 0.274} & \multicolumn{1}{c|}{\underline{ 0.327}} & 0.307 & \multicolumn{1}{c|}{0.346} & 0.338 & \multicolumn{1}{c|}{0.385} & 0.306 & \multicolumn{1}{c|}{0.353} & 0.323 & \multicolumn{1}{c|}{0.353} & 0.543 & \multicolumn{1}{c|}{0.559} & 2.408 & \multicolumn{1}{c|}{1.407} & 0.348 & \multicolumn{1}{c|}{0.376} & 0.469 & \multicolumn{1}{c|}{0.498} & 1.031 & \multicolumn{1}{c|}{0.775} & 3.255 & \multicolumn{1}{c|}{1.421} & 3.963 & 1.585 \\
 & 720 & \textbf{0.414} & \multicolumn{1}{c|}{\textbf{0.379}} & \underline{ 0.417} & \multicolumn{1}{c|}{\underline{ 0.390}} & 0.426 & \multicolumn{1}{c|}{0.417} & 0.436 & \multicolumn{1}{c|}{0.440} & 0.433 & \multicolumn{1}{c|}{0.427} & 0.474 & \multicolumn{1}{c|}{0.449} & 0.712 & \multicolumn{1}{c|}{0.614} & 1.913 & \multicolumn{1}{c|}{1.166} & 0.461 & \multicolumn{1}{c|}{0.438} & 0.589 & \multicolumn{1}{c|}{0.557} & 1.096 & \multicolumn{1}{c|}{0.791} & 3.909 & \multicolumn{1}{c|}{1.543} & 3.711 & 1.532 \\ \cmidrule(l){2-28} 
 & Avg & \textbf{0.270} & \multicolumn{1}{c|}{\textbf{0.317}} & \underline{ 0.277} & \multicolumn{1}{c|}{\underline{ 0.323}} & 0.293 & \multicolumn{1}{c|}{0.335} & 0.316 & \multicolumn{1}{c|}{0.368} & 0.296 & \multicolumn{1}{c|}{0.343} & 0.320 & \multicolumn{1}{c|}{0.353} & 0.463 & \multicolumn{1}{c|}{0.488} & 1.342 & \multicolumn{1}{c|}{0.930} & 0.332 & \multicolumn{1}{c|}{0.366} & 0.447 & \multicolumn{1}{c|}{0.487} & 0.987 & \multicolumn{1}{c|}{0.756} & 3.370 & \multicolumn{1}{c|}{1.440} & 3.978 & 1.587 \\ \bottomrule
\end{tabular}
\label{few_shot_10}
\end{table*}

\begin{table*}[t]
\centering
\fontsize{5.4pt}{5.4pt} \selectfont 
\renewcommand{\arraystretch}{1.2} 
\setlength{\tabcolsep}{0.7pt} 
\caption{\textbf{Few-Shot (5\% Data)}: Comprehensive performance comparison using only 5\% of the training data. "-" indicates that the training set was insufficient for the model. \textbf{Bold} indicates the best result, and \underline{underlined} indicates the second best, respectively.}
\begin{tabular}{@{}c|c|cccccccccccccccccccccccccc@{}}
\toprule
\multirow{2}{*}{\rotatebox{90}{Data}} & Method & \multicolumn{2}{c}{\begin{tabular}[c]{@{}c@{}}TVTS\\ (Ours)\end{tabular}} & \multicolumn{2}{c}{\begin{tabular}[c]{@{}c@{}}TIME-LLM\\ \citeyearpar{jin2024time}\end{tabular}} & \multicolumn{2}{c}{\begin{tabular}[c]{@{}c@{}}GPT4TS\\ \citeyearpar{zhou2023one}\end{tabular}} & \multicolumn{2}{c}{\begin{tabular}[c]{@{}c@{}}DLinear\\ \citeyearpar{zeng2023transformers}\end{tabular}} & \multicolumn{2}{c}{\begin{tabular}[c]{@{}c@{}}PatchTST\\ \citeyearpar{nie2023a}\end{tabular}} & \multicolumn{2}{c}{\begin{tabular}[c]{@{}c@{}}TimesNet\\ \citeyearpar{wu2023timesnet}\end{tabular}} & \multicolumn{2}{c}{\begin{tabular}[c]{@{}c@{}}FEDformer\\ \citeyearpar{piao2024fredformer}\end{tabular}} & \multicolumn{2}{c}{\begin{tabular}[c]{@{}c@{}}Autoformer\\ \citeyearpar{wu2021autoformer}\end{tabular}} & \multicolumn{2}{c}{\begin{tabular}[c]{@{}c@{}}Stationary\\ \citeyearpar{liu2022non}\end{tabular}} & \multicolumn{2}{c}{\begin{tabular}[c]{@{}c@{}}ETSformer\\ \citeyearpar{woo2023etsformer}\end{tabular}} & \multicolumn{2}{c}{\begin{tabular}[c]{@{}c@{}}LightTS\\ \citeyearpar{Zhang2022LessIM}\end{tabular}} & \multicolumn{2}{c}{\begin{tabular}[c]{@{}c@{}}Informer\\ \citeyearpar{zhou2021informer}\end{tabular}} & \multicolumn{2}{c}{\begin{tabular}[c]{@{}c@{}}Reformer\\ \citeyearpar{Kitaev2020Reformer}\end{tabular}} \\ \cmidrule(l){2-28} 
 & Metric & MSE & \multicolumn{1}{c|}{MAE} & MSE & \multicolumn{1}{c|}{MAE} & MSE & \multicolumn{1}{c|}{MAE} & MSE & \multicolumn{1}{c|}{MAE} & MSE & \multicolumn{1}{c|}{MAE} & MSE & \multicolumn{1}{c|}{MAE} & MSE & \multicolumn{1}{c|}{MAE} & MSE & \multicolumn{1}{c|}{MAE} & MSE & \multicolumn{1}{c|}{MAE} & MSE & \multicolumn{1}{c|}{MAE} & MSE & \multicolumn{1}{c|}{MAE} & MSE & \multicolumn{1}{c|}{MAE} & MSE & MAE \\ \midrule
\multirow{5}{*}{\rotatebox{90}{ETTh1}} & 96 & \textbf{0.456} & \multicolumn{1}{c|}{\textbf{0.444}} & \underline{ 0.483} & \multicolumn{1}{c|}{\underline{ 0.464}} & 0.543 & \multicolumn{1}{c|}{0.506} & 0.547 & \multicolumn{1}{c|}{0.503} & 0.557 & \multicolumn{1}{c|}{0.519} & 0.892 & \multicolumn{1}{c|}{0.625} & 0.593 & \multicolumn{1}{c|}{0.529} & 0.681 & \multicolumn{1}{c|}{0.570} & 0.952 & \multicolumn{1}{c|}{0.650} & 1.169 & \multicolumn{1}{c|}{0.832} & 1.483 & \multicolumn{1}{c|}{0.910} & 1.225 & \multicolumn{1}{c|}{0.812} & 1.198 & 0.795 \\
 & 192 & \textbf{0.535} & \multicolumn{1}{c|}{\textbf{0.491}} & \underline{ 0.629} & \multicolumn{1}{c|}{\underline{ 0.540}} & 0.748 & \multicolumn{1}{c|}{0.580} & 0.720 & \multicolumn{1}{c|}{0.604} & 0.711 & \multicolumn{1}{c|}{0.570} & 0.940 & \multicolumn{1}{c|}{0.665} & 0.652 & \multicolumn{1}{c|}{0.563} & 0.725 & \multicolumn{1}{c|}{0.602} & 0.943 & \multicolumn{1}{c|}{0.645} & 1.221 & \multicolumn{1}{c|}{0.853} & 1.525 & \multicolumn{1}{c|}{0.930} & 1.249 & \multicolumn{1}{c|}{0.828} & 1.273 & 0.853 \\
 & 336 & \textbf{0.722} & \multicolumn{1}{c|}{\underline{ 0.596}} & 0.768 & \multicolumn{1}{c|}{0.626} & 0.754 & \multicolumn{1}{c|}{0.595} & 0.984 & \multicolumn{1}{c|}{0.727} & 0.816 & \multicolumn{1}{c|}{0.619} & 0.945 & \multicolumn{1}{c|}{0.653} & \underline{ 0.731} & \multicolumn{1}{c|}{\textbf{0.594}} & 0.761 & \multicolumn{1}{c|}{0.624} & 0.935 & \multicolumn{1}{c|}{0.644} & 1.179 & \multicolumn{1}{c|}{0.832} & 1.347 & \multicolumn{1}{c|}{0.870} & 1.202 & \multicolumn{1}{c|}{0.811} & 1.254 & 0.857 \\
 & 720 & \textbf{-} & \multicolumn{1}{c|}{\textbf{-}} & - & \multicolumn{1}{c|}{-} & - & \multicolumn{1}{c|}{-} & - & \multicolumn{1}{c|}{-} & - & \multicolumn{1}{c|}{-} & - & \multicolumn{1}{c|}{-} & - & \multicolumn{1}{c|}{-} & - & \multicolumn{1}{c|}{-} & - & \multicolumn{1}{c|}{-} & - & \multicolumn{1}{c|}{-} & - & \multicolumn{1}{c|}{-} & - & \multicolumn{1}{c|}{-} & - & - \\ \cmidrule(l){2-28} 
 & Avg & \textbf{0.571} & \multicolumn{1}{c|}{\textbf{0.510}} & \underline{ 0.627} & \multicolumn{1}{c|}{\underline{ 0.543}} & 0.681 & \multicolumn{1}{c|}{0.560} & 0.750 & \multicolumn{1}{c|}{0.611} & 0.694 & \multicolumn{1}{c|}{0.569} & 0.925 & \multicolumn{1}{c|}{0.647} & 0.658 & \multicolumn{1}{c|}{0.562} & 0.722 & \multicolumn{1}{c|}{0.598} & 0.943 & \multicolumn{1}{c|}{0.646} & 1.189 & \multicolumn{1}{c|}{0.839} & 1.451 & \multicolumn{1}{c|}{0.903} & 1.225 & \multicolumn{1}{c|}{0.817} & 1.241 & 0.835 \\ \midrule
\multirow{5}{*}{\rotatebox{90}{ETTm1}} & 96 & 0.348 & \multicolumn{1}{c|}{0.387} & \textbf{0.316} & \multicolumn{1}{c|}{\underline{ 0.377}} & 0.386 & \multicolumn{1}{c|}{0.405} & \underline{ 0.332} & \multicolumn{1}{c|}{\textbf{0.374}} & 0.399 & \multicolumn{1}{c|}{0.414} & 0.606 & \multicolumn{1}{c|}{0.518} & 0.628 & \multicolumn{1}{c|}{0.544} & 0.726 & \multicolumn{1}{c|}{0.578} & 0.823 & \multicolumn{1}{c|}{0.587} & 1.031 & \multicolumn{1}{c|}{0.747} & 1.048 & \multicolumn{1}{c|}{0.733} & 1.130 & \multicolumn{1}{c|}{0.775} & 1.234 & 0.798 \\
 & 192 & \textbf{0.411} & \multicolumn{1}{c|}{\textbf{0.403}} & 0.450 & \multicolumn{1}{c|}{0.464} & \underline{ 0.440} & \multicolumn{1}{c|}{0.438} & 0.358 & \multicolumn{1}{c|}{0.390} & 0.441 & \multicolumn{1}{c|}{\underline{ 0.436}} & 0.681 & \multicolumn{1}{c|}{0.539} & 0.666 & \multicolumn{1}{c|}{0.566} & 0.750 & \multicolumn{1}{c|}{0.591} & 0.844 & \multicolumn{1}{c|}{0.591} & 1.087 & \multicolumn{1}{c|}{0.766} & 1.097 & \multicolumn{1}{c|}{0.756} & 1.150 & \multicolumn{1}{c|}{0.788} & 1.287 & 0.839 \\
 & 336 & \underline{ 0.432} & \multicolumn{1}{c|}{\textbf{0.411}} & 0.450 & \multicolumn{1}{c|}{0.424} & 0.485 & \multicolumn{1}{c|}{0.459} & \textbf{0.402} & \multicolumn{1}{c|}{\underline{ 0.416}} & 0.499 & \multicolumn{1}{c|}{0.467} & 0.786 & \multicolumn{1}{c|}{0.597} & 0.807 & \multicolumn{1}{c|}{0.628} & 0.851 & \multicolumn{1}{c|}{0.659} & 0.870 & \multicolumn{1}{c|}{0.603} & 1.138 & \multicolumn{1}{c|}{0.787} & 1.147 & \multicolumn{1}{c|}{0.775} & 1.198 & \multicolumn{1}{c|}{0.809} & 1.288 & 0.842 \\
 & 720 & \textbf{0.496} & \multicolumn{1}{c|}{\textbf{0.452}} & \underline{ 0.483} & \multicolumn{1}{c|}{\underline{ 0.471}} & 0.577 & \multicolumn{1}{c|}{0.499} & 0.511 & \multicolumn{1}{c|}{0.489} & 0.767 & \multicolumn{1}{c|}{0.587} & 0.796 & \multicolumn{1}{c|}{0.593} & 0.822 & \multicolumn{1}{c|}{0.633} & 0.857 & \multicolumn{1}{c|}{0.655} & 0.893 & \multicolumn{1}{c|}{0.611} & 1.245 & \multicolumn{1}{c|}{0.831} & 1.200 & \multicolumn{1}{c|}{0.799} & 1.175 & \multicolumn{1}{c|}{0.794} & 1.247 & 0.828 \\ \cmidrule(l){2-28} 
 & Avg & \underline{ 0.422} & \multicolumn{1}{c|}{\textbf{0.413}} & 0.425 & \multicolumn{1}{c|}{0.434} & 0.472 & \multicolumn{1}{c|}{0.450} & \textbf{0.400} & \multicolumn{1}{c|}{\underline{ 0.417}} & 0.526 & \multicolumn{1}{c|}{0.476} & 0.717 & \multicolumn{1}{c|}{0.561} & 0.730 & \multicolumn{1}{c|}{0.592} & 0.796 & \multicolumn{1}{c|}{0.620} & 0.857 & \multicolumn{1}{c|}{0.598} & 1.125 & \multicolumn{1}{c|}{0.782} & 1.123 & \multicolumn{1}{c|}{0.765} & 1.163 & \multicolumn{1}{c|}{0.791} & 1.264 & 0.826 \\ \midrule
\multirow{5}{*}{\rotatebox{90}{ETTm2}} & 96 & \underline{ 0.187} & \multicolumn{1}{c|}{\underline{ 0.271}} & \textbf{0.174} & \multicolumn{1}{c|}{\textbf{0.261}} & 0.199 & \multicolumn{1}{c|}{0.280} & 0.236 & \multicolumn{1}{c|}{0.326} & 0.206 & \multicolumn{1}{c|}{0.288} & 0.220 & \multicolumn{1}{c|}{0.299} & 0.229 & \multicolumn{1}{c|}{0.320} & 0.232 & \multicolumn{1}{c|}{0.322} & 0.238 & \multicolumn{1}{c|}{0.316} & 0.404 & \multicolumn{1}{c|}{0.485} & 1.108 & \multicolumn{1}{c|}{0.772} & 3.599 & \multicolumn{1}{c|}{1.478} & 3.883 & 1.545 \\
 & 192 & \underline{ 0.235} & \multicolumn{1}{c|}{\underline{ 0.308}} & \textbf{0.215} & \multicolumn{1}{c|}{\textbf{0.287}} & 0.256 & \multicolumn{1}{c|}{0.316} & 0.306 & \multicolumn{1}{c|}{0.373} & 0.264 & \multicolumn{1}{c|}{0.324} & 0.311 & \multicolumn{1}{c|}{0.361} & 0.394 & \multicolumn{1}{c|}{0.361} & 0.291 & \multicolumn{1}{c|}{0.357} & 0.298 & \multicolumn{1}{c|}{0.349} & 0.479 & \multicolumn{1}{c|}{0.521} & 1.317 & \multicolumn{1}{c|}{0.850} & 3.578 & \multicolumn{1}{c|}{1.475} & 3.553 & 1.484 \\
 & 336 & \underline{ 0.301} & \multicolumn{1}{c|}{\textbf{0.327}} & \textbf{0.273} & \multicolumn{1}{c|}{\underline{ 0.330}} & 0.318 & \multicolumn{1}{c|}{0.353} & 0.380 & \multicolumn{1}{c|}{0.423} & 0.334 & \multicolumn{1}{c|}{0.367} & 0.338 & \multicolumn{1}{c|}{0.366} & 0.378 & \multicolumn{1}{c|}{0.427} & 0.478 & \multicolumn{1}{c|}{0.517} & 0.353 & \multicolumn{1}{c|}{0.380} & 0.552 & \multicolumn{1}{c|}{0.555} & 1.415 & \multicolumn{1}{c|}{0.879} & 3.561 & \multicolumn{1}{c|}{1.473} & 3.446 & 1.460 \\
 & 720 & \textbf{0.430} & \multicolumn{1}{c|}{\textbf{0.399}} & \underline{ 0.433} & \multicolumn{1}{c|}{\underline{ 0.412}} & 0.460 & \multicolumn{1}{c|}{0.436} & 0.674 & \multicolumn{1}{c|}{0.583} & 0.454 & \multicolumn{1}{c|}{0.432} & 0.509 & \multicolumn{1}{c|}{0.465} & 0.523 & \multicolumn{1}{c|}{0.510} & 0.553 & \multicolumn{1}{c|}{0.538} & 0.475 & \multicolumn{1}{c|}{0.445} & 0.701 & \multicolumn{1}{c|}{0.627} & 1.822 & \multicolumn{1}{c|}{0.984} & 3.896 & \multicolumn{1}{c|}{1.533} & 3.445 & 1.460 \\ \cmidrule(l){2-28} 
 & Avg & \underline{ 0.288} & \multicolumn{1}{c|}{\underline{ 0.326}} & \textbf{0.274} & \multicolumn{1}{c|}{\textbf{0.323}} & 0.308 & \multicolumn{1}{c|}{0.346} & 0.399 & \multicolumn{1}{c|}{0.426} & 0.314 & \multicolumn{1}{c|}{0.352} & 0.344 & \multicolumn{1}{c|}{0.372} & 0.381 & \multicolumn{1}{c|}{0.404} & 0.388 & \multicolumn{1}{c|}{0.433} & 0.341 & \multicolumn{1}{c|}{0.372} & 0.534 & \multicolumn{1}{c|}{0.547} & 1.415 & \multicolumn{1}{c|}{0.871} & 3.658 & \multicolumn{1}{c|}{1.489} & 3.581 & 1.487 \\ \bottomrule
\end{tabular}
\label{few_shot_5}
\end{table*}

\subsection{Statistical Significance and Stability.}
To assess whether the performance gains of TVTS are robust to random initialization, we repeat all experiments using five independent random seeds and report the mean performance, standard deviation, and statistical significance in Table~\ref{tab:significance}. The standard deviations range from 0.001 to 0.004 for MSE and from 0.001 to 0.003 for MAE, demonstrating consistently stable performance across different runs. We further conduct Welch's $t$-test~\cite{welch1947generalization} between TVTS and the strongest competing baseline for each metric. TVTS achieves statistically significant improvements at the $p<0.05$ level on \textbf{15 of the 16} evaluated metrics. The only exception is MSE on Traffic ($p=0.9896$), where TVTS remains competitive but does not yield a statistically significant improvement. Overall, the low run-to-run variance and significance results indicate that the observed gains are systematic and unlikely to arise from random seed variation.

\begin{table}[t]
\centering
\fontsize{8pt}{8pt} \selectfont 
\renewcommand{\arraystretch}{1} 
\setlength{\tabcolsep}{12pt} 
\caption{Statistical significance and stability analysis over five independent random seeds. MSE and MAE are averaged over four forecasting horizons $H\in\{96,192,336,720\}$ with $L=96$. Welch's $t$-test~\cite{welch1947generalization} compares TVTS with the strongest competing baseline for each metric. $^{*}$ indicates statistical significance at $p<0.05$.}
\label{tab:significance}
\begin{tabular}{lcccccc}
\toprule
Dataset
& MSE
& Std.
& MAE
& Std.
& MSE $p$-value
& MAE $p$-value \\
\midrule
ETTm1
& 0.375 & 0.001
& 0.386 & 0.001
& $1.6726{\times}10^{-4}$ $^{*}$
& $7.6944{\times}10^{-6}$ $^{*}$ \\

ETTm2
& 0.270 & 0.001
& 0.315 & 0.001
& $4.6255{\times}10^{-4}$ $^{*}$
& $2.8319{\times}10^{-4}$ $^{*}$ \\

ETTh1
& 0.428 & 0.001
& 0.426 & 0.001
& $3.6466{\times}10^{-6}$ $^{*}$
& $1.4067{\times}10^{-2}$ $^{*}$ \\

ETTh2
& 0.363 & 0.002
& 0.390 & 0.001
& $1.8208{\times}10^{-2}$ $^{*}$
& $1.0684{\times}10^{-3}$ $^{*}$ \\

ECL
& 0.157 & 0.001
& 0.249 & 0.001
& $2.2533{\times}10^{-6}$ $^{*}$
& $1.6582{\times}10^{-4}$ $^{*}$ \\

Exchange
& 0.334 & 0.002
& 0.390 & 0.001
& $1.8712{\times}10^{-5}$ $^{*}$
& $1.5132{\times}10^{-3}$ $^{*}$ \\

Traffic
& 0.428 & 0.002
& 0.277 & 0.002
& $9.8959{\times}10^{-1}$
& $4.0653{\times}10^{-2}$ $^{*}$ \\

Weather
& 0.240 & 0.004
& 0.267 & 0.003
& $2.5548{\times}10^{-2}$ $^{*}$
& $1.1501{\times}10^{-2}$ $^{*}$ \\
\bottomrule
\end{tabular}
\end{table}

\section{Ablation Studies}\label{abla_app}
Table \ref{abla_app_table} details ablation results across seven datasets ($L=96$). Empirical evidence confirms that both TVCF and DGC are pivotal. Component-wise, the high-dimensional ECL dataset shows greater sensitivity to DGC removal (MSE degrades 0.157$\to$0.184) compared to TVCF removal ($\to$0.172), underscoring DGC's critical role in modeling complex multivariate topological dependencies. Conversely, TVCF dominates on other datasets by capturing intrinsic non-stationary volatility. 

\textbf{Structure \& Objectives.} 
The significant error increase with \textbf{Random $\mathbf{M}$} (e.g., +11.8\% MSE on ECL) confirms that topology must be semantically learned. Furthermore, our sparse structure outperforms \textbf{Full Attention} (0.157 vs. 0.175), successfully avoiding the computational noise and over-smoothing typical of dense connections. Finally, ablating $\mathcal{L_F}$ or $\mathcal{L_O}$ destabilizes performance, validating their necessity for ensuring spectral consistency and basis diversity, respectively.

\begin{table}[t]
\centering
\fontsize{7pt}{7pt} \selectfont 
\renewcommand{\arraystretch}{1.1} 
\setlength{\tabcolsep}{1pt} 
\caption{Ablation results with $L = 96$ across the forecast horizons $H \in \{96, 192, 336, 720\}$.}
\begin{tabular}{@{}c|c|cc|cc|cc|cc|cc|cc|cc|cc|cc|cc@{}}
\toprule
\multirow{2}{*}{\rotatebox{90}{Data}} & Model & \multicolumn{2}{c|}{TVTS} & \multicolumn{2}{c|}{w/o FDRP} & \multicolumn{2}{c|}{w/o DGC} & \multicolumn{2}{c|}{w/o TVCF} & \multicolumn{2}{c|}{Full Attention} & \multicolumn{2}{c|}{Random-$\mathbf{M}$} & \multicolumn{2}{c|}{Based-$\mathbf{H}$} & \multicolumn{2}{c|}{Dual-$\mathbf{A}$} & \multicolumn{2}{c|}{w/o $\mathcal{L_F}$} & \multicolumn{2}{c}{w/o $\mathcal{L_O}$} \\ \cmidrule(l){2-22} 
 & Metric & MSE & MAE & MSE & MAE & MSE & MAE & MSE & MAE & MSE & MAE & MSE & MAE & MSE & MAE & MSE & MAE & MSE & MAE & MSE & MAE \\ \midrule
\multirow{5}{*}{\rotatebox{90}{ETTm1}} & 96 & \textbf{0.313} & \textbf{0.350} & 0.320 & 0.358 & 0.316 & 0.353 & 0.319 & 0.352 & 0.321 & 0.354 & 0.319 & 0.355 & 0.315 & 0.354 & 0.314 & 0.358 & 0.321 & 0.357 & 0.320 & 0.354 \\
 & 192 & \textbf{0.356} & \textbf{0.369} & 0.359 & 0.371 & 0.359 & 0.377 & 0.358 & 0.379 & 0.359 & 0.376 & 0.357 & 0.376 & 0.358 & 0.370 & 0.358 & 0.375 & 0.356 & 0.376 & 0.359 & 0.379 \\
 & 336 & \textbf{0.384} & \textbf{0.397} & 0.387 & 0.398 & 0.388 & 0.402 & 0.392 & 0.403 & 0.389 & 0.402 & 0.393 & 0.402 & 0.386 & 0.398 & 0.387 & 0.399 & 0.391 & 0.404 & 0.390 & 0.402 \\
 & 720 & \textbf{0.445} & \textbf{0.429} & 0.447 & 0.430 & 0.449 & 0.438 & 0.449 & 0.439 & 0.448 & 0.437 & 0.448 & 0.437 & 0.447 & 0.430 & 0.446 & 0.430 & 0.447 & 0.442 & 0.445 & 0.438 \\ \cmidrule(l){2-22} 
 & Avg & \textbf{0.375} & \textbf{0.386} & 0.378 & 0.389 & 0.378 & 0.393 & 0.380 & 0.393 & 0.379 & 0.392 & 0.379 & 0.393 & 0.377 & 0.388 & 0.376 & 0.391 & 0.379 & 0.395 & 0.379 & 0.393 \\ \midrule
\multirow{5}{*}{\rotatebox{90}{ETTm2}} & 96 & \textbf{0.170} & \textbf{0.250} & 0.171 & 0.251 & 0.171 & 0.251 & 0.172 & 0.252 & 0.171 & 0.252 & \textbf{0.170} & 0.251 & 0.171 & 0.251 & \textbf{0.170} & \textbf{0.250} & 0.175 & 0.256 & \textbf{0.170} & \textbf{0.250} \\
 & 192 & \textbf{0.233} & \textbf{0.291} & 0.235 & 0.295 & 0.239 & 0.299 & 0.240 & 0.298 & 0.236 & 0.294 & 0.237 & 0.295 & 0.235 & 0.293 & \textbf{0.233} & 0.294 & 0.236 & 0.295 & 0.235 & 0.294 \\
 & 336 & \textbf{0.289} & \textbf{0.330} & 0.293 & 0.333 & 0.294 & 0.334 & 0.296 & 0.333 & 0.291 & 0.332 & 0.291 & 0.331 & 0.292 & 0.332 & \textbf{0.289} & 0.331 & 0.299 & 0.337 & 0.291 & 0.331 \\
 & 720 & \textbf{0.388} & \textbf{0.387} & 0.389 & 0.389 & 0.393 & 0.390 & 0.397 & 0.394 & 0.393 & 0.389 & 0.389 & 0.388 & 0.389 & 0.389 & 0.389 & 0.388 & 0.394 & 0.391 & 0.395 & 0.390 \\ \cmidrule(l){2-22} 
 & Avg & \textbf{0.270} & \textbf{0.315} & 0.272 & 0.317 & 0.274 & 0.319 & 0.276 & 0.319 & 0.273 & 0.317 & 0.272 & 0.316 & 0.272 & 0.316 & \textbf{0.270} & 0.316 & 0.276 & 0.320 & 0.273 & 0.316 \\ \midrule
\multirow{5}{*}{\rotatebox{90}{ETTh1}} & 96 & \textbf{0.367} & \textbf{0.389} & 0.369 & 0.391 & 0.372 & 0.392 & 0.371 & 0.391 & 0.369 & 0.391 & 0.372 & 0.392 & 0.368 & \textbf{0.389} & 0.368 & 0.390 & 0.373 & 0.391 & 0.369 & \textbf{0.389} \\
 & 192 & \textbf{0.421} & \textbf{0.419} & 0.423 & 0.423 & 0.426 & 0.422 & 0.425 & 0.421 & 0.425 & 0.421 & 0.428 & 0.422 & 0.423 & 0.420 & 0.421 & 0.420 & 0.428 & 0.423 & 0.424 & 0.419 \\
 & 336 & \textbf{0.463} & \textbf{0.438} & 0.476 & 0.447 & 0.475 & 0.444 & 0.466 & 0.443 & 0.473 & 0.443 & 0.472 & 0.444 & 0.468 & 0.440 & 0.464 & 0.438 & 0.474 & 0.446 & 0.468 & 0.444 \\
 & 720 & \textbf{0.461} & \textbf{0.457} & 0.474 & 0.463 & 0.484 & 0.471 & 0.502 & 0.486 & 0.492 & 0.478 & 0.573 & 0.510 & 0.473 & 0.460 & 0.464 & 0.459 & 0.503 & 0.483 & 0.506 & 0.485 \\ \cmidrule(l){2-22} 
 & Avg & \textbf{0.428} & \textbf{0.426} & 0.436 & 0.431 & 0.439 & 0.432 & 0.441 & 0.435 & 0.440 & 0.433 & 0.461 & 0.442 & 0.433 & 0.427 & 0.429 & 0.427 & 0.445 & 0.436 & 0.442 & 0.434 \\ \midrule
\multirow{5}{*}{\rotatebox{90}{ETTh2}} & 96 & \textbf{0.281} & \textbf{0.332} & 0.289 & 0.334 & 0.288 & 0.338 & 0.291 & 0.338 & 0.286 & 0.338 & 0.311 & 0.350 & 0.285 & 0.334 & 0.285 & 0.333 & 0.304 & 0.346 & 0.304 & 0.346 \\
 & 192 & \textbf{0.355} & \textbf{0.379} & 0.356 & 0.380 & 0.359 & 0.383 & 0.360 & 0.383 & 0.358 & 0.383 & 0.358 & 0.384 & 0.356 & 0.380 & 0.357 & 0.380 & 0.364 & 0.388 & 0.359 & 0.384 \\
 & 336 & \textbf{0.405} & \textbf{0.416} & 0.407 & 0.420 & 0.420 & 0.431 & 0.417 & 0.428 & 0.410 & 0.421 & 0.421 & 0.431 & 0.409 & 0.420 & 0.406 & \textbf{0.416} & 0.417 & 0.431 & 0.411 & 0.424 \\
 & 720 & \textbf{0.410} & \textbf{0.431} & 0.417 & 0.435 & 0.423 & 0.441 & 0.414 & 0.435 & 0.414 & 0.436 & 0.419 & 0.438 & 0.415 & 0.433 & 0.415 & 0.433 & 0.419 & 0.439 & 0.427 & 0.444 \\ \cmidrule(l){2-22} 
 & Avg & \textbf{0.363} & \textbf{0.390} & 0.367 & 0.392 & 0.373 & 0.398 & 0.371 & 0.396 & 0.367 & 0.395 & 0.377 & 0.401 & 0.366 & 0.392 & 0.366 & 0.391 & 0.376 & 0.401 & 0.375 & 0.400 \\ \midrule
\multirow{5}{*}{\rotatebox{90}{ECL}} & 96 & \textbf{0.132} & \textbf{0.223} & 0.133 & 0.226 & 0.158 & 0.246 & 0.137 & 0.233 & 0.135 & 0.227 & 0.145 & 0.239 & 0.134 & 0.227 & 0.135 & 0.224 & 0.137 & 0.232 & 0.133 & 0.224 \\
 & 192 & \textbf{0.148} & \textbf{0.240} & 0.150 & 0.243 & 0.169 & 0.256 & 0.158 & 0.250 & 0.159 & 0.251 & 0.163 & 0.257 & 0.152 & 0.243 & \textbf{0.148} & 0.242 & 0.167 & 0.259 & 0.150 & 0.242 \\
 & 336 & \textbf{0.162} & \textbf{0.254} & 0.166 & 0.263 & 0.185 & 0.272 & 0.175 & 0.267 & 0.187 & 0.274 & 0.176 & 0.269 & 0.166 & 0.263 & 0.169 & 0.265 & 0.176 & 0.270 & 0.174 & 0.265 \\
 & 720 & \textbf{0.187} & \textbf{0.279} & 0.190 & 0.283 & 0.222 & 0.303 & 0.219 & 0.303 & 0.218 & 0.301 & 0.228 & 0.311 & 0.192 & 0.282 & 0.196 & 0.281 & 0.196 & 0.286 & 0.190 & 0.279 \\ \cmidrule(l){2-22} 
 & Avg & \textbf{0.157} & \textbf{0.249} & 0.160 & 0.254 & 0.184 & 0.269 & 0.172 & 0.263 & 0.175 & 0.263 & 0.178 & 0.269 & 0.161 & 0.254 & 0.162 & 0.253 & 0.169 & 0.262 & 0.162 & 0.253 \\ \midrule
\multirow{5}{*}{\rotatebox{90}{Exchange}} & 96 & \textbf{0.080} & 0.199 & 0.084 & 0.202 & 0.084 & 0.202 & 0.084 & 0.204 & 0.085 & 0.205 & 0.091 & 0.213 & 0.082 & 0.203 & 0.083 & 0.202 & 0.089 & 0.210 & \textbf{0.080} & \textbf{0.197} \\
 & 192 & \textbf{0.169} & 0.293 & 0.181 & 0.302 & 0.185 & 0.304 & 0.175 & 0.298 & 0.183 & 0.304 & 0.182 & 0.303 & 0.182 & 0.302 & 0.183 & 0.301 & 0.171 & 0.295 & 0.170 & \textbf{0.289} \\
 & 336 & \textbf{0.298} & \textbf{0.397} & 0.309 & 0.411 & 0.342 & 0.423 & 0.370 & 0.444 & 0.347 & 0.427 & 0.342 & 0.422 & 0.310 & 0.411 & 0.323 & 0.418 & 0.344 & 0.424 & 0.325 & 0.411 \\
 & 720 & \textbf{0.790} & \textbf{0.669} & 0.821 & 0.687 & 0.823 & 0.683 & 0.827 & 0.684 & 0.813 & 0.679 & 0.836 & 0.688 & 0.833 & 0.689 & 0.832 & 0.674 & 0.824 & 0.689 & 0.811 & 0.676 \\ \cmidrule(l){2-22} 
 & Avg & \textbf{0.334} & \textbf{0.390} & 0.349 & 0.401 & 0.359 & 0.403 & 0.364 & 0.408 & 0.357 & 0.404 & 0.363 & 0.407 & 0.352 & 0.401 & 0.355 & 0.399 & 0.357 & 0.405 & 0.347 & 0.393 \\ \midrule
\multirow{5}{*}{\rotatebox{90}{Weather}} & 96 & \textbf{0.154} & \textbf{0.197} & 0.157 & 0.201 & 0.165 & 0.204 & 0.166 & 0.208 & 0.165 & 0.205 & 0.163 & 0.207 & 0.159 & 0.202 & 0.155 & 0.202 & 0.169 & 0.211 & 0.163 & 0.204 \\
 & 192 & \textbf{0.203} & \textbf{0.244} & 0.206 & 0.246 & 0.209 & 0.246 & 0.212 & 0.250 & 0.212 & 0.248 & 0.211 & 0.250 & 0.205 & 0.247 & 0.205 & 0.247 & 0.211 & 0.250 & 0.211 & 0.248 \\
 & 336 & \textbf{0.262} & \textbf{0.287} & 0.265 & 0.289 & 0.264 & 0.287 & 0.267 & 0.291 & 0.267 & 0.289 & 0.267 & 0.291 & 0.265 & 0.289 & 0.263 & 0.287 & 0.266 & 0.291 & 0.263 & 0.287 \\
 & 720 & \textbf{0.342} & \textbf{0.338} & 0.346 & 0.341 & 0.344 & 0.342 & 0.347 & 0.345 & 0.350 & 0.344 & 0.347 & 0.345 & 0.348 & 0.342 & \textbf{0.342} & 0.339 & 0.346 & 0.344 & 0.345 & 0.342 \\ \cmidrule(l){2-22} 
 & Avg & \textbf{0.240} & \textbf{0.267} & 0.244 & 0.269 & 0.246 & 0.270 & 0.248 & 0.274 & 0.249 & 0.272 & 0.247 & 0.273 & 0.244 & 0.270 & 0.241 & 0.269 & 0.248 & 0.274 & 0.246 & 0.270 \\ \bottomrule
\end{tabular}
\label{abla_app_table}
\end{table}

\section{Visualization}\label{Visualization_app}

\subsection{Analyzing Filter Behavior}\label{Filter_app}
\begin{wrapfigure}[30]{r}{0.50\textwidth}
    \vspace{-0.5em}
    \centering
    \captionsetup{
        font=small,
        justification=justified,
        singlelinecheck=false,
        skip=3pt
    }
    \captionsetup[subfigure]{
        font=footnotesize,
        justification=centering,
        singlelinecheck=true,
        skip=1pt
    }

    \begin{subfigure}[t]{0.485\linewidth}
        \centering
        \includegraphics[width=\linewidth]
        {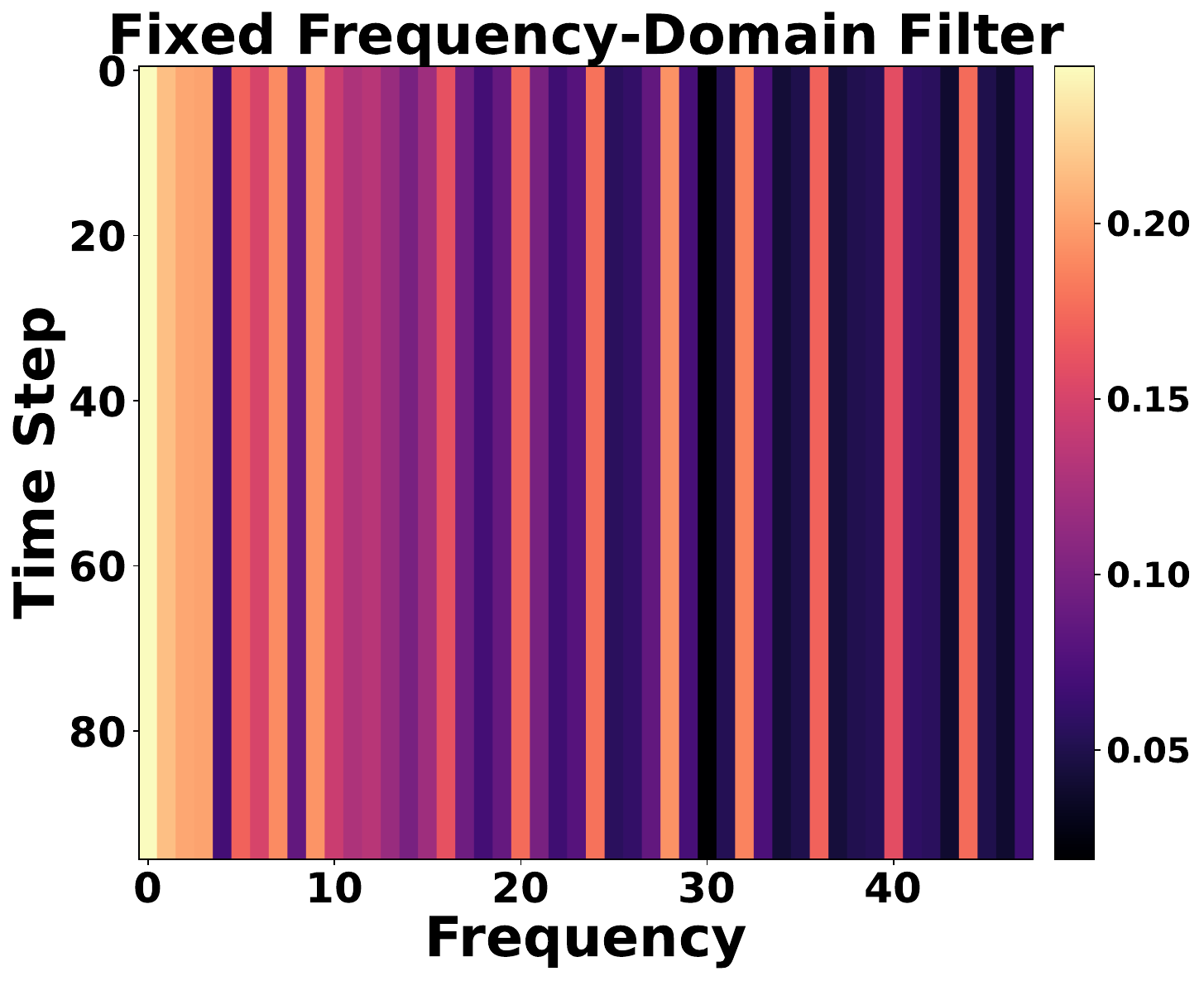}
        \caption{Fixed on ECL}
        \label{fig:ecl_fixed_app}
    \end{subfigure}
    \hfill
    \begin{subfigure}[t]{0.485\linewidth}
        \centering
        \includegraphics[width=\linewidth]
        {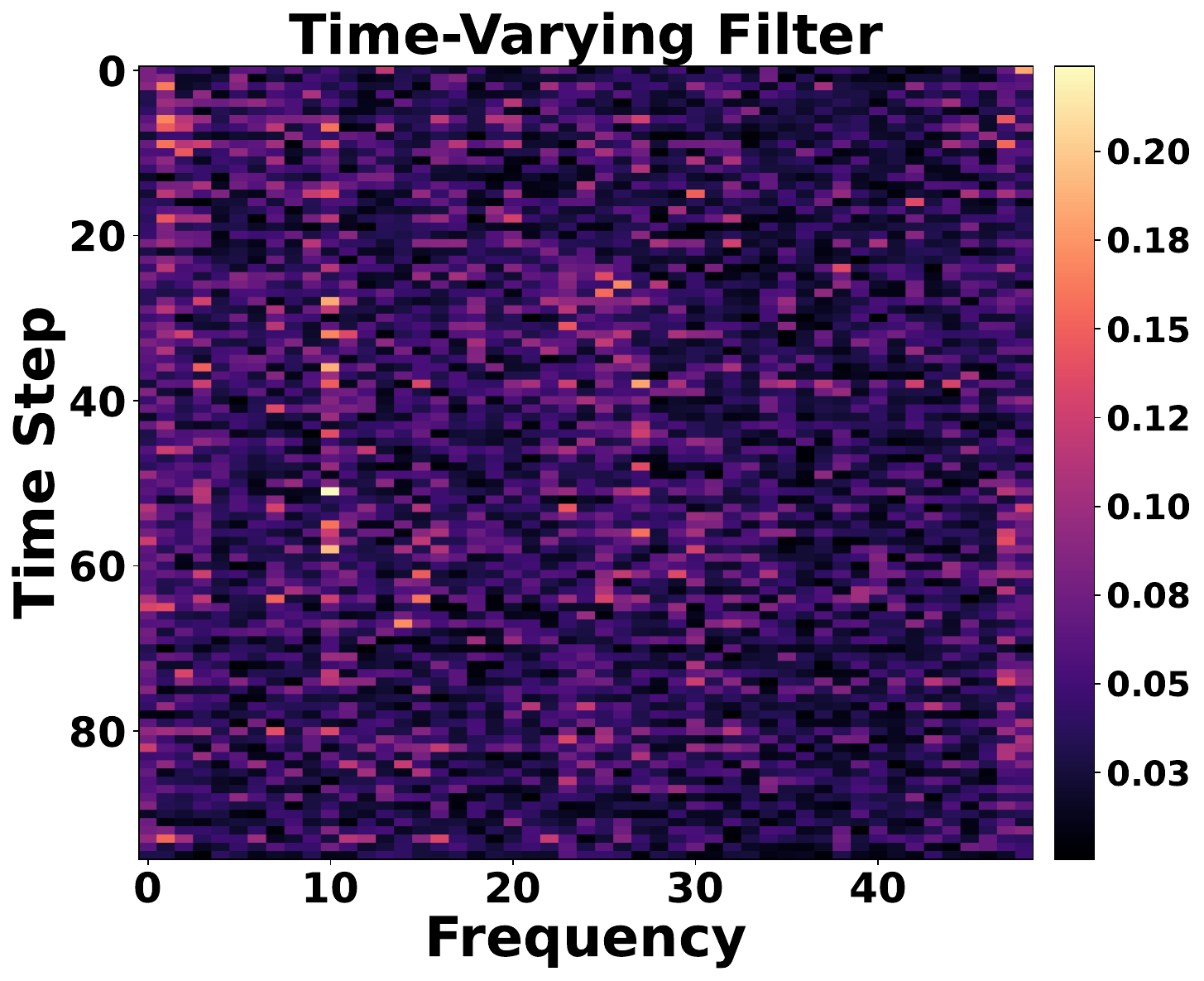}
        \caption{TV on ECL}
        \label{fig:ecl_tv_app}
    \end{subfigure}
    \begin{subfigure}[t]{0.485\linewidth}
        \centering
        \includegraphics[width=\linewidth]
        {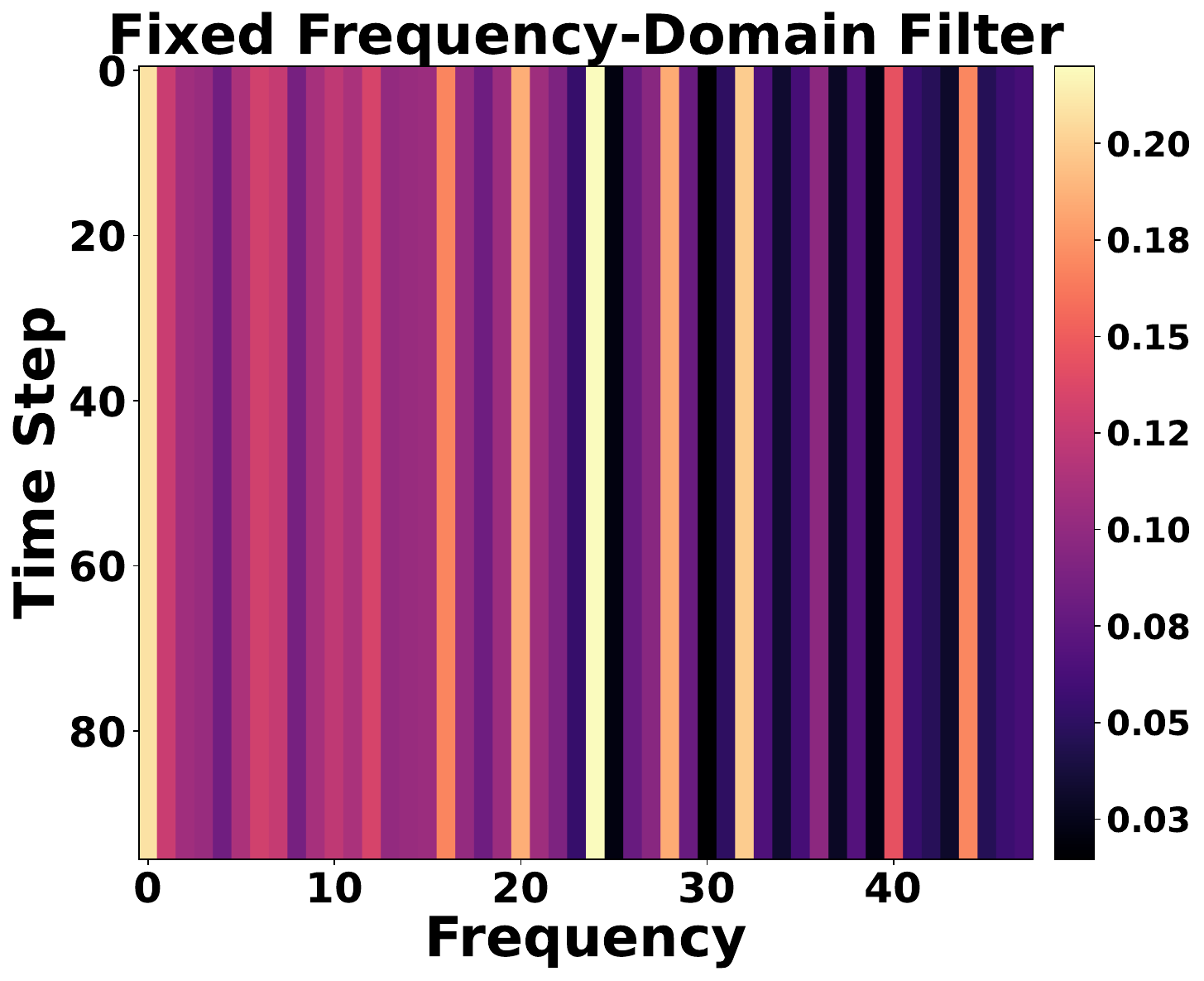}
        \caption{Fixed on ETTh1}
        \label{fig:etth1_fixed_app}
    \end{subfigure}
    \hfill
    \begin{subfigure}[t]{0.485\linewidth}
        \centering
        \includegraphics[width=\linewidth]
        {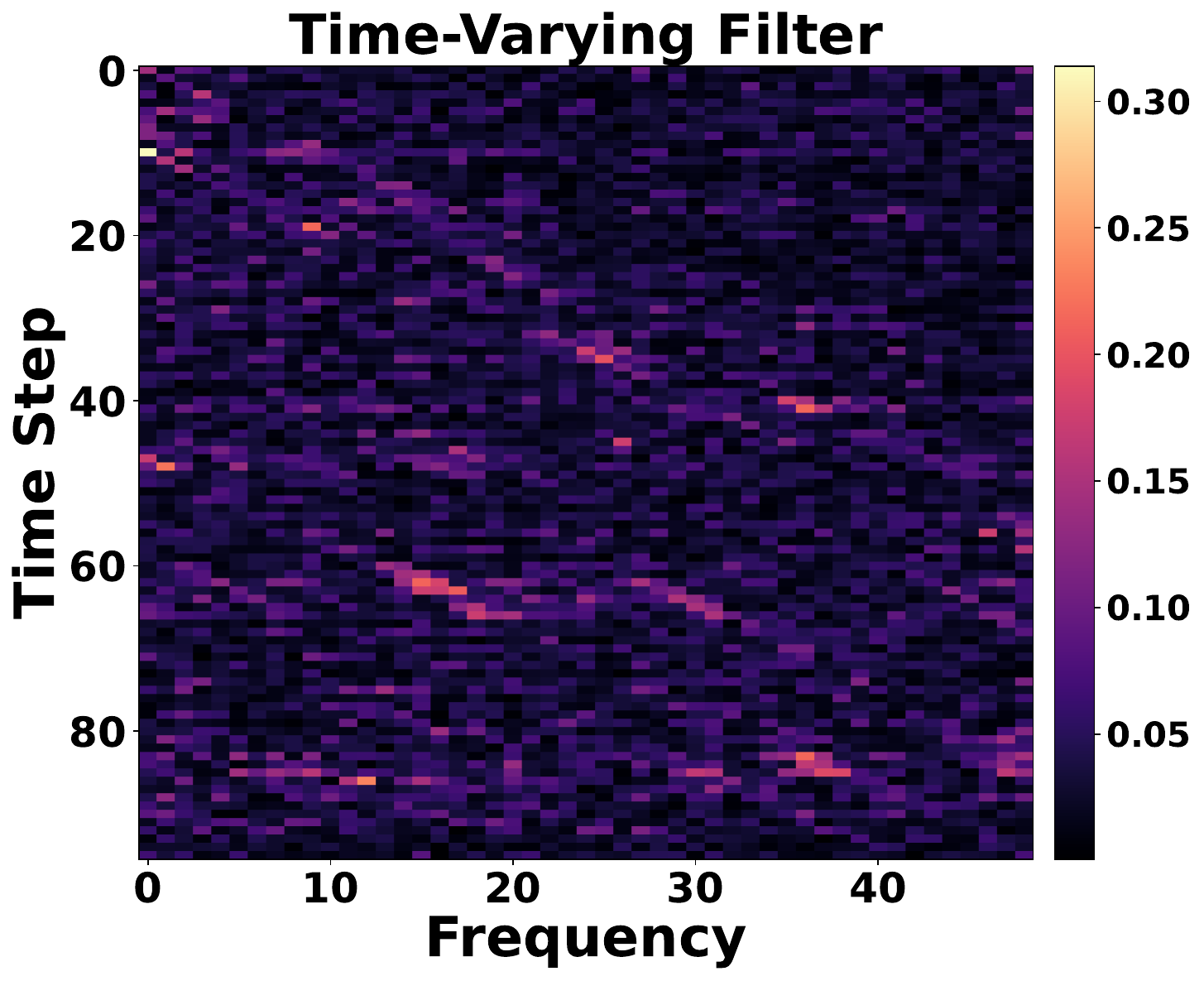}
        \caption{TV on ETTh1}
        \label{fig:etth1_tv_app}
    \end{subfigure}
    \begin{subfigure}[t]{0.485\linewidth}
        \centering
        \includegraphics[width=\linewidth]
        {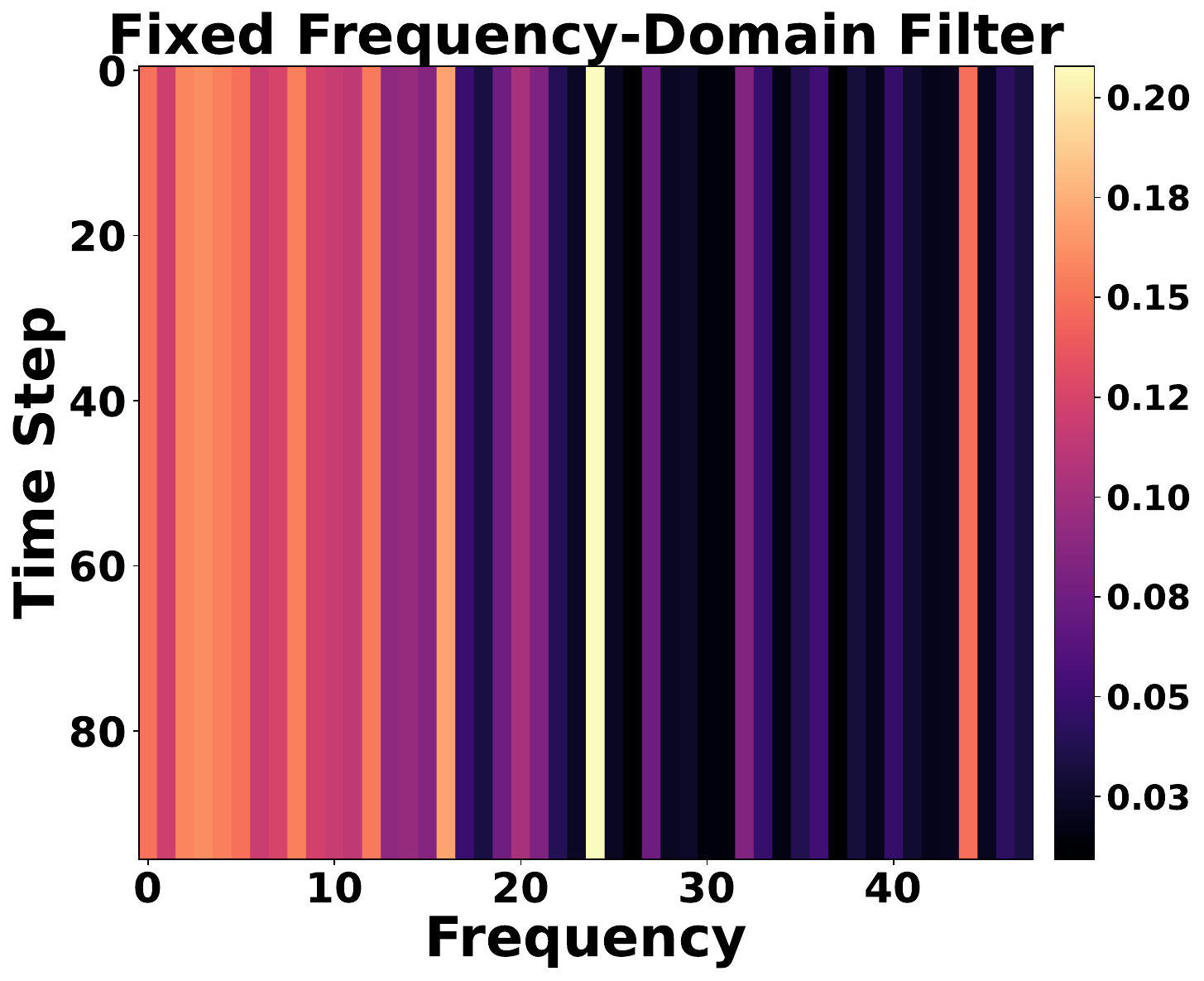}
        \caption{Fixed on ETTh2}
        \label{fig:etth2_fixed_app}
    \end{subfigure}
    \hfill
    \begin{subfigure}[t]{0.485\linewidth}
        \centering
        \includegraphics[width=\linewidth]
        {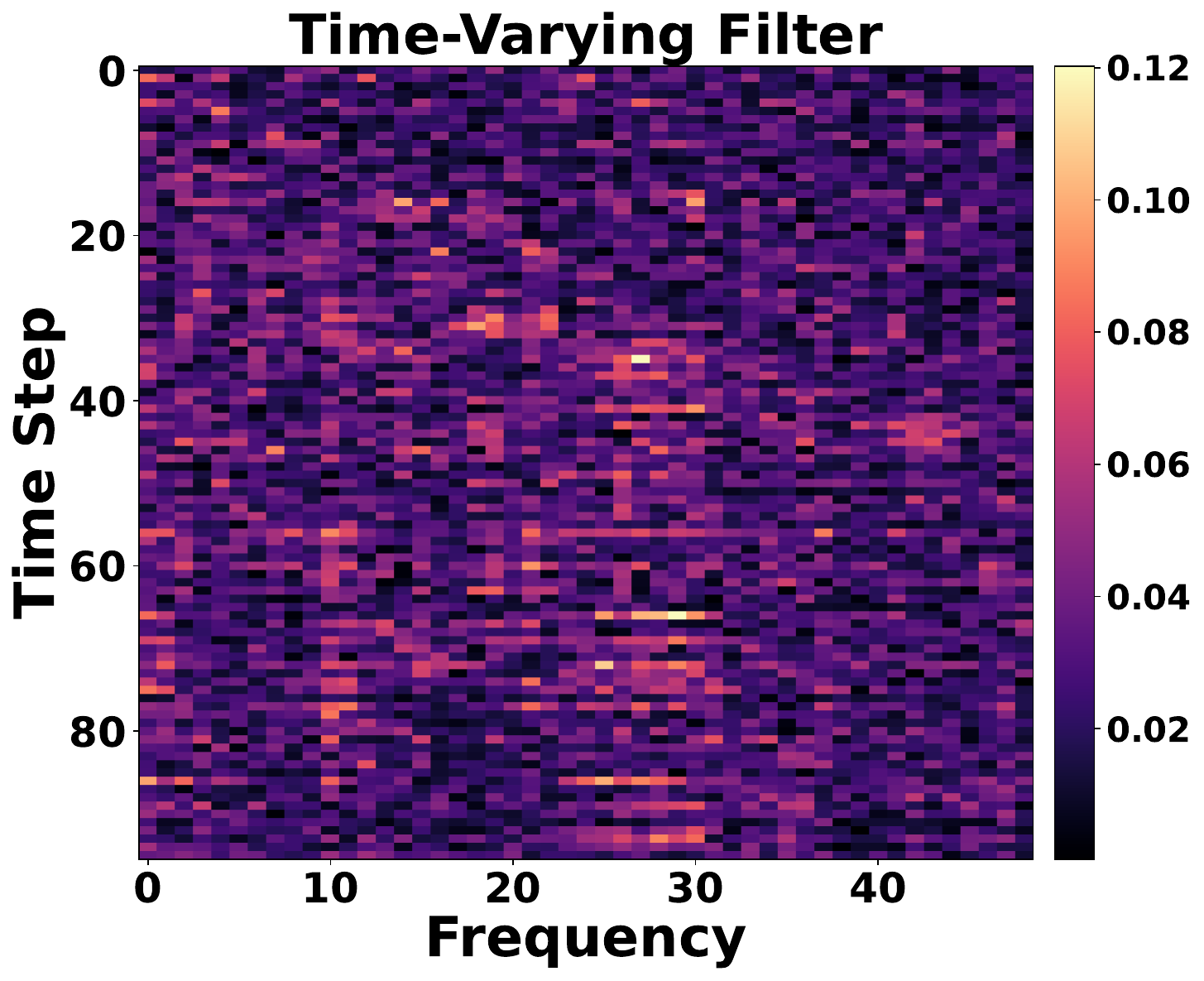}
        \caption{TV on ETTh2}
        \label{fig:etth2_tv_app}
    \end{subfigure}
    \caption{
        Visualization of learned graph spectral filters on ECL, ETTh1,
        and ETTh2. The horizontal and vertical axes denote spectral bands
        and time steps, respectively ($L=96$, $H=96$). ``Fixed'' refers
        to the static frequency-domain filter \cite{yi2024filternet},
        while ``TV'' denotes our time-varying filter.
    }
    \label{Visu_filter_app}
\end{wrapfigure}

To provide an intuitive interpretation of the TVCF formulated in Eq. \ref{gft_igft}, Figure \ref{Visu_filter_app} visualizes the learned spectral weights of both the Fixed Filter and TV Filter on the three datasets ($L=H=96$).

We observe a stark contrast in the spectral learning patterns. The \textbf{Fixed Filter} (Figure \ref{Visu_filter_app} (a, c, e)) manifests a static ``vertical striping'' pattern, indicating that it assigns identical spectral weights across all time steps. This approach inherently assumes temporal invariance, which is often incompatible with real-world dynamics. For instance, electricity load profiles typically exhibit distinct temporal shifts, characterized by surges during peak evening hours and recessions during off-peak dawn intervals; a static filter fails to differentiate these phase-dependent spectral characteristics. 

In contrast, our \textbf{Time-Varying (TV) Filter} (Figure \ref{Visu_filter_app} (b, d, f)) generates a heterogeneous heatmap with dynamic weight distributions. This diversity signifies that the model successfully allocates time-specific spectral learners, dynamically modulating the importance of frequency bands at each time step. Consequently, the TV Filter can promptly amplify critical spectral components relevant to the current state, thereby preserving the fidelity of local temporal trends and enhancing the model's resilience against the non-stationary distribution shifts inherent in complex multivariate systems.

    
    

\subsection{Analysis of Clustering Performance}\label{clustering_app}
\subsubsection{Benchmarking Against Channel Clustering Paradigms}\label{clustering_app_1}
To strictly validate the superiority of our clustering strategy, we benchmarked TVTS against state-of-the-art channel learning baselines, specifically DUET \cite{qiu2025duet} and BIM$^3$ \cite{gao2025bidirectional} (results detailed in Table \ref{overall_clustering_app}). These methods predominantly rely on linear pattern extractors to capture temporal features, coupled with Euclidean-based metric learning to perform soft clustering in the frequency under predefined similarity assumptions.

Extensive experiments across six datasets reveal that TVTS maintains a commanding lead, securing the best performance in \textbf{29} (MSE) and \textbf{28} (MAE) out of 30 cases. This dominance is consistent across varying dimensionalities, from low-variate scenarios to high-dimensional environments like ECL. Quantitatively, on the ETTm1 dataset, TVTS achieves an average MSE of \textbf{0.375}, reducing error by \textbf{3.1\%} compared to the strongest baseline, BIM$^3$. On the larger ECL dataset, the improvement is even more pronounced with an average MSE of \textbf{0.157}, marking an \textbf{8.2\%} reduction relative to BIM$^3$.

These results corroborate our hypothesis regarding the limitations of existing paradigms. The linear time-pattern learning in baselines often yields rigid representations that fail to capture temporal dynamics. Furthermore, their reliance on Euclidean distance tends to capture magnitude proximity while overlooking directional dependencies. In contrast, TVTS leverages the TVCF module to extract dynamic spectral features. Notably, by adopting cosine-based similarity in the DGC module, we prioritize the directional consistency of channel trends rather than mere geometric distance, thereby constructing a more semantic and predictive topology.

\begin{figure}[t]
	\centering
    \subfloat[BIM$^3$ on ETTh1]{
		\includegraphics[scale=0.38]{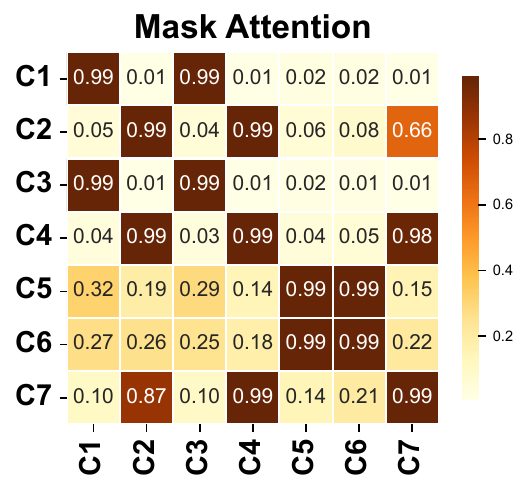}
	}%
    \subfloat[DUET on ETTh1]{
		\includegraphics[scale=0.38]{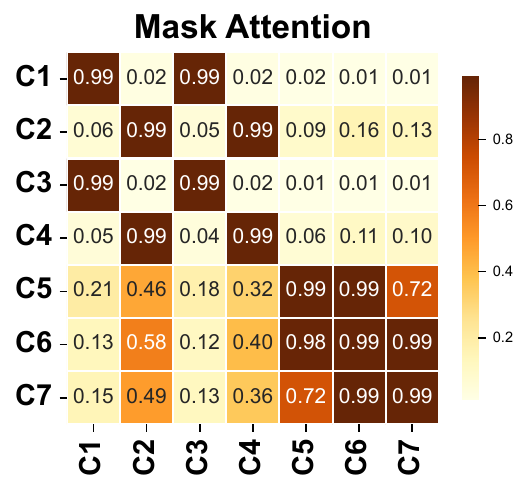}
	}%
    \subfloat[BIM$^3$ on ETTm1]{
		\includegraphics[scale=0.38]{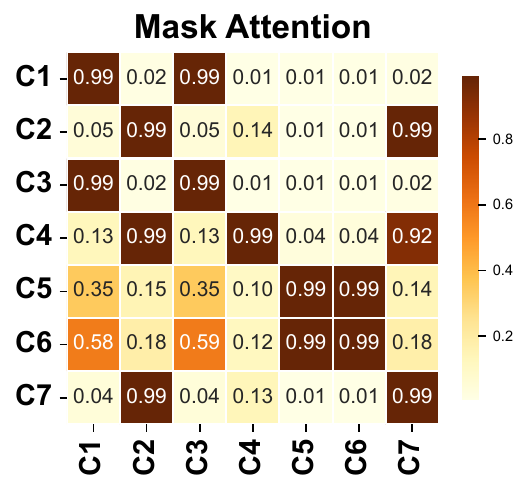}
	}%
    \subfloat[DUET on ETTm1]{
		\includegraphics[scale=0.38]{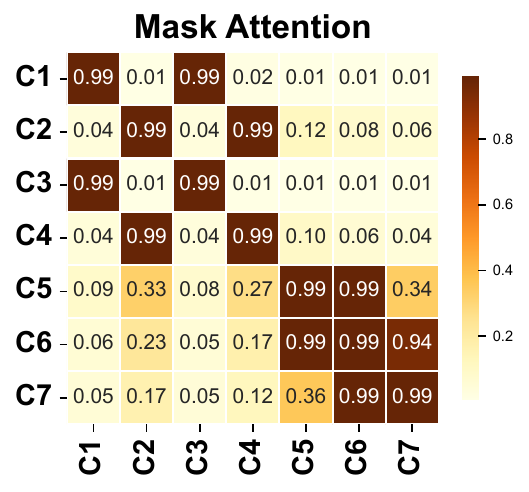}
	}%
 \vspace{-0.3em}
     \subfloat[BIM$^3$ on PEMS04]{
		\includegraphics[scale=0.355]{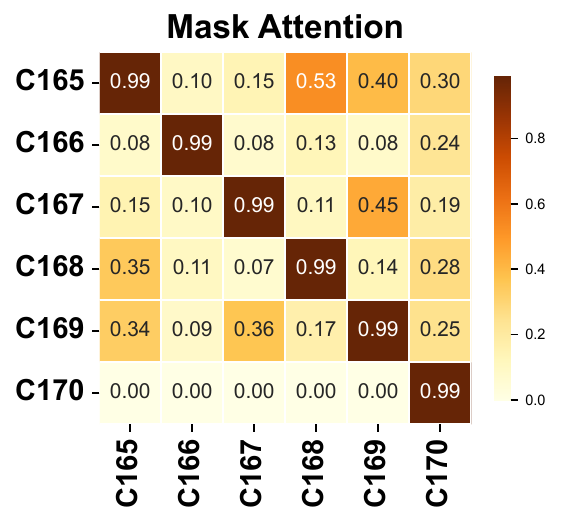}
	}%
      \subfloat[BIM$^3$ on PEMS04]{
		\includegraphics[scale=0.355]{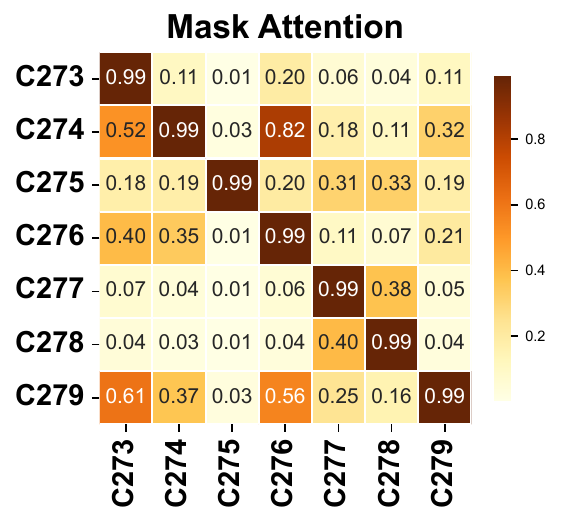}
	}%
    \subfloat[DUET on PEMS04]{
		\includegraphics[scale=0.355]{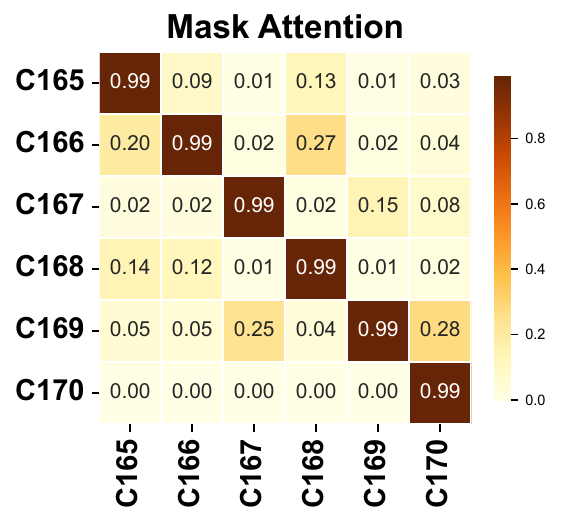}
	}%
     \subfloat[DUET on PEMS04]{
		\includegraphics[scale=0.355]{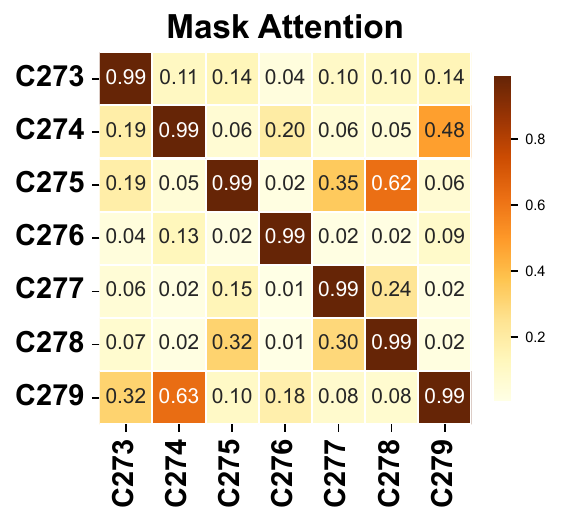}
	}%
 \vspace{-0.3em}
    \subfloat[BIM$^3$ on PEMS08]{
		\includegraphics[scale=0.36]{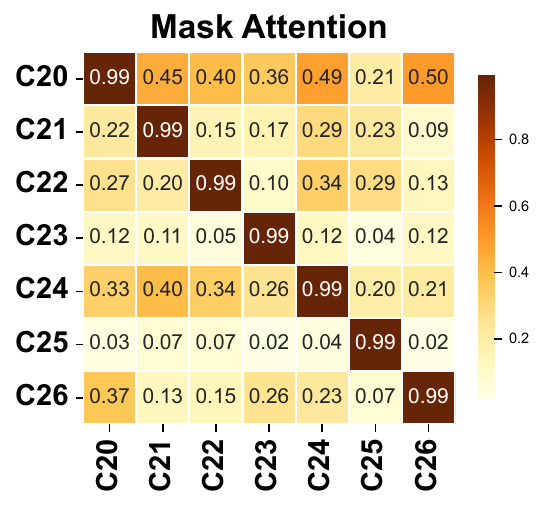}
	}%
      \subfloat[BIM$^3$ on PEMS08]{
		\includegraphics[scale=0.36]{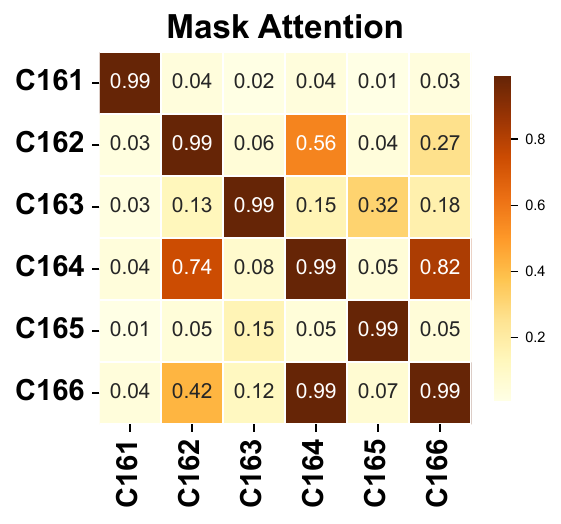}
	}%
    \subfloat[DUET on PEMS08]{
		\includegraphics[scale=0.36]{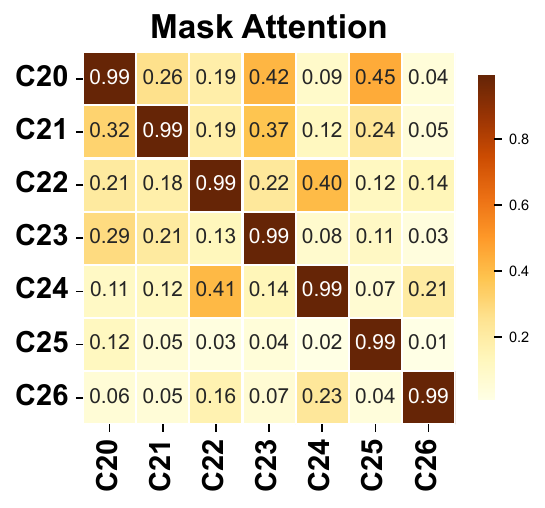}
	}%
     \subfloat[DUET on PEMS08]{
		\includegraphics[scale=0.36]{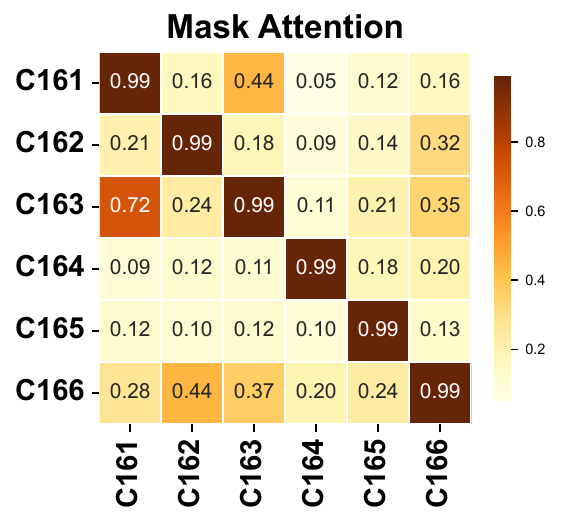}
	}%
	\centering
    \caption{Visualization of channel dependency masks learned by BIM$^3$ and DUET. Note the strictly symmetric diagonal patterns characteristic of distance-based metric learning, which implies these models capture undirected rather than directional dependencies.}
	\label{baseline_channel_mask_app}
\end{figure}
\subsubsection{Visualization of Clustering Weights.}\label{channel_mask_att_app}
\paragraph{\textbf{Visualization of Baseline Channel Masks.}}
Figure \ref{baseline_channel_mask_app} visualizes the channel mask attention matrices learned by the state-of-the-art clustering baselines, DUET \cite{qiu2025duet} and BIM$^3$ \cite{gao2025bidirectional}, across multiple datasets (ETTh1 (N=1-7), ETTm1 (N=1-7), PEMS04 (N=165-170), and PEMS08 (N=161-166)). A ubiquitous characteristic observed across all cases is the strictly symmetric diagonal structure of the feature matrices. This phenomenon stems from the fundamental reliance of these methods on distance-based metric learning (specifically Euclidean or Mahalanobis distance) to measure channel similarity \cite{qiu2025duet}. Such metrics inherently satisfy the symmetry axiom ($d(x,y) = d(y,x)$), forcing the models to learn bidirectional and undirected representations. Consequently, while these baselines effectively cluster variables with similar magnitudes, they theoretically fail to capture the anisotropic (directional) non-reciprocal dependencies, such as traffic propagation, that are critical for interpreting complex multivariate dynamics.

\begin{figure}[t]
	\centering
 
   \subfloat[ETTm1 (N=1-7)]{
		\includegraphics[scale=0.36]{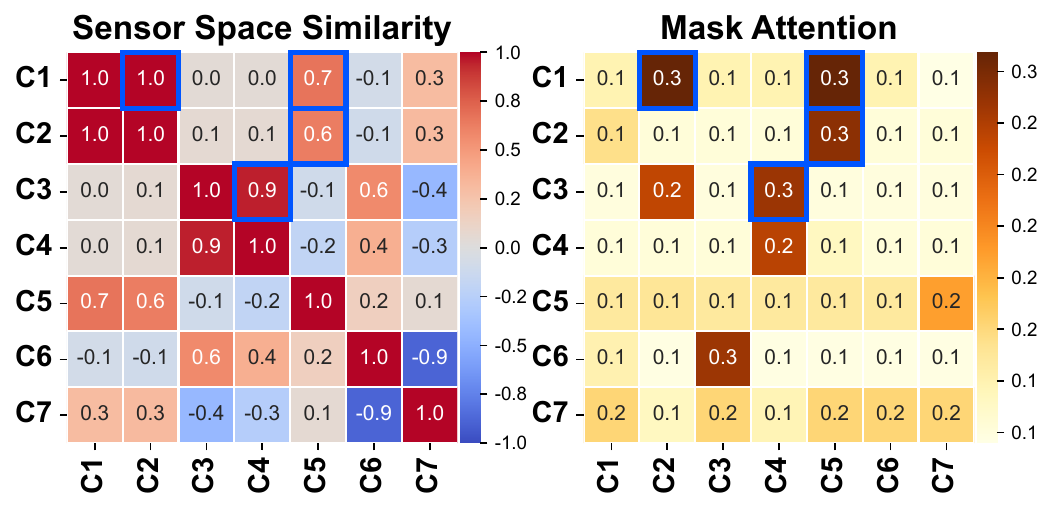}
	}%
    \subfloat[PEMS04 (N=165-170)]{
		\includegraphics[scale=0.36]{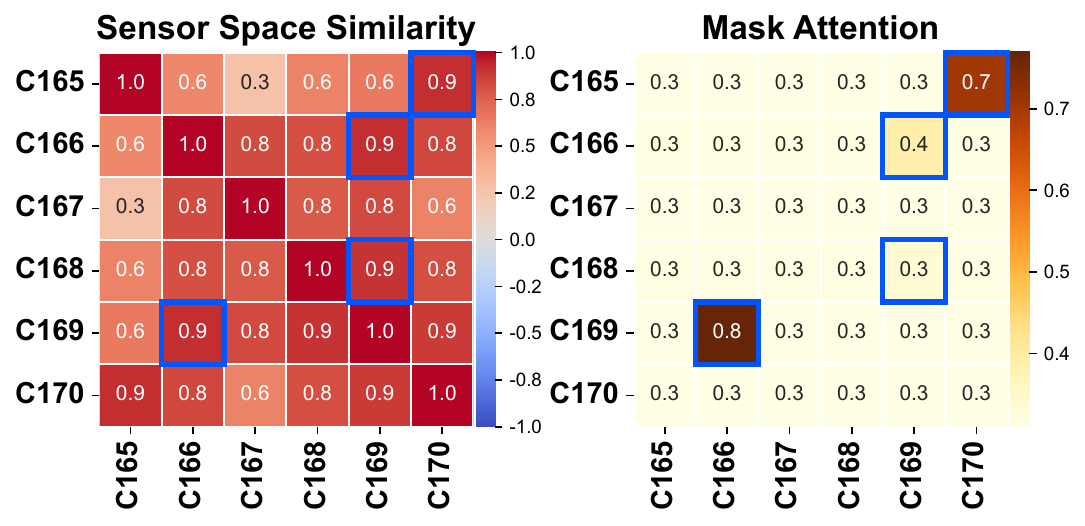}
	}%
 \vspace{-0.3em}
  	\subfloat[PEMS04 (N=273-279)]{
		\includegraphics[scale=0.36]{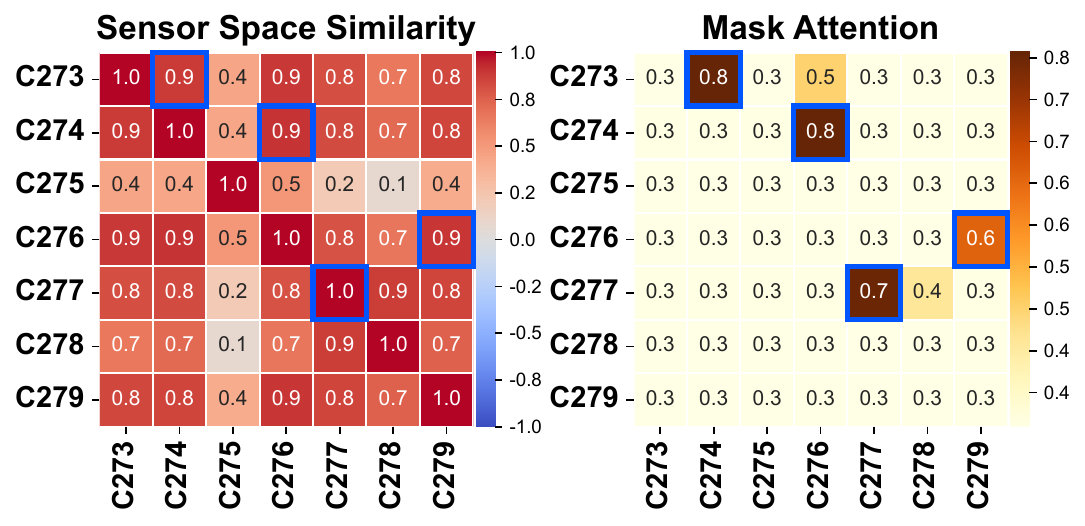}
  }
 	\subfloat[PEMS07 (N=299-306)]{
		\includegraphics[scale=0.36]{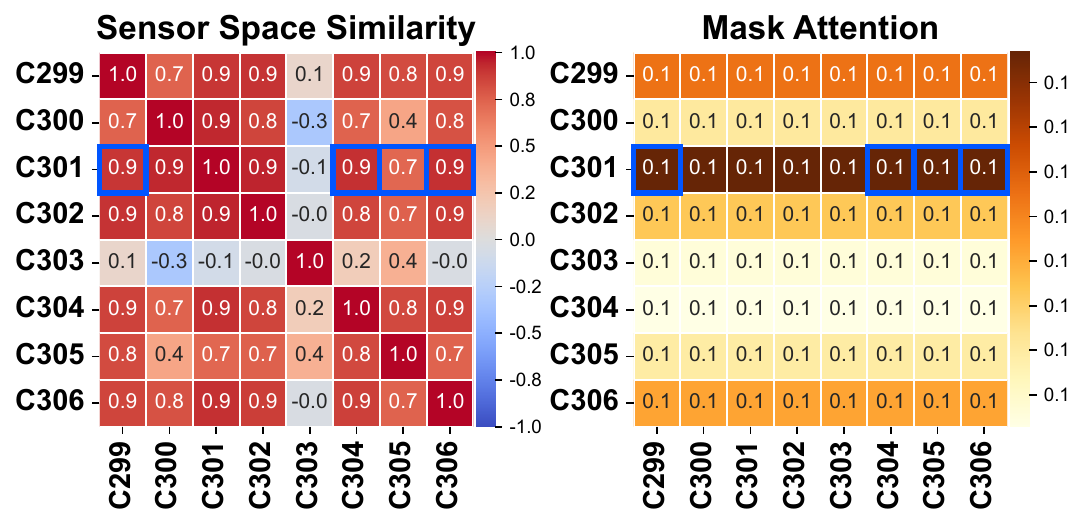}
	}%
 \vspace{-0.3em}
   	\subfloat[PEMS08 (N=20-26)]{
		\includegraphics[scale=0.36]{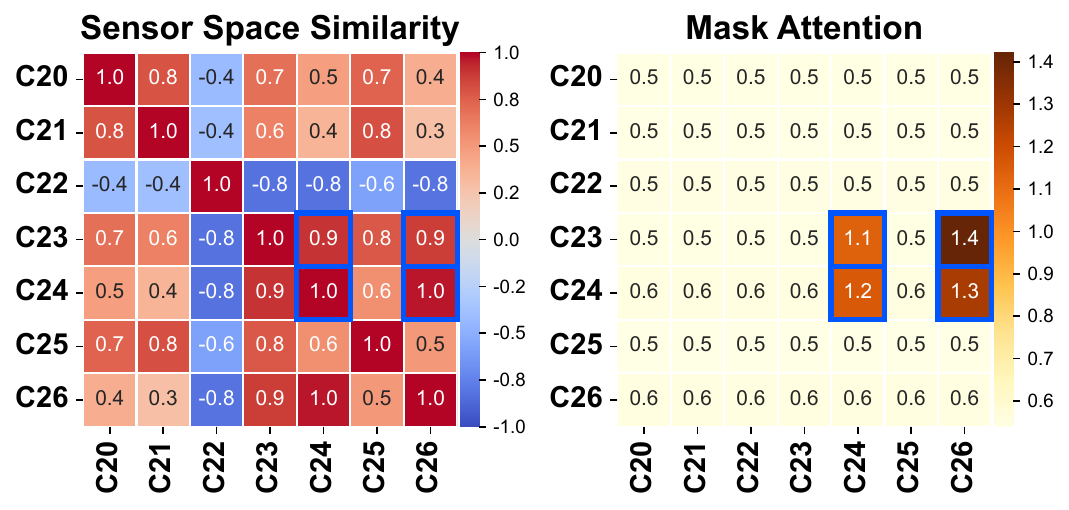}
	}%
     \subfloat[PEMS08 (N=161-166)]{
		\includegraphics[scale=0.36]{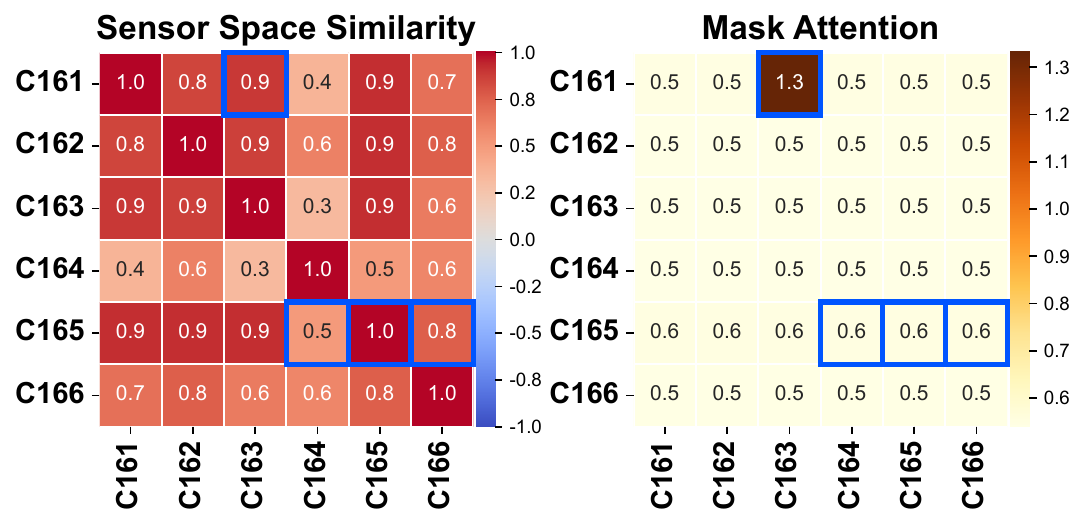}
	}%
	\centering
    \caption{Additional topological visualizations across diverse datasets. In each subfigure, the left panel displays the static, symmetric sensor similarity, while the right panel illustrates the learned Geometric Clustering Mask Attention. The results consistently highlight the model's capability to extract sparse and anisotropic dependency flows from dense, static correlations.}
	\label{channel_show_attentioon_app}
\end{figure}

\paragraph{\textbf{Extended Visualization of DGC Channel Masks.}} To further substantiate the robustness of our topological learning, we present extended visualizations of the Geometric Clustering Mask Attention across the ETTm1, PEMS04, PEMS07, and PEMS08 datasets in Figure \ref{channel_show_attentioon_app}. Consistent with the observations in the main text, a distinct contrast remains evident across all scenarios: the static sensor space similarities (left panels) exhibit dense, symmetric patterns, reflecting inherent correlations but high redundancy. In stark contrast, the learned DGC masks (right panels) demonstrate significant sparsity and anisotropy. By breaking the symmetry constraint, the module successfully identifies and amplifies specific directional dependencies (e.g., the asymmetric weights in PEMS07 and PEMS08), thereby effectively pruning noise and reconstructing the latent directed correlation flows required for accurate multivariate modeling.

\begin{figure}[t]
	\centering
   \subfloat[ETTh1 (Similarity)]{
		\includegraphics[scale=0.2]{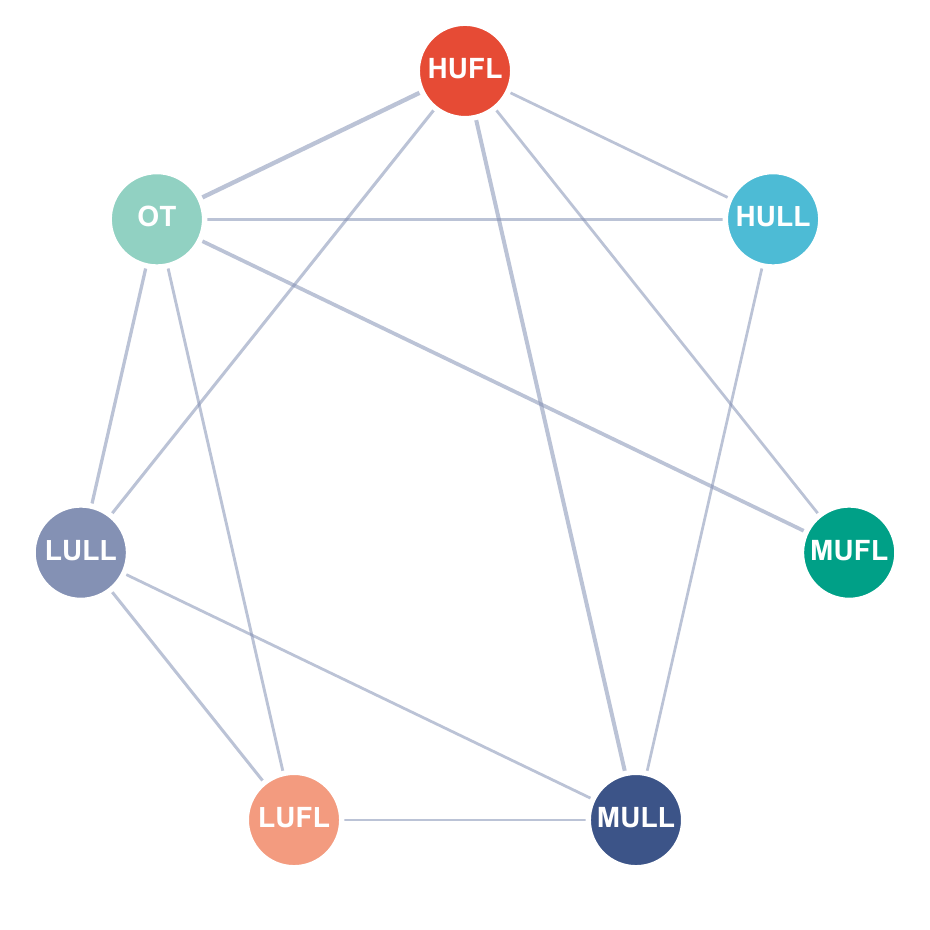}
	}%
    \subfloat[ETTh1 (Directed)]{
		\includegraphics[scale=0.2]{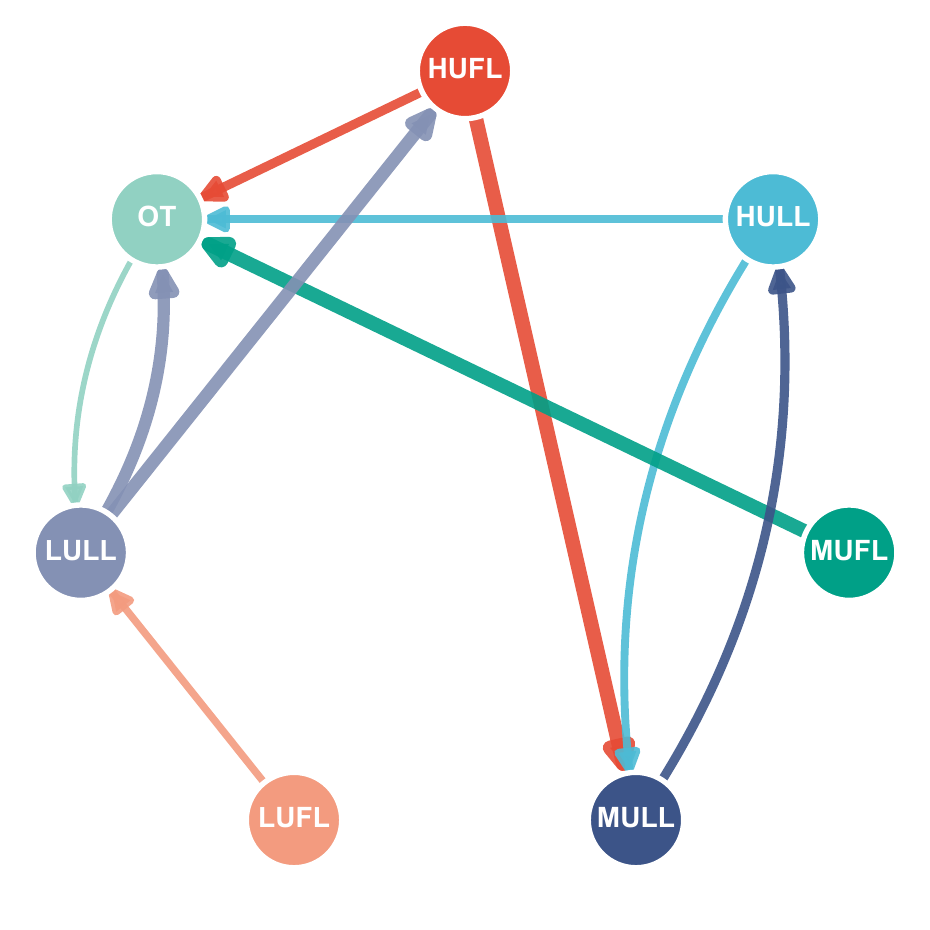}
	}%
    \subfloat[ETTh2 (Similarity)]{
		\includegraphics[scale=0.2]{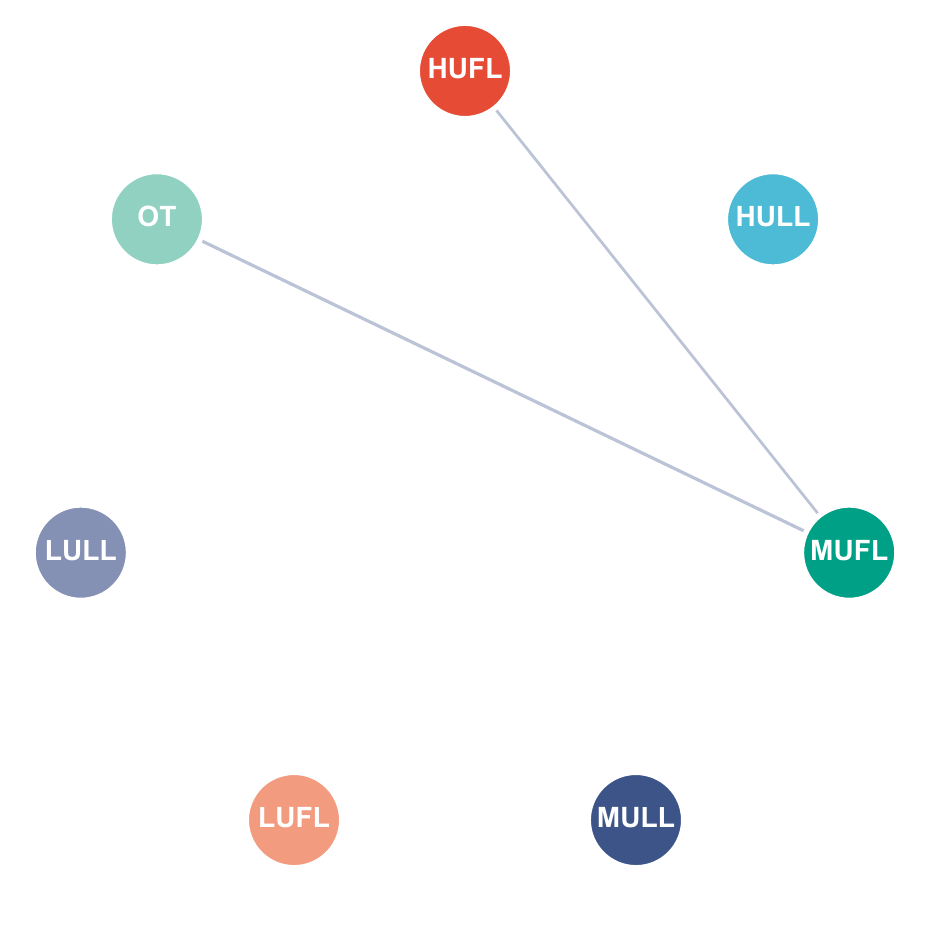}
	}%
    \subfloat[ETTh2 (Directed)]{
		\includegraphics[scale=0.2]{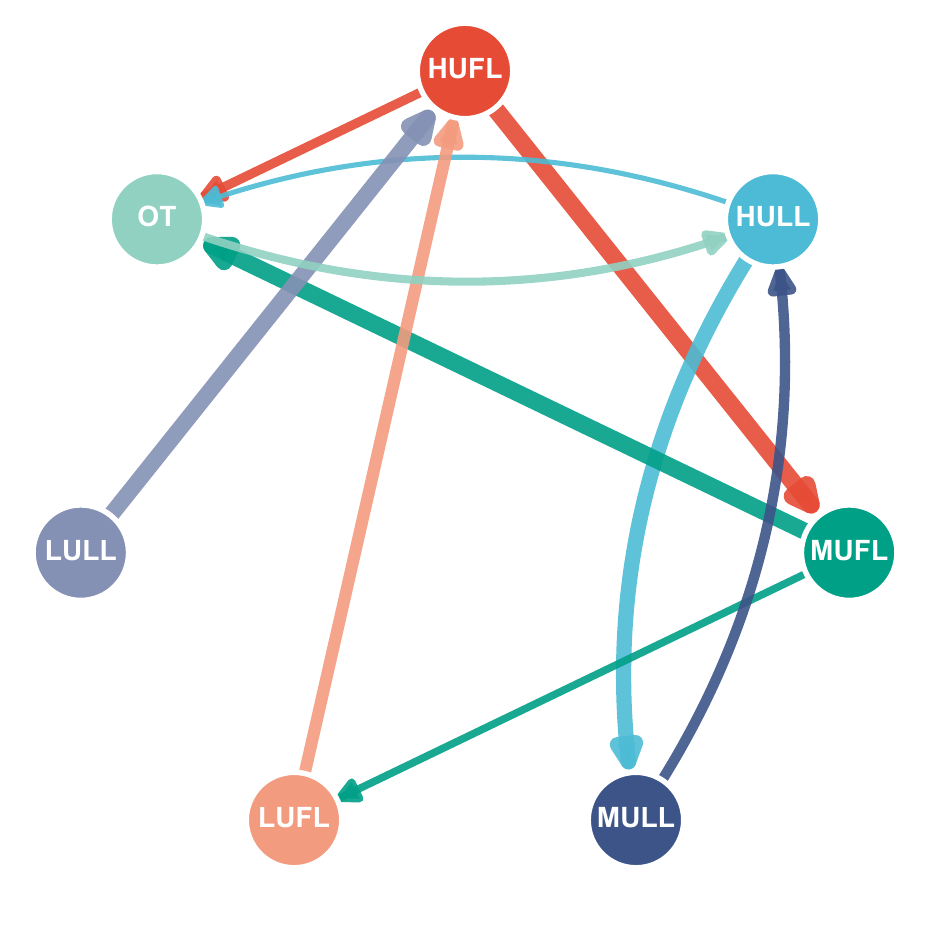}
	}%
 \vspace{-0.3em}
  	\subfloat[ETTm1 (Similarity)]{
		\includegraphics[scale=0.2]{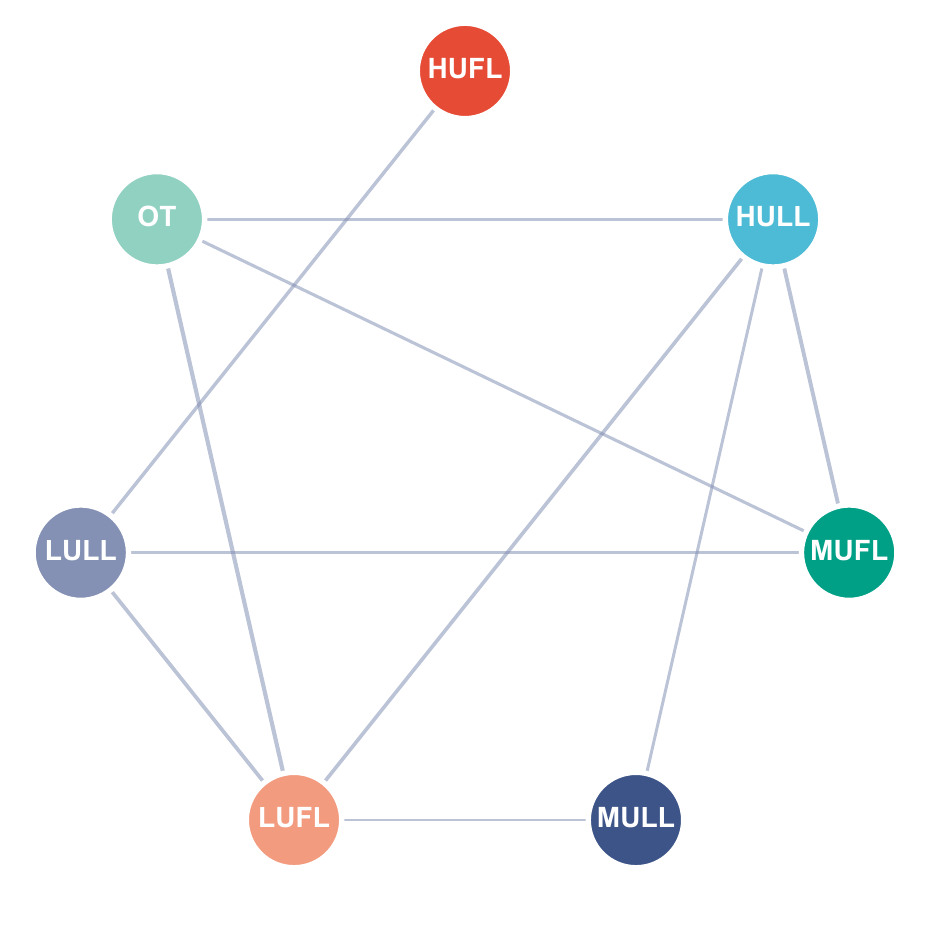}
	}%
    \subfloat[ETTm1 (Directed)]{
		\includegraphics[scale=0.2]{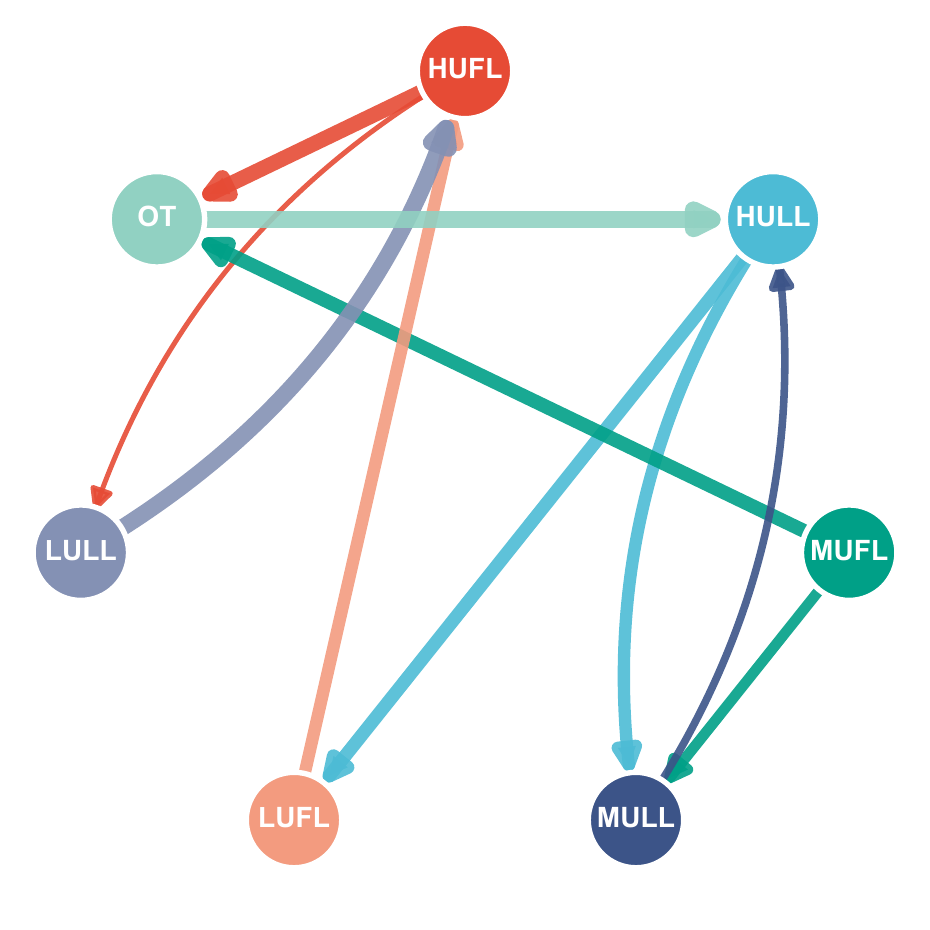}
	}%
    \subfloat[Exchange (Similarity)]{
		\includegraphics[scale=0.2]{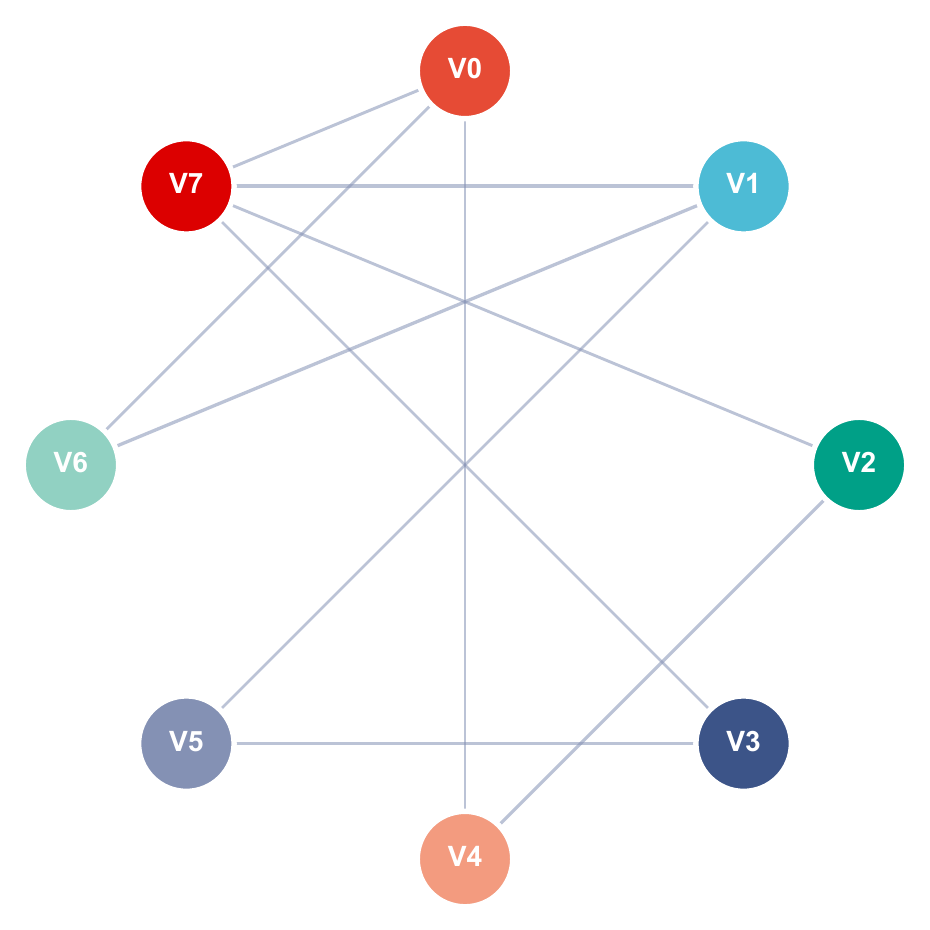}
	}%
    \subfloat[Exchange (Directed)]{
		\includegraphics[scale=0.2]{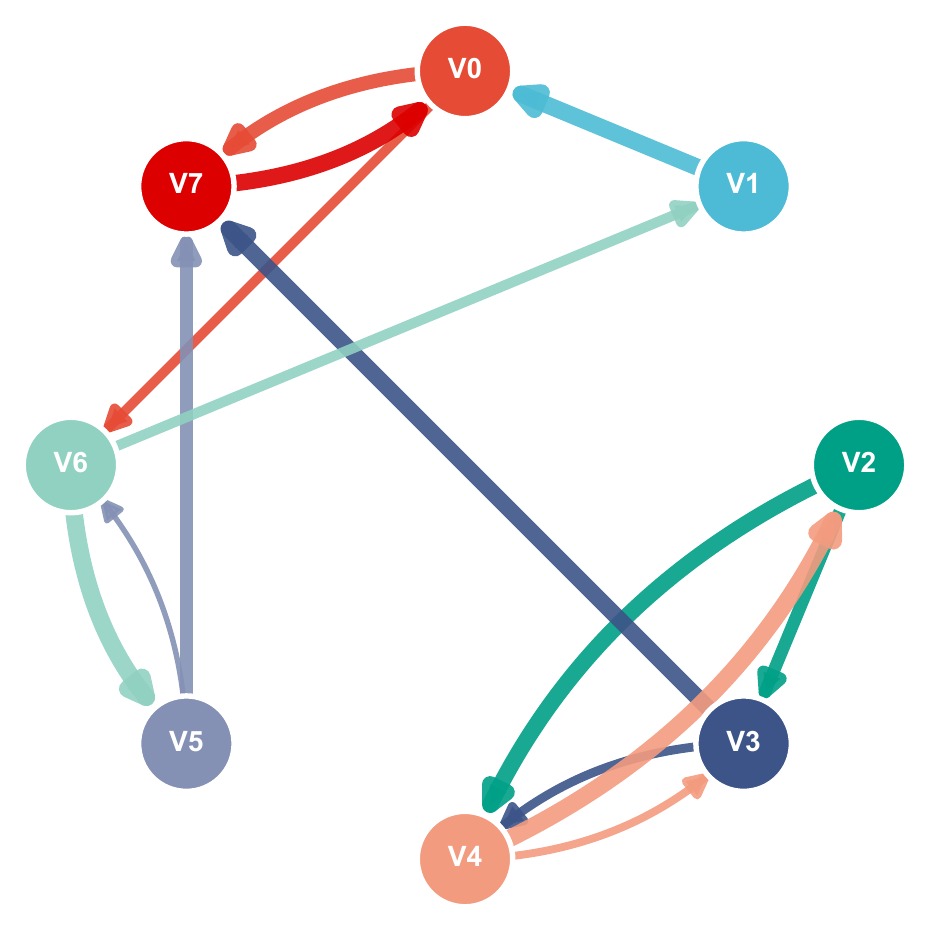}
	}%
    \vspace{-0.3em}
  	\subfloat[ECL (Similarity)]{
		\includegraphics[scale=0.2]{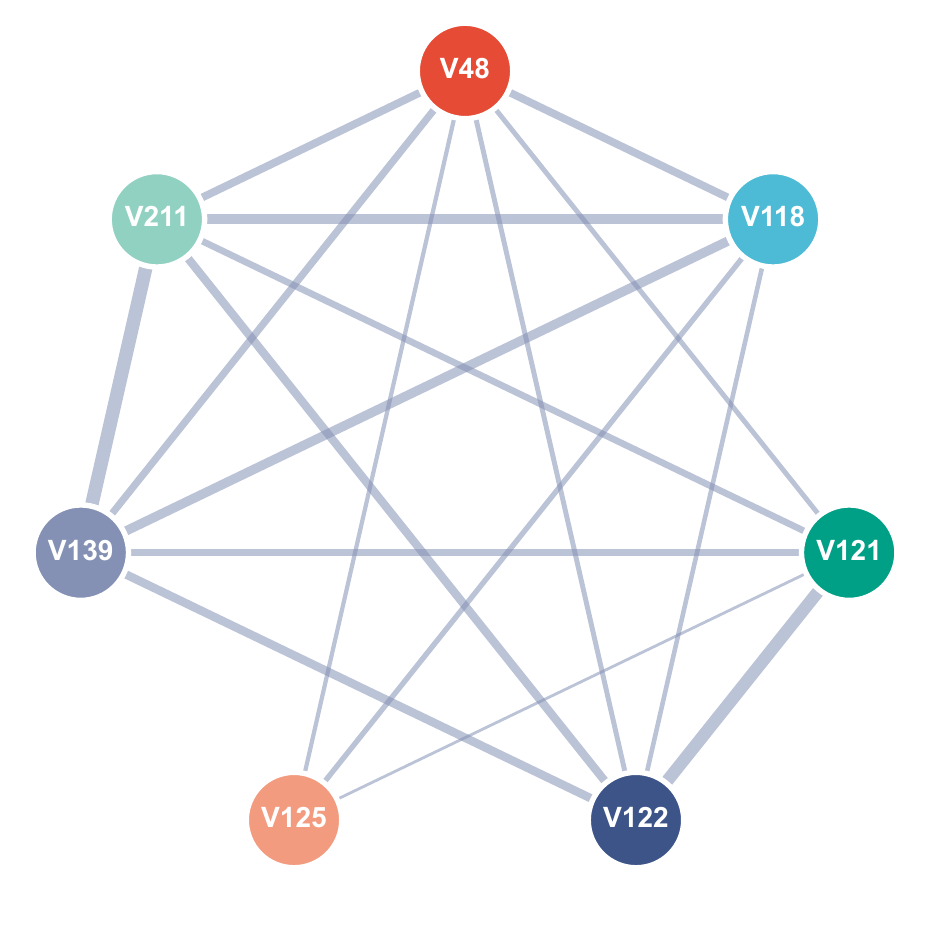}
	}%
    \subfloat[ECL (Directed)]{
		\includegraphics[scale=0.2]{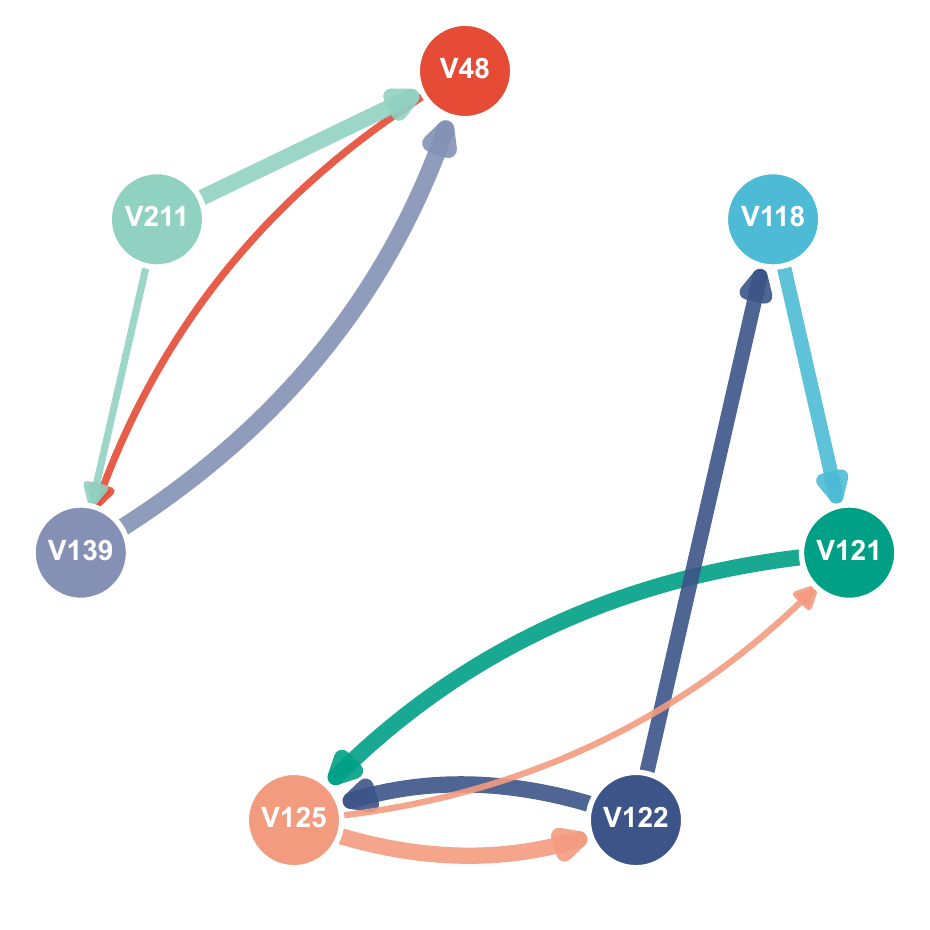}
	}%
    \subfloat[Weather (Similarity)]{
		\includegraphics[scale=0.2]{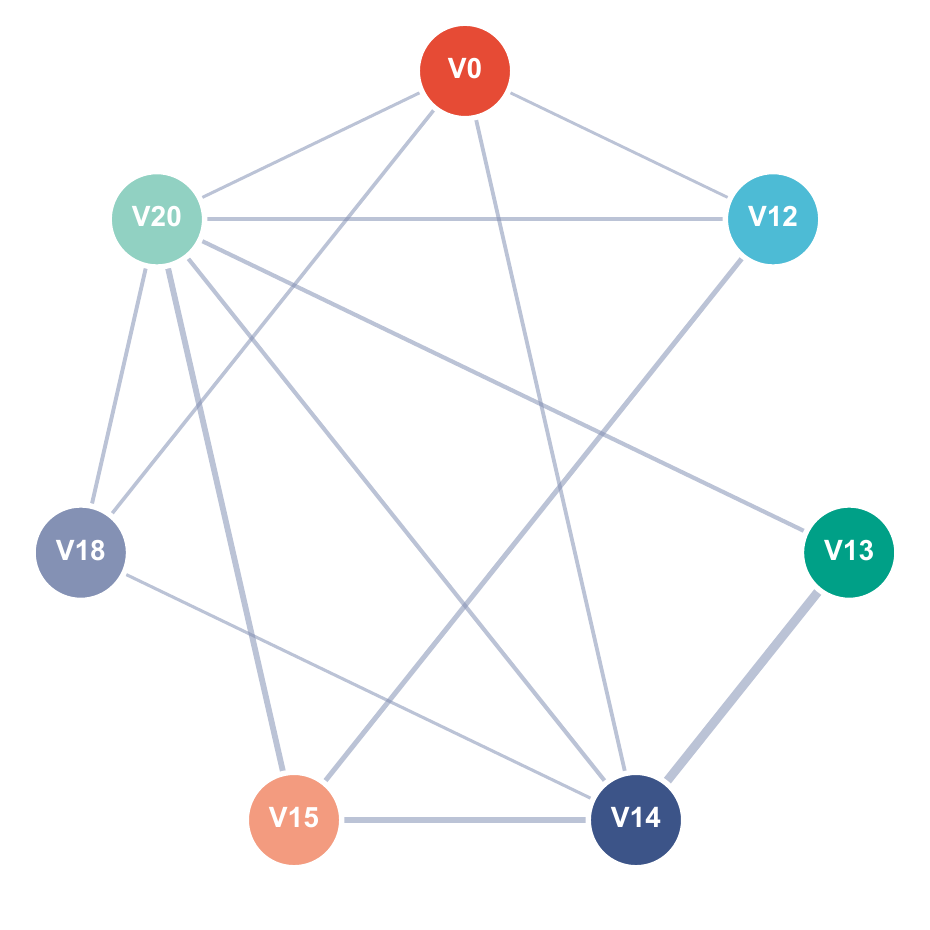}
	}%
    \subfloat[Weather (Directed)]{
		\includegraphics[scale=0.2]{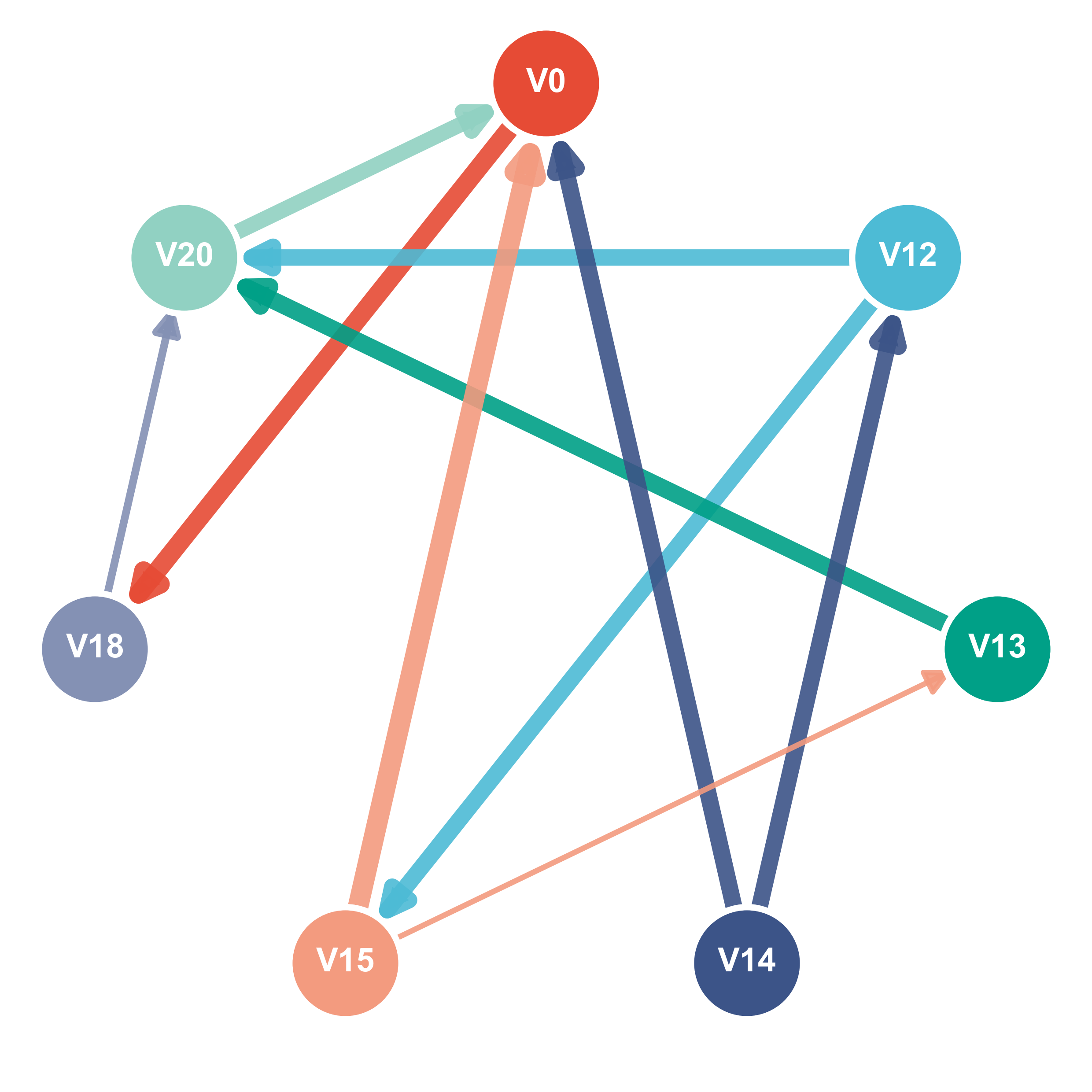}
	}%
     \vspace{-0.3em}
  	\subfloat[PEMS04 (Similarity)]{
		\includegraphics[scale=0.2]{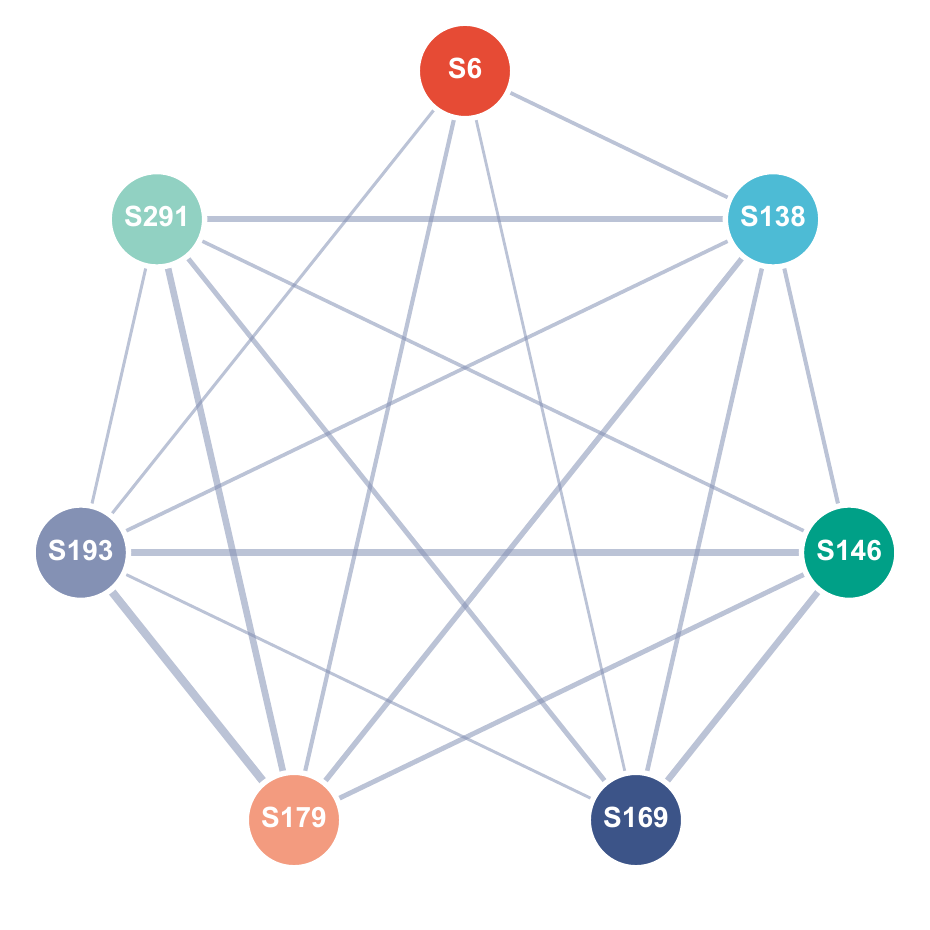}
	}%
    \subfloat[PEMS04 (Directed)]{
		\includegraphics[scale=0.2]{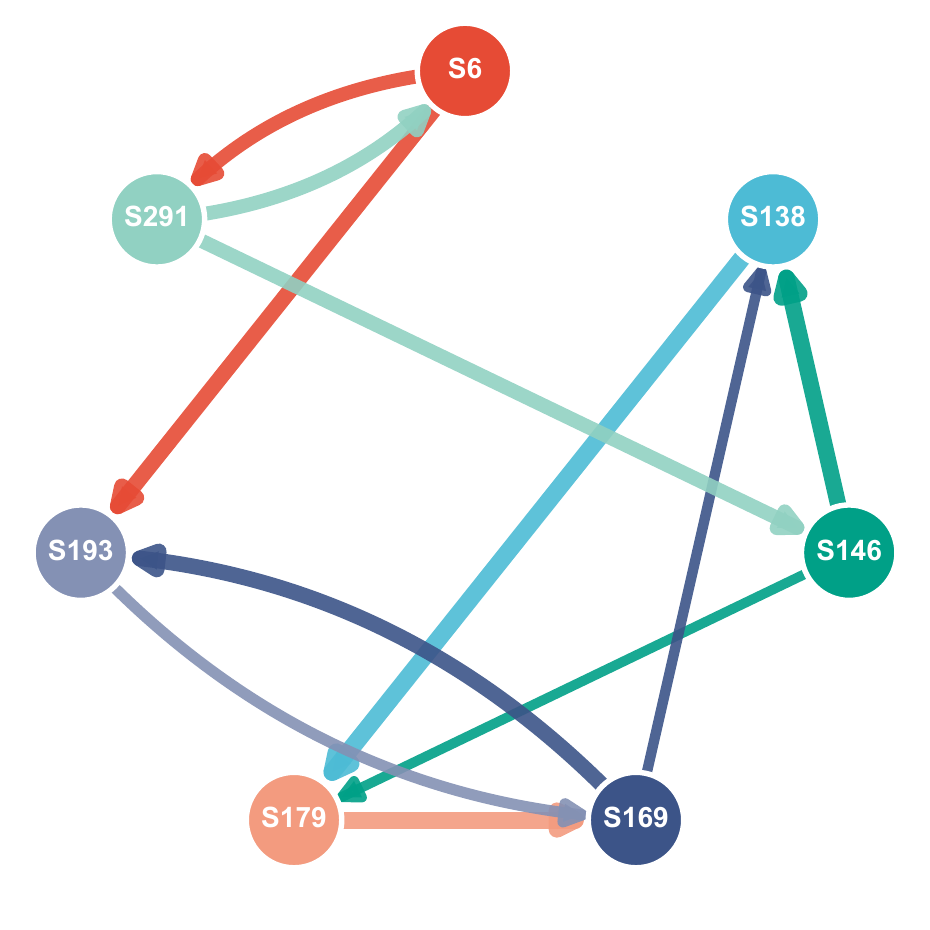}
	}%
    \subfloat[PEMS08 (Similarity)]{
		\includegraphics[scale=0.2]{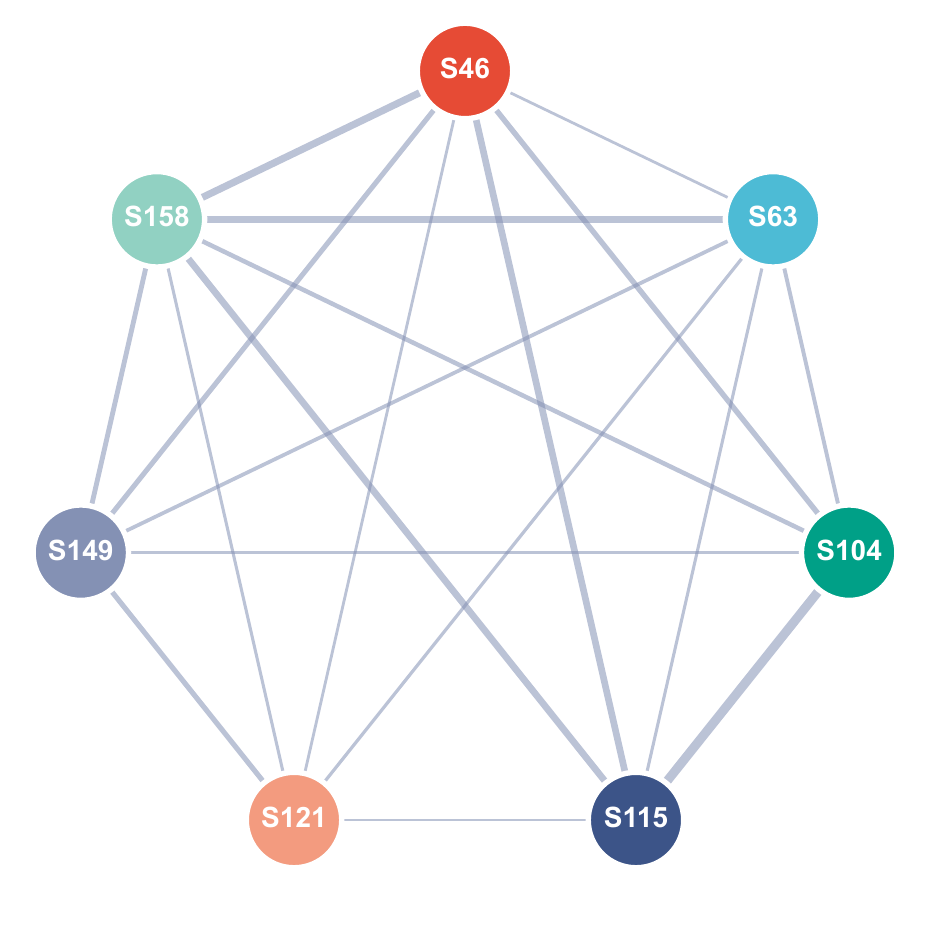}
	}%
    \subfloat[PEMS08 (Directed)]{
		\includegraphics[scale=0.2]{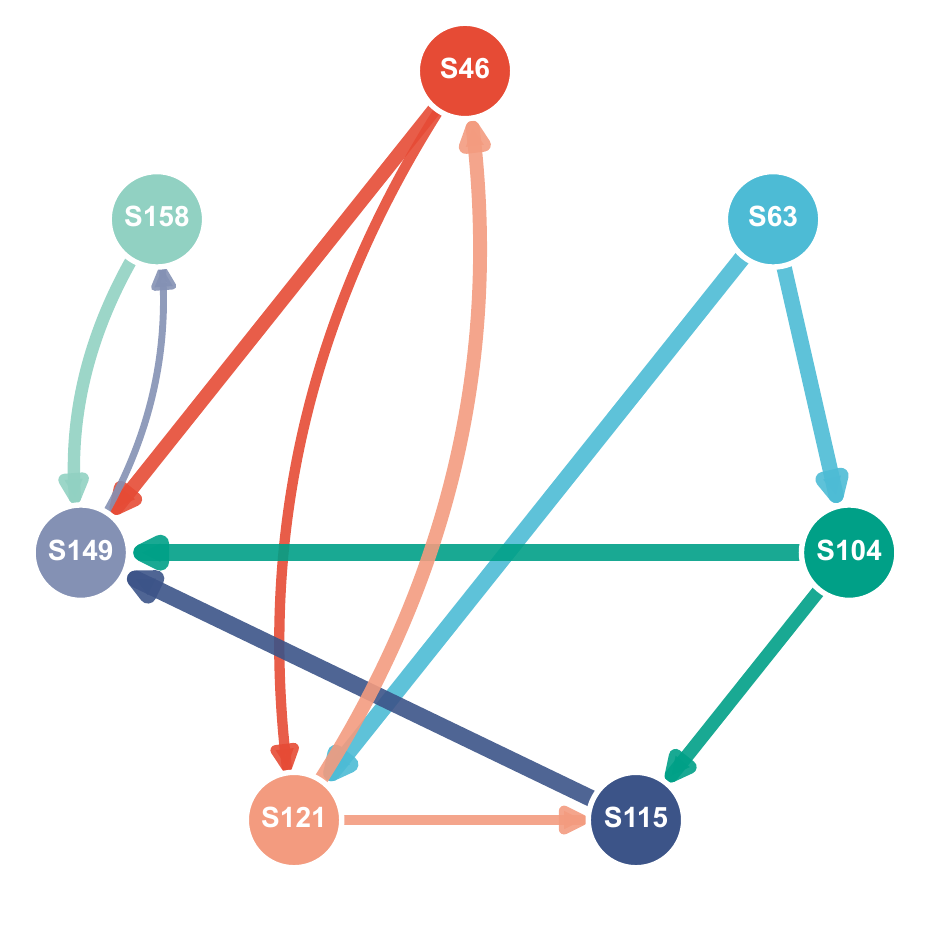}
	}%
	\centering
    \caption{Visualization of static similarity graphs and DGC-learned directed topologies across eight datasets. For each dataset, the left panel shows the symmetric cosine-similarity graph, while the right panel presents the directed topology learned by DGC. Arrow direction denotes dependency orientation, and edge thickness indicates dependency strength.}
	\label{fig:dgc_directed_graph}
\end{figure}

\paragraph{\textbf{Topological Visualization of Directed Dependencies.}}
To provide an intuitive view of the latent geometry learned by DGC, we visualize the reconstructed cross-variable topologies as directed graphs in Figure~\ref{fig:dgc_directed_graph}. For each dataset, the left panel shows the static cosine-similarity graph, which is inherently symmetric and undirected, whereas the right panel presents the sparse directed topology learned by DGC. Arrow direction denotes dependency orientation, while edge thickness encodes dependency strength. Across datasets, similarity graphs form dense reciprocal webs that obscure directional information, whereas DGC produces markedly sparse and anisotropic structures. By decoupling source and target embeddings, DGC relaxes the reciprocity constraint ($\mathbf{A}_{ij}\neq\mathbf{A}_{ji}$) and recovers directional predictive connectivity beyond pairwise correlation. The learned topology is also dataset-dependent: on traffic benchmarks such as PEMS04 and PEMS08, DGC identifies pronounced unidirectional flows consistent with directional traffic propagation; on ETT/ECL/Exchange benchmarks, many relations remain bidirectional but exhibit unequal strengths in opposite directions. This indicates that DGC does not impose arbitrary orientations, but preserves reciprocal interactions while distinguishing their asymmetric influence. Overall, DGC suppresses redundant symmetric correlations and reconstructs latent directional dependencies that benefit multivariate forecasting.

\begin{figure}[t]
	\centering
   \subfloat[ETTh1]{
		\includegraphics[scale=0.17]{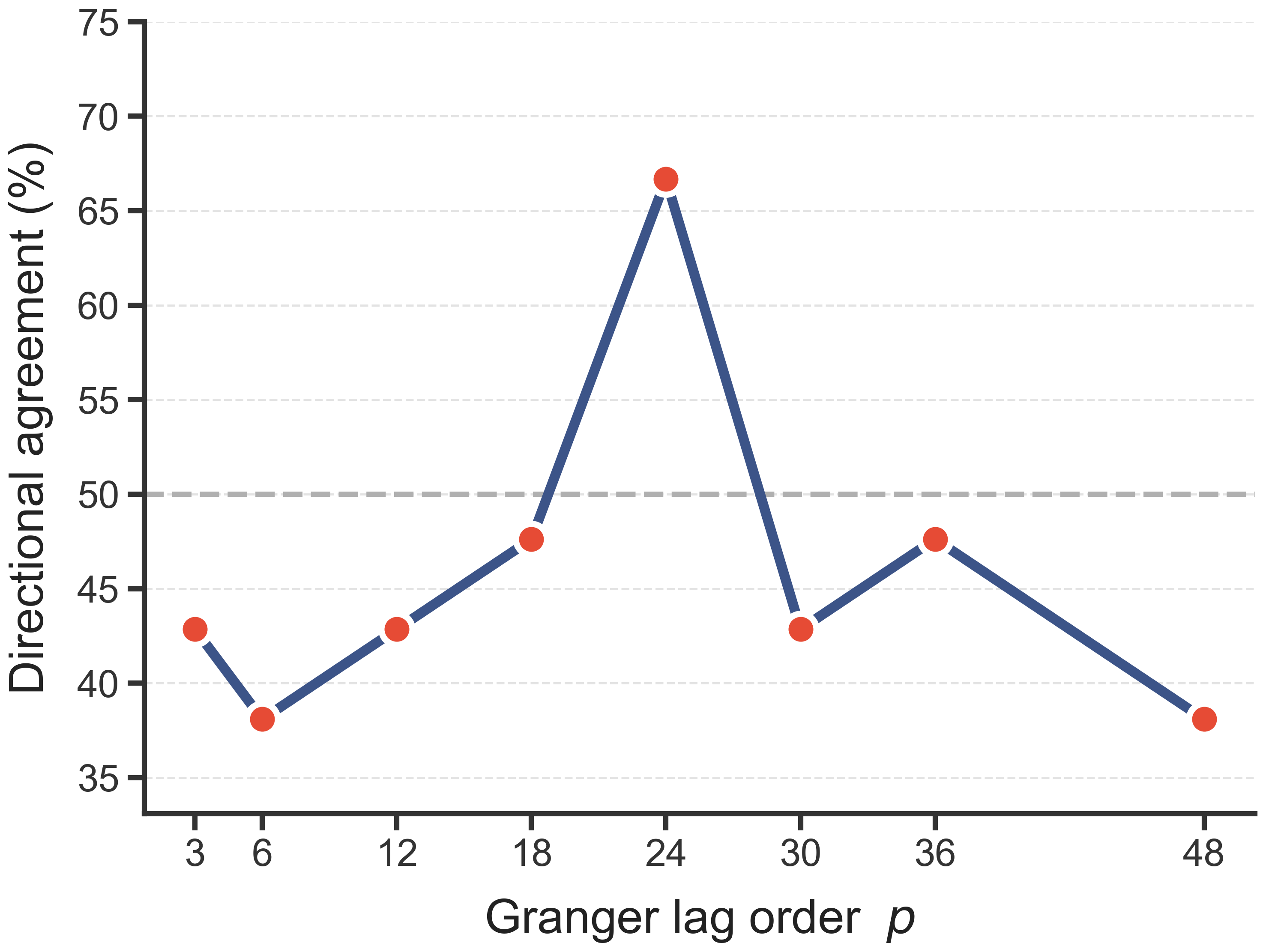}
	}%
    \subfloat[Exchange]{
		\includegraphics[scale=0.17]{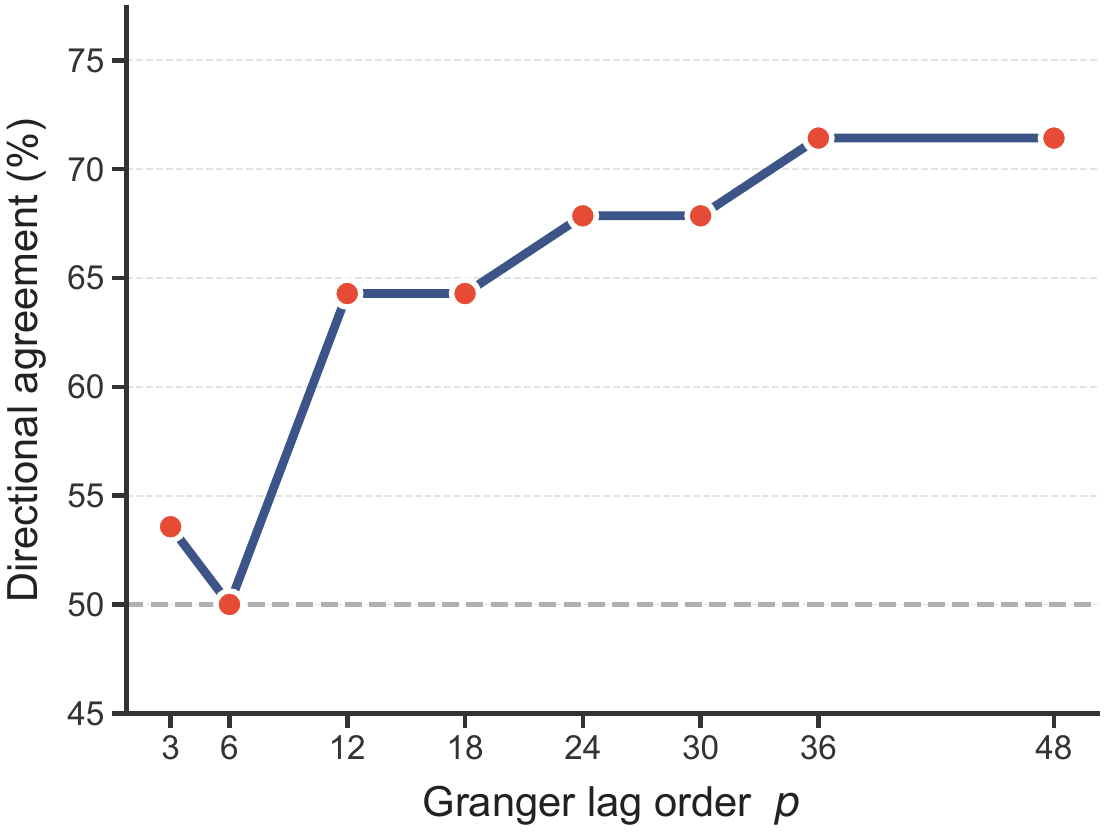}
	}%
    \subfloat[PEMS04]{
		\includegraphics[scale=0.17]{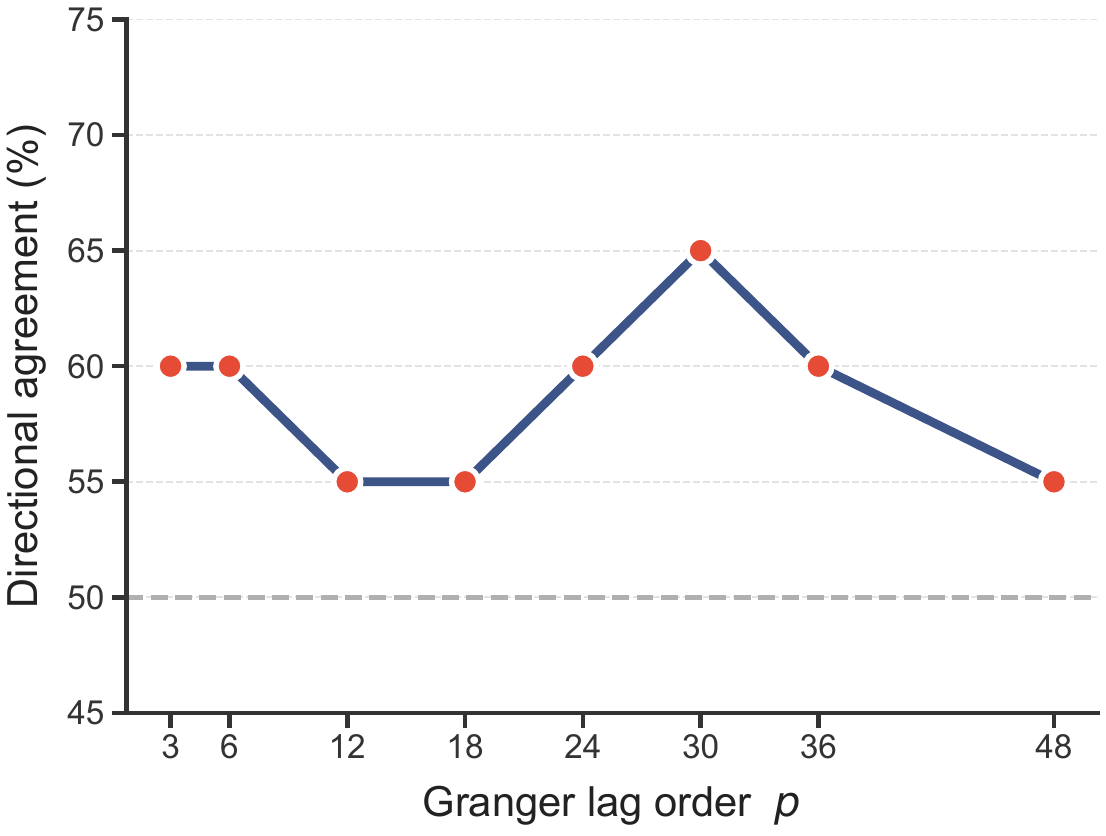}
	}%
    \subfloat[PEMS08]{
		\includegraphics[scale=0.17]{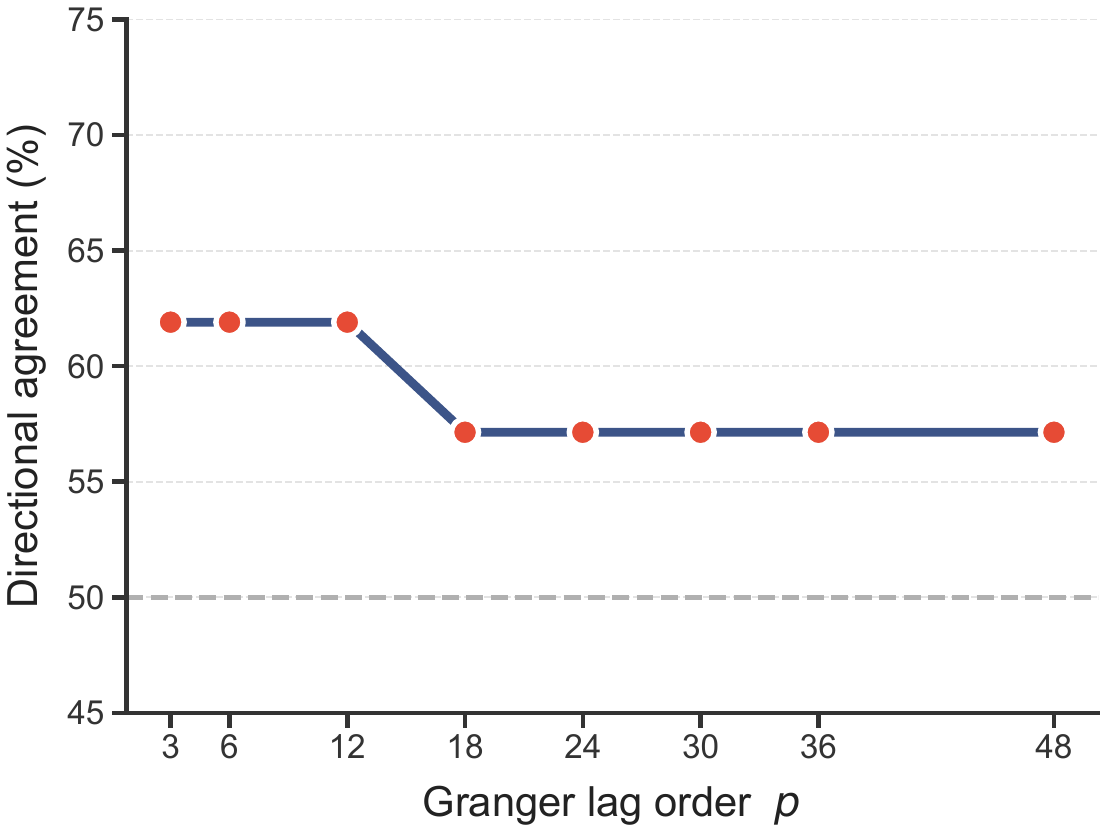}
	}%
	\centering
    \caption{Directional agreement between DGC and pairwise Granger-predictive relations \cite{granger1969investigating} across different lag orders $p$ on the four datasets. Agreement is measured by the directional consistency between $\mathbf{D}_{ij}=\mathbf{A}_{ij}-\mathbf{A}_{ji}$ and the corresponding Granger direction score $\mathbf{L}_{ij}$.}
	\label{fig:dgc_agreement_vs_lag}
\end{figure}

\paragraph{\textbf{Agreement with Granger-Predictive Directions across Temporal Scales.}}
Beyond verifying that DGC learns asymmetric topologies, we further examine whether its preferred directions align with predictive lead--lag relations. We adopt pairwise Granger causality~\cite{granger1969investigating} as an external directional reference, since it tests whether the history of one variable improves the prediction of another. Specifically, we measure the directional agreement between the DGC preference score $\mathbf{D}_{ij}=\mathbf{A}_{ij}-\mathbf{A}_{ji}$ and the corresponding Granger direction score $\mathbf{L}_{ij}$ across different lag orders $p$, as shown in Figure~\ref{fig:dgc_agreement_vs_lag}. Rather than consistently fluctuating around the 50\% chance-level baseline, the agreement exhibits clear scale-dependent patterns. On ETTh1, it reaches 66.7\% at $p=24$, consistent with the dominant daily dependency in hourly observations. On Exchange, the agreement increases with the lag order and saturates at 71.4\%, indicating longer-memory predictive interactions. On PEMS04, it remains between 55\% and 65\%, while PEMS08 maintains stable agreement of 57--62\% across all examined lag orders. These results suggest that DGC does not merely exploit an arbitrary asymmetric parameterization, but learns dataset-specific directional structures aligned with predictive dependencies at informative temporal scales. We therefore interpret this correspondence as evidence of predictive directionality rather than definitive structural causation.

\subsection{Visualizing Robustness to Transient Fluctuations}\label{case_study_app}
\begin{figure*}[t]
	\centering
  	\subfloat[TVTS]{
		\includegraphics[scale=0.175]{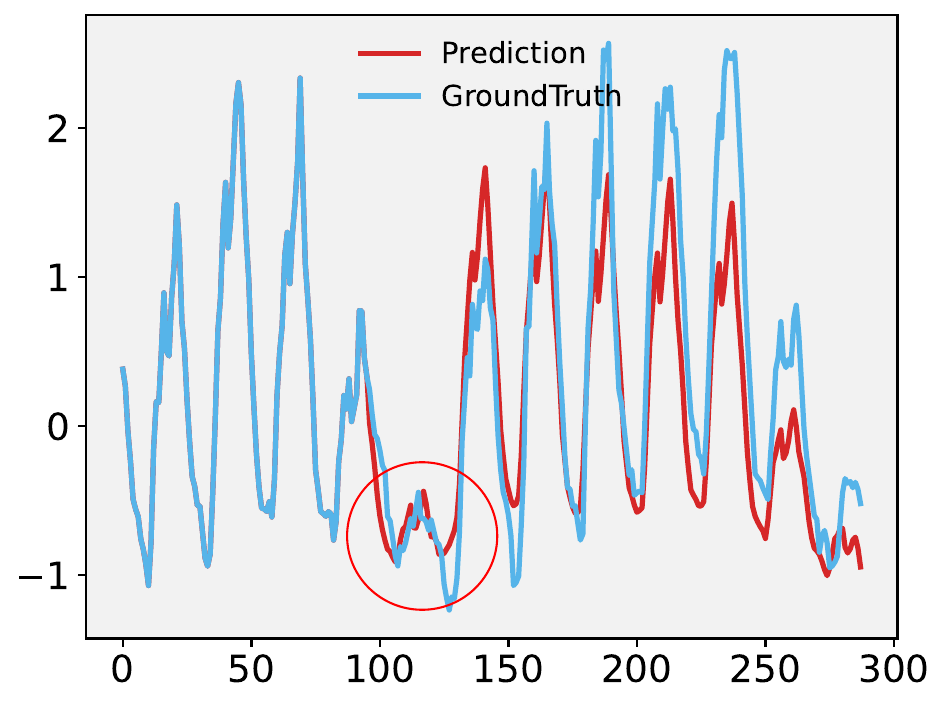}
	}%
    \hspace{-1.em}
  	\subfloat[CARD]{
		\includegraphics[scale=0.175]{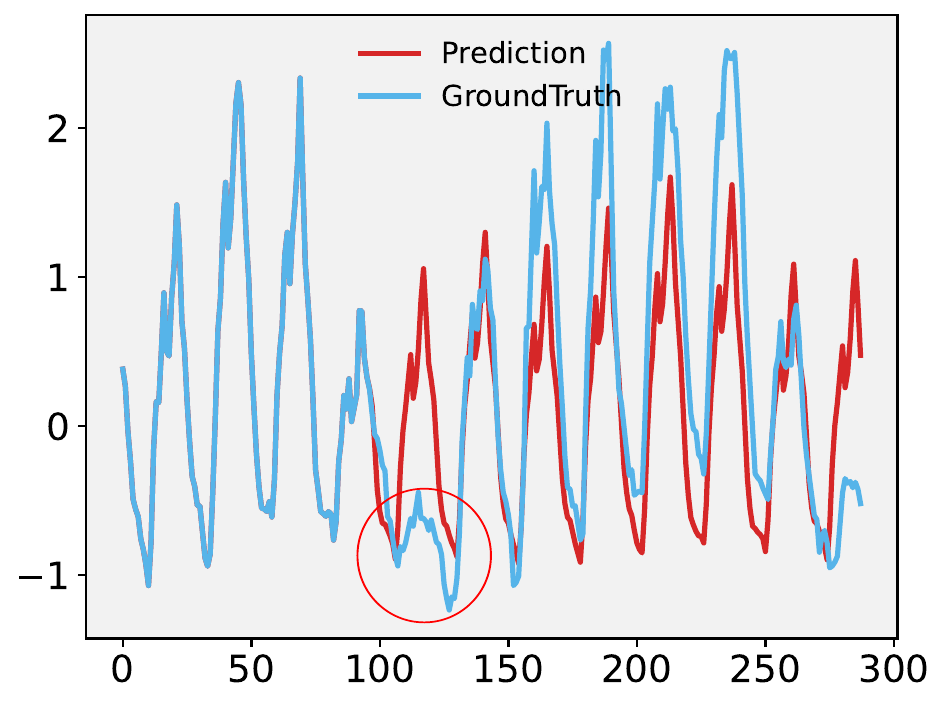}
	}%
     \hspace{-1.em}
 	\subfloat[PatchTST]{
		\includegraphics[scale=0.175]{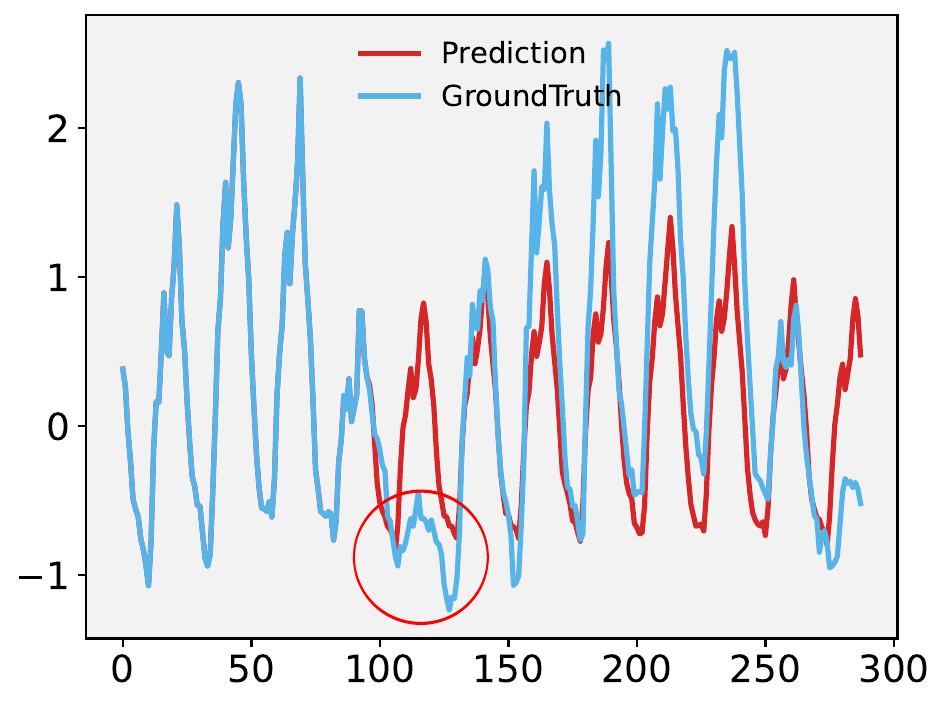}
	}%
     \hspace{-1.em}
    \subfloat[FreDF]{
		\includegraphics[scale=0.175]{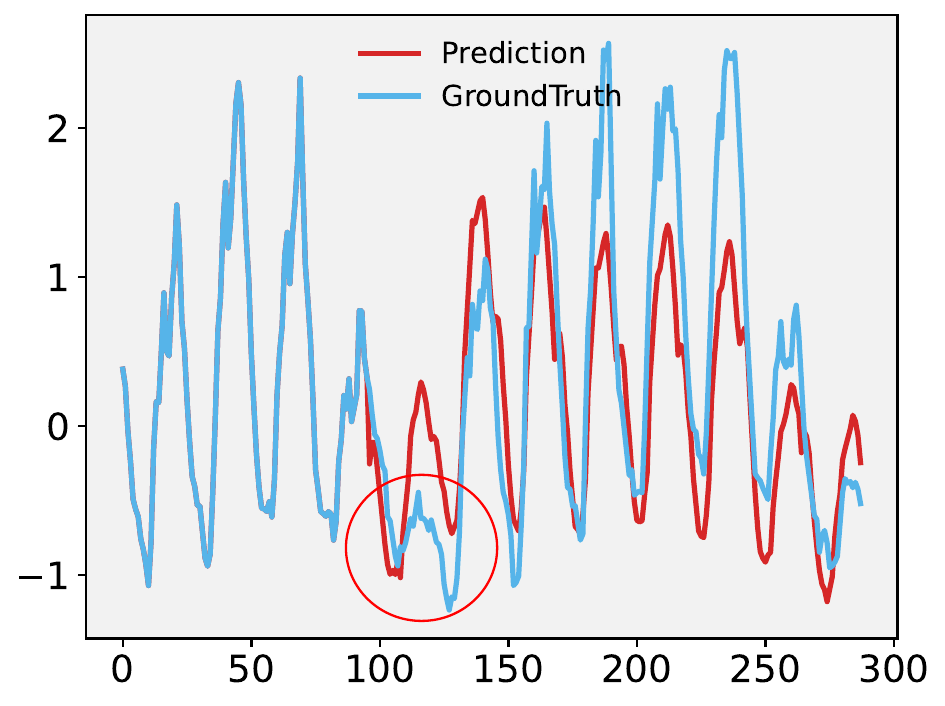}
	}%
     \hspace{-1.em}
	   \subfloat[FilterNet]{
		\includegraphics[scale=0.175]{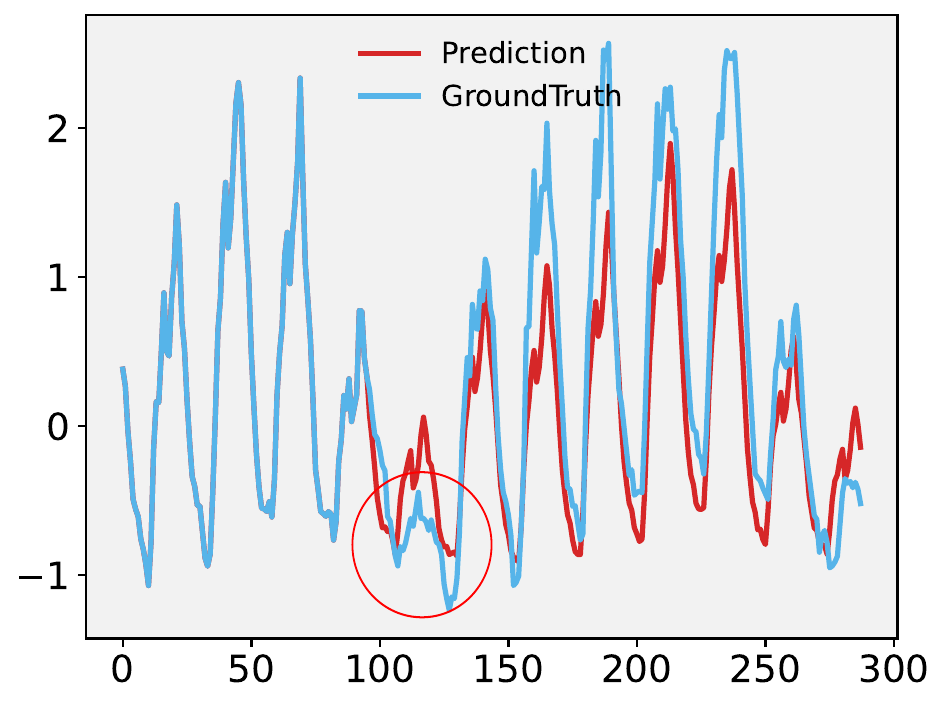}
	}%
   
  	\subfloat[TVTS]{
		\includegraphics[scale=0.172]{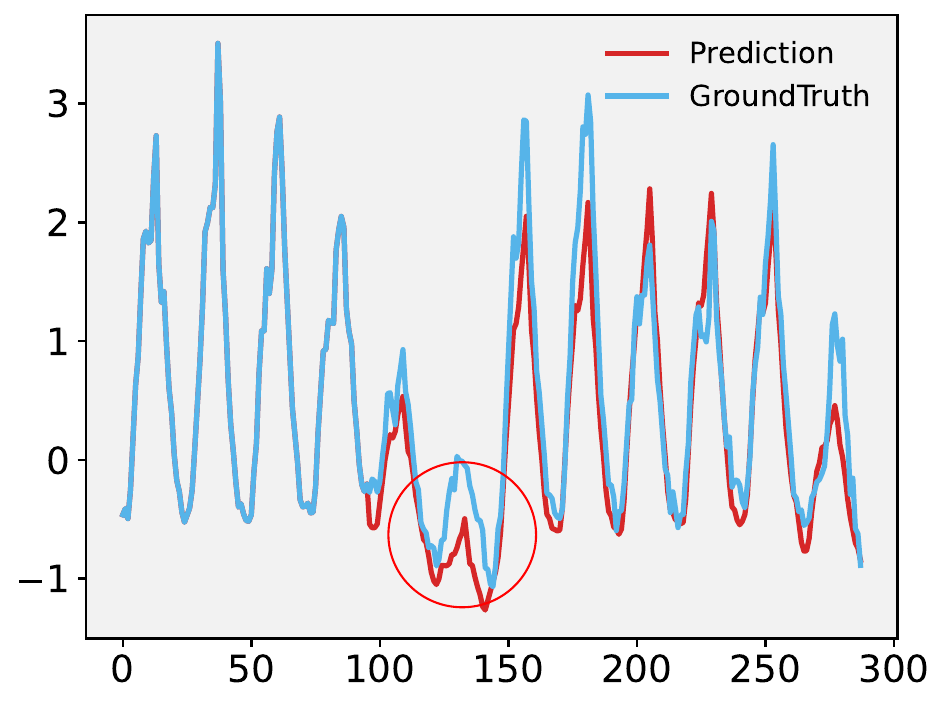}
	}%
    \hspace{-1.em}
  	\subfloat[CARD]{
		\includegraphics[scale=0.172]{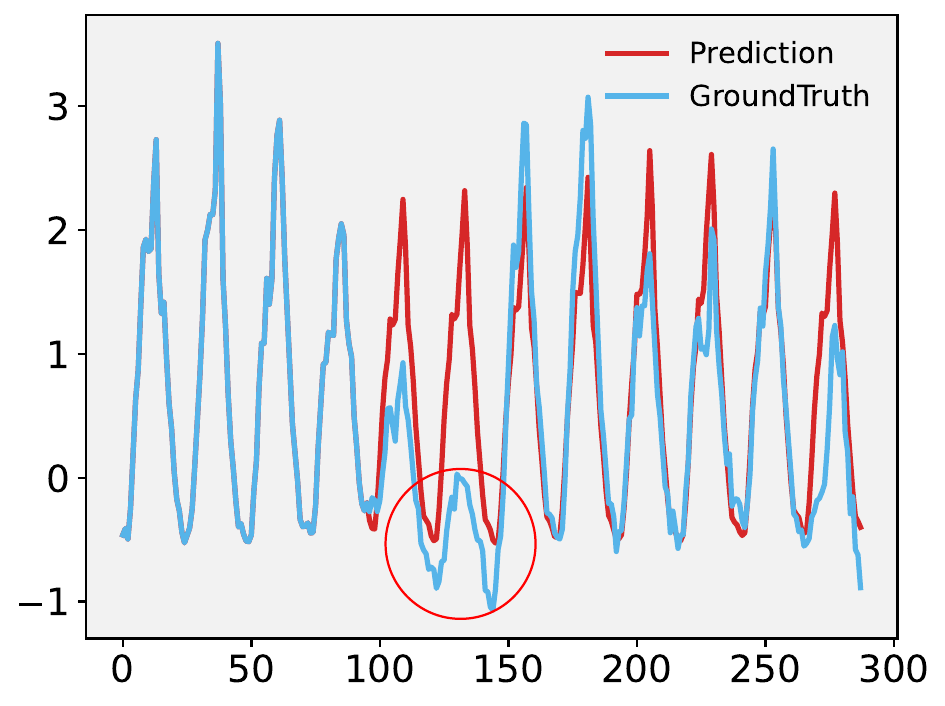}
	}%
    \hspace{-1.em}
 	\subfloat[PatchTST]{
		\includegraphics[scale=0.172]{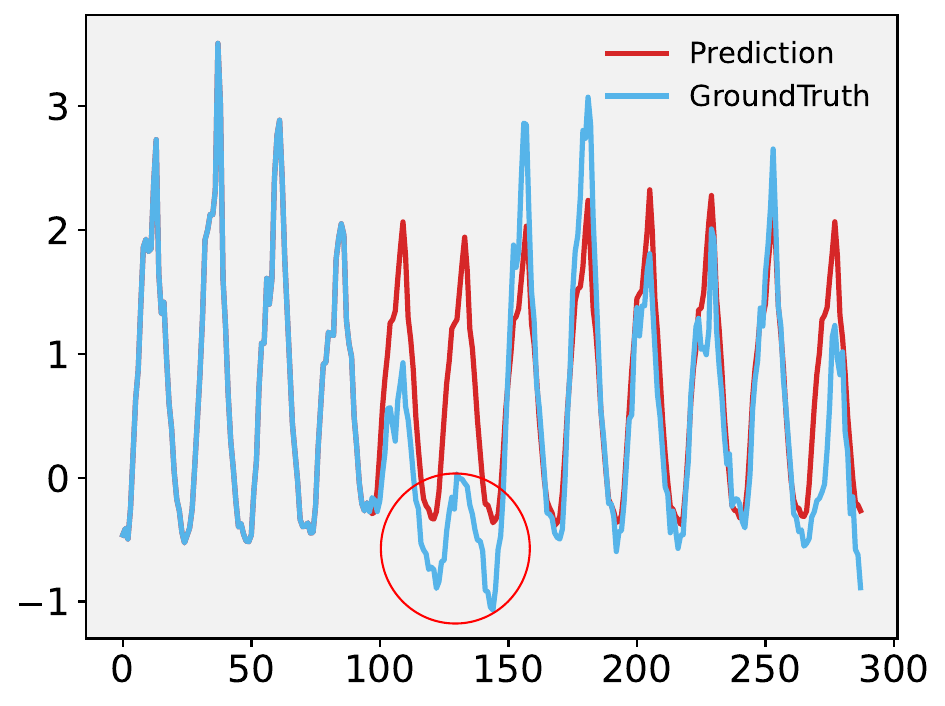}
	}%
    \hspace{-1.em}
    \subfloat[FreDF]{
		\includegraphics[scale=0.172]{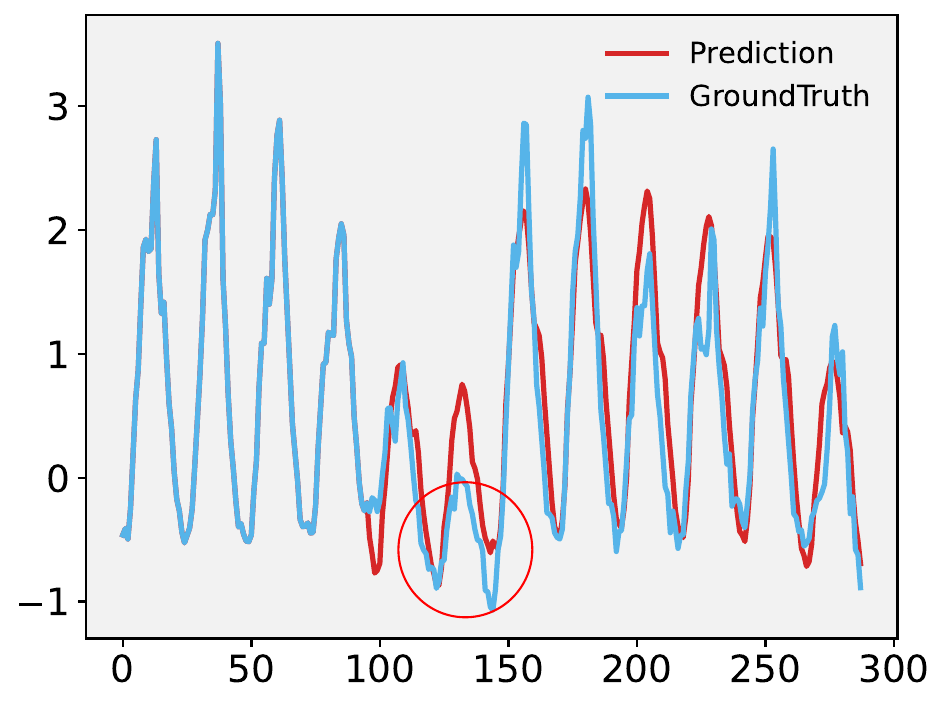}
	}%
	   \subfloat[FilterNet]{
		\includegraphics[scale=0.172]{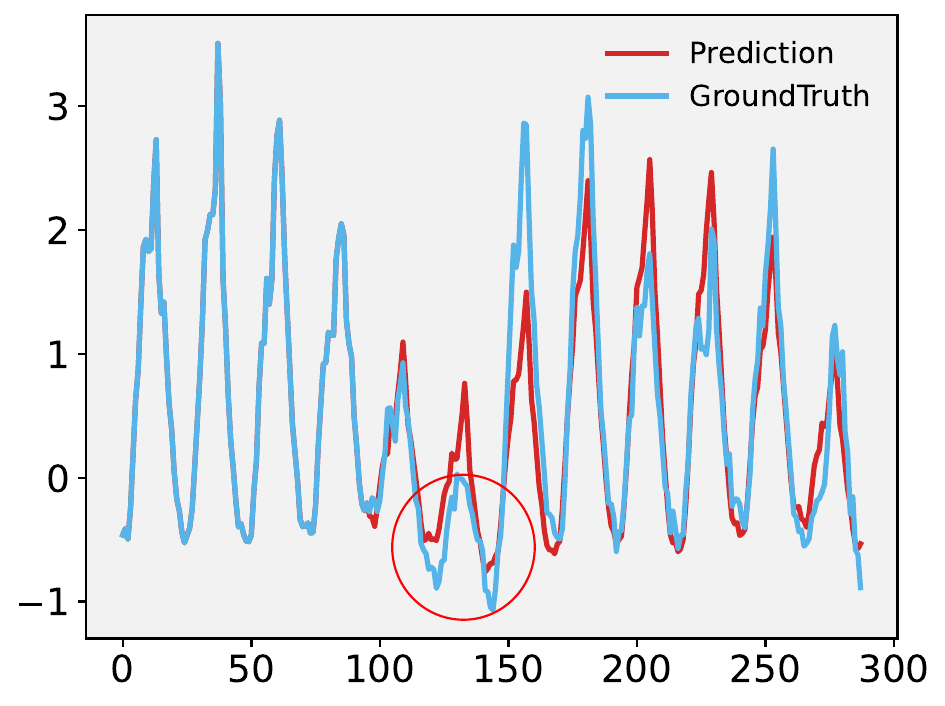}
	}%

  	\subfloat[TVTS]{
		\includegraphics[scale=0.175]{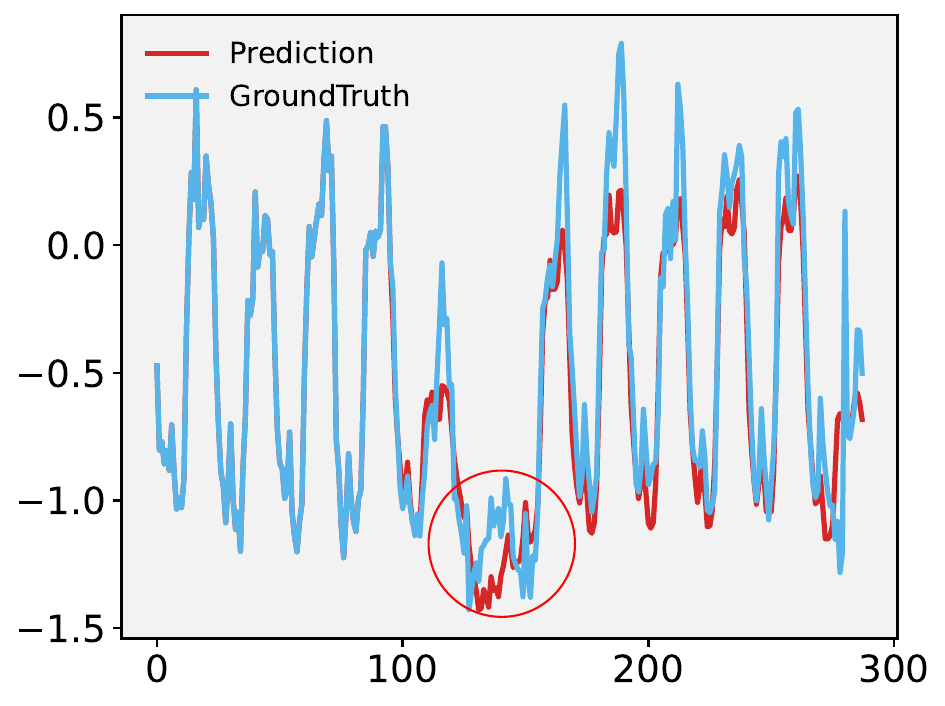}
	}%
    \hspace{-1.em}
  	\subfloat[CARD]{
		\includegraphics[scale=0.175]{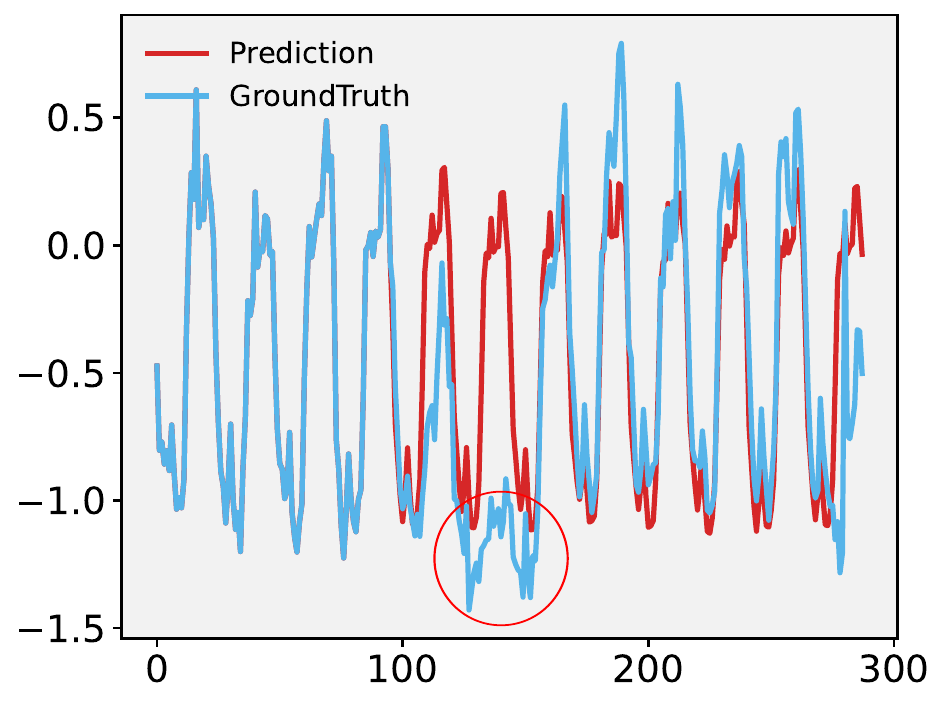}
	}%
    \hspace{-1.em}
 	\subfloat[PatchTST]{
		\includegraphics[scale=0.175]{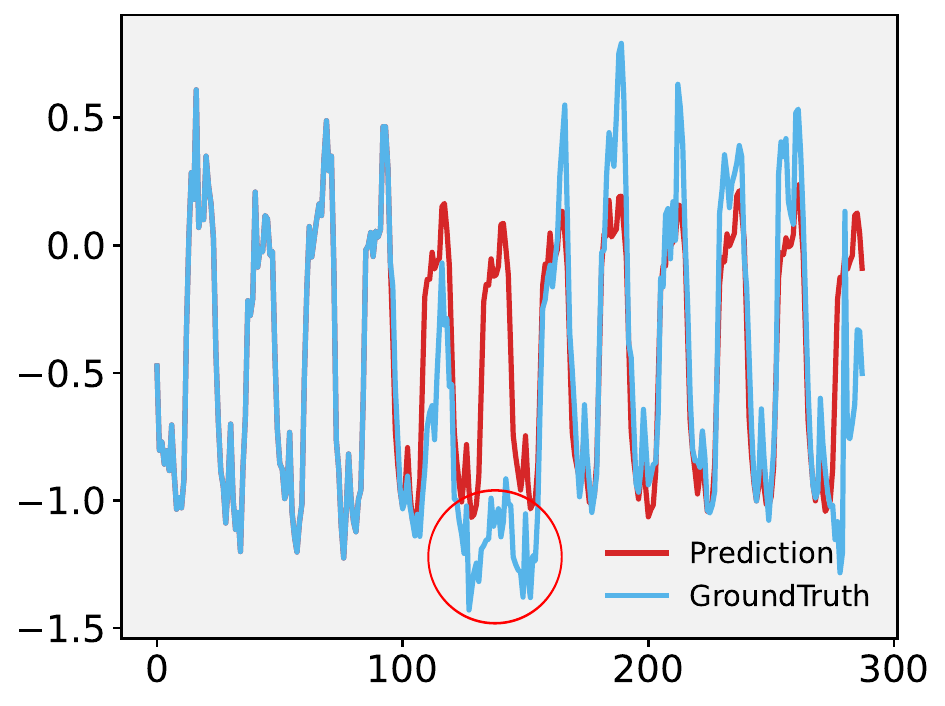}
	}%
    \hspace{-1.em}
    \subfloat[FreDF]{
		\includegraphics[scale=0.175]{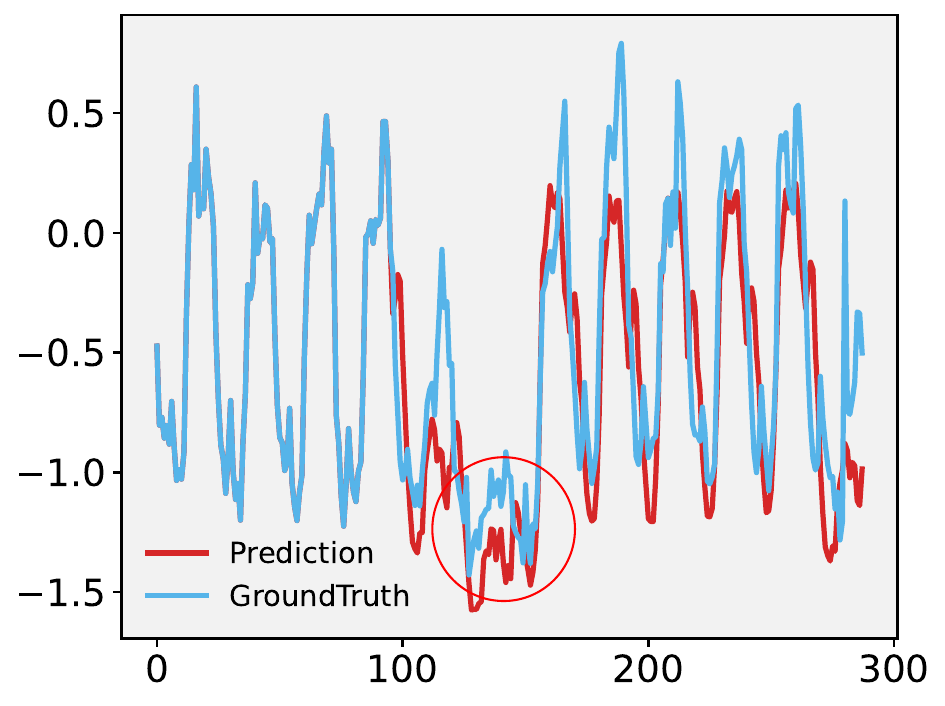}
	}%
    \hspace{-1.em}
	   \subfloat[FilterNet]{
		\includegraphics[scale=0.175]{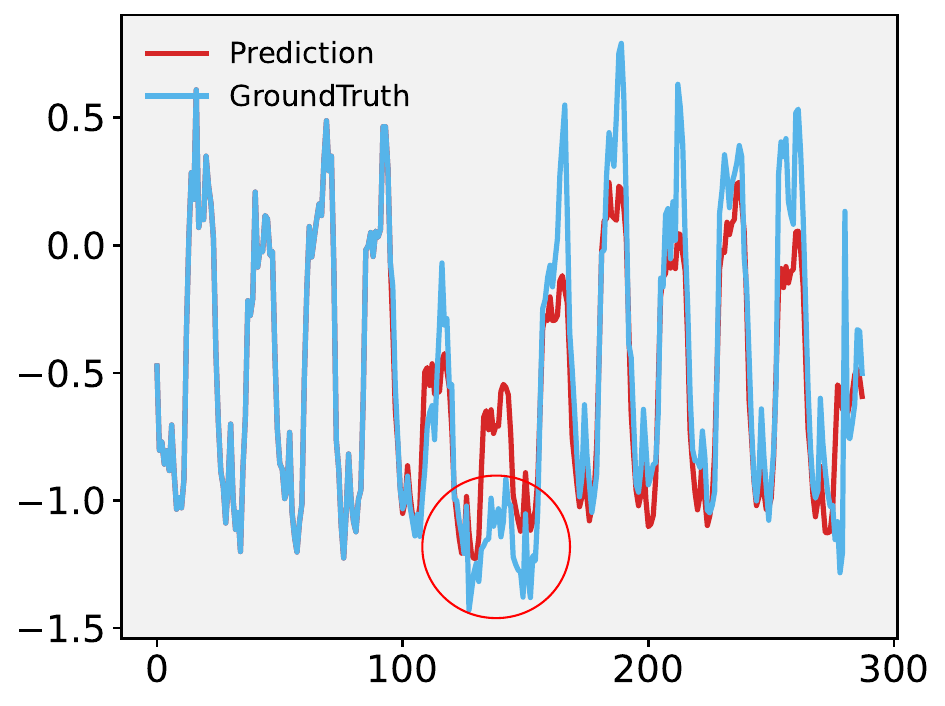}
	}%
	\centering
    \caption{Visualization of forecasting comparisons on ECL with ``input-96-prediction-192''. The \textbf{red circles} highlight regions with sharp non-stationary fluctuations, demonstrating TVTS's superior capability in capturing transient changes compared to baselines.}
	\label{Visu_case}
\end{figure*}

To intuitively validate model robustness, Figure \ref{Visu_case} visualizes forecasting trajectories on the challenging ECL dataset, specifically focusing on sharp, non-stationary transient troughs (highlighted in \textcolor{red}{red}). Standard Transformer-based baselines (e.g., PatchTST, CARD) exhibit pronounced over-smoothing, failing to capture these rapid drops. This limitation stems from the inherent low-pass filtering nature of canonical self-attention, which tends to average out high-frequency local evolutions. Similarly, frequency-domain methods like FreDF and FilterNet struggle with phase alignment, as their \textit{fixed} spectral filters apply a shared response across temporal positions. In stark contrast, TVTS reconstructs these irregular shifts with exceptional fidelity. The core advantage lies in the time-varying nature of our TVCF module. Unlike static baselines, TVCF assigns distinct learned spectral responses to different temporal positions, allowing it to instantaneously capture rapid magnitude drops and recovery phases without succumbing to noise. This visualization empirically verifies that our time-varying design effectively reconciles the trade-off between global trend coherence and local detail preservation, resolving the lag and underestimation issues prevalent in static architectures.

\begin{figure}[t]
	\centering
   \subfloat[MSE on ETTh1]{
		\includegraphics[scale=0.273]{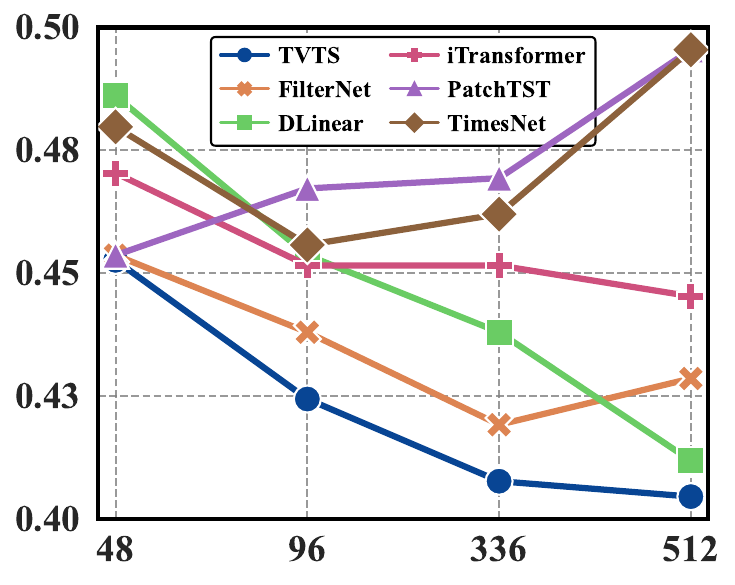}
	}%
    \hspace{-1.em}
 	\subfloat[MAE on ETTh1]{
		\includegraphics[scale=0.273]{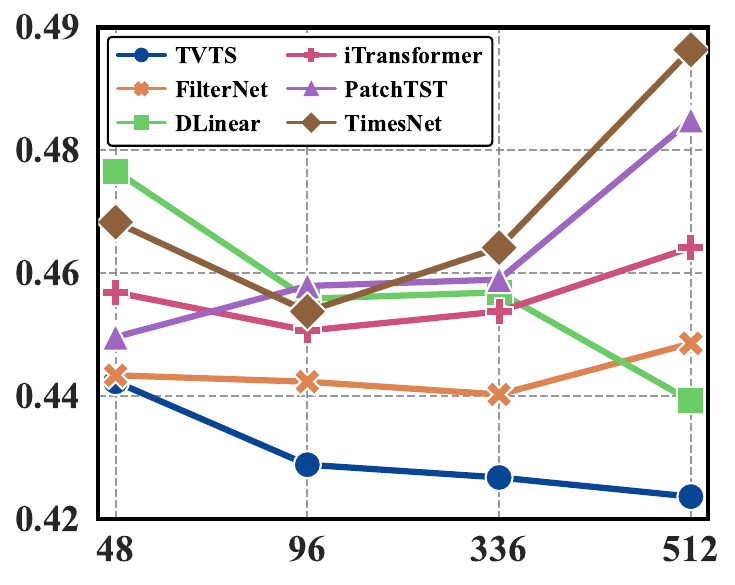}
	}%
    \hspace{-1.em}
	\subfloat[MSE on ETTm1]{
		\includegraphics[scale=0.273]{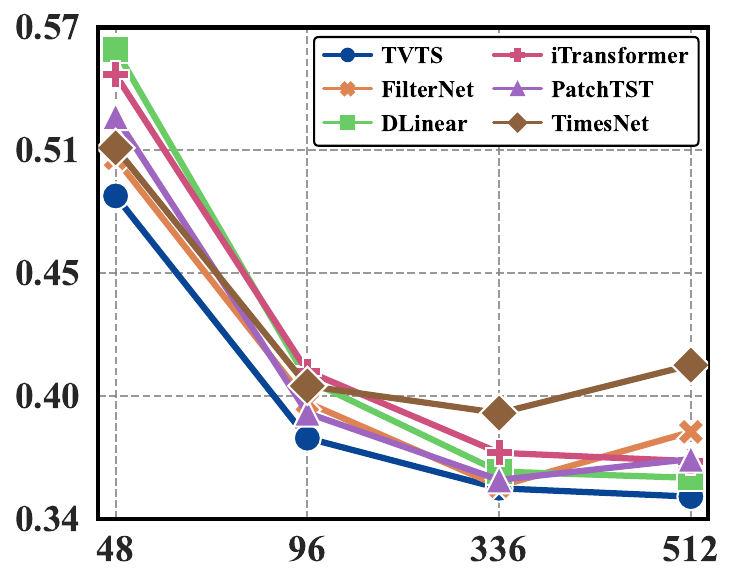}
	}%
    \hspace{-1.em}
 	\subfloat[MAE on ETTm1]{
		\includegraphics[scale=0.273]{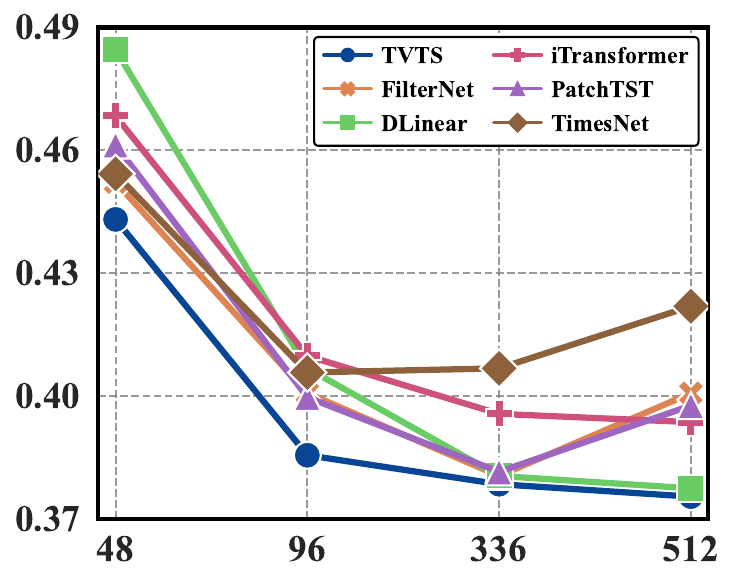}
	}%
	\centering
    \caption{Average forecasting performance with look-back windows $L \in \{48, 96, 336, 512\}$ and horizons $H \in \{96, 192, 336, 720\}$.}
	\label{Visualization_look_back_app}
\end{figure}

\subsection{Additional Real-World Validation on the Oder Watershed}
\label{app:river_direction}

\subsubsection{Supplementary Experimental Setup}

To complement the Elbe flood experiment presented in
Section~\ref{sec:river_direction}, we further evaluate DGC
on the Oder watershed from the CausalRivers
benchmark~\cite{stein2025causalrivers}.
The dataset contains 22 river gauges and 21 directed
reference edges, with discharge measurements aggregated
to hourly resolution. In comparison, the Elbe flood
dataset contains 42 gauges and 42 reference edges,
with observations at 15-minute intervals.
We follow the same evaluation protocol as in the main text.
Both datasets are chronologically divided into training,
validation, and test sets (70\%/20\%/10\%), with $L=96$
and $H=24$. TVTS is optimized using forecasting supervision
without access to the physical reference graphs.
For each reference edge $u\rightarrow v$, directional
agreement is determined by $W_{vu}>W_{uv}$, following
the row-receiver/column-sender convention.

\subsubsection{Results and Analysis}

\begin{figure}[t]
    \centering
    \includegraphics[width=0.98\linewidth]
    {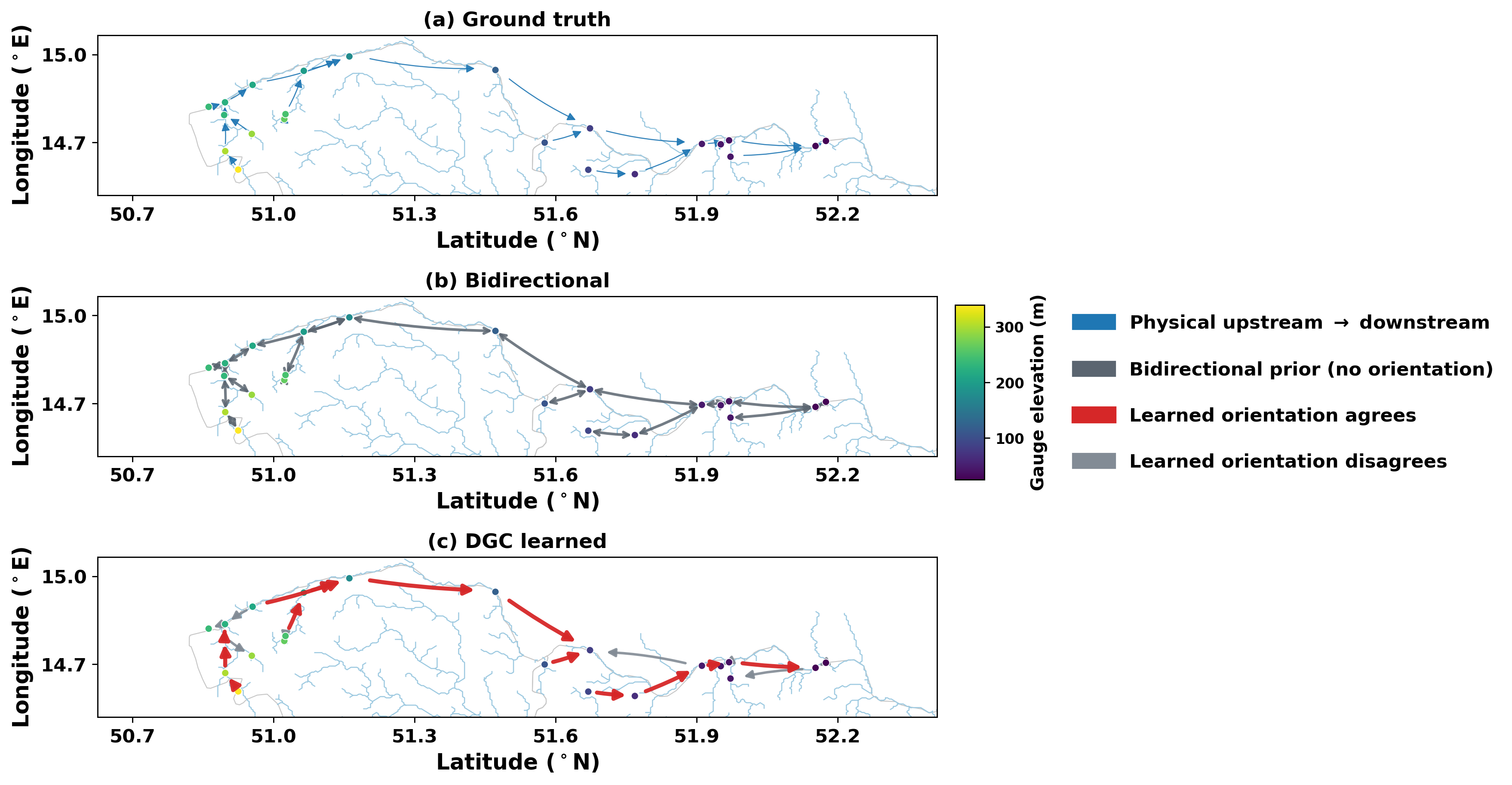}
    \caption{Supplementary directional validation on the
    Oder watershed (22 gauges and 21 reference edges).
    Red arrows indicate agreement between DGC-learned
    orientations and physical flow directions, while
    gray arrows indicate disagreement.}
    \label{fig:frfp-real-rivers}
\end{figure}

Figure~\ref{fig:frfp-real-rivers} presents the physical
flow directions and DGC-learned orientations on the
Oder watershed. DGC correctly identifies 13 of 21
reference directions (61.9\%), matching the agreement
rate observed on the Elbe flood dataset (26/42, 61.9\%).
The consistent agreement across these two river systems
provides additional evidence that forecasting-trained
DGC relations can exhibit directional preferences aligned
with independently established physical dependencies.
Importantly, DGC receives neither physical direction
labels nor pair-specific propagation constraints during
training. These results therefore support its ability
to learn meaningful asymmetric predictive relations,
rather than relying on explicitly prescribed directions.
Nevertheless, directional agreement is evaluated only
over the known reference edges. The reported results
demonstrate partial alignment with physical directions,
rather than complete graph recovery or causal identification.

\section{Impact of Look-back Window Size.}
The length of the historical look-back window determines the richness of the temporal context available for forecasting. To assess the capacity to exploit long-term dependencies, we analyze performance trends under varying look-back lengths $L \in \{48, 96, 336, 512\}$ on the ETTh1 and ETTm1 datasets. As illustrated in Figure \ref{Visualization_look_back_app} (numerical details in Table \ref{length_48_512_app}), TVTS consistently achieves the lowest error rates. A pivotal observation is the \textit{monotonic improvement} of TVTS: as context expands to $L=512$, our model continuously reduces error, whereas strong baselines (e.g., TimesNet, iTransformer) exhibit saturation or deterioration (a ``U-shaped'' trend). This divergence validates the effectiveness of our core designs against the limitations highlighted in the Introduction. First, conventional models relying on time-invariant filters or global attention often struggle with the local statistical shifts inherent in longer sequences. In contrast, our TVCF module dynamically modulates filter weights across the sequence, allowing it to adaptively capture evolving temporal patterns rather than applying a rigid, location-agnostic rule. Second, extended windows exacerbate the noise accumulation found in symmetric ``all-to-all'' structures. TVTS mitigates this via the DGC module, which employs direction-aware metric learning and Top-$k$ sparsification. By constructing a latent anisotropic topology that focuses solely on informative, directed dependencies, TVTS effectively filters out the redundancy that typically degrade performance in long-sequence modeling.

\begin{table*}[t]
\centering
\fontsize{5.8pt}{6.5pt} \selectfont 
\renewcommand{\arraystretch}{1} 
\setlength{\tabcolsep}{0.8pt} 
\caption{Performance comparison across varying look-back windows $L \in \{48, 96, 336, 512\}$ and prediction horizons $H \in \{96, 192, 336, 720\}$. The best results are highlighted in \textbf{bold}. TVTS achieves the best MSE in 33 and best MAE in 37 out of 40 cases, with predictive errors progressively decreasing as the look-back window $L$ expands.}
\begin{tabular}{@{}c|c|c|cccccccccccc|c|cccccccccccc@{}}
\toprule
\multirow{2}{*}{\rotatebox{90}{L}} & \multirow{2}{*}{\rotatebox{90}{Dataset}} & Model & \multicolumn{2}{c}{TVTS} & \multicolumn{2}{c}{FilterNet} & \multicolumn{2}{c}{DLinear} & \multicolumn{2}{c}{iTrans.} & \multicolumn{2}{c}{PatchTST} & \multicolumn{2}{c|}{TimesNet} & \multirow{2}{*}{\rotatebox{90}{L}} & \multicolumn{2}{c}{TVTS} & \multicolumn{2}{c}{FilterNet} & \multicolumn{2}{c}{DLinear} & \multicolumn{2}{c}{iTrans.} & \multicolumn{2}{c}{PatchTST} & \multicolumn{2}{c}{TimesNet} \\ \cmidrule(lr){3-15} \cmidrule(l){17-28} 
 &  & Metrics & MSE & \multicolumn{1}{c|}{MAE} & MSE & \multicolumn{1}{c|}{MAE} & MSE & \multicolumn{1}{c|}{MAE} & MSE & \multicolumn{1}{c|}{MAE} & MSE & \multicolumn{1}{c|}{MAE} & MSE & MAE &  & MSE & \multicolumn{1}{c|}{MAE} & MSE & \multicolumn{1}{c|}{MAE} & MSE & \multicolumn{1}{c|}{MAE} & MSE & \multicolumn{1}{c|}{MAE} & MSE & \multicolumn{1}{c|}{MAE} & MSE & MAE \\ \midrule
\multirow{10}{*}{\rotatebox{90}{48}} & \multirow{5}{*}{\rotatebox{90}{ETTh1}} & 96 & 0.380 & \multicolumn{1}{c|}{\textbf{0.393}} & \textbf{0.379} & \multicolumn{1}{c|}{0.399} & 0.419 & \multicolumn{1}{c|}{0.423} & 0.397 & \multicolumn{1}{c|}{0.405} & 0.385 & \multicolumn{1}{c|}{0.399} & 0.424 & 0.432 & \multirow{10}{*}{\rotatebox{90}{96}} & \textbf{0.367} & \multicolumn{1}{c|}{\textbf{0.389}} & 0.382 & \multicolumn{1}{c|}{0.402} & 0.386 & \multicolumn{1}{c|}{0.400} & 0.386 & \multicolumn{1}{c|}{0.405} & 0.414 & \multicolumn{1}{c|}{0.419} & 0.384 & 0.402 \\
 &  & 192 & 0.463 & \multicolumn{1}{c|}{0.441} & 0.447 & \multicolumn{1}{c|}{0.431} & 0.469 & \multicolumn{1}{c|}{0.455} & 0.456 & \multicolumn{1}{c|}{0.440} & \textbf{0.437} & \multicolumn{1}{c|}{\textbf{0.430}} & 0.479 & 0.462 &  & \textbf{0.421} & \multicolumn{1}{c|}{\textbf{0.419}} & 0.430 & \multicolumn{1}{c|}{0.429} & 0.437 & \multicolumn{1}{c|}{0.432} & 0.441 & \multicolumn{1}{c|}{0.436} & 0.460 & \multicolumn{1}{c|}{0.445} & 0.436 & 0.429 \\
 &  & 336 & \textbf{0.484} & \multicolumn{1}{c|}{\textbf{0.455}} & 0.503 & \multicolumn{1}{c|}{0.458} & 0.517 & \multicolumn{1}{c|}{0.485} & 0.510 & \multicolumn{1}{c|}{0.470} & \textbf{0.484} & \multicolumn{1}{c|}{0.459} & 0.525 & 0.484 &  & \textbf{0.463} & \multicolumn{1}{c|}{\textbf{0.438}} & 0.472 & \multicolumn{1}{c|}{0.451} & 0.481 & \multicolumn{1}{c|}{0.459} & 0.487 & \multicolumn{1}{c|}{0.458} & 0.501 & \multicolumn{1}{c|}{0.466} & 0.491 & 0.469 \\
 &  & 720 & \textbf{0.491} & \multicolumn{1}{c|}{\textbf{0.467}} & 0.496 & \multicolumn{1}{c|}{0.471} & 0.544 & \multicolumn{1}{c|}{0.526} & 0.524 & \multicolumn{1}{c|}{0.498} & 0.517 & \multicolumn{1}{c|}{0.495} & 0.496 & 0.477 &  & \textbf{0.461} & \multicolumn{1}{c|}{\textbf{0.457}} & 0.481 & \multicolumn{1}{c|}{0.473} & 0.519 & \multicolumn{1}{c|}{0.516} & 0.503 & \multicolumn{1}{c|}{0.491} & 0.500 & \multicolumn{1}{c|}{0.488} & 0.521 & 0.500 \\ \cmidrule(lr){3-15} \cmidrule(l){17-28} 
 &  & Avg & \textbf{0.455} & \multicolumn{1}{c|}{\textbf{0.439}} & 0.456 & \multicolumn{1}{c|}{0.440} & 0.487 & \multicolumn{1}{c|}{0.472} & 0.472 & \multicolumn{1}{c|}{0.453} & 0.456 & \multicolumn{1}{c|}{0.446} & 0.481 & 0.464 &  & \textbf{0.428} & \multicolumn{1}{c|}{\textbf{0.426}} & 0.441 & \multicolumn{1}{c|}{0.439} & 0.456 & \multicolumn{1}{c|}{0.452} & 0.454 & \multicolumn{1}{c|}{0.447} & 0.469 & \multicolumn{1}{c|}{0.454} & 0.458 & 0.450 \\ \cmidrule(lr){2-15} \cmidrule(l){17-28} 
 & \multirow{5}{*}{\rotatebox{90}{ETTm1}} & 96 & \textbf{0.417} & \multicolumn{1}{c|}{\textbf{0.402}} & 0.448 & \multicolumn{1}{c|}{0.416} & 0.503 & \multicolumn{1}{c|}{0.448} & 0.475 & \multicolumn{1}{c|}{0.428} & 0.457 & \multicolumn{1}{c|}{0.421} & 0.481 & 0.419 &  & \textbf{0.313} & \multicolumn{1}{c|}{\textbf{0.350}} & 0.321 & \multicolumn{1}{c|}{0.361} & 0.345 & \multicolumn{1}{c|}{0.372} & 0.334 & \multicolumn{1}{c|}{0.368} & 0.329 & \multicolumn{1}{c|}{0.367} & 0.338 & 0.375 \\
 &  & 192 & 0.477 & \multicolumn{1}{c|}{\textbf{0.431}} & 0.479 & \multicolumn{1}{c|}{0.434} & 0.540 & \multicolumn{1}{c|}{0.469} & 0.522 & \multicolumn{1}{c|}{0.452} & 0.502 & \multicolumn{1}{c|}{0.444} & \textbf{0.467} & 0.438 &  & \textbf{0.356} & \multicolumn{1}{c|}{\textbf{0.369}} & 0.367 & \multicolumn{1}{c|}{0.387} & 0.380 & \multicolumn{1}{c|}{0.389} & 0.377 & \multicolumn{1}{c|}{0.391} & 0.367 & \multicolumn{1}{c|}{0.385} & 0.374 & 0.387 \\
 &  & 336 & \textbf{0.514} & \multicolumn{1}{c|}{\textbf{0.457}} & 0.532 & \multicolumn{1}{c|}{0.465} & 0.583 & \multicolumn{1}{c|}{0.497} & 0.569 & \multicolumn{1}{c|}{0.479} & 0.566 & \multicolumn{1}{c|}{0.480} & 0.528 & 0.468 &  & \textbf{0.384} & \multicolumn{1}{c|}{\textbf{0.397}} & 0.401 & \multicolumn{1}{c|}{0.409} & 0.413 & \multicolumn{1}{c|}{0.413} & 0.426 & \multicolumn{1}{c|}{0.420} & 0.399 & \multicolumn{1}{c|}{0.410} & 0.410 & 0.411 \\
 &  & 720 & \textbf{0.555} & \multicolumn{1}{c|}{\textbf{0.483}} & 0.578 & \multicolumn{1}{c|}{0.493} & 0.618 & \multicolumn{1}{c|}{0.522} & 0.628 & \multicolumn{1}{c|}{0.511} & 0.590 & \multicolumn{1}{c|}{0.497} & 0.579 & 0.489 &  & \textbf{0.445} & \multicolumn{1}{c|}{\textbf{0.429}} & 0.477 & \multicolumn{1}{c|}{0.448} & 0.474 & \multicolumn{1}{c|}{0.453} & 0.491 & \multicolumn{1}{c|}{0.459} & 0.454 & \multicolumn{1}{c|}{0.439} & 0.478 & 0.450 \\ \cmidrule(lr){3-15} \cmidrule(l){17-28} 
 &  & Avg & \textbf{0.491} & \multicolumn{1}{c|}{\textbf{0.443}} & 0.509 & \multicolumn{1}{c|}{0.452} & 0.561 & \multicolumn{1}{c|}{0.484} & 0.549 & \multicolumn{1}{c|}{0.468} & 0.529 & \multicolumn{1}{c|}{0.461} & 0.514 & 0.454 &  & \textbf{0.375} & \multicolumn{1}{c|}{\textbf{0.386}} & 0.392 & \multicolumn{1}{c|}{0.401} & 0.403 & \multicolumn{1}{c|}{0.407} & 0.407 & \multicolumn{1}{c|}{0.410} & 0.387 & \multicolumn{1}{c|}{0.400} & 0.400 & 0.406 \\ \midrule
\multirow{10}{*}{\rotatebox{90}{336}} & \multirow{5}{*}{\rotatebox{90}{ETTh1}} & 96 & \textbf{0.368} & \multicolumn{1}{c|}{\textbf{0.389}} & 0.379 & \multicolumn{1}{c|}{0.404} & 0.384 & \multicolumn{1}{c|}{0.405} & 0.389 & \multicolumn{1}{c|}{0.402} & 0.401 & \multicolumn{1}{c|}{0.405} & 0.398 & 0.418 & \multirow{10}{*}{\rotatebox{90}{512}} & 0.370 & \multicolumn{1}{c|}{\textbf{0.383}} & 0.397 & \multicolumn{1}{c|}{0.419} & \textbf{0.365} & \multicolumn{1}{c|}{0.394} & 0.394 & \multicolumn{1}{c|}{0.419} & 0.386 & \multicolumn{1}{c|}{0.412} & 0.440 & 0.455 \\
 &  & 192 & \textbf{0.404} & \multicolumn{1}{c|}{\textbf{0.413}} & 0.417 & \multicolumn{1}{c|}{0.428} & 0.430 & \multicolumn{1}{c|}{0.442} & 0.443 & \multicolumn{1}{c|}{0.439} & 0.462 & \multicolumn{1}{c|}{0.446} & 0.447 & 0.449 &  & 0.407 & \multicolumn{1}{c|}{0.410} & 0.426 & \multicolumn{1}{c|}{0.438} & \textbf{0.400} & \multicolumn{1}{c|}{0.418} & 0.429 & \multicolumn{1}{c|}{0.443} & 0.445 & \multicolumn{1}{c|}{0.457} & 0.488 & 0.488 \\
 &  & 336 & \textbf{0.431} & \multicolumn{1}{c|}{\textbf{0.432}} & 0.437 & \multicolumn{1}{c|}{0.443} & 0.447 & \multicolumn{1}{c|}{0.448} & 0.479 & \multicolumn{1}{c|}{0.470} & 0.509 & \multicolumn{1}{c|}{0.474} & 0.493 & 0.468 &  & \textbf{0.421} & \multicolumn{1}{c|}{\textbf{0.428}} & 0.436 & \multicolumn{1}{c|}{0.442} & \textbf{0.428} & \multicolumn{1}{c|}{0.439} & 0.440 & \multicolumn{1}{c|}{0.454} & 0.463 & \multicolumn{1}{c|}{0.463} & 0.480 & 0.485 \\
 &  & 720 & \textbf{0.444} & \multicolumn{1}{c|}{\textbf{0.463}} & 0.458 & \multicolumn{1}{c|}{0.472} & 0.504 & \multicolumn{1}{c|}{0.515} & 0.504 & \multicolumn{1}{c|}{0.488} & 0.513 & \multicolumn{1}{c|}{0.493} & 0.518 & 0.504 &  & \textbf{0.438} & \multicolumn{1}{c|}{\textbf{0.462}} & 0.470 & \multicolumn{1}{c|}{0.481} & 0.470 & \multicolumn{1}{c|}{0.492} & 0.529 & \multicolumn{1}{c|}{0.525} & 0.691 & \multicolumn{1}{c|}{0.588} & 0.574 & 0.537 \\ \cmidrule(lr){3-15} \cmidrule(l){17-28} 
 &  & Avg & \textbf{0.412} & \multicolumn{1}{c|}{\textbf{0.424}} & 0.423 & \multicolumn{1}{c|}{0.437} & 0.441 & \multicolumn{1}{c|}{0.453} & 0.454 & \multicolumn{1}{c|}{0.450} & 0.471 & \multicolumn{1}{c|}{0.455} & 0.464 & 0.460 &  & \textbf{0.409} & \multicolumn{1}{c|}{\textbf{0.421}} & 0.432 & \multicolumn{1}{c|}{0.445} & 0.416 & \multicolumn{1}{c|}{0.436} & 0.448 & \multicolumn{1}{c|}{0.460} & 0.496 & \multicolumn{1}{c|}{0.480} & 0.496 & 0.491 \\ \cmidrule(lr){2-15} \cmidrule(l){17-28} 
 & \multirow{5}{*}{\rotatebox{90}{ETTm1}} & 96 & \textbf{0.289} & \multicolumn{1}{c|}{\textbf{0.340}} & \textbf{0.289} & \multicolumn{1}{c|}{0.344} & 0.300 & \multicolumn{1}{c|}{0.345} & 0.303 & \multicolumn{1}{c|}{0.357} & 0.294 & \multicolumn{1}{c|}{0.345} & 0.335 & 0.380 &  & \textbf{0.281} & \multicolumn{1}{c|}{\textbf{0.337}} & 0.330 & \multicolumn{1}{c|}{0.371} & 0.303 & \multicolumn{1}{c|}{0.346} & 0.303 & \multicolumn{1}{c|}{0.359} & 0.299 & \multicolumn{1}{c|}{0.353} & 0.338 & 0.377 \\
 &  & 192 & 0.332 & \multicolumn{1}{c|}{\textbf{0.366}} & \textbf{0.331} & \multicolumn{1}{c|}{0.369} & 0.336 & \multicolumn{1}{c|}{\textbf{0.366}} & 0.345 & \multicolumn{1}{c|}{0.383} & 0.334 & \multicolumn{1}{c|}{0.371} & 0.358 & 0.388 &  & \textbf{0.328} & \multicolumn{1}{c|}{\textbf{0.365}} & 0.351 & \multicolumn{1}{c|}{0.387} & 0.335 & \multicolumn{1}{c|}{0.365} & 0.343 & \multicolumn{1}{c|}{0.382} & 0.359 & \multicolumn{1}{c|}{0.397} & 0.437 & 0.426 \\
 &  & 336 & \textbf{0.361} & \multicolumn{1}{c|}{\textbf{0.386}} & 0.364 & \multicolumn{1}{c|}{0.389} & 0.372 & \multicolumn{1}{c|}{0.390} & 0.382 & \multicolumn{1}{c|}{0.405} & 0.371 & \multicolumn{1}{c|}{0.392} & 0.406 & 0.418 &  & \textbf{0.360} & \multicolumn{1}{c|}{\textbf{0.385}} & 0.380 & \multicolumn{1}{c|}{0.404} & 0.365 & \multicolumn{1}{c|}{0.385} & 0.377 & \multicolumn{1}{c|}{0.402} & 0.370 & \multicolumn{1}{c|}{0.399} & 0.408 & 0.426 \\
 &  & 720 & 0.422 & \multicolumn{1}{c|}{0.422} & 0.425 & \multicolumn{1}{c|}{0.423} & 0.427 & \multicolumn{1}{c|}{0.423} & 0.443 & \multicolumn{1}{c|}{0.439} & \textbf{0.421} & \multicolumn{1}{c|}{\textbf{0.419}} & 0.449 & 0.443 &  & \textbf{0.417} & \multicolumn{1}{c|}{\textbf{0.418}} & 0.450 & \multicolumn{1}{c|}{0.441} & 0.419 & \multicolumn{1}{c|}{0.417} & 0.433 & \multicolumn{1}{c|}{0.434} & 0.433 & \multicolumn{1}{c|}{0.442} & 0.458 & 0.457 \\ \cmidrule(lr){3-15} \cmidrule(l){17-28} 
 &  & Avg & \textbf{0.351} & \multicolumn{1}{c|}{\textbf{0.379}} & 0.352 & \multicolumn{1}{c|}{0.381} & 0.359 & \multicolumn{1}{c|}{0.381} & 0.368 & \multicolumn{1}{c|}{0.396} & 0.355 & \multicolumn{1}{c|}{0.382} & 0.387 & 0.407 &  & \textbf{0.347} & \multicolumn{1}{c|}{\textbf{0.376}} & 0.378 & \multicolumn{1}{c|}{0.401} & 0.356 & \multicolumn{1}{c|}{0.378} & 0.364 & \multicolumn{1}{c|}{0.394} & 0.365 & \multicolumn{1}{c|}{0.398} & 0.410 & 0.422 \\ \bottomrule
\end{tabular}
\label{length_48_512_app}
\end{table*}

\begin{figure*}[t]
	\centering
     \subfloat[$M$ on ETTm2]{
		\includegraphics[scale=0.178]{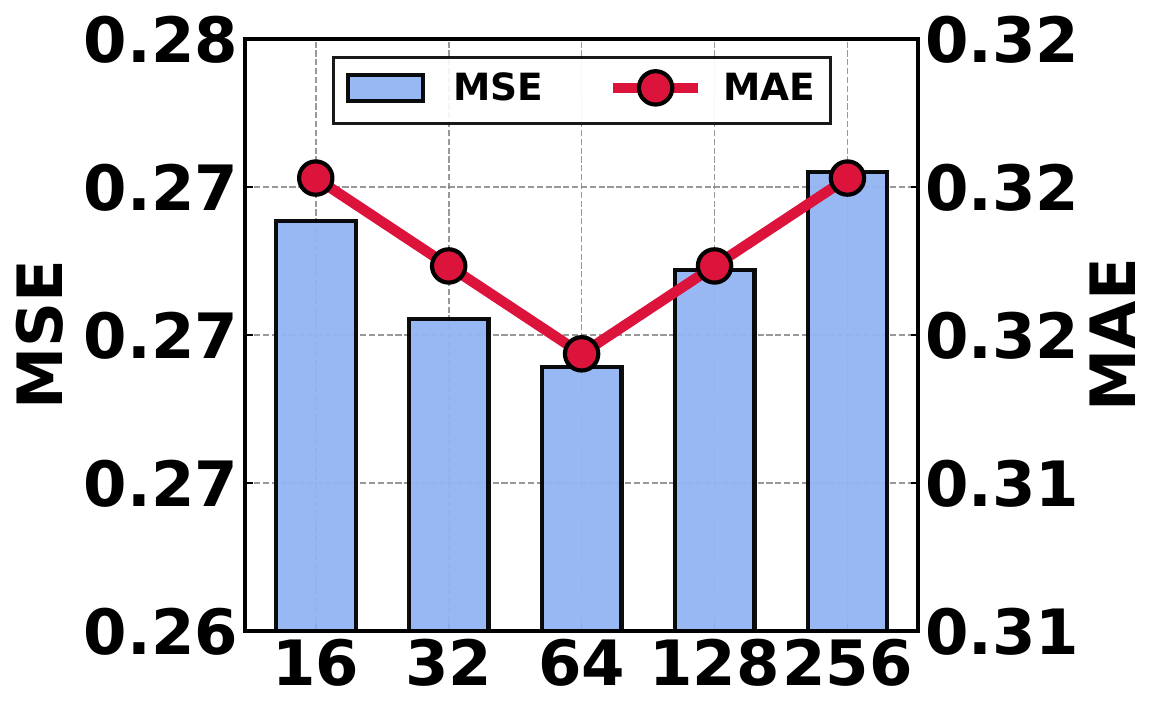}
	}%
    \hspace{-1.1em}
     \subfloat[$M$ on Weather]{
		\includegraphics[scale=0.178]{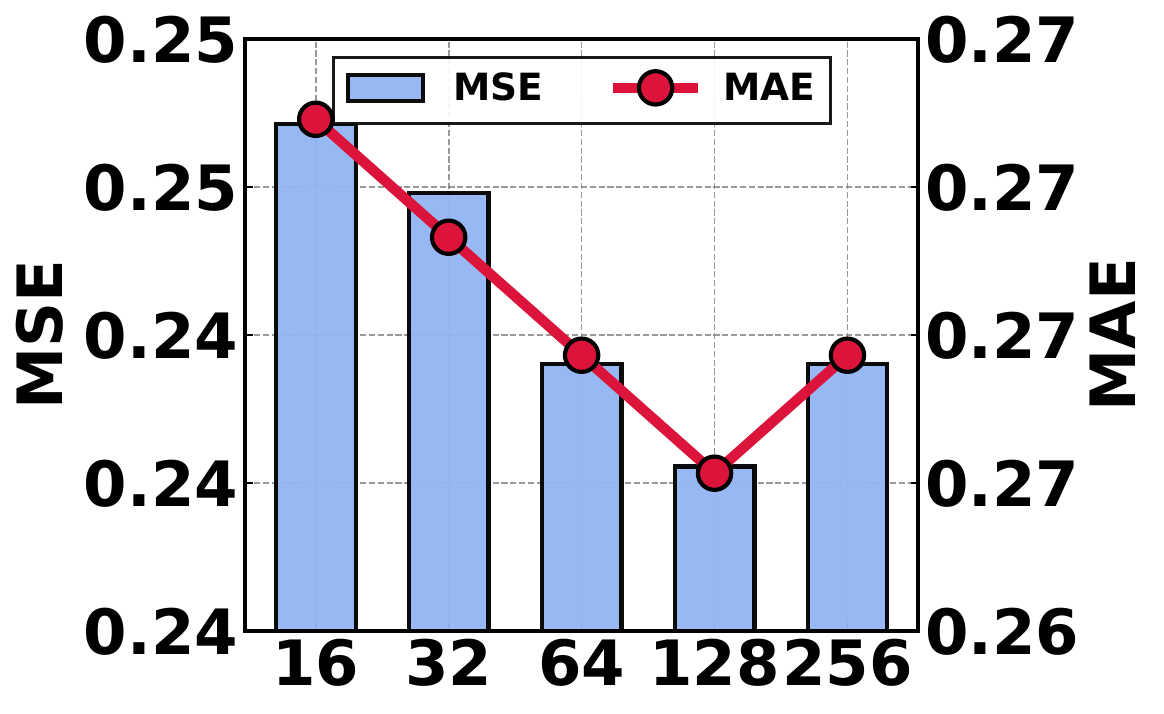}
	}%
    \hspace{-1.1em}
  	\subfloat[Top-$k$ on ETTm2]{
		\includegraphics[scale=0.178]{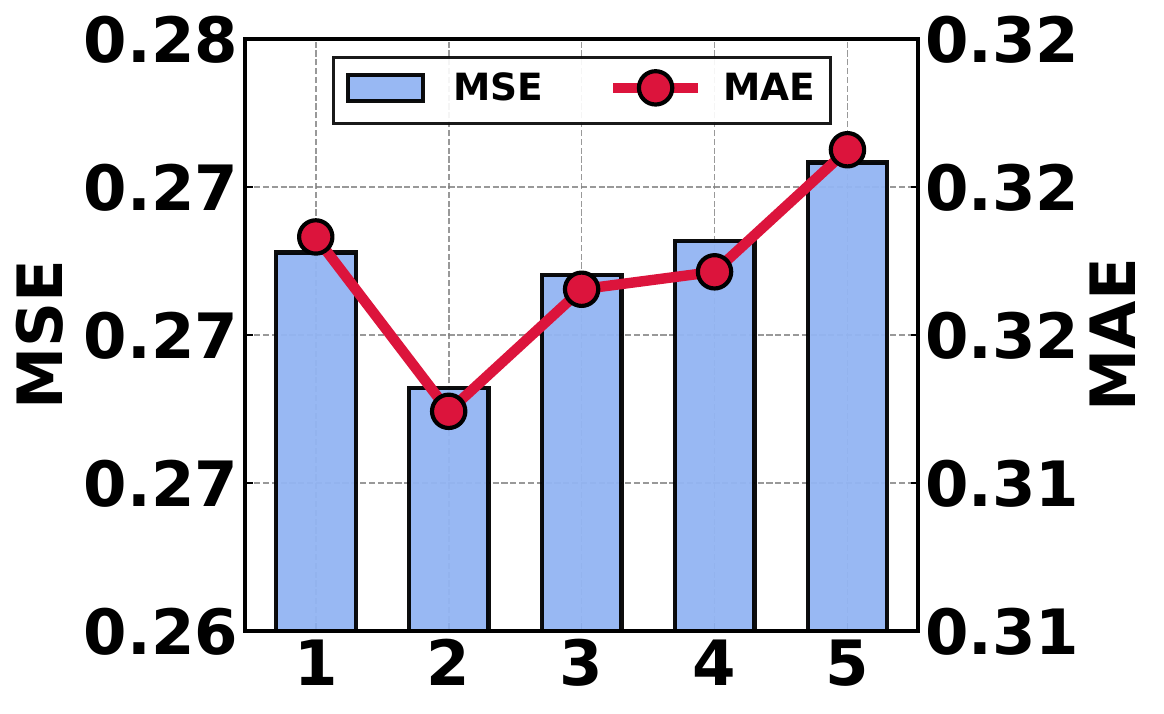}
	}%
    \hspace{-1.1em}
 	\subfloat[Top-$k$ on Weather]{
		\includegraphics[scale=0.178]{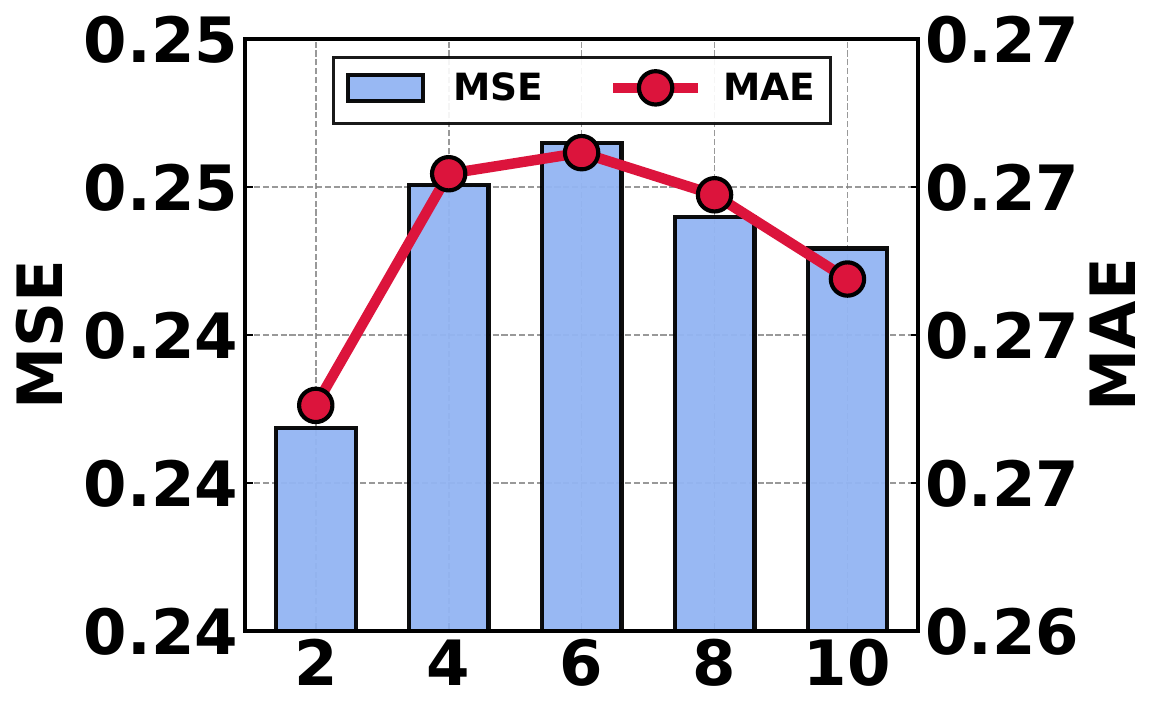}
	}%
 
    \subfloat[$\beta$ on ECL]{
		\includegraphics[scale=0.178]{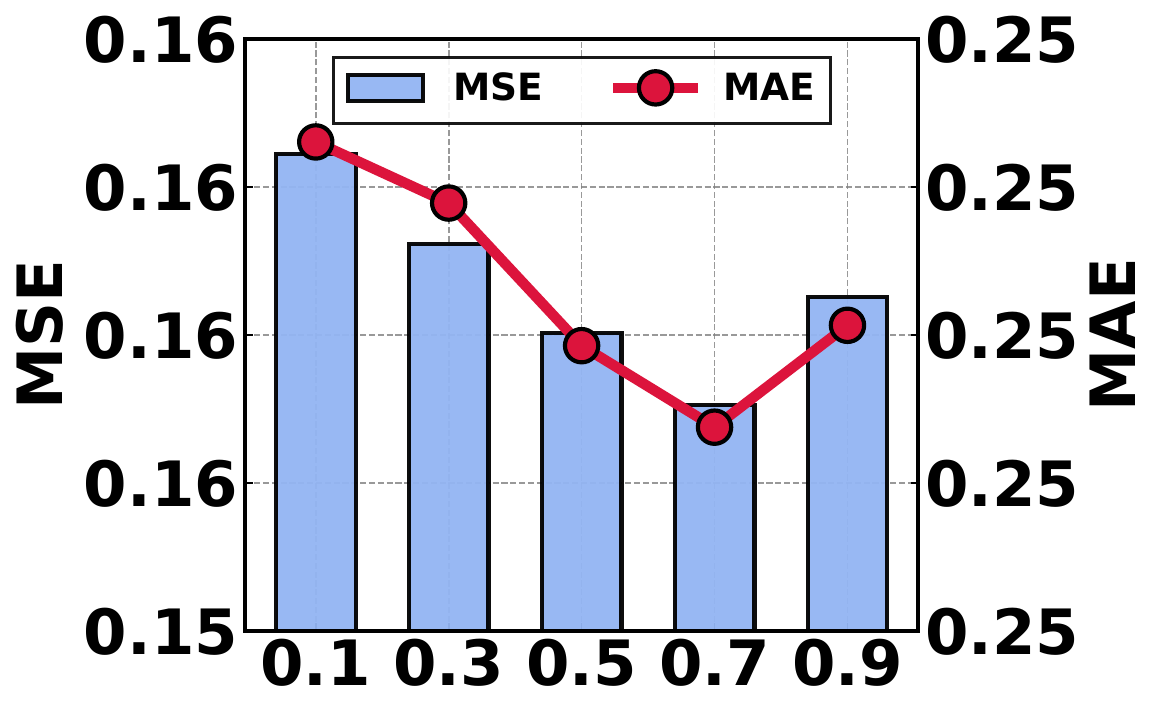}
	}%
    \hspace{-1.1em}
  	\subfloat[$\beta$ on ETTh2]{
		\includegraphics[scale=0.178]{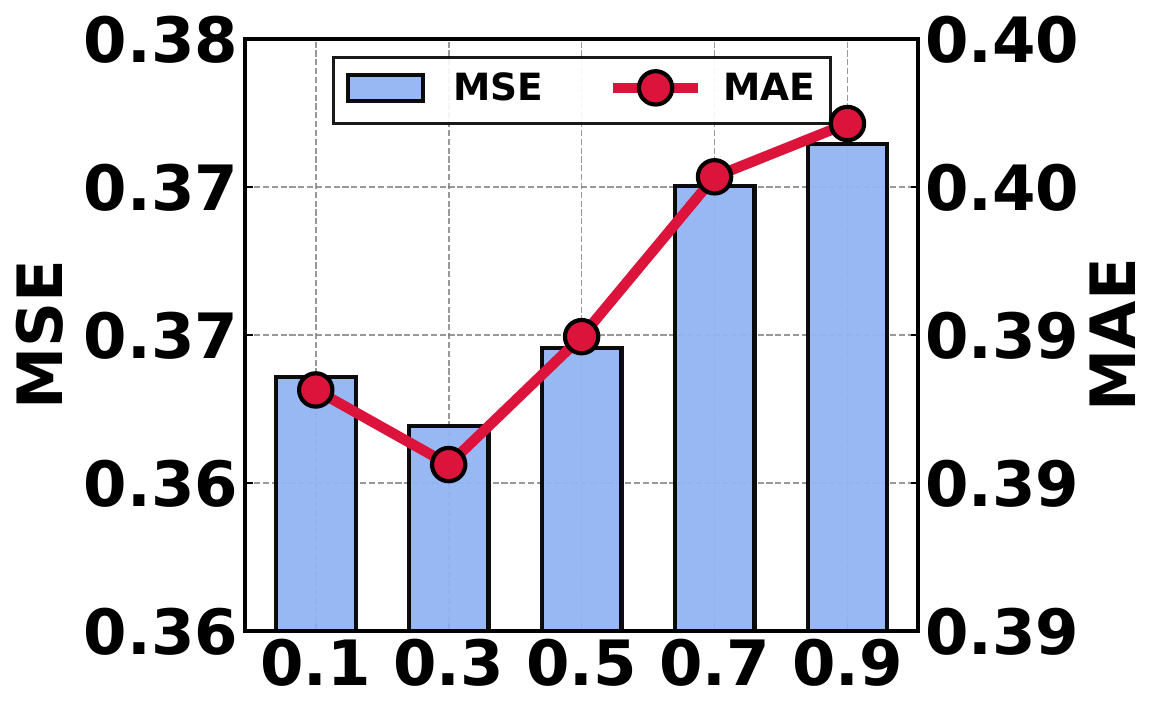}
	}%
    \hspace{-1.1em}
  	\subfloat[$\beta$ on ETTm2]{
		\includegraphics[scale=0.178]{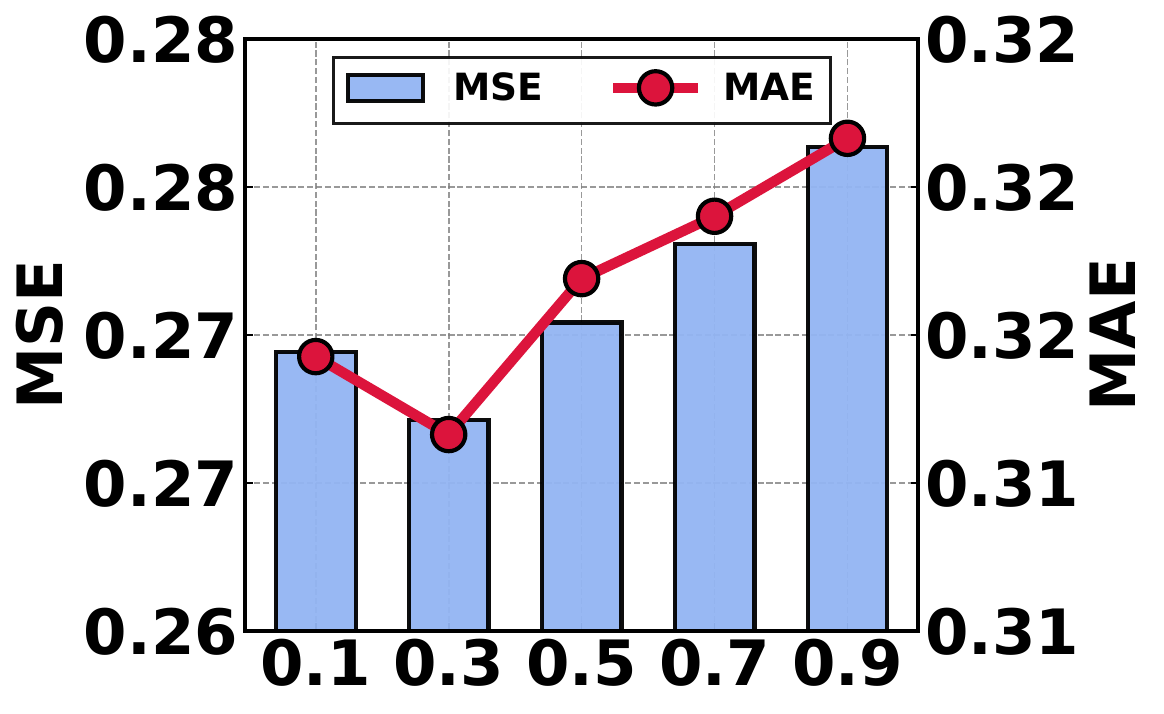}
	}%
    \hspace{-1.1em}
  	\subfloat[$\beta$ on Weather]{
		\includegraphics[scale=0.178]{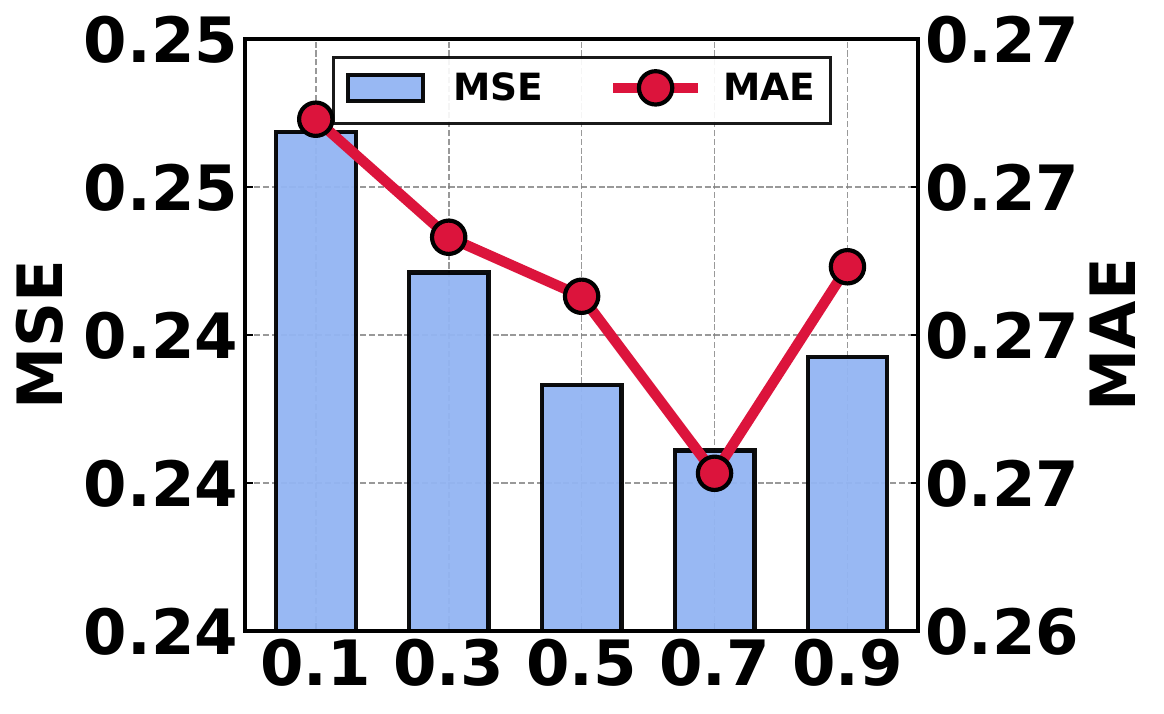}
	}%
	\centering
    \caption{Parameter sensitivity analysis regarding basis size $M$, sparsity Top-$k$, and balancing coefficient $\beta$ on the four datasets. Performance is averaged over horizons $H \in \{96, 192, 336, 720\}$ with input length $L=96$. See Table \ref{sens_par_app_M} and Table \ref{sens_par_app_K} for full results.}
	\label{Vis_par_app}
\end{figure*}
\section{Sensitivity Analysis}\label{sensi_app}
\textbf{Extended Analysis on $M$ and Top-$k$.} We extend the sensitivity analysis of the spectral basis size $M$ and sparsity threshold $k$ to the ETTm2 and Weather datasets, as shown in Figure \ref{Vis_par_app} (a-d). Corroborating our primary findings, performance metrics follow a distinct convex trajectory. This reaffirms that optimal forecasting demands balancing spectral resolution against noise (via $M$) and aligning the constructed topology with the dataset's intrinsic connectivity density (via $k$).

\textbf{Impact of Balancing Coefficient $\beta$.} We further investigate the coefficient $\beta$ (Figure \ref{Vis_par_app} e-h), which modulates the trade-off between time-domain reconstruction and frequency-domain consistency. A divergence in optimal $\beta$ emerges across datasets:
\vspace{-0.5em}
\begin{itemize}[leftmargin=*]
    \item \textbf{Lower-dimensional/Stable Regimes (e.g., ETTh2, ETTm2):} Performance peaks at a lower $\beta \approx 0.3$. This indicates that for series with fewer variates and stable patterns, direct time-domain supervision provides sufficient gradients for convergence, acting as the primary robust objective.
    \item \textbf{High-dimensional/Complex Regimes (e.g., ECL, Weather):} The model favors a higher $\beta \approx 0.7$. These datasets are characterized by intricate periodicities and high-frequency transient fluctuations. Here, stronger spectral supervision becomes critical, guiding the model to capture global trends and rapid variations that are often obscured in purely time-domain objectives.
\end{itemize}
\vspace{-0.5em}
Therefore, adaptively selecting $\beta$ based on dataset is crucial for maximizing prediction gains.

\begin{table}[t]
\centering
\fontsize{4.3pt}{4.3pt} \selectfont 
\renewcommand{\arraystretch}{1.3} 
\setlength{\tabcolsep}{0.5pt} 
\caption{Performance comparison with clustering-based baselines (DUET \cite{qiu2025duet}, BIM$^3$ \cite{gao2025bidirectional}). The look-back length $L$ is uniformly set to 96.}
\begin{tabular}{@{}cc|ccccc|ccccc|ccccc|ccccc|ccccc|ccccc|c@{}}
\toprule
\multicolumn{2}{c|}{Dataset} & \multicolumn{5}{c|}{ETTm1} & \multicolumn{5}{c|}{ETTm2} & \multicolumn{5}{c|}{ETTh1} & \multicolumn{5}{c|}{ETTh2} & \multicolumn{5}{c|}{ECL} & \multicolumn{5}{c|}{Weather} & \multirow{2}{*}{1$^{st}$} \\ \cmidrule(r){1-32}
\multicolumn{1}{c|}{Model} & Metric & 96 & 192 & 336 & \multicolumn{1}{c|}{720} & Avg & 96 & 192 & 336 & \multicolumn{1}{c|}{720} & Avg & 96 & 192 & 336 & \multicolumn{1}{c|}{720} & Avg & 96 & 192 & 336 & \multicolumn{1}{c|}{720} & Avg & 96 & 192 & 336 & \multicolumn{1}{c|}{720} & Avg & 96 & 192 & 336 & \multicolumn{1}{c|}{720} & Avg &  \\ \midrule
\multicolumn{1}{c|}{\multirow{2}{*}{\begin{tabular}[c]{@{}c@{}}DUET\\ \citeyearpar{qiu2025duet}\end{tabular}}} & MSE & 0.324 & \underline{ 0.369} & 0.404 & \multicolumn{1}{c|}{\underline{ 0.463}} & 0.390 & \underline{ 0.174} & \underline{ 0.243} & 0.304 & \multicolumn{1}{c|}{0.399} & \underline{ 0.280} & 0.377 & \underline{ 0.429} & \underline{ 0.471} & \multicolumn{1}{c|}{0.496} & 0.443 & 0.296 & \underline{ 0.368} & \underline{ 0.411} & \multicolumn{1}{c|}{\underline{ 0.412}} & \underline{ 0.372} & 0.145 & 0.163 & 0.175 & \multicolumn{1}{c|}{\underline{ 0.204}} & 0.172 & 0.163 & \underline{ 0.218} & 0.274 & \multicolumn{1}{c|}{0.349} & 0.251 & 0 \\
\multicolumn{1}{c|}{} & MAE & 0.354 & 0.379 & 0.402 & \multicolumn{1}{c|}{0.437} & 0.393 & \underline{ 0.255} & \underline{ 0.302} & 0.341 & \multicolumn{1}{c|}{0.397} & \underline{ 0.324} & 0.393 & \underline{ 0.425} & 0.446 & \multicolumn{1}{c|}{0.480} & 0.436 & 0.345 & \underline{ 0.389} & \underline{ 0.422} & \multicolumn{1}{c|}{\underline{ 0.434}} & \underline{ 0.398} & 0.233 & 0.248 & 0.262 & \multicolumn{1}{c|}{\underline{ 0.291}} & 0.259 & 0.202 & 0.252 & 0.294 & \multicolumn{1}{c|}{0.343} & 0.273 & 0 \\ \midrule
\multicolumn{1}{c|}{\multirow{2}{*}{\begin{tabular}[c]{@{}c@{}}BIM$^3$\\ \citeyearpar{gao2025bidirectional}\end{tabular}}} & MSE & \underline{ 0.316} & 0.371 & \underline{ 0.392} & \multicolumn{1}{c|}{0.468} & \underline{ 0.387} & 0.176 & 0.265 & \underline{ 0.293} & \multicolumn{1}{c|}{\underline{ 0.397}} & 0.283 & \underline{ 0.369} & 0.432 & 0.475 & \multicolumn{1}{c|}{\underline{ 0.476}} & \underline{ 0.438} & \underline{ 0.287} & 0.390 & 0.414 & \multicolumn{1}{c|}{0.431} & 0.381 & \underline{ 0.144} & \underline{ 0.162} & \underline{ 0.174} & \multicolumn{1}{c|}{\underline{ 0.204}} & \underline{ 0.171} & \textbf{0.153} & \textbf{0.203} & \underline{ 0.264} & \multicolumn{1}{c|}{\underline{ 0.345}} & \underline{ 0.241} & 2 \\
\multicolumn{1}{c|}{} & MAE & \underline{ 0.351} & \underline{ 0.378} & \underline{ 0.391} & \multicolumn{1}{c|}{\underline{ 0.436}} & \underline{ 0.389} & 0.259 & 0.320 & \underline{ 0.331} & \multicolumn{1}{c|}{\underline{ 0.392}} & 0.326 & \underline{ 0.392} & \underline{ 0.425} & \underline{ 0.445} & \multicolumn{1}{c|}{\underline{ 0.468}} & \underline{ 0.433} & \underline{ 0.336} & 0.398 & 0.427 & \multicolumn{1}{c|}{0.442} & 0.401 & \underline{ 0.231} & \underline{ 0.247} & \underline{ 0.259} & \multicolumn{1}{c|}{0.292} & \underline{ 0.257} & \textbf{0.195} & \textbf{0.242} & \underline{ 0.289} & \multicolumn{1}{c|}{\underline{ 0.341}} & \underline{ 0.267} & 2 \\ \midrule
\multicolumn{1}{c|}{\multirow{2}{*}{\begin{tabular}[c]{@{}c@{}}TVTS\\ (Ours)\end{tabular}}} & MSE & \textbf{0.313} & \textbf{0.356} & \textbf{0.384} & \multicolumn{1}{c|}{\textbf{0.445}} & \textbf{0.375} & \textbf{0.170} & \textbf{0.233} & \textbf{0.289} & \multicolumn{1}{c|}{\textbf{0.387}} & \textbf{0.270} & \textbf{0.367} & \textbf{0.421} & \textbf{0.463} & \multicolumn{1}{c|}{\textbf{0.461}} & \textbf{0.428} & \textbf{0.281} & \textbf{0.355} & \textbf{0.405} & \multicolumn{1}{c|}{\textbf{0.410}} & \textbf{0.363} & \textbf{0.132} & \textbf{0.148} & \textbf{0.162} & \multicolumn{1}{c|}{\textbf{0.187}} & \textbf{0.157} & \underline{ 0.154} & \textbf{0.203} & \textbf{0.262} & \multicolumn{1}{c|}{\textbf{0.342}} & \textbf{0.240} & \textbf{29} \\
\multicolumn{1}{c|}{} & MAE & \textbf{0.350} & \textbf{0.369} & \textbf{0.397} & \multicolumn{1}{c|}{\textbf{0.429}} & \textbf{0.386} & \textbf{0.250} & \textbf{0.291} & \textbf{0.330} & \multicolumn{1}{c|}{\textbf{0.387}} & \textbf{0.315} & \textbf{0.389} & \textbf{0.419} & \textbf{0.438} & \multicolumn{1}{c|}{\textbf{0.457}} & \textbf{0.426} & \textbf{0.332} & \textbf{0.379} & \textbf{0.416} & \multicolumn{1}{c|}{\textbf{0.431}} & \textbf{0.390} & \textbf{0.223} & \textbf{0.240} & \textbf{0.254} & \multicolumn{1}{c|}{\textbf{0.279}} & \textbf{0.249} & \underline{ 0.197} & \underline{ 0.244} & \textbf{0.287} & \multicolumn{1}{c|}{\textbf{0.338}} & \textbf{0.267} & \textbf{28} \\ \bottomrule
\end{tabular}
\label{overall_clustering_app}
\end{table}

\begin{table*}[t]
\centering
\fontsize{6pt}{6pt} \selectfont 
\renewcommand{\arraystretch}{1.2} 
\setlength{\tabcolsep}{0.9pt} 
\caption{Detailed data presentation of parameter (Top-$k$) sensitivity analysis in the TVTS model.}
\begin{tabular}{@{}c|c|cccccccccc|c|c|cccccccccc@{}}
\toprule
\multirow{2}{*}{Dataset} & Model & \multicolumn{2}{c}{K=1} & \multicolumn{2}{c}{K=2} & \multicolumn{2}{c}{K=3} & \multicolumn{2}{c}{K=4} & \multicolumn{2}{c|}{K=5} & \multirow{2}{*}{Dataset} & Model & \multicolumn{2}{c}{K=1} & \multicolumn{2}{c}{K=2} & \multicolumn{2}{c}{K=3} & \multicolumn{2}{c}{K=4} & \multicolumn{2}{c}{K=5} \\ \cmidrule(lr){2-12} \cmidrule(l){14-24} 
 & Metric & MSE & \multicolumn{1}{c|}{MAE} & MSE & \multicolumn{1}{c|}{MAE} & MSE & \multicolumn{1}{c|}{MAE} & MSE & \multicolumn{1}{c|}{MAE} & MSE & MAE &  & Metric & MSE & \multicolumn{1}{c|}{MAE} & MSE & \multicolumn{1}{c|}{MAE} & MSE & \multicolumn{1}{c|}{MAE} & MSE & \multicolumn{1}{c|}{MAE} & MSE & MAE \\ \midrule
\multirow{5}{*}{ETTm2} & 96 & 0.172 & \multicolumn{1}{c|}{0.251} & \textbf{0.170} & \multicolumn{1}{c|}{\textbf{0.250}} & 0.171 & \multicolumn{1}{c|}{0.251} & 0.171 & \multicolumn{1}{c|}{0.252} & 0.173 & 0.251 & \multirow{5}{*}{ETTh2} & 96 & 0.283 & \multicolumn{1}{c|}{0.332} & \textbf{0.281} & \multicolumn{1}{c|}{\textbf{0.332}} & 0.285 & \multicolumn{1}{c|}{0.335} & 0.286 & \multicolumn{1}{c|}{0.335} & 0.290 & 0.336 \\
 & 192 & 0.235 & \multicolumn{1}{c|}{0.295} & \textbf{0.233} & \multicolumn{1}{c|}{\textbf{0.291}} & 0.233 & \multicolumn{1}{c|}{0.292} & 0.235 & \multicolumn{1}{c|}{0.293} & 0.236 & 0.295 &  & 192 & 0.356 & \multicolumn{1}{c|}{0.380} & \textbf{0.355} & \multicolumn{1}{c|}{\textbf{0.379}} & 0.356 & \multicolumn{1}{c|}{0.382} & 0.355 & \multicolumn{1}{c|}{0.380} & 0.359 & 0.384 \\
 & 336 & 0.296 & \multicolumn{1}{c|}{0.333} & \textbf{0.289} & \multicolumn{1}{c|}{\textbf{0.330}} & 0.292 & \multicolumn{1}{c|}{0.331} & 0.292 & \multicolumn{1}{c|}{0.331} & 0.295 & 0.331 &  & 336 & 0.408 & \multicolumn{1}{c|}{0.419} & \textbf{0.405} & \multicolumn{1}{c|}{\textbf{0.416}} & 0.406 & \multicolumn{1}{c|}{0.417} & 0.414 & \multicolumn{1}{c|}{0.428} & 0.407 & 0.424 \\
 & 720 & 0.388 & \multicolumn{1}{c|}{0.389} & \textbf{0.387} & \multicolumn{1}{c|}{\textbf{0.387}} & 0.393 & \multicolumn{1}{c|}{0.391} & 0.394 & \multicolumn{1}{c|}{0.390} & 0.395 & 0.396 &  & 720 & 0.419 & \multicolumn{1}{c|}{0.436} & \textbf{0.410} & \multicolumn{1}{c|}{\textbf{0.431}} & 0.414 & \multicolumn{1}{c|}{0.434} & 0.414 & \multicolumn{1}{c|}{0.436} & 0.420 & 0.438 \\ \cmidrule(lr){2-12} \cmidrule(l){14-24} 
 & Avg & 0.273 & \multicolumn{1}{c|}{0.317} & \textbf{0.270} & \multicolumn{1}{c|}{\textbf{0.315}} & 0.272 & \multicolumn{1}{c|}{0.316} & 0.273 & \multicolumn{1}{c|}{0.317} & 0.275 & 0.318 &  & Avg & 0.367 & \multicolumn{1}{c|}{0.392} & \textbf{0.363} & \multicolumn{1}{c|}{\textbf{0.390}} & 0.365 & \multicolumn{1}{c|}{0.392} & 0.367 & \multicolumn{1}{c|}{0.395} & 0.369 & 0.396 \\ \midrule
Dataset & Metric & \multicolumn{2}{c|}{K=5} & \multicolumn{2}{c|}{K=10} & \multicolumn{2}{c|}{K=15} & \multicolumn{2}{c|}{K=20} & \multicolumn{2}{c|}{K=25} & Dataset & Metric & \multicolumn{2}{c|}{K=2} & \multicolumn{2}{c|}{K=4} & \multicolumn{2}{c|}{K=6} & \multicolumn{2}{c|}{K=8} & \multicolumn{2}{c}{K=10} \\ \midrule
\multirow{5}{*}{ECL} & 96 & 0.137 & \multicolumn{1}{c|}{0.231} & \textbf{0.132} & \multicolumn{1}{c|}{\textbf{0.223}} & 0.133 & \multicolumn{1}{c|}{0.224} & 0.137 & \multicolumn{1}{c|}{0.232} & 0.136 & 0.229 & \multirow{5}{*}{Weather} & 96 & 0.156 & \multicolumn{1}{c|}{0.201} & \multicolumn{1}{l}{0.163} & \multicolumn{1}{l|}{0.199} & 0.168 & \multicolumn{1}{c|}{0.205} & 0.159 & \multicolumn{1}{c|}{0.205} & \textbf{0.154} & \textbf{0.197} \\
 & 192 & 0.151 & \multicolumn{1}{c|}{0.242} & 0.149 & \multicolumn{1}{c|}{0.240} & \textbf{0.148} & \multicolumn{1}{c|}{\textbf{0.240}} & \textbf{0.148} & \multicolumn{1}{c|}{\textbf{0.240}} & 0.152 & 0.246 &  & 192 & \textbf{0.203} & \multicolumn{1}{c|}{\textbf{0.244}} & 0.209 & \multicolumn{1}{c|}{0.247} & 0.208 & \multicolumn{1}{c|}{0.245} & 0.209 & \multicolumn{1}{c|}{0.245} & 0.210 & 0.249 \\
 & 336 & 0.169 & \multicolumn{1}{c|}{0.259} & 0.164 & \multicolumn{1}{c|}{\textbf{0.254}} & 0.163 & \multicolumn{1}{c|}{\textbf{0.254}} & \textbf{0.162} & \multicolumn{1}{c|}{\textbf{0.254}} & \multicolumn{1}{l}{0.165} & \multicolumn{1}{l|}{0.257} &  & 336 & \textbf{0.262} & \multicolumn{1}{c|}{\textbf{0.287}} & 0.269 & \multicolumn{1}{c|}{0.292} & 0.266 & \multicolumn{1}{c|}{0.288} & 0.268 & \multicolumn{1}{c|}{0.288} & 0.267 & 0.289 \\
 & 720 & 0.190 & \multicolumn{1}{c|}{0.281} & \textbf{0.187} & \multicolumn{1}{c|}{\textbf{0.279}} & 0.189 & \multicolumn{1}{c|}{0.281} & \multicolumn{1}{l}{0.194} & \multicolumn{1}{l|}{0.286} & 0.196 & 0.286 &  & 720 & \textbf{0.342} & \multicolumn{1}{c|}{\textbf{0.338}} & 0.345 & \multicolumn{1}{c|}{0.343} & 0.348 & \multicolumn{1}{c|}{0.344} & 0.347 & \multicolumn{1}{c|}{0.342} & 0.347 & 0.339 \\ \cmidrule(lr){2-12} \cmidrule(l){14-24} 
 & Avg & 0.162 & \multicolumn{1}{c|}{0.253} & \textbf{0.158} & \multicolumn{1}{c|}{\textbf{0.249}} & \textbf{0.158} & \multicolumn{1}{c|}{0.250} & 0.160 & \multicolumn{1}{c|}{0.253} & 0.162 & 0.255 &  & Avg & \textbf{0.241} & \multicolumn{1}{c|}{\textbf{0.268}} & 0.247 & \multicolumn{1}{c|}{0.270} & 0.248 & \multicolumn{1}{c|}{0.271} & 0.246 & \multicolumn{1}{c|}{0.270} & 0.245 & 0.269 \\ \bottomrule
\end{tabular}
\label{sens_par_app_K}
\end{table*}

\section{Computational Efficiency Analysis.} 
Table \ref{Efficiency_app} presents a rigorous computational profiling of TVTS vis-\`a-vis state-of-the-art baselines, scrutinizing critical metrics including parameter efficiency, FLOPs, and execution costs (training/inference time and memory footprint). Empirical evidence indicates that TVTS achieves a superior equilibrium between predictive performance and computational frugality, maintaining a linear complexity profile comparable to lightweight linear models such as DLinear and TimeMixer, while significantly outperforming complex Transformer-based architectures. This efficiency is intrinsically attributed to the model's formulation as a \textbf{Linear Operator}, which circumvents the quadratic bottleneck of canonical attention mechanisms. Crucially, time-varying weights can be learned during training and are static operators for deployment during inference. Specifically, the TVCF leverages the Graph Fourier Transform to expeditiously capture non-stationary temporal dynamics in the spectral domain without incurring heavy recurrent overheads. Furthermore, the DGC module optimizes multivariate modeling by capturing inter-variable dependencies through sparse clustering, effectively mitigating dimensional redundancy. Consequently, TVTS demonstrates exceptional scalability, particularly on high-dimensional datasets like ECL and Traffic, proving its prowess in modeling long-range dependencies with minimal resource consumption.

\begin{table*}[t]
\centering
\fontsize{7pt}{7pt} \selectfont 
\renewcommand{\arraystretch}{1} 
\setlength{\tabcolsep}{1.pt} 
\caption{Detailed data presentation of parameter ($M, \beta$) sensitivity analysis in the TVTS model.}
\begin{tabular}{@{}cccccccccccc|cccccccccc@{}}
\toprule
\multicolumn{12}{c|}{Impact of $M$} & \multicolumn{10}{c}{Impact of $\beta$} \\ \midrule
\multicolumn{1}{c|}{\multirow{2}{*}{\rotatebox{90}{Data}}} & \multicolumn{1}{c|}{Model} & \multicolumn{2}{c}{16} & \multicolumn{2}{c}{32} & \multicolumn{2}{c}{64} & \multicolumn{2}{c}{128} & \multicolumn{2}{c|}{256} & \multicolumn{2}{c}{0.1} & \multicolumn{2}{c}{0.3} & \multicolumn{2}{c}{0.5} & \multicolumn{2}{c}{0.7} & \multicolumn{2}{c}{0.9} \\ \cmidrule(l){2-22} 
\multicolumn{1}{c|}{} & \multicolumn{1}{c|}{Metric} & MSE & \multicolumn{1}{c|}{MAE} & MSE & \multicolumn{1}{c|}{MAE} & MSE & \multicolumn{1}{c|}{MAE} & MSE & \multicolumn{1}{c|}{MAE} & MSE & MAE & MSE & \multicolumn{1}{c|}{MAE} & MSE & \multicolumn{1}{c|}{MAE} & MSE & \multicolumn{1}{c|}{MAE} & MSE & \multicolumn{1}{c|}{MAE} & MSE & MAE \\ \midrule
\multicolumn{1}{c|}{\multirow{5}{*}{\rotatebox{90}{ETTm2}}} & \multicolumn{1}{c|}{96} & 0.172 & \multicolumn{1}{c|}{0.251} & \textbf{0.170} & \multicolumn{1}{c|}{\textbf{0.250}} & \textbf{0.170} & \multicolumn{1}{c|}{\textbf{0.250}} & 0.172 & \multicolumn{1}{c|}{0.252} & 0.176 & 0.252 & 0.171 & \multicolumn{1}{c|}{0.252} & \textbf{0.170} & \multicolumn{1}{c|}{\textbf{0.250}} & \textbf{0.170} & \multicolumn{1}{c|}{0.252} & 0.171 & \multicolumn{1}{c|}{0.252} & 0.173 & 0.253 \\
\multicolumn{1}{c|}{} & \multicolumn{1}{c|}{192} & 0.235 & \multicolumn{1}{c|}{0.295} & 0.235 & \multicolumn{1}{c|}{0.294} & \textbf{0.233} & \multicolumn{1}{c|}{\textbf{0.291}} & 0.235 & \multicolumn{1}{c|}{0.293} & 0.237 & 0.295 & 0.235 & \multicolumn{1}{c|}{0.292} & \textbf{0.233} & \multicolumn{1}{c|}{\textbf{0.291}} & 0.237 & \multicolumn{1}{c|}{0.295} & 0.236 & \multicolumn{1}{c|}{0.295} & 0.237 & 0.295 \\
\multicolumn{1}{c|}{} & \multicolumn{1}{c|}{336} & 0.296 & \multicolumn{1}{c|}{0.333} & 0.290 & \multicolumn{1}{c|}{0.331} & \textbf{0.289} & \multicolumn{1}{c|}{\textbf{0.330}} & 0.291 & \multicolumn{1}{c|}{0.331} & 0.294 & 0.332 & 0.291 & \multicolumn{1}{c|}{0.331} & \textbf{0.289} & \multicolumn{1}{c|}{\textbf{0.330}} & 0.293 & \multicolumn{1}{c|}{0.332} & 0.296 & \multicolumn{1}{c|}{0.334} & 0.299 & 0.335 \\
\multicolumn{1}{c|}{} & \multicolumn{1}{c|}{720} & 0.388 & \multicolumn{1}{c|}{0.389} & \textbf{0.387} & \multicolumn{1}{c|}{\textbf{0.387}} & 0.388 & \multicolumn{1}{c|}{0.388} & 0.389 & \multicolumn{1}{c|}{0.389} & 0.390 & 0.389 & 0.389 & \multicolumn{1}{c|}{0.388} & \textbf{0.387} & \multicolumn{1}{c|}{\textbf{0.387}} & 0.389 & \multicolumn{1}{c|}{0.389} & 0.394 & \multicolumn{1}{c|}{0.391} & 0.398 & 0.394 \\ \cmidrule(l){2-22} 
\multicolumn{1}{c|}{} & \multicolumn{1}{c|}{Avg} & 0.273 & \multicolumn{1}{c|}{0.317} & 0.271 & \multicolumn{1}{c|}{0.316} & \textbf{0.270} & \multicolumn{1}{c|}{\textbf{0.315}} & 0.272 & \multicolumn{1}{c|}{0.316} & 0.274 & 0.317 & 0.272 & \multicolumn{1}{c|}{0.316} & \textbf{0.270} & \multicolumn{1}{c|}{\textbf{0.315}} & 0.272 & \multicolumn{1}{c|}{0.317} & 0.274 & \multicolumn{1}{c|}{0.318} & 0.277 & 0.319 \\ \midrule
\multicolumn{1}{c|}{\multirow{5}{*}{\rotatebox{90}{ETTh2}}} & \multicolumn{1}{c|}{96} & 0.284 & \multicolumn{1}{c|}{0.332} & \textbf{0.281} & \multicolumn{1}{c|}{\textbf{0.332}} & 0.286 & \multicolumn{1}{c|}{0.336} & 0.288 & \multicolumn{1}{c|}{0.337} & 0.290 & 0.335 & 0.282 & \multicolumn{1}{c|}{0.333} & \textbf{0.281} & \multicolumn{1}{c|}{\textbf{0.332}} & 0.284 & \multicolumn{1}{c|}{0.334} & 0.288 & \multicolumn{1}{c|}{0.337} & 0.291 & 0.339 \\
\multicolumn{1}{c|}{} & \multicolumn{1}{c|}{192} & 0.356 & \multicolumn{1}{c|}{0.380} & \textbf{0.355} & \multicolumn{1}{c|}{\textbf{0.379}} & 0.357 & \multicolumn{1}{c|}{0.381} & 0.357 & \multicolumn{1}{c|}{0.381} & 0.359 & 0.382 & \textbf{0.355} & \multicolumn{1}{c|}{\textbf{0.379}} & 0.356 & \multicolumn{1}{c|}{0.380} & 0.357 & \multicolumn{1}{c|}{0.381} & 0.362 & \multicolumn{1}{c|}{0.385} & 0.363 & 0.385 \\
\multicolumn{1}{c|}{} & \multicolumn{1}{c|}{336} & 0.407 & \multicolumn{1}{c|}{0.418} & \textbf{0.405} & \multicolumn{1}{c|}{\textbf{0.416}} & 0.407 & \multicolumn{1}{c|}{0.418} & 0.409 & \multicolumn{1}{c|}{0.419} & 0.408 & 0.420 & 0.408 & \multicolumn{1}{c|}{0.418} & \textbf{0.405} & \multicolumn{1}{c|}{\textbf{0.416}} & 0.409 & \multicolumn{1}{c|}{0.422} & 0.420 & \multicolumn{1}{c|}{0.429} & 0.421 & 0.429 \\
\multicolumn{1}{c|}{} & \multicolumn{1}{c|}{720} & 0.419 & \multicolumn{1}{c|}{0.437} & \textbf{0.410} & \multicolumn{1}{c|}{\textbf{0.431}} & 0.413 & \multicolumn{1}{c|}{0.433} & 0.416 & \multicolumn{1}{c|}{0.433} & 0.420 & 0.435 & 0.414 & \multicolumn{1}{c|}{0.436} & \textbf{0.410} & \multicolumn{1}{c|}{\textbf{0.431}} & 0.413 & \multicolumn{1}{c|}{0.434} & 0.416 & \multicolumn{1}{c|}{0.435} & 0.417 & 0.438 \\ \cmidrule(l){2-22} 
\multicolumn{1}{c|}{} & \multicolumn{1}{c|}{Avg} & 0.367 & \multicolumn{1}{c|}{0.392} & \textbf{0.363} & \multicolumn{1}{c|}{\textbf{0.390}} & 0.366 & \multicolumn{1}{c|}{0.392} & 0.368 & \multicolumn{1}{c|}{0.393} & 0.369 & 0.393 & 0.365 & \multicolumn{1}{c|}{0.392} & \textbf{0.363} & \multicolumn{1}{c|}{\textbf{0.390}} & 0.366 & \multicolumn{1}{c|}{0.393} & 0.372 & \multicolumn{1}{c|}{0.397} & 0.373 & 0.398 \\ \midrule
\multicolumn{1}{c|}{\multirow{5}{*}{\rotatebox{90}{ECL}}} & \multicolumn{1}{c|}{96} & 0.137 & \multicolumn{1}{c|}{0.232} & 0.135 & \multicolumn{1}{c|}{0.227} & 0.132 & \multicolumn{1}{c|}{0.224} & \textbf{0.132} & \multicolumn{1}{c|}{\textbf{0.223}} & 0.134 & 0.227 & 0.135 & \multicolumn{1}{c|}{0.230} & 0.134 & \multicolumn{1}{c|}{0.227} & 0.133 & \multicolumn{1}{c|}{0.225} & \textbf{0.132} & \multicolumn{1}{c|}{\textbf{0.223}} & 0.134 & 0.224 \\
\multicolumn{1}{c|}{} & \multicolumn{1}{c|}{192} & 0.152 & \multicolumn{1}{c|}{0.244} & 0.150 & \multicolumn{1}{c|}{0.242} & 0.149 & \multicolumn{1}{c|}{0.241} & \textbf{0.148} & \multicolumn{1}{c|}{\textbf{0.240}} & 0.152 & 0.248 & 0.152 & \multicolumn{1}{c|}{0.244} & 0.152 & \multicolumn{1}{c|}{0.244} & 0.149 & \multicolumn{1}{c|}{0.241} & \textbf{0.148} & \multicolumn{1}{c|}{\textbf{0.240}} & 0.149 & 0.241 \\
\multicolumn{1}{c|}{} & \multicolumn{1}{c|}{336} & 0.169 & \multicolumn{1}{c|}{0.259} & 0.165 & \multicolumn{1}{c|}{0.256} & 0.165 & \multicolumn{1}{c|}{0.256} & 0.164 & \multicolumn{1}{c|}{0.256} & \textbf{0.162} & \textbf{0.254} & \textbf{0.162} & \multicolumn{1}{c|}{\textbf{0.254}} & 0.163 & \multicolumn{1}{c|}{0.255} & 0.164 & \multicolumn{1}{c|}{0.256} & 0.164 & \multicolumn{1}{c|}{0.257} & 0.166 & 0.258 \\
\multicolumn{1}{c|}{} & \multicolumn{1}{c|}{720} & 0.196 & \multicolumn{1}{c|}{0.285} & 0.194 & \multicolumn{1}{c|}{0.286} & 0.191 & \multicolumn{1}{c|}{0.282} & \textbf{0.187} & \multicolumn{1}{c|}{\textbf{0.279}} & 0.188 & 0.281 & 0.196 & \multicolumn{1}{c|}{0.285} & 0.191 & \multicolumn{1}{c|}{0.284} & 0.189 & \multicolumn{1}{c|}{0.281} & \textbf{0.187} & \multicolumn{1}{c|}{\textbf{0.279}} & 0.188 & 0.281 \\ \cmidrule(l){2-22} 
\multicolumn{1}{c|}{} & \multicolumn{1}{c|}{Avg} & 0.164 & \multicolumn{1}{c|}{0.255} & 0.161 & \multicolumn{1}{c|}{0.253} & 0.159 & \multicolumn{1}{c|}{0.251} & \textbf{0.158} & \multicolumn{1}{c|}{\textbf{0.250}} & 0.159 & 0.253 & 0.161 & \multicolumn{1}{c|}{0.253} & 0.160 & \multicolumn{1}{c|}{0.253} & 0.159 & \multicolumn{1}{c|}{0.251} & \textbf{0.158} & \multicolumn{1}{c|}{\textbf{0.250}} & 0.159 & 0.251 \\ \midrule
\multicolumn{1}{c|}{\multirow{5}{*}{\rotatebox{90}{Weather}}} & \multicolumn{1}{c|}{96} & 0.160 & \multicolumn{1}{c|}{0.202} & 0.159 & \multicolumn{1}{c|}{0.199} & 0.157 & \multicolumn{1}{c|}{0.199} & \textbf{0.154} & \multicolumn{1}{c|}{\textbf{0.197}} & 0.155 & 0.198 & 0.166 & \multicolumn{1}{c|}{0.203} & 0.161 & \multicolumn{1}{c|}{0.202} & 0.157 & \multicolumn{1}{c|}{0.199} & \textbf{0.154} & \multicolumn{1}{c|}{\textbf{0.197}} & 0.156 & 0.199 \\
\multicolumn{1}{c|}{} & \multicolumn{1}{c|}{192} & 0.214 & \multicolumn{1}{c|}{0.251} & 0.213 & \multicolumn{1}{c|}{0.249} & 0.208 & \multicolumn{1}{c|}{0.247} & \textbf{0.203} & \multicolumn{1}{c|}{\textbf{0.244}} & 0.209 & 0.248 & 0.216 & \multicolumn{1}{c|}{0.253} & 0.212 & \multicolumn{1}{c|}{0.252} & 0.205 & \multicolumn{1}{c|}{0.248} & \textbf{0.203} & \multicolumn{1}{c|}{\textbf{0.244}} & 0.207 & 0.249 \\
\multicolumn{1}{c|}{} & \multicolumn{1}{c|}{336} & 0.275 & \multicolumn{1}{c|}{0.294} & 0.273 & \multicolumn{1}{c|}{0.294} & 0.265 & \multicolumn{1}{c|}{0.288} & \textbf{0.262} & \multicolumn{1}{c|}{\textbf{0.287}} & 0.266 & 0.289 & 0.269 & \multicolumn{1}{c|}{0.293} & 0.266 & \multicolumn{1}{c|}{0.291} & 0.265 & \multicolumn{1}{c|}{0.293} & \textbf{0.262} & \multicolumn{1}{c|}{\textbf{0.287}} & 0.264 & 0.292 \\
\multicolumn{1}{c|}{} & \multicolumn{1}{c|}{720} & 0.349 & \multicolumn{1}{c|}{0.345} & 0.346 & \multicolumn{1}{c|}{0.343} & 0.343 & \multicolumn{1}{c|}{0.341} & \textbf{0.342} & \multicolumn{1}{c|}{\textbf{0.338}} & \textbf{0.342} & \textbf{0.339} & 0.345 & \multicolumn{1}{c|}{0.342} & \textbf{0.342} & \multicolumn{1}{c|}{\textbf{0.338}} & 0.342 & \multicolumn{1}{c|}{0.339} & 0.343 & \multicolumn{1}{c|}{0.339} & 0.345 & 0.341 \\ \cmidrule(l){2-22} 
\multicolumn{1}{c|}{} & \multicolumn{1}{c|}{Avg} & 0.250 & \multicolumn{1}{c|}{0.273} & 0.248 & \multicolumn{1}{c|}{0.271} & 0.243 & \multicolumn{1}{c|}{0.269} & \textbf{0.240} & \multicolumn{1}{c|}{\textbf{0.267}} & 0.243 & 0.269 & 0.249 & \multicolumn{1}{c|}{0.273} & 0.245 & \multicolumn{1}{c|}{0.271} & 0.242 & \multicolumn{1}{c|}{0.270} & \textbf{0.241} & \multicolumn{1}{c|}{\textbf{0.267}} & 0.243 & 0.270 \\ \bottomrule
\end{tabular}
\label{sens_par_app_M}
\end{table*}

\begin{table*}[t]
\centering
\fontsize{8pt}{8pt} \selectfont 
\renewcommand{\arraystretch}{1.2} 
\setlength{\tabcolsep}{1pt} 
\caption{Computational efficiency evaluation of TVTS against state-of-the-art baselines across five real-world datasets. We report key resource metrics including parameter counts, FLOPs, and execution costs for both training and inference phases (denoted as T.T./I.T. for time and T.M./I.M. for memory). Experiments are conducted with fixed look-back and horizon windows of $L=H=96$ and a batch size of 16, while other hyperparameters for baseline models follow their official implementations.}
\begin{tabular}{@{}cc|cccccccccccc@{}}
\toprule
\multicolumn{2}{c|}{Models} & \cellcolor{gray!15}TVTS & DUET & FilterTS & CARD & Crossfm. & iTrans & \multicolumn{1}{l}{Fredfm.} & TimeMix. & DLinear & TimesNet & PatchTST & FreTS \\ \midrule
\multicolumn{1}{c|}{\multirow{6}{*}{\rotatebox{90}{ETTh1}}} & Params(M) & \multicolumn{1}{c|}{\cellcolor{gray!15}1.81} & \multicolumn{1}{c|}{4.75} & \multicolumn{1}{c|}{0.68} & \multicolumn{1}{c|}{0.03} & \multicolumn{1}{c|}{36.97} & \multicolumn{1}{c|}{4.83} & \multicolumn{1}{c|}{8.59} & \multicolumn{1}{c|}{0.08} & \multicolumn{1}{c|}{0.02} & \multicolumn{1}{c|}{299.94} & \multicolumn{1}{c|}{3.76} & 0.42 \\
\multicolumn{1}{c|}{} & FLOPS(M) & \multicolumn{1}{c|}{\cellcolor{gray!15}20.54} & \multicolumn{1}{c|}{32.75} & \multicolumn{1}{c|}{8.13} & \multicolumn{1}{c|}{1.41} & \multicolumn{1}{c|}{1,507.47} & \multicolumn{1}{c|}{33.99} & \multicolumn{1}{c|}{135.01} & \multicolumn{1}{c|}{10.72} & \multicolumn{1}{c|}{0.13} & \multicolumn{1}{c|}{289,708.00} & \multicolumn{1}{c|}{272.20} & 2.94 \\
\multicolumn{1}{c|}{} & T.T.(ms/iter) & \multicolumn{1}{c|}{\cellcolor{gray!15}16.16} & \multicolumn{1}{c|}{25.33} & \multicolumn{1}{c|}{26.60} & \multicolumn{1}{c|}{29.10} & \multicolumn{1}{c|}{90.05} & \multicolumn{1}{c|}{10.11} & \multicolumn{1}{c|}{26.48} & \multicolumn{1}{c|}{27.99} & \multicolumn{1}{c|}{1.42} & \multicolumn{1}{c|}{501.98} & \multicolumn{1}{c|}{8.37} & 3.63 \\
\multicolumn{1}{c|}{} & T.M.(GB) & \multicolumn{1}{c|}{\cellcolor{gray!15}0.03} & \multicolumn{1}{c|}{0.08} & \multicolumn{1}{c|}{0.05} & \multicolumn{1}{c|}{0.03} & \multicolumn{1}{c|}{1.11} & \multicolumn{1}{c|}{0.21} & \multicolumn{1}{c|}{0.24} & \multicolumn{1}{c|}{0.05} & \multicolumn{1}{c|}{0.02} & \multicolumn{1}{c|}{5.80} & \multicolumn{1}{c|}{0.14} & 0.03 \\
\multicolumn{1}{c|}{} & I.T.(ms/iter) & \multicolumn{1}{c|}{\cellcolor{gray!15}3.28} & \multicolumn{1}{c|}{8.18} & \multicolumn{1}{c|}{9.74} & \multicolumn{1}{c|}{4.05} & \multicolumn{1}{c|}{24.90} & \multicolumn{1}{c|}{1.72} & \multicolumn{1}{c|}{3.73} & \multicolumn{1}{c|}{3.86} & \multicolumn{1}{c|}{0.21} & \multicolumn{1}{c|}{155.97} & \multicolumn{1}{c|}{1.38} & 0.49 \\
\multicolumn{1}{c|}{} & I.M.(MB) & \multicolumn{1}{c|}{\cellcolor{gray!15}8.60} & \multicolumn{1}{c|}{22.48} & \multicolumn{1}{c|}{20.38} & \multicolumn{1}{c|}{11.02} & \multicolumn{1}{c|}{201.63} & \multicolumn{1}{c|}{156.00} & \multicolumn{1}{c|}{78.04} & \multicolumn{1}{c|}{18.06} & \multicolumn{1}{c|}{8.48} & \multicolumn{1}{c|}{1,396.24} & \multicolumn{1}{c|}{51.83} & 14.47 \\ \midrule
\multicolumn{1}{c|}{\multirow{6}{*}{\rotatebox{90}{ECL}}} & Params(M) & \multicolumn{1}{c|}{\cellcolor{gray!15}1.88} & \multicolumn{1}{c|}{8.96} & \multicolumn{1}{c|}{2.75} & \multicolumn{1}{c|}{1.39} & \multicolumn{1}{c|}{9.68} & \multicolumn{1}{c|}{4.83} & \multicolumn{1}{c|}{12.12} & \multicolumn{1}{c|}{0.12} & \multicolumn{1}{c|}{0.02} & \multicolumn{1}{c|}{300.58} & \multicolumn{1}{c|}{3.76} & 0.42 \\
\multicolumn{1}{c|}{} & FLOPS(GB) & \multicolumn{1}{c|}{\cellcolor{gray!15}0.67} & \multicolumn{1}{c|}{3.39} & \multicolumn{1}{c|}{0.41} & \multicolumn{1}{c|}{5.07} & \multicolumn{1}{c|}{13.54} & \multicolumn{1}{c|}{1.87} & \multicolumn{1}{c|}{5.55} & \multicolumn{1}{c|}{1.74} & \multicolumn{1}{c|}{0.01} & \multicolumn{1}{c|}{293.98} & \multicolumn{1}{c|}{12.48} & 0.13 \\
\multicolumn{1}{c|}{} & T.T.(ms/iter) & \multicolumn{1}{c|}{\cellcolor{gray!15}33.27} & \multicolumn{1}{c|}{226.29} & \multicolumn{1}{c|}{51.96} & \multicolumn{1}{c|}{78.25} & \multicolumn{1}{c|}{587.51} & \multicolumn{1}{c|}{10.66} & \multicolumn{1}{c|}{26.59} & \multicolumn{1}{c|}{57.09} & \multicolumn{1}{c|}{1.37} & \multicolumn{1}{c|}{509.17} & \multicolumn{1}{c|}{65.83} & 3.78 \\
\multicolumn{1}{c|}{} & T.M.(GB) & \multicolumn{1}{c|}{\cellcolor{gray!15}0.44} & \multicolumn{1}{c|}{1.75} & \multicolumn{1}{c|}{1.13} & \multicolumn{1}{c|}{5.08} & \multicolumn{1}{c|}{13.15} & \multicolumn{1}{c|}{0.70} & \multicolumn{1}{c|}{1.24} & \multicolumn{1}{c|}{4.24} & \multicolumn{1}{c|}{0.04} & \multicolumn{1}{c|}{5.82} & \multicolumn{1}{c|}{3.02} & 0.30 \\
\multicolumn{1}{c|}{} & I.T.(ms/iter) & \multicolumn{1}{c|}{\cellcolor{gray!15}13.26} & \multicolumn{1}{c|}{65.33} & \multicolumn{1}{c|}{25.66} & \multicolumn{1}{c|}{28.21} & \multicolumn{1}{c|}{192.42} & \multicolumn{1}{c|}{3.46} & \multicolumn{1}{c|}{7.08} & \multicolumn{1}{c|}{22.79} & \multicolumn{1}{c|}{0.20} & \multicolumn{1}{c|}{157.13} & \multicolumn{1}{c|}{20.52} & 0.48 \\
\multicolumn{1}{c|}{} & I.M.(GB) & \multicolumn{1}{c|}{\cellcolor{gray!15}0.20} & \multicolumn{1}{c|}{1.26} & \multicolumn{1}{c|}{0.47} & \multicolumn{1}{c|}{0.63} & \multicolumn{1}{c|}{0.94} & \multicolumn{1}{c|}{0.23} & \multicolumn{1}{c|}{0.26} & \multicolumn{1}{c|}{0.82} & \multicolumn{1}{c|}{0.02} & \multicolumn{1}{c|}{1.41} & \multicolumn{1}{c|}{0.93} & 0.23 \\ \midrule
\multicolumn{1}{c|}{\multirow{6}{*}{\rotatebox{90}{Exchange}}} & Params(M) & \multicolumn{1}{c|}{\cellcolor{gray!15}1.81} & \multicolumn{1}{c|}{6.86} & \multicolumn{1}{c|}{0.67} & \multicolumn{1}{c|}{1.39} & \multicolumn{1}{c|}{8.40} & \multicolumn{1}{c|}{4.83} & \multicolumn{1}{c|}{8.59} & \multicolumn{1}{c|}{0.08} & \multicolumn{1}{c|}{0.02} & \multicolumn{1}{c|}{299.94} & \multicolumn{1}{c|}{3.76} & 0.42 \\
\multicolumn{1}{c|}{} & FLOPS(M) & \multicolumn{1}{c|}{\cellcolor{gray!15}18.21} & \multicolumn{1}{c|}{53.98} & \multicolumn{1}{c|}{9.29} & \multicolumn{1}{c|}{114.83} & \multicolumn{1}{c|}{380.79} & \multicolumn{1}{c|}{38.88} & \multicolumn{1}{c|}{135.01} & \multicolumn{1}{c|}{12.25} & \multicolumn{1}{c|}{0.15} & \multicolumn{1}{c|}{287,909.00} & \multicolumn{1}{c|}{311.08} & 3.36 \\
\multicolumn{1}{c|}{} & T.T.(ms/iter) & \multicolumn{1}{c|}{\cellcolor{gray!15}12.62} & \multicolumn{1}{c|}{30.79} & \multicolumn{1}{c|}{27.83} & \multicolumn{1}{c|}{35.57} & \multicolumn{1}{c|}{87.58} & \multicolumn{1}{c|}{10.14} & \multicolumn{1}{c|}{28.56} & \multicolumn{1}{c|}{27.46} & \multicolumn{1}{c|}{1.47} & \multicolumn{1}{c|}{505.39} & \multicolumn{1}{c|}{9.75} & 3.51 \\
\multicolumn{1}{c|}{} & T.M.(GB) & \multicolumn{1}{c|}{\cellcolor{gray!15}0.03} & \multicolumn{1}{c|}{0.12} & \multicolumn{1}{c|}{0.05} & \multicolumn{1}{c|}{0.17} & \multicolumn{1}{c|}{0.47} & \multicolumn{1}{c|}{0.21} & \multicolumn{1}{c|}{0.24} & \multicolumn{1}{c|}{0.06} & \multicolumn{1}{c|}{0.02} & \multicolumn{1}{c|}{5.80} & \multicolumn{1}{c|}{0.15} & 0.03 \\
\multicolumn{1}{c|}{} & I.T.(ms/iter) & \multicolumn{1}{c|}{\cellcolor{gray!15}2.95} & \multicolumn{1}{c|}{6.88} & \multicolumn{1}{c|}{6.00} & \multicolumn{1}{c|}{6.02} & \multicolumn{1}{c|}{24.62} & \multicolumn{1}{c|}{1.70} & \multicolumn{1}{c|}{6.86} & \multicolumn{1}{c|}{3.81} & \multicolumn{1}{c|}{0.21} & \multicolumn{1}{c|}{156.33} & \multicolumn{1}{c|}{2.47} & 0.48 \\
\multicolumn{1}{c|}{} & I.M.(GB) & \multicolumn{1}{c|}{\cellcolor{gray!15}0.01} & \multicolumn{1}{c|}{0.03} & \multicolumn{1}{c|}{0.02} & \multicolumn{1}{c|}{0.98} & \multicolumn{1}{c|}{0.07} & \multicolumn{1}{c|}{0.16} & \multicolumn{1}{c|}{0.08} & \multicolumn{1}{c|}{0.02} & \multicolumn{1}{c|}{0.01} & \multicolumn{1}{c|}{1.40} & \multicolumn{1}{c|}{0.05} & 0.02 \\ \midrule
\multicolumn{1}{c|}{\multirow{6}{*}{\rotatebox{90}{Traffic}}} & Params(M) & \multicolumn{1}{c|}{\cellcolor{gray!15}3.49} & \multicolumn{1}{c|}{11.07} & \multicolumn{1}{c|}{7.72} & \multicolumn{1}{c|}{0.98} & \multicolumn{1}{c|}{14.65} & \multicolumn{1}{c|}{4.83} & \multicolumn{1}{c|}{11.09} & \multicolumn{1}{c|}{0.12} & \multicolumn{1}{c|}{0.02} & \multicolumn{1}{c|}{301.69} & \multicolumn{1}{c|}{3.76} & 0.42 \\
\multicolumn{1}{c|}{} & FLOPS(GB) & \multicolumn{1}{c|}{\cellcolor{gray!15}4.32} & \multicolumn{1}{c|}{15.60} & \multicolumn{1}{c|}{1.36} & \multicolumn{1}{c|}{10.47} & \multicolumn{1}{c|}{51.52} & \multicolumn{1}{c|}{6.45} & \multicolumn{1}{c|}{14.78} & \multicolumn{1}{c|}{4.66} & \multicolumn{1}{c|}{0.02} & \multicolumn{1}{c|}{288.72} & \multicolumn{1}{c|}{33.52} & 0.36 \\
\multicolumn{1}{c|}{} & T.T.(s/iter) & \multicolumn{1}{c|}{\cellcolor{gray!15}0.24} & \multicolumn{1}{c|}{9.93} & \multicolumn{1}{c|}{0.17} & \multicolumn{1}{c|}{0.18} & \multicolumn{1}{c|}{1.81} & \multicolumn{1}{c|}{0.04} & \multicolumn{1}{c|}{0.10} & \multicolumn{1}{c|}{0.17} & \multicolumn{1}{c|}{0.00} & \multicolumn{1}{c|}{5.86} & \multicolumn{1}{c|}{0.17} & 0.01 \\
\multicolumn{1}{c|}{} & T.M.(GB) & \multicolumn{1}{c|}{\cellcolor{gray!15}3.47} & \multicolumn{1}{c|}{11.34} & \multicolumn{1}{c|}{3.04} & \multicolumn{1}{c|}{9.50} & \multicolumn{1}{c|}{10.49} & \multicolumn{1}{c|}{2.95} & \multicolumn{1}{c|}{5.76} & \multicolumn{1}{c|}{11.33} & \multicolumn{1}{c|}{0.07} & \multicolumn{1}{c|}{5.86} & \multicolumn{1}{c|}{8.01} & 0.78 \\
\multicolumn{1}{c|}{} & I.T.(ms/iter) & \multicolumn{1}{c|}{\cellcolor{gray!15}56.77} & \multicolumn{1}{c|}{1,683.16} & \multicolumn{1}{c|}{80.83} & \multicolumn{1}{c|}{61.21} & \multicolumn{1}{c|}{151.24} & \multicolumn{1}{c|}{13.45} & \multicolumn{1}{c|}{31.60} & \multicolumn{1}{c|}{67.21} & \multicolumn{1}{c|}{0.20} & \multicolumn{1}{c|}{15.64} & \multicolumn{1}{c|}{55.10} & 3.48 \\
\multicolumn{1}{c|}{} & I.M.(GB) & \multicolumn{1}{c|}{\cellcolor{gray!15}1.23} & \multicolumn{1}{c|}{8.81} & \multicolumn{1}{c|}{1.21} & \multicolumn{1}{c|}{1.69} & \multicolumn{1}{c|}{0.75} & \multicolumn{1}{c|}{1.27} & \multicolumn{1}{c|}{1.84} & \multicolumn{1}{c|}{2.20} & \multicolumn{1}{c|}{0.04} & \multicolumn{1}{c|}{1.42} & \multicolumn{1}{c|}{2.44} & 0.59 \\ \midrule
\multicolumn{1}{c|}{\multirow{6}{*}{\rotatebox{90}{Weather}}} & Params(M) & \multicolumn{1}{c|}{\cellcolor{gray!15}1.85} & \multicolumn{1}{c|}{2.13} & \multicolumn{1}{c|}{0.75} & \multicolumn{1}{c|}{0.03} & \multicolumn{1}{c|}{11.21} & \multicolumn{1}{c|}{4.83} & \multicolumn{1}{c|}{0.50} & \multicolumn{1}{c|}{0.10} & \multicolumn{1}{c|}{0.02} & \multicolumn{1}{c|}{299.97} & \multicolumn{1}{c|}{3.76} & 0.42 \\
\multicolumn{1}{c|}{} & FLOPS(GB) & \multicolumn{1}{c|}{\cellcolor{gray!15}0.04} & \multicolumn{1}{c|}{0.05} & \multicolumn{1}{c|}{0.02} & \multicolumn{1}{c|}{0.04} & \multicolumn{1}{c|}{1.29} & \multicolumn{1}{c|}{0.10} & \multicolumn{1}{c|}{0.01} & \multicolumn{1}{c|}{0.05} & \multicolumn{1}{c|}{0.00} & \multicolumn{1}{c|}{291.21} & \multicolumn{1}{c|}{0.82} & 0.01 \\
\multicolumn{1}{c|}{} & T.T.(ms/iter) & \multicolumn{1}{c|}{\cellcolor{gray!15}19.04} & \multicolumn{1}{c|}{18.01} & \multicolumn{1}{c|}{27.85} & \multicolumn{1}{c|}{28.69} & \multicolumn{1}{c|}{91.59} & \multicolumn{1}{c|}{9.45} & \multicolumn{1}{c|}{37.85} & \multicolumn{1}{c|}{33.30} & \multicolumn{1}{c|}{1.38} & \multicolumn{1}{c|}{505.88} & \multicolumn{1}{c|}{9.89} & 3.53 \\
\multicolumn{1}{c|}{} & T.M.(GB) & \multicolumn{1}{c|}{\cellcolor{gray!15}0.04} & \multicolumn{1}{c|}{0.05} & \multicolumn{1}{c|}{0.09} & \multicolumn{1}{c|}{0.05} & \multicolumn{1}{c|}{1.21} & \multicolumn{1}{c|}{0.22} & \multicolumn{1}{c|}{0.05} & \multicolumn{1}{c|}{0.16} & \multicolumn{1}{c|}{0.02} & \multicolumn{1}{c|}{5.80} & \multicolumn{1}{c|}{0.02} & 0.04 \\
\multicolumn{1}{c|}{} & I.T.(ms/iter) & \multicolumn{1}{c|}{\cellcolor{gray!15}4.28} & \multicolumn{1}{c|}{5.48} & \multicolumn{1}{c|}{6.00} & \multicolumn{1}{c|}{4.11} & \multicolumn{1}{c|}{29.73} & \multicolumn{1}{c|}{1.66} & \multicolumn{1}{c|}{7.19} & \multicolumn{1}{c|}{5.10} & \multicolumn{1}{c|}{0.20} & \multicolumn{1}{c|}{156.27} & \multicolumn{1}{c|}{2.96} & 0.48 \\
\multicolumn{1}{c|}{} & I.M.(MB) & \multicolumn{1}{c|}{\cellcolor{gray!15}10.16} & \multicolumn{1}{c|}{17.05} & \multicolumn{1}{c|}{39.97} & \multicolumn{1}{c|}{14.45} & \multicolumn{1}{c|}{125.18} & \multicolumn{1}{c|}{34.88} & \multicolumn{1}{c|}{18.28} & \multicolumn{1}{c|}{36.03} & \multicolumn{1}{c|}{9.06} & \multicolumn{1}{c|}{1,397.18} & \multicolumn{1}{c|}{90.78} & 24.37 \\ \bottomrule
\end{tabular}
\label{Efficiency_app}
\end{table*}

\end{document}